\documentclass[11pt,letterpaper]{article}
\ifdefined\pdfminorversion
\fi

\usepackage[T1]{fontenc}
\usepackage{lmodern}
\usepackage[margin=1in,top=0.93in,bottom=0.95in,footskip=30pt]{geometry}
\usepackage{amsmath,amssymb}
\usepackage{graphicx}
\usepackage{xcolor}
\usepackage{booktabs,tabularx}
\usepackage[font=small,labelfont=bf,labelsep=period]{caption}
\usepackage[numbers,sort&compress]{natbib}
\usepackage{hyperref}
\usepackage{bookmark}

\definecolor{linkblue}{HTML}{174F76}
\hypersetup{
  colorlinks=true,allcolors=linkblue,
  bookmarksnumbered=true,bookmarksopen=true,bookmarksopenlevel=1,
  pdftitle={A Bayesian Framework for Evaluating Large Language Models as Synthetic Participants},
  pdfauthor={Konstantina Sokratous, Niels L. Bracher, Jerry M. Huang, Peter D. Kvam, Stefan T. Radev},
  pdfkeywords={Large language models, Adaptive experimental design, Cognitive modeling, Bayesian inference}
}
\newcommand{\doi}[1]{\href{https://doi.org/#1}{doi:\nolinkurl{#1}}}

\newcommand{\email}[1]{\href{mailto:#1}{#1}}

\makeatletter
\newcommand{\ps@participants}{%
  \let\@oddhead\@empty
  \let\@evenhead\@empty
  \def\@oddfoot{\normalfont\hfil\thepage\hfil
    \llap{\footnotesize\hyperref[tab:participant-guide]{Participant guide}}}%
  \let\@evenfoot\@oddfoot}
\makeatother

\newcolumntype{Y}{>{\raggedright\arraybackslash}X}
\newcolumntype{P}[1]{>{\raggedright\arraybackslash}p{#1}}

\NewDocumentEnvironment{promptquote}{+b}{%
  \begin{quote}
  \setlength{\fboxsep}{9pt}%
  \colorbox{black!6}{%
    \parbox{\dimexpr\linewidth-2\fboxsep\relax}{%
      \small\raggedright
      \setlength{\parskip}{0.45\baselineskip}%
      #1%
    }%
  }%
  \end{quote}
}{}

\title{A Bayesian Framework for Evaluating\\
       Large Language Models as Synthetic Participants}
\author{%
  Konstantina Sokratous\textsuperscript{1,*}\quad
  Niels L. Bracher\textsuperscript{2,\dag}\quad
  Jerry M. Huang\textsuperscript{2,\dag}\\[3pt]
  Peter D. Kvam\textsuperscript{3}\quad
  Stefan T. Radev\textsuperscript{2}}
\date{}

\makeatletter
\renewcommand{\maketitle}{%
  \begingroup\centering
  {\LARGE\bfseries \@title\par}
  \vspace{13pt}
  {\large \@author\par}
  \vspace{10pt}
  \footnotesize
  \textsuperscript{1}Department of Psychological Sciences, University of Missouri\\
  200 S. 7th St, Columbia, Missouri 65202, United States\par
  \vspace{4pt}
  \textsuperscript{2}Center for Modeling, Simulation, and Imaging in Medicine (CeMSIM)\\
  Rensselaer Polytechnic Institute, 110 8th Street, Troy, New York 12180, United States\par
  \vspace{4pt}
  \textsuperscript{3}Department of Psychology, The Ohio State University\\
  1835 Neil Avenue, Columbus, Ohio 43210, United States\par
  \vspace{8pt}
  \textsuperscript{*}Correspondence to \email{ksokratous@missouri.edu}\quad
  \href{https://orcid.org/0000-0003-4489-5494}{ORCID 0000-0003-4489-5494}\\
  \email{brachn@rpi.edu}\quad \email{huangm13@rpi.edu}\quad
  \email{kvam.4@osu.edu}\quad \email{radevs@rpi.edu}\\[2pt]
  \textsuperscript{\dag}These authors contributed equally to this work.\par
  \endgroup
  \vspace{12pt}
}
\makeatother

\begin{document}
\maketitle

\begin{abstract}
\noindent A central challenge in using large language models (LLMs) as synthetic participants is determining which inferences their responses can support. We introduce a general measurement framework that combines generative cognitive models, amortized Bayesian inference, and adaptive experimental design.
It enables efficient assessment of reliability, human-likeness of inferred preferences, and cross-task consistency.
Comparing valuations of risky and delayed rewards in 924 humans and five LLMs, we find that synthetic responses are more predictable, but exhibit markedly lower variance in risk attitudes and much shallower temporal discounting. Profile prompting shifts typical preferences but recovers little of the diversity observed in humans. Providing cross-task response histories does little to recover the human association between risk tolerance and patience. Finally, adaptive querying achieves low estimation error with 50--75\% fewer trials. Our framework provides a basis for building benchmarks that can be expanded across experimental paradigms and reused as models evolve.

\end{abstract}

\section{Introduction}

There is a growing interest in employing large language models (LLMs) as synthetic participants in behavioral research \cite{hussain2024tutorial, cui2025replication, ashokkumar2026predict}. The appeal is straightforward: by lifting recruitment constraints, LLM-based experimentation could enable researchers to screen experimental designs and manipulations at scale, informing the selection of targeted studies to conduct with human participants. Moreover, it is applicable to virtually any domain, from health-related digital twins for disease treatment and prevention \cite{Katsoulakis2024} to consumer research anticipating responses across market segments \cite{benomar2026personas}.

The scientific utility of synthetic participants depends on whether they preserve the properties of human behavior \textit{relevant to the intended inference targets}, even when they exhibit systematic discrepancies in other aspects of behavior. For psychological research, these properties include how individuals respond to experimental manipulations and how these sensitivities vary across individuals, or, perhaps more importantly, how they co-vary across tasks. Early LLMs were able to reproduce qualitative patterns in several classic behavioral experiments and economic paradigms \cite{aher2023llmGames,filippas2024LLMecon}. Across 70 preregistered survey experiments, GPT-4's predictions were strongly correlated with 469 observed treatment effects ($r= 0.85$), even as it systematically overestimated their magnitudes \cite{ashokkumar2026predict}. A similar inflation of effects was found in a 156 scenario-based experiments, even if LLMs capably matched direction and significance for most main effects \cite{cui2025replication}. Agreement at the aggregate level can coexist with considerable distortions of individual differences and relationships between variables \cite{argyle2023SimulateSamples,xie2026realismLLM,bisbee2024LLMsurvey}.

Conditioning on demographic identities or rich individual histories offers only partial remedies \cite{wang2025LLMflatten,peng2026LLMtwins}. For example, digital twins based on each participant's past answers to more than 500 questions showed only weak individual-level agreement with human responses (mean $r = 0.20$) across 19 studies \cite{peng2026LLMtwins}. Similarly, a global study of economic preferences found that synthetic responses explained only 1.3\% of the individual-level variance in human preferences \cite{Chen2026LLMpref}. A synthetic sample can thus make people's responses look more uniform than they are, despite matching the average responder.

Recent efforts to improve synthetic behavior include conditioning LLMs on examples of human decisions \cite{feng-etal-2025-noise}, fine-tuning them on large collections of behavioral experiments \cite{binz2025centaur} and providing descriptions of human decision processes \cite{zhu2026grounding}. Economic models have also been used to infer latent preferences from LLM choices \cite{cook2026llms}. But while LLMs can reproduce qualitative features of collective behavior, they can still miss its magnitude and temporal dynamics. Cognitive grounding can reduce some discrepancies and align synthetic responses with a human-calibrated reference, but improvements vary across models and experimental roles \cite{zhu2026grounding}, and the process remains largely heuristic. These developments motivate a general procedure for determining whether the characteristics inferred from synthetic responses are reliably measurable, comparable to those of humans, and coherent across experimental conditions.

\begin{figure}[!tbp]
    \centering
    \makeatletter
    \ifdefined\Gread@transgroupfalse
      \let\Gread@transgrouptrue\Gread@transgroupfalse
    \fi
    \makeatother
    \includegraphics[width=\linewidth]{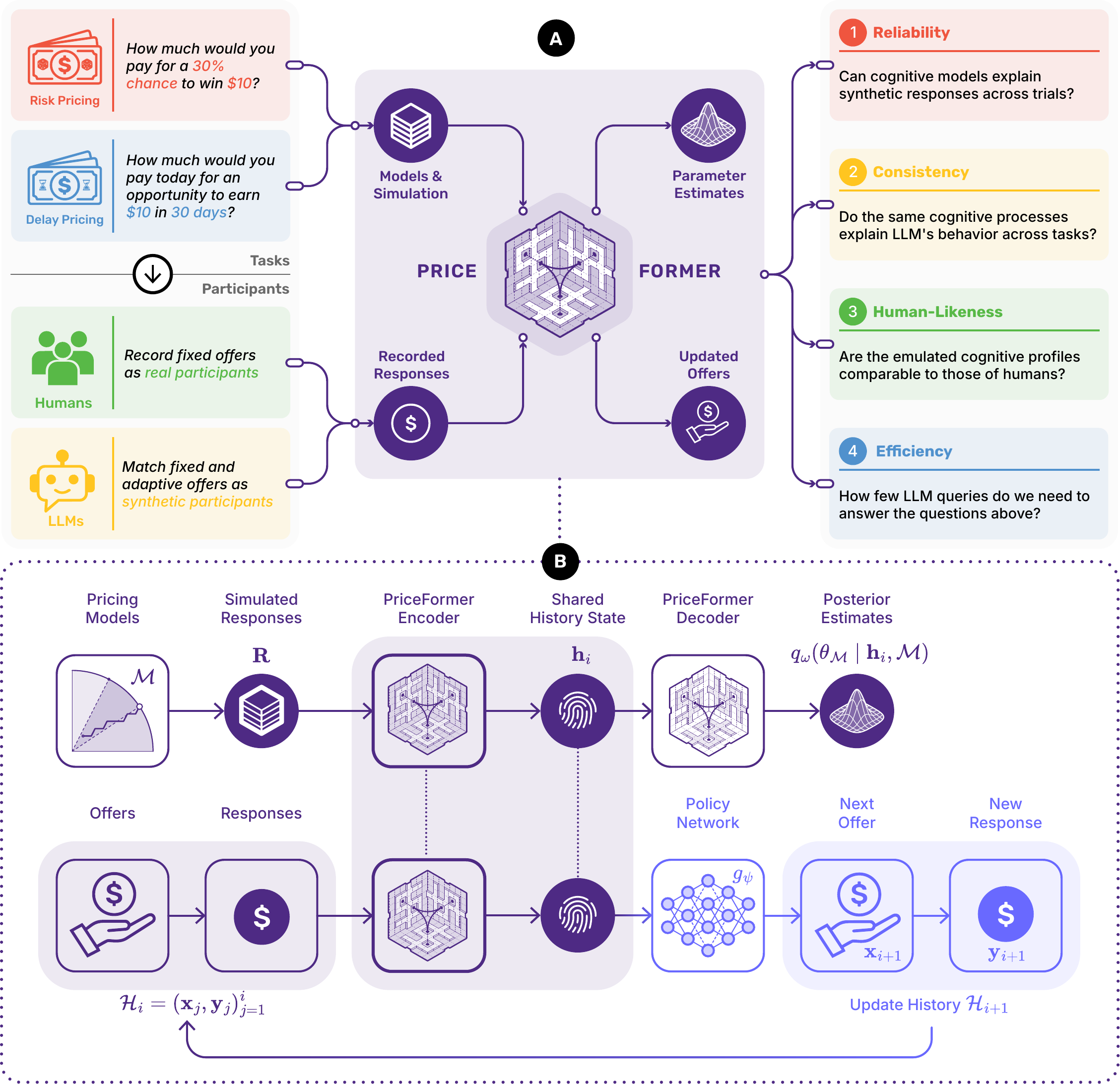}
    \caption{\textbf{Overview of the proposed framework.} \textbf{A} Humans and LLMs perform behavioral experiments, in this case responding to risky and delayed monetary offers. Task-performing cognitive models provide a common reference for both populations. A single meta-amortized estimator (PriceFormer) trained on simulations from these models estimates posterior distributions over cognitive parameters. Bayesian adaptive design selects informative offers based on previous responses. These components enable us to assess 1) reliability across trials; 2) relationships between preferences across tasks; 3) discrepancies between typical human and synthetic responses; and 4) increase the efficiency of preference measurement. \textbf{B} The PriceFormer architecture in detail. An encoder-decoder transformer enables posterior estimation of model parameters, while a policy network proposes the next trial given the past experimental history. }
    \label{fig:main}
\end{figure}

More often than not, assessing the fidelity of synthetic behavior requires examining higher-order structure that can only be inferred from the observed responses. For instance, examining the covariance between responses to differentially keyed items (e.g., such as forward versus reversed questionnaire items) revealed that ostensible persona differences among LLMs largely reflect directional response biases rather than differences in personality traits \cite{meyer2026apparent}.

Task-performing cognitive models \citep{kriegeskorte2018cognitive} are principled instruments for capturing such higher-order structure in behavioral data through interpretable parameters. Here, we develop an adaptive Bayesian measurement framework that treats these parameters as common inference targets for human and synthetic respondents. The need for such a measurement perspective becomes evident when considering the mixed evidence on the ability of LLMs to reproduce human behavior.

Our framework provides a common computational infrastructure for addressing the four key requirements for synthetic participants shown in \autoref{fig:main}. Given a family of cognitive models and experimental designs, we use the models to provide a common frame of reference for humans and synthetic participants. Their parameters characterize how individual behavior changes as a function of experimental manipulations \cite{kriegeskorte2018cognitive}. Building on meta-amortized cognitive modeling \cite{huang2026cogformer,huang2026meta}, we train a single posterior neural estimator on simulations across this collection, enabling rapid individual-level inference and uncertainty quantification for both human and synthetic participants without repeating the computationally expensive iterative fitting \cite{radev2020bayesflow}.

Since our framework is grounded in a Bayesian workflow, posterior predictive checks and misspecification diagnostics \cite{schmitt2024detecting} allow us to assess whether a cognitive model that describes human behavior can also adequately account for synthetic responses. Even when a common model describes both populations, the estimated parameters can reveal systematic and interpretable differences in behavioral sensitivities and individual variability that are difficult to discern from raw responses. Across tasks, comparing the joint distributions of separately estimated cognitive parameters allows us to assess whether synthetic participants reproduce the associations observed in humans.

Our framework additionally uses these estimates to optimize data acquisition, minimizing cost and maximizing the information value of elicited responses. Building on methods for jointly amortizing inference and adaptive design \cite{huang2025aline,bracher2026jadai}, we use a policy that uses each participant's previous responses to select informative new trials. This aims to reduce the number of LLM queries needed to measure and estimate preferences accurately. Both the posterior estimator and adaptive policy are trained on simulations from cognitive models, allowing them to be reapplied between LLMs, elicitation conditions, and model updates within the specified design and model space. Additional cognitive models and experimental paradigms can be incorporated by expanding the training simulations, providing a way to develop increasingly comprehensive human benchmarks.

We illustrate our framework in two valuation tasks involving risky and delayed outcomes, comparing 924 human participants with five LLMs, including one fine-tuned specifically on human behavioral data. We show that the predictability and steerability of synthetic responses can coexist with substantial discrepancies in individual variability and cross-task preference structure. Furthermore, we demonstrate that adaptive experimental design can drastically reduce the number of queries needed to estimate individual preferences and make comparisons between samples (e.g., human and synthetic). Our findings highlight the utility of our framework for evaluating synthetic responders from a model-based perspective.

\section{Results}
\label{sec:results}

For each valuation task (risk and delay), we fitted a cognitive model to the prices elicited from 924 humans and five LLMs. Our comparisons do not assume that humans and LLMs generate prices through the same cognitive mechanisms. Rather, the models provide a common ``scale'' for quantifying how their valuations respond to experimental manipulations. We first establish whether the inferred preference parameters can be interpreted as reliable measures of individual differences in synthetic participants.

\subsection[Experiment 1: Reliability and predictive adequacy of preference measurement]{Experiment 1: Reliability and predictive adequacy\\of preference measurement}
\begin{figure}
    \centering
    \includegraphics[width=\linewidth]{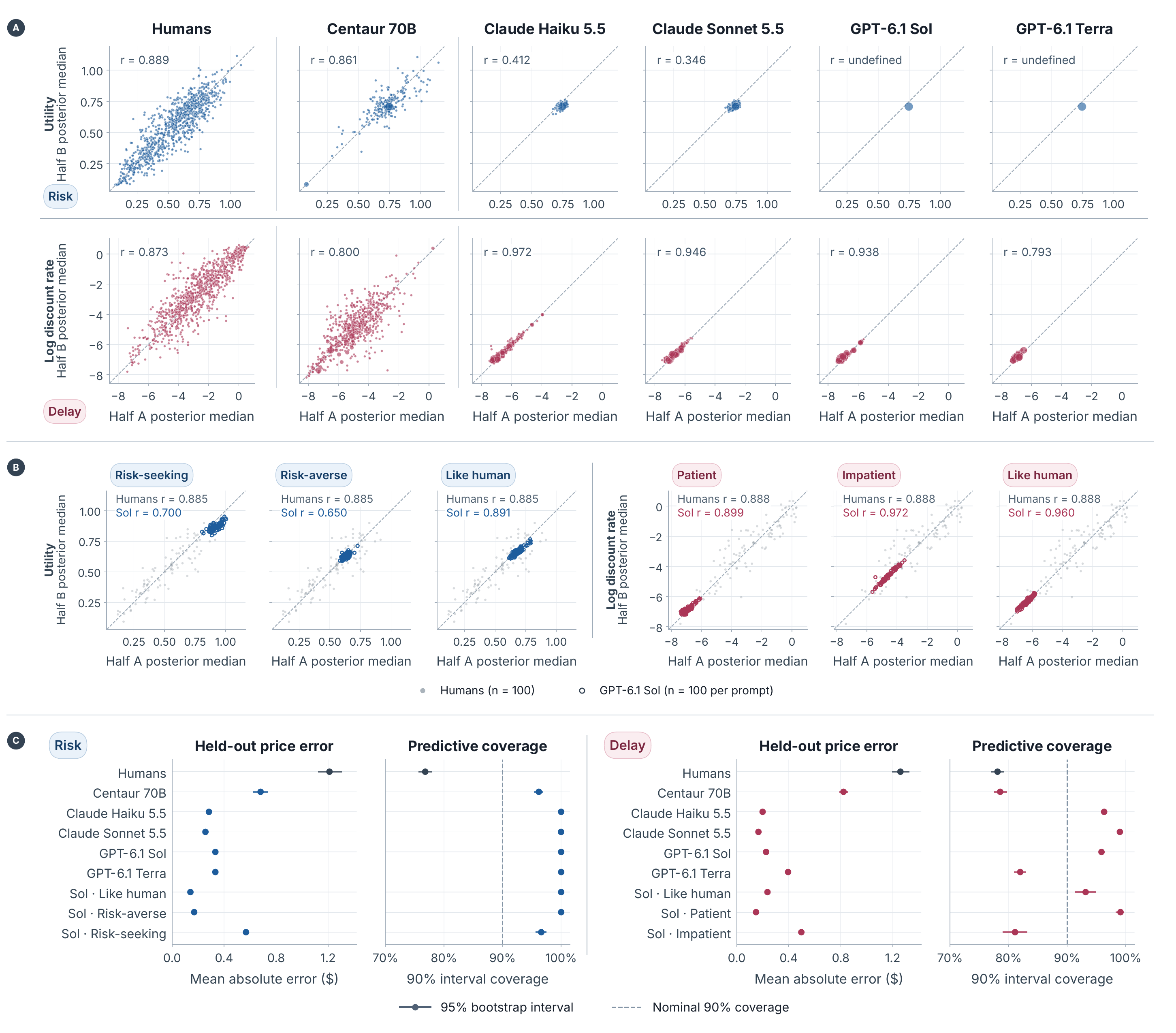}
    \caption{\textbf{Split-half reliability and held-out price prediction.} \textbf{A} Posterior medians for risk utility and log discount rate from 20 offers split into two halves, shown for 924 humans and five LLMs with split-half correlation $r$. \textbf{B} The same split compares a random subsample of 100 humans, used in both tasks, with 100 GPT-6.1 Sol (\emph{light}) histories per cognitive profile and task. \textbf{C} Mean absolute error and coverage of central 90\% predictive intervals for 10 offers predicted from the other 10. Near complete coverage for four LLMs in the risk task indicates that their prices varied less than the fitted model anticipated.}
    \label{fig:split-half}
\end{figure}

First, we test whether our cognitive models can account for synthetic responses consistently across trials. This is a prerequisite for interpreting their fitted parameters as measurements of preference along with their resulting distributions, rather than just as a description of noise. We divided the 20 questions in each task into two complementary sets of ten and independently estimated the preference parameters from each half. Human participants showed strong agreement between the two sets of estimates for both risk $r=0.889$ and delay $r=0.873$, \autoref{fig:split-half}A). The pricing models and tasks therefore measure stable individual differences in human participants. Any shortfall in LLMs can be attributed to synthetic participants rather than to the measurement instrument.

Among LLMs, reliability depended strongly on the task. In the delay task, split-half correlations ranged from $0.793 - 0.972$ and exceeded the human benchmark for three out of five models. Whatever distinguished one LLM session from another, the model read it as a stable discounting tendency at least as consistently as it did for people. In the risk task, Centaur approached human reliability $r=0.861$, as opposed to the weaker correlation for Haiku $r=0.412$ and Sonnet $r=0.346$. For these two models, the utility parameter estimated from one half of the questions carried little information about the other half. Differences between their sessions in risk pricing were therefore largely not stable dispositions and a study of risk attitudes built on these models would mostly measure noise. The same models here were reliable in one task but not in the other suggesting that reliability is a property of a particular model and task and it must be established separately for each paradigm in which a synthetic participant is used.

At the other extreme, Sol and Terra produced identical responses across 800 sessions. Therefore, split-half reliability could not be computed for them. Their responses were perfectly consistent but were in effect a single respondent repeated 800 times. Adding sessions adds no information about a population and treating such sessions as independent participants would overstate the evidence for any effect. Consistency of responses and measurable individual differences are distinct properties of a synthetic sample. Only the latter supports inferences about variation between people.

We explored whether prompting Sol to adopt a particular profiles shifted the inferred preferences consistently. We instructed the LLM to respond `like a human' or to adopt specific attitudes toward risk or delay (Fig.~\ref{fig:split-half}B). The median utility parameter rose from 0.630 under the risk-averse prompt to 0.962 under the risk-seeking prompt and the median log discount rate increased from $-7.183$ under the patient prompt to $-4.527$ under the impatient prompt. This ordering held in both halves of all 12 splits. Interestingly, even identical instructions produced reliably different preferences across sessions. Within each prompting condition, split-half correlations ranged from $0.650$ to $0.891$ for risk and from $0.899$ to $0.972$ for delay. For risk such between-session variation was absent at baseline. A single sentence of instruction can thus serve as an experimental condition whose effect we can quantify in terms of cognitive model parameters.

Finally, we looked at whether the inferred cognitive parameters could predict responses to previously unseen offers that had not been used to estimate them. This tests whether the model captures the process that generates the prices instead of simply summarizing them. We fitted the model to one half of each respondent’s prices and predicted the remaining half, then reversed the roles of the two halves to obtain predictions for all 20 questions. Held-out errors were lower for all five LLMs than for humans in both tasks (Fig.~\ref{fig:split-half}C, \autoref{tab:held_out_prediction}). The same cognitive model thus describes synthetic pricing at least as well as human pricing, so the human versus LLM comparisons in the following experiments are not undermined by a poorer fit to the LLM data.

It must be clarified, however, that a lower prediction error does not indicate greater human-likeness. The nominal 90\% posterior predictive intervals contained more than 99.9\% of the risk responses generated by Haiku, Sonnet, Sol and Terra. These models varied less from trial to trial than the stochastic process assumed by the cognitive model, and their prices were easier to predict precisely because they lacked the trial-to-trial variability that characterizes human valuation. A researcher who evaluated synthetic participants by predictive accuracy alone would conclude that they are all well described and possibly even better described than humans. It is the calibration of the predictions that reveals a qualitative difference in how humans and LLMs generate responses.

\subsection[Experiment 2: Human–LLM differences in preferences and individual variability]{Experiment 2: Human–LLM differences in preferences\\and individual variability}
\begin{figure}
    \centering
    \includegraphics[width=\textwidth]{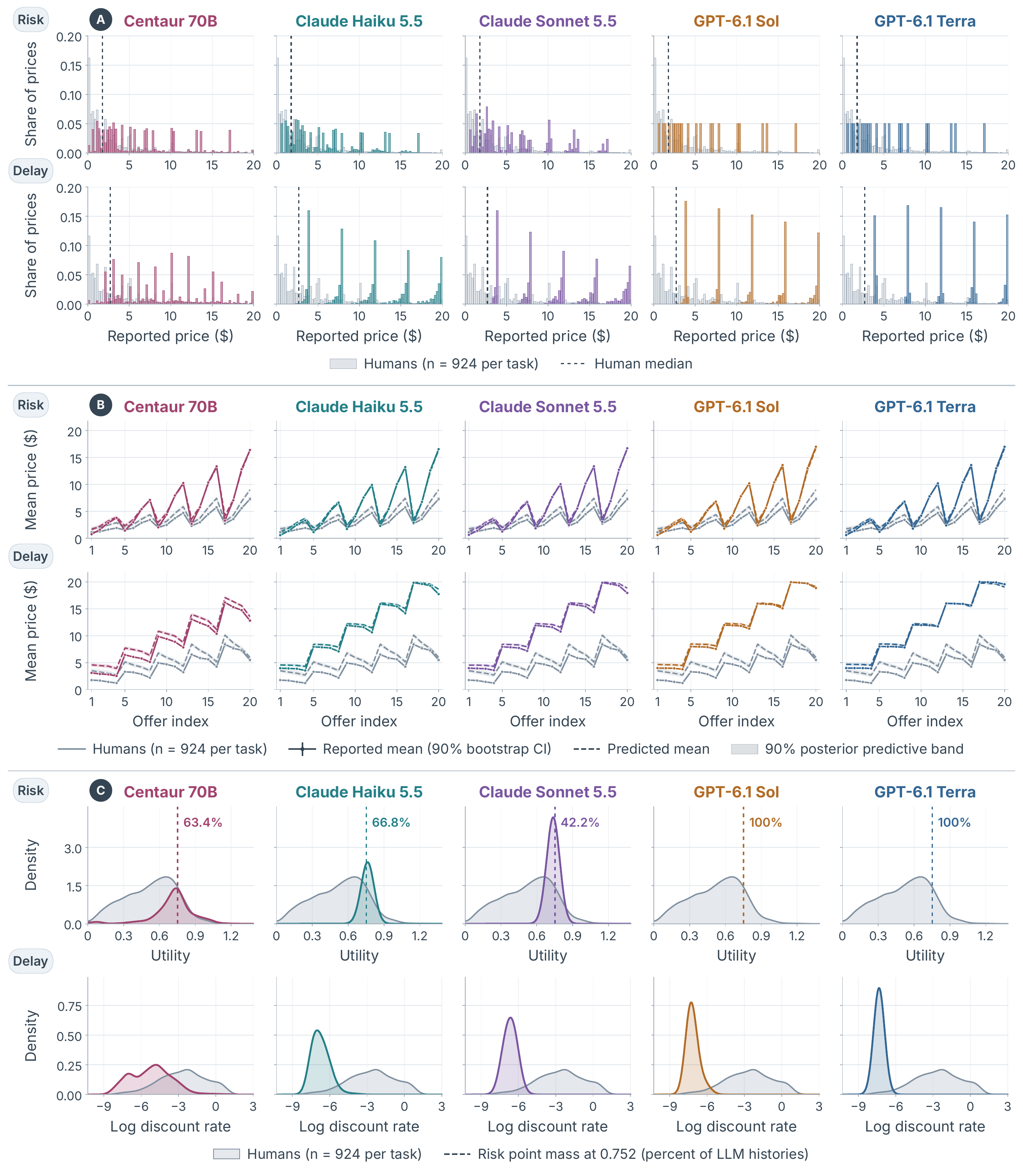}
    \caption{\textbf{Human and LLM prices and inferred preferences. LLMs reported higher prices and showed less variation in inferred risk preferences than humans.} Five LLMs compared with 924 humans on the same 20 offers per task with risk and delay. \textbf{A} Reported price distributions pooled across offers. \textbf{B} Mean reported and predicted prices by offer. Whiskers show 90\% bootstrap intervals, and shading shows 90\% posterior predictive bands after fitting all 20 prices. \textbf{C} Distributions of posterior median utility and log discount rate. Percentages mark the share of LLM histories at utility \(0.752\).}
    \label{fig:human-likeness}
\end{figure}

\begin{figure}
    \centering
    \includegraphics[width=0.98\linewidth]{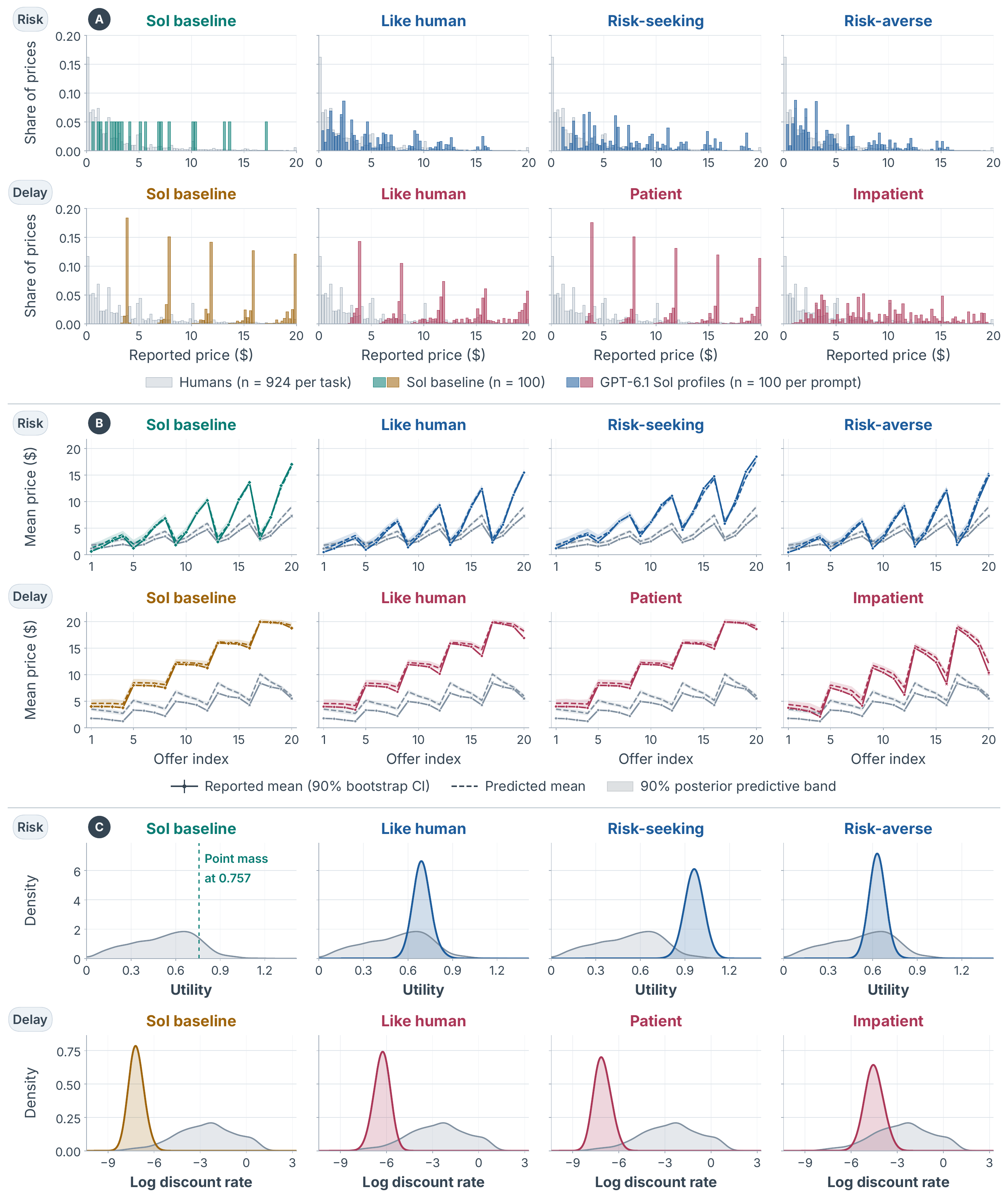}
    \caption{\textbf{Human and GPT-6.1 Sol responses across prompt profiles. `Human-like prompting' moved Sol's median preference estimates toward human values.} Each task compares 924 humans with 100 Sol histories per condition on the same 20 offers. \textbf{A} Reported price distributions pooled across offers. \textbf{B} Mean reported and predicted prices by offer, with 90\% bootstrap intervals and 90\% posterior predictive bands after fitting all 20 prices. \textbf{C} Distributions of posterior median utility and log discount rate. The dotted line marks the baseline risk utility point mass at \(0.757\). Under the \emph{like-human} prompt, the interquartile range of risk utility was about one-ninth of the human range.}
    \label{fig:human-vs-sol}
\end{figure}

We next looked at whether synthetic participants reproduced the behavioral and cognitive characteristics of humans. This property matters most when LLM responses are used to anticipate how people would respond to a new product or a policy or an experimental manipulation. Both populations responded to the same 20 questions per task and their parameters inferred from reported prices alone using the same task-specific models and posterior estimator. Across all five LLMS, median valuations were higher than those of humans for both risky (\$4.30--\$4.80 versus \$1.77) and delayed rewards (\$8.00--\$11.95 versus \$2.70; Fig.~\ref{fig:human-likeness}A). Used as stand-ins for consumers or participants, any of these models would therefore overstate how much people are willing to pay for uncertain or delayed outcomes.

The size of this discrepancy depended on the question. Increasing the probability of winning \$20 from 15\% to 85\% raised mean human valuations from \$2.72 to \$7.27. LLM valuations rose from \$2.90 - \$3.29 to \$16.40-\$17.00, close to the expected values of the expected values of the two gambles (\$3 and \$17). The LLMs thus priced gambles at approximately their expected value, as a normative rational agent would (specifically OpenAI models did exactly that in the baseline conditions with 0 variation, multiplying always the payoff with the probability of winning, consistent with Expected Utility Theory). Humans, by contrast, valued high-probability gambles far below their expected values. This pattern is consistent with the hyper-rationality for LLM-based digital twins \cite{peng2026LLMtwins}. A further consequence is that LLM agreement depends on which offers are examined. An evaluation restricted to low-probability gambles would have found close correspondence between human and synthetic participants, and only offer spanning full range revealed the divergence. Posterior predictive checks reproduced these offer-specific differences (Fig.~\ref{fig:human-likeness}B). The parameter differences reported below genuine differences in behavior and not just a failure of the model to fit either population.

Characterizing each respondent with a common set of parameters allowed us to separate the ways in which a synthetic sample can differ from a human one in its typical preference and in how much preferences vary across individuals (Fig.~\ref{fig:human-likeness}C). In the risk task, median utility across all five LLMs was $0.752$ compared with $0.553$ in humans, so the typical synthetic participant was less risk-averse than the typical person. More strikingly, between $42.2\%$ and $100\%$ of synthetic response histories within each model yielded the same utility estimate, as opposed to human estimates that varied widely (IQR, $0.361$-$0.688$). The synthetic samples thus collapse largely onto a single risk attitude. This reproduces at the level of latent preferences, the compression of variation previously documented for survey responses \cite{bisbee2024LLMsurvey,wang2025LLMflatten}. Such a sample could at best approximate the human average, but it could not in any case represent the range of risk attitude on which individual difference research and market segmentation depend.

In the delay task, median log discount rates ranged from $-7.38$ to $-5.10$ across LLMs, compared with $-2.55$ in humans. Under the hyperbolic discount function, the payoff weight falls to one half at a delay of $1/\kappa$ days. For the median human this is about 13 days, but for the LLMs it is between roughly 5 months and 4 years. Synthetic participants were thus far more patient than people, which contrasts an earlier report that GPT models were less patients than humans \cite{goli2024Frontiers}. The reversal suggests that LLM time preferences are not a fixed property of the technology but change across model generations and must be re-measured as models are updated. Centaur, which was fine tuned on human data \citep{binz2025centaur}, showed the greatest overlap with the human distribution of discount rates. This suggests that exposure to human behavior instead of general LLM capability alone, may be what brings synthetic heterogeneity closer to that of humans. Individual-level cognitive modeling thus separates two kinds of discrepancy. Errors in the typical preference might be in principle corrected, whereas missing heterogeneity determines whether a synthetic sample can be used to study variation between people at all.

We then asked whether instruction-induced profiles could close these gaps (Fig.~\ref{fig:human-vs-sol}). As previously mentioned, Sol was instructed to respond either `like human' or like a `risk-averse/risk-seeking', `patient/impatient' human. In the `like human' prompt, utility shifted from $0.752$ to $0.692$ and its median log discount rate from $-7.24$ to $-6.19$. Both estimates moved towards human medians, but remain still well short of them.

The model's default notion of a human respondent appears to be a person who is more tolerant of risk and more patient than the people in our sample. Among the prompts we tested, the medians closest to human values were obtained only when the model was explicitly instructed to be risk-averse or impatient. To obtain human-like synthetic preferences, a research would therefore need to know in advance the direction in which humans deviate from the model's default, which is precisely the information synthetic participants are meant to supply.

Prompting also changed the location of the preference distribution but not its spread. Under the human-like prompt, the IQR of the utility parameter estimates was approximately nine times narrower than in humans ($0.037$ versus $0.327$), despite comparable split-half reliability. Synthetic sessions differed from one another consistently, but only slightly. Because reliability is a correlation, it is sensitive to how much individuals differ, and a reliable synthetic sample can still underrepresent human heterogeneity by almost an order of magnitude.

\subsection{Experiment 3: Cross-task structure of synthetic preferences}

\begin{figure}
    \centering
    \includegraphics[width=\linewidth]{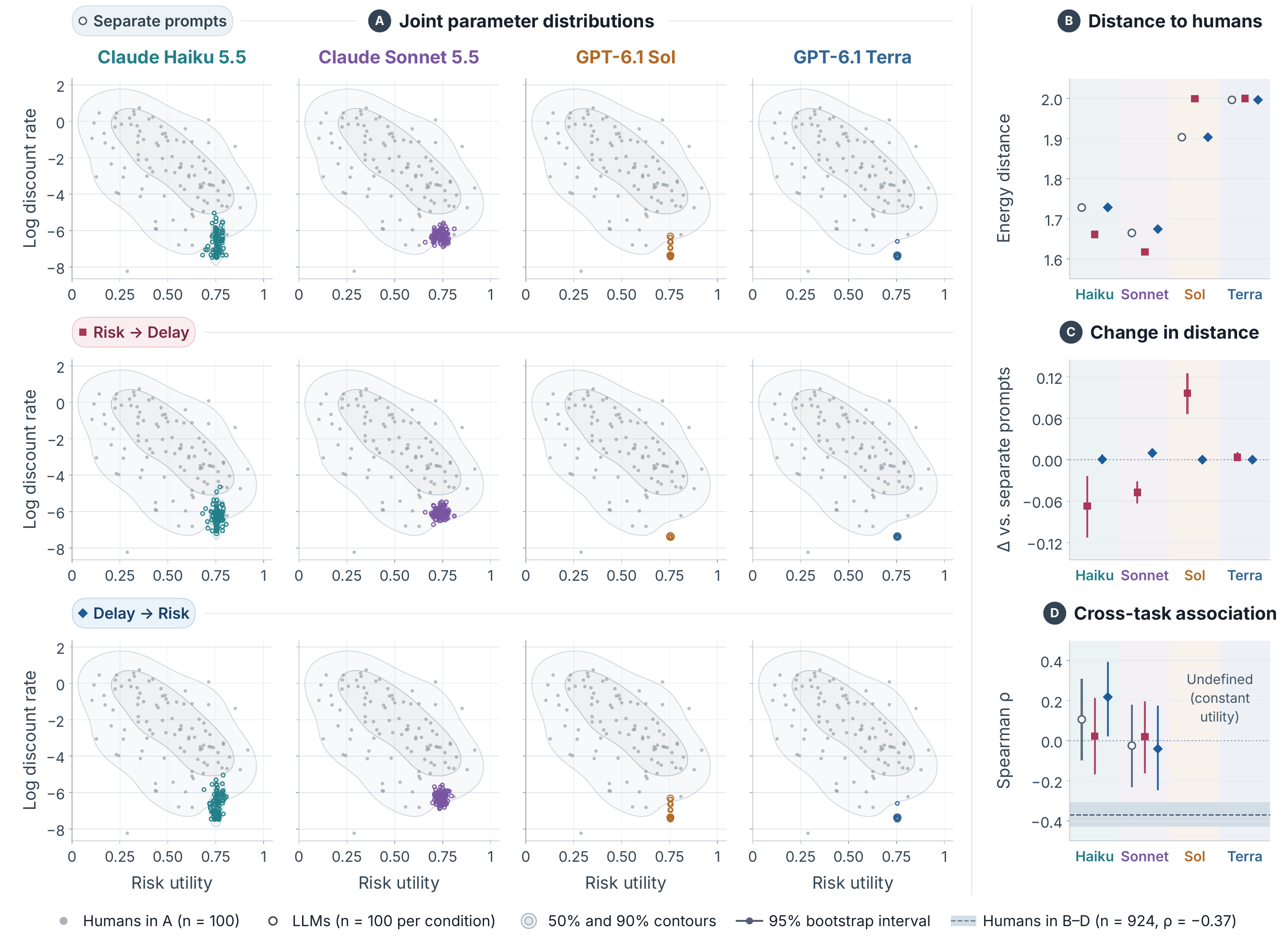}
\caption{\textbf{Cross-task consistency of human and synthetic preferences.} \textbf{A} Joint distributions of inferred utility exponents and log discount rates under independent and history-conditioned prompting. Contours enclose 50\% and 90\% of the estimated probability mass. \textbf{B} Energy distance between human and synthetic preference distributions. \textbf{C} Change in energy distance relative to separate prompting. \textbf{D} Spearman correlations between risk and time preferences, with the human reference shown as a dashed line and 95\% bootstrap intervals shown by error bars and shading. Providing risk histories brought Haiku and Sonnet closer to the human preference distribution, with correlations near zero. Each condition includes 100 response pairs per LLM. Human comparisons use 100 participants in \textbf{A} and 924 in \textbf{B-D}.}
\label{fig:cross_task_consistency}
\end{figure}

A synthetic participant that is coherent within each task may still fail to behave as a single individual across tasks. This matters whenever researchers want to study how preferences relate to one another or to predict a person's behavior in one domain from their behavior in another. We addressed this question by examining the joint distribution of the parameters inferred from the two tasks. Among human participants, the utility and log discount rate were negatively associated (Spearman's $\rho = -0.370$, 95\% CI $[-0.429,-0.308]$; Fig.~\ref{fig:cross_task_consistency}A,D). People who were more tolerant of risk also tended to discount delayed rewards less steeply. In humans, risk and time preferences therefore share a common component, consistent with a valuation process shared across two tasks \cite{sokratous2026TimeFlips}. The association provides a reference that any synthetic population intended to represent individual should reproduce.

When responses are elicited independently, an LLM has no access to its earlier decisions so a lack of cross-task coherence could simply reflect the absence of memory. We ran this experiment to supply each model with its complete set of responses from one task as context when eliciting responses to the other, giving it a behavioral history from which it could infer a consistent identity. Condition delay responses on risk histories reduced the energy distance between human and synthetic preference distributions for Haiku ($\Delta = -0.067$) and Sonnet ($\Delta = -0.047$). It increased the distance for Sol ($\Delta = 0.096$) and changed it little for Terra (Fig.~\ref{fig:cross_task_consistency}B,C). Conditioning risk responses on delay histories produced no comparable improvement for any model. Behavioral context can therefore make synthetic preferences more human-like but it can also make them less so, and its effect depends both on the model and the direction in which information is passed. Supplying a model with its own history is thus not a general remedy and its effect must be verified for each model and task.

The improvements for Haiku and Sonnet concerned the distribution of each preference separately, not the relation between them. After conditioning on risk histories, the correlation between risk and time preferences remained close to zero for both (Haiku $\rho = 0.022$ and Sonnet $\rho = 0.020$), far from the human value of $-0.370$. Sol and Terra produced identical utility estimates across all sessions and prompting conditions, so cross-task correlations could not be defined for these models.

\subsection[Experiment 4: Efficient preference measurement through adaptive acquisition]{Experiment 4: Efficient preference measurement\\through adaptive acquisition}
\begin{figure}
    \centering
    \includegraphics[width=\linewidth]{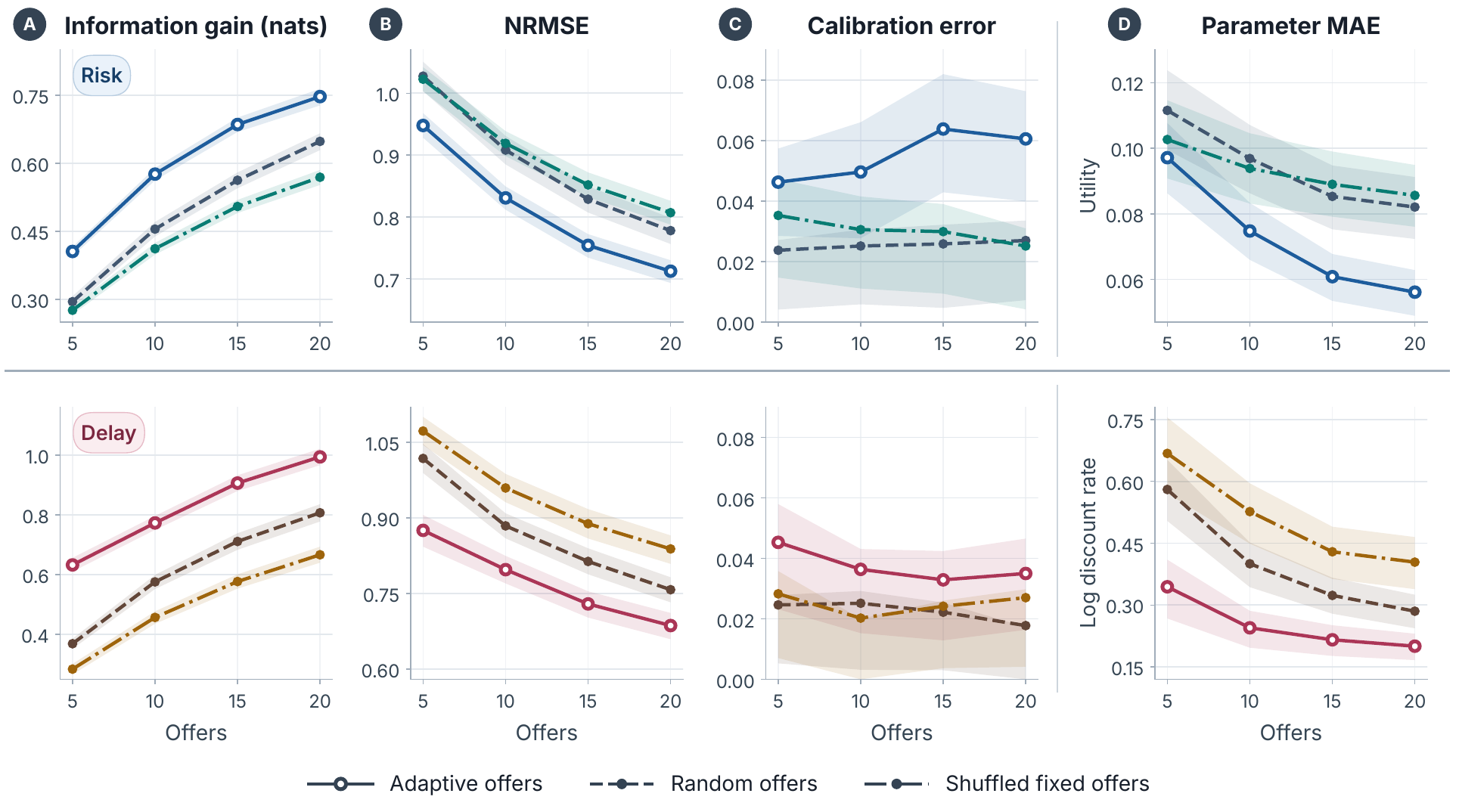}
    \caption{\textbf{Information gain and recovery with adaptive offers. Adaptive offers recovered preferences with far fewer trials in simulations.} Adaptive, random, and shuffled fixed designs were compared at 5--20 offers for 200 simulated participants per task, with response times masked. Risk is shown above delay. \textbf{A} Information gain (nats). \textbf{B} Normalized recovery error. \textbf{C} Credible-interval calibration error. \textbf{D} Mean absolute error for risk utility or the log discount rate. Shading shows pointwise 95\% bootstrap intervals. Ten adaptive risk offers and five adaptive delay offers achieved lower point-estimation errors than 20 shuffled fixed offers. Higher calibration error under adaptive elicitation indicates less reliable uncertainty estimates.}
    \label{fig:in-silico}
\end{figure}

The analyses above required 20 questions per task and session, repeated across hundreds of sessions, several models and several elicitation conditions. Every offer to an LLM is a query with a monetary and computational cost. Whether synthetic participants can be audited routinely for example after each model update, therefore depends on how many questions are needed to estimate their preferences. In the final experiment, we asked whether adaptive design optimization (ADO) could recover preference parameters from fewer offers. For 200 simulated participants per task, the adaptive policy selected each new proposed question based on the prices elicited so far (see \autoref{fig:in-silico}). At 20 offers, ADO yielded 0.75 nats of information gain in the risk task and 0.99 nats in the delay task, compared with 0.65 and 0.81 nats, respectively, for offers sampled at random from the same range. Choosing offers in light of earlier responses therefore extracts more information per query than a non-adaptive design of the same length.

With one offer per LLM query, these benchmarks correspond to 50\% fewer calls per session for risk and 75\% fewer for delay relative to the 20-offer fixed design. Combined with an amortized estimator that needs no refitting for new data, a fixed query budget can therefore cover two to four times as many independent conditions. This is particularly important for questions such as the ones addressed in Experiments 1-3. Estimating reliability, characterizing heterogeneity and testing cross-task structure all require many sessions per condition, and the number of conditions grow quickly with every model, prompt, and elicitation format considered.

\section{Discussion}
\label{sec:discussions}

The case for synthetic participants rests on the simple premise that a collection of LLM responses can stand in for a collection of people. Our framework makes this premise empirically testable by grounding the evaluation of synthetic participants in cognitive models that characterize individual behavior. Combining these models with meta-amortized Bayesian inference and adaptive design optimization enabled us to examine multiple properties of human and synthetic behavior within the same evaluation, efficiently and across experimental paradigms. We demonstrate this by fitting the same cognitive models to over 900 people and five different LLMs in two canonical willingness-to-pay valuation tasks.

By the standards most often used to vet synthetic participants, LLMs appeared exemplary. Their responses were reliable, more predictable than those of humans and steerable by a single sentence of instruction. By the standard that matters most for behavioral science, however, they fell short. None reproduced the diversity of human risk attitudes. None of the models we could assess reproduced the link between risk and time preferences that characterizes people, even when given their own earlier decisions as context. Their predictability arose from lacking the variability of human valuation, not from capturing it directly or indirectly. Synthetic participants can thus be reliable, predictable, and steerable, and still fail to describe a population because consistency trades off with individuality.

Our framework renders these discrepancies measurable by characterizing human and synthetic respondents through a common set of cognitive parameters. This allows us to distinguish four dimensions of behavioral fidelity that aggregate comparisons often obscure: typical preferences, between-individual variation, within-individual variability, and cross-task structure. Bayesian model criticism further allows us to assess the adequacy of these measurements and identify discrepancies in the variability of observed and predicted responses. Meta-amortized inference and adaptive design make such assessments computationally efficient and reusable across experimental paradigms. The question thus shifts from whether LLMs behave like humans, which has no single answer, to \textit{whether a synthetic population preserves the behavioral properties required for a particular scientific inference}.

Our framework also helps reconcile the optimism and the skepticism in the literature by demonstrating how agreement at aggregate level can coexist with substantial discrepancies in individual behavior. LLM valuations increased with probability but the magnitude of this increase and the underlying distribution of risk preferences differed sharply from those of humans. In the end, the most predictable synthetic respondents were the least human-like. LLMs priced gambles at almost exactly its expected value, acting surely as rational, risk neutral agents. But this came at a cost of severely . Systematic departures from expected utility are among the most foundational findings in behavioral decision research \cite{kahneman1979prospect}. When synthetic participants behave ``hyperrationally'' \cite{peng2026LLMtwins}, they erase the very phenomenon an experiment is intended to induce.

A particularly important advantage of our approach is its potential longevity in a rapidly evolving technological landscape. Behavioral findings about particular LLMs have a limited shelf life, as their responses can change anytime (e.g., across updates). The amortized artifacts in our framework are trained on simulations from external (i.e., ``timeless'') models. Consequently, any LLM succession can be evaluated using the same trained estimator, policy, and human reference within the specified model and design space. In simulations, adaptive design recovered preference parameters with comparable accuracy using half as many risk offers and a quarter as many delay offers. These efficiency gains make it practical to repeat evaluations as new models emerge. The framework can thus outlive the particular LLMs investigated here and provide a consistent basis for tracking changes in their behavior over time.

Researchers can adapt our framework to their own domain by specifying a collection of generative cognitive models, priors over their parameters, and experimental designs under which responses can be simulated. We provide all the computational machinery online for training a common posterior estimator across a collection, conducting model validation, and learning adaptive design policies as long as the simulations are differentiable with respect to the design variables. With suitable human reference data, researchers can then use these tools to evaluate synthetic participants within their own paradigms.

The flexibility opens up the possibility of progressively expanding the assessment of synthetic participants. Researchers could incorporate additional models and extend to multiple other paradigms, all within a unified framework. Extending amortization over additional cognitive models, domains, and paradigms would allow us to build an increasingly comprehensive human benchmark that encompasses both the variability of individual cognitive profiles and the relationships between them. Such a benchmark could serve as a quantitative reference for assessing the fidelity of any synthetic behavioral experiment.

\textbf{Limitations and outlook.} Our comparisons are necessarily conditional on the cognitive models we employ, which may be differentially misspecified for human and synthetic behavior. However, we use cognitive models as measurement instruments rather than mechanistic accounts of LLM behavior. Their parameters characterize the computational phenotype of each respondent without assuming that humans and LLMs implement the same cognitive processes. Unlike descriptive summary statistics, generative cognitive models also yield predictions about behavior under new experimental conditions.

Furthermore, our empirical evaluation is restricted to two valuation tasks and a particular human reference population. Extending these evaluations across cognitive models, experimental paradigms, and human populations remains an important next step. Finally, although our framework quantifies discrepancies between human and synthetic behavior, it does not prescribe how to correct them in a principled way. One promising avenue would be to equip LLMs with modular simulation `skills' or `routines' that implement cognitive models of human behavior (where desired or necessary) or perhaps, sample individual level cognitive profiles from empirically estimated population distributions. Conditioning responses across tasks on a shared sampled profile could provide means of recovering human behavior and its heterogeneity from cross-task structure and become a pertinent direction for future research.

\section{Conclusion}
\label{sec:conclusion}

The appeal of synthetic participants lies in what they promise to tell us about people without having to collect human data. Had we relied exclusively on synthetic participants, we might have overlooked some of the key individual differences and relationships that behavioral science seeks to explain. Our framework makes it possible to identify where substitutions preserve scientific conclusions and where they risk distorting them, by providing a principled evaluation layer for synthetic participants and quantitative targets against which future attempts to steer their behavior can be assessed.
As cognitive models, human reference data and experimental designs accumulate, so too can our understanding of the scientific uses and limitations of artificial behavior. While the capabilities of LLMs are arguably a fluid moving target, the scientific standards by which we evaluate synthetic participants can remain principled. We argue that amortized Bayesian inference and adaptive design make such evaluations efficient and responsive to tractability constraints. Future work should explore the generalizability of our approach across broader classes of cognitive models and experimental paradigms.

\section{Methods}
\label{sec:methods}

Previously, research compared experimental effects between humans and LLMs \cite{cui2025replication,ashokkumar2026predict} and used economic models to infer preferences from LLM choices \cite{cook2026llms}. We extend these approaches by fitting the same generative cognitive models to human and LLM responses and using those models to guide data collection. Bayesian posteriors quantify uncertainty about each participant's latent preferences and posterior predictions on held-out trials help distinguish poor cognitive model fit from differences in inferred preferences between humans and LLMs.

Adaptive design optimization selects each new trial based on the responses already observed, with the goal of resolving parameter uncertainty in fewer queries \cite{bracher2026jadai}.
Meta-amortization makes this framework flexible by training a single posterior estimator across a class of cognitive models, tasks and experimental designs \cite{huang2026cogformer, huang2026meta}.
After training, the estimator can be reused for new response histories without refitting.
And as new questions arise, the training simulations can be expanded to include alternative models of risk and delay, or designs that elicit both choices and prices, and even additional behavioral tasks.

Collecting matched human data across these extensions would allow us to build a broader benchmark for testing whether LLMs reproduce typical human preferences and their diversity across individuals, and perhaps even how they relate across tasks.

\subsection{Pricing models}
\label{ssec:pricing-models}

Preference measurement in humans and LLMs illustrates why agreement on one level can be insufficient. Recently, researchers used respondent profiles to simulate six economic preferences including risk-taking and patience across 74 countries for over 60,000 participants \cite{Chen2026LLMpref}. The results suggest that simulations can recover the direction of demographic gradients particularly well for risk-taking (among other) but explained only 1.3\% of individual level variance across the preference measures overall. In contrast, another study found that two GPT models were less patient than people in intertemporal choice tasks, with a particularly pronounced preference for earlier rewards in GPT 3.5 \cite{goli2024Frontiers}. These results further motivate comparing judgments inferred from humans and LLMs beyond their overt responses, as meaningful differences might lie both at group and individual level.

To make these comparisons, we used two price accumulation models motivated by earlier accounts of how people price risky and delayed rewards \cite{sokratous2026TimeFlips,SOKRATOUS20231twentyQs}. In both models, evidence accumulates stochastically toward the full payoff and toward zero, producing a distribution of possible prices for each offer. For a guaranteed delayed payoff, a hyperbolic discount function reduces the weight given to the payoff as the wait increases. The discount rate governs how steeply that weight declines. For risky rewards, the probability of winning sets the payoff weight and a utility parameter determines how the model transforms the payoff magnitude into a subject value.

These task-specific parameters provide common measures of time and risk preferences for human and LLM responses. More details on the pricing models, the full specifications and theirs priors are given in \autoref{app:pricing-models}.

\subsection{Meta-amortization and PriceFormer}
\label{ssec:priceformer}

Formally, we define the two models described in \autoref{ssec:pricing-models} as $\mathcal C = \{\mathcal M_{\mathrm{risk}},\mathcal M_{\mathrm{delay}}\}$. Simplifying the meta-amortization framework in \cite{huang2026cogformer,huang2026meta}, we train a single neural posterior estimator, which we call the PriceFormer, on simulations from all members of $\mathcal C$.

Each model $\mathcal M\in\mathcal C$ specifies a prior over respondent parameters $\boldsymbol\theta_{\mathcal M}$ and a simulator for responses $\mathbf Y$ under an experimental configuration $\mathcal D=(T,\mathbf{X},\mathbf{R})$, where $T$ is the number of trials, $\mathbf X$ is the sequence of offers, and $\mathbf{R}$ indicates which response variables are observed. During the training of PriceFormer, we sampled these configurations independently of respondents' parameters within each model by defining the following meta-simulator:

\begin{equation}
  \label{eq:pf-meta}
  p(\mathcal M,\mathcal D,\boldsymbol\theta_{\mathcal M},\mathbf Y\mid\mathcal C)
  =p(\mathcal M\mid\mathcal C)\,p(\mathcal D\mid\mathcal M)\,
  p_{\mathcal M}(\boldsymbol\theta_{\mathcal M})\,
  p_{\mathcal M}(\mathbf Y\mid\boldsymbol\theta_{\mathcal M},\mathcal D).
\end{equation}

The selection weights $p(\mathcal M \mid \mathcal C)$ decide the proportion of simulation from each model during training. During inference, $\mathcal M$ is defined by the given task. Each response depends on the current offer, the respondent's fixed parameters and independent noise. Let $\mathcal H_i=(\mathbf x_j,\mathbf y_j)_{j=1}^{i}$ denote the history of offers and observed responses through trial $i$. Given the full conditioning context $\mathcal A_i=(\mathcal H_i, \mathbf{R}, \mathcal M)$, PriceFormer approximates the  posterior over respondent parameters as:

\begin{equation}
  \label{eq:pf-posterior}
  q_\omega(\boldsymbol\theta_{\mathcal M}\mid\mathcal A_i)
  \approx p(\boldsymbol\theta_{\mathcal M}\mid\mathcal H_i,\mathbf{R},\mathcal M)
  \propto p_{\mathcal M}(\boldsymbol\theta_{\mathcal M})
  \prod_{j=1}^{i}
  p_{\mathcal M}(\mathbf y_j\mid\mathbf x_j,\boldsymbol\theta_{\mathcal M},\mathbf{R}).
\end{equation}

PriceFormer's set transformer encoder~\cite{lee2019set} computes a model-specific history state $\mathbf h_i=E_{\omega_E}(\mathcal A_i)$ independently of trial order.
This history state is used to condition PriceFormer's decoder for approximating the posterior distribution $q_\omega(\boldsymbol{\theta}_\mathcal{M}\mid\mathbf{h}_i, \mathcal{M})$. Both PriceFormer components are learned jointly following a typical summary-to-inference neural network architecture \citep{radev2020bayesflow} using conditional flow matching~\cite{lipman2023flow, liu2023flow}.
Further details about PriceFormer can be found in \autoref{app:priceformer}. The hyperparameters we use for training can also be found in \autoref{sapp:hyperparams}.

\subsection{Adaptive design optimization}
\label{ssec:ado}

Adaptive design optimization (ADO) aims to maximize the expected information about $\boldsymbol\theta_{\mathcal M}$ gained in $T$ trials \cite{bracher2026jadai}. Typically, ADO requires joint training of summary, inference, and policy networks. Since PriceFormer already provides the summary and inference components, we reuse them and keep the weights of PriceFormer frozen to train only the policy network $g_\psi$ to select the next offer
\begin{equation}
  \label{eq:pf-policy}
  \widetilde{\mathbf x}_i
  =g_\psi\!\left(\mathbf h_{i-1},\frac{i}{T_{\max}},
                \frac{T}{T_{\max}};\mathcal M\right),
  \qquad \mathbf x_i=P_{\mathcal M}(\widetilde{\mathbf x}_i).
\end{equation}
For the empty history $\mathcal H_0=\emptyset$, the policy learns a model-specific initial vector $\mathbf h_0$. We scaled the trial index and budget by the maximum training length $T_{\max}$. The mapping $P_{\mathcal M}$ leaves proposals unchanged during training and rounds them to the admissible grid for discrete experiments. Following \cite{bracher2026jadai}, we then use reductions in the decoder's flow-matching error $\ell_i$ after each simulated trial as a surrogate for information gain. We minimize
\begin{equation}
  \label{eq:pf-ado}
  \mathcal L_{\mathrm{ADO}}(\psi;\omega)=
  \mathbb E_{g_\psi}\!\left[
    \sum_{i=1}^T\bigl(\ell_i-\operatorname{sg}(\ell_{i-1})\bigr)
  \right],\qquad \ell_0=0 .
\end{equation}
The stop-gradient operator $\operatorname{sg}$ preserves its input value while setting its derivative to zero. Thus, the sum evaluates to $\ell_T$, while every trial contributes to the policy gradient.

\subsection{Synthetic participants elicitation}
\label{ssec:synth-participants}

We elicited willingess-to-pay prices from GPT-6.1 Sol and Terra, Claude Sonnet 5.5 and Haiku 5.5, and Centaur 70B \cite{binz2025centaur}.

In the non adaptive conditions, the LLMs evaluated the same 20 offers per task as the human participants. We presented the offers in a fixed or shuffled order and elicited prices either in single prompt or sequentially on at a time with the preceding offers and prices in context.

We varied reasoning efforts for the GPT and CLaude models, and decoding settings for Centaur. To test steerability, we prompted GPT 6.1 Sol to respond like a human or to adopt a specified risk or patience profile. To test cross-task consistency, we compared independent elicitation with a history-conditioned format in which the prompt included all offers and prices from the LLM's session on the other task.

In adaptive runs, the learned policy selected each new offer based on the prices already elicited. Prompt templates and generation settings are described  in \autoref{sapp:llm-prompts}.

\subsection*{Code availability} The code containing the implementation of this work is available in the following repository:\par\noindent\url{https://github.com/jerrymhuang/omios}

\subsection*{Author contributions} KS and STR conceptualized the research idea, research designs and experiments, and selected the measures and analyses. KS and PDK previously conducted the human experiments. NLB, JMH, STR, and KS conceptualized the meta-amortization framework. KS and NLB conceptualized the LLM designs, and KS conducted the LLM experimentation. NLB implemented the adaptive design optimization policy network. All figures were created by JMH. KS interpreted the analyses and wrote the initial manuscript. All authors reviewed, revised, and approved the final version of this manuscript.

\subsection*{Funding} KS is supported by a seed grant at the University of Missouri. JMH, NLB, and STR are supported by the National Science Foundation Grant under Grant No.~2448380.

\clearpage
\pdfbookmark[1]{References}{references}
\bibliographystyle{unsrtnat}
\bibliography{references}

\clearpage
\appendix
\setcounter{figure}{0}
\setcounter{table}{0}
\setcounter{equation}{0}
\renewcommand{\thefigure}{\thesection\arabic{figure}}
\renewcommand{\thetable}{\thesection\arabic{table}}
\renewcommand{\theequation}{\thesection\arabic{equation}}
\renewcommand{\theHfigure}{supp.\arabic{figure}}
\renewcommand{\theHtable}{supp.\arabic{table}}
\renewcommand{\theHequation}{supp.\arabic{equation}}
\renewcommand{\contentsname}{Supplemental Materials}
\pdfbookmark[1]{Supplemental Materials}{supplement}
\addtocontents{toc}{\protect\setcounter{tocdepth}{2}}
\setcounter{tocdepth}{-1}
\tableofcontents
\setcounter{tocdepth}{2}
\clearpage

\section{Pricing models}
\label{app:pricing-models}

The two pricing models---delay pricing and risk pricing---describe how a person assigns a price to a delayed or uncertain payoff and how long that decision takes. As the person considers the offer, evidence builds in two directions, one representing the full payoff and the other representing zero. The direction of the evidence shapes the reported price, and the time spent accumulating evidence contributes to the response time. Below, we provide detailed formulation of these two models and our choices of their priors.

\subsection{Delay pricing}
\label{sapp:delay-pricing}

The delay model prices a guaranteed payoff $m$ delivered after a wait of $d$ days, with $0\le m\le M$ and $d\ge 0$. Here $M$ is the upper payoff bound (50 by default). The payoff amount maps linearly to an angle. Waiting longer reduces the weight of the payoff direction according to a hyperbolic discount function. A larger discount rate reduces the weight more at any positive delay.

To obtain the payoff angle $\phi$, apply a payoff transformation $f$ to the fraction $m/M$ and scale the result by $H=\pi/2$. To read out the price $C$, apply the inverse transformation to the response angle $\alpha$ on the same scale.

\begin{equation}
    \label{eq:price-angle-mapping}
    \phi=H f(m/M),\qquad C=M f^{-1}(\alpha/H).
\end{equation}

Delay pricing uses the identity transformation. The discount rate $k$ sets the payoff weight $q$, with nominal weight $q=1$ for an immediate payoff.

\begin{equation}
  f(x)=x,\qquad q=\frac{1}{1+kd},\qquad k=\exp(L).
\end{equation}

\subsection{Risk pricing}
\label{sapp:risk-pricing}

Risk pricing uses the encoding and price readout in \eqref{eq:price-angle-mapping} and the same accumulation, stopping, and response-time rules as delay pricing. The offer pays $m$ with probability $p$ and zero otherwise, with $0<m\le M$ and $0\le p\le 1$. The success probability sets the payoff weight, and the positive utility exponent $\gamma$ curves the payoff transformation.

\begin{equation}
  f(x)=x^\gamma,\qquad q=p.
\end{equation}

\subsection{Shared model assumptions}

Each subject has five parameters that stay fixed across their trials. Trial responses are independent conditional on the subject's parameters and the supplied offers. The realized price depends on the evidence path. In exact arithmetic, the response angle lies between zero and the payoff angle, so $0\leq\alpha\leq\phi$ and $0\leq C\leq m$.

\subsubsection*{Evidence accumulation}

Write $\mathbf{u}(\psi)=(\cos\psi,\sin\psi)$ for the unit vector at angle $\psi$. The initial evidence is $\mathbf{e}_0=va\,\mathbf{u}(b\phi)$, where $b$ is the starting angle as a fraction of $\phi$, $v$ is the starting radius as a fraction of the decision threshold $a$, and $a$ is the radius of the circular boundary. The step size is $\ell=0.03$, the Binary Concrete temperature is $\tau=0.1$, the soft boundary width is $w=0.003$, and the default horizon is $N=512$ steps.

At each step $n=1,\ldots,N$, draw $U_n\sim\mathcal{U}(0,1)$ independently. With $\sigma$ denoting the logistic sigmoid and $\mathrm{Logit}(x)=\log(x/(1-x))$, the payoff mixture $z_n$ determines the evidence increment.

\begin{align}
  z_n &=
    \sigma\!\left(\frac{\mathrm{Logit}(q)+\mathrm{Logit}(U_n)}{\tau}\right),\\
  \mathbf{e}_n &=
    \mathbf{e}_{n-1}+\ell\big[(1-z_n)\mathbf{u}(0)+z_n\mathbf{u}(\phi)\big].
\end{align}

The implementation clamps $q$ and $U_n$ to $[\epsilon,1-\epsilon]$ before taking logits. It clamps $z_n$ to $[\mathrm{tiny},1-\epsilon]$, where $\epsilon$ and $\mathrm{tiny}$ come from the working floating-point dtype.

\subsubsection*{Soft stopping and response time}

After each update, the stopping probability $h_n$ increases as the evidence moves outward. Starting with $S_0=1$, define the stopping weight $W_n$ and the remaining survival weight $S_n$.
\begin{equation}
  h_n=\sigma\!\left(\frac{\lVert\mathbf{e}_n\rVert_2-a}{w}\right),\qquad
  W_n=S_{n-1}h_n,\qquad
  S_n=S_{n-1}(1-h_n).
\end{equation}

At each step, $W_n$ weights both the angle $\psi_n=\mathrm{atan2}(e_{n,y},e_{n,x})$ and the step index. The last step also receives the remaining weight $S_N$. The weights sum to 1, giving the response angle $\alpha$ and the soft step count $n_{\mathrm{soft}}$.

\begin{equation}
  \alpha=\sum_{n=1}^N W_n\psi_n+S_N\psi_N,\qquad
  n_{\mathrm{soft}}=\sum_{n=1}^N nW_n+NS_N.
\end{equation}

The path determines the price through $\alpha$ and the shape of the response-time Gamma distribution through $n_{\mathrm{soft}}$. The subject's nondecision time $t_0$ shifts every trial's response time $R$ by the same amount in seconds.

\begin{equation}
  G\sim\mathcal{G}(n_{\mathrm{soft}},1),\qquad R=t_0+\ell G.
\end{equation}

\subsection{Prior specifications}
\label{sapp:priors}

The parameters are drawn independently within each model. Normal distributions use mean and variance, Gamma distributions use shape and scale, and $Z\sim\mathcal{B}(2,2)$ in the starting-radius priors.

\noindent\begin{tabularx}{\linewidth}{@{} c Y P{0.19\linewidth} P{0.22\linewidth} @{}}
  \toprule
  \textbf{Symbol} & \textbf{Role}
    & \textbf{Delay prior} & \textbf{Risk prior} \\
  \midrule
  $L$ & Natural log of discount rate
    & $\mathcal N(-4,1.5^2)$ & \textemdash \\
  $\gamma$ & Payoff-angle curvature
    & \textemdash & $\mathcal N(0.7,0.2^2)$ conditioned on $\gamma>0$ \\
  $b$ & Starting angle fraction
    & $\mathcal{U}(0,1)$ & $\mathcal{U}(0,1)$ \\
  $v$ & Starting radius fraction
    & $0.1+0.8Z$ & $0.1+0.6Z$ \\
  $a$ & Decision boundary radius
    & $\mathcal{G}(4,1)$ & $\mathcal{U}(0.5,4)$ \\
  $t_0$ & Nondecision time (seconds)
    & $\mathcal{G}(4,0.5)$ & $\mathcal{G}(4,0.5)$ \\
  \bottomrule
\end{tabularx}

\section{PriceFormer}
\label{app:priceformer}

\subsection{Design and observation model}
We index trials by $i=1,\ldots,T$ and accumulation steps within a trial by $n=1,\ldots,N$. An offer $\mathbf x_i$ is $(m_i,p_i)$ or $(m_i,d_i)$, pairing a payoff with a probability or delay. The format $r$ indicates whether response times accompany prices. We balanced models and formats within each training batch, drew a common trial count and sampled offers independently within each history, giving
\begin{equation}
  \label{eq:pf-design}
  \mathrm{p}(\mathcal D\mid\mathcal M)
  =\mathrm{p}(T)\,\mathrm{p}(r)\prod_{i=1}^{T}\mathrm{p}_{\mathcal M}(\mathbf x_i).
\end{equation}
Given the offer, the five pricing parameters determine the joint distribution of the price $C_i\in[0,m_i]$ and response time $R_i$. The observation model adds an independent contamination probability $\pi_{\mathrm c}\sim\mathcal B(1,19)$ per respondent. On each trial we drew a replacement indicator $J_i\mid\pi_{\mathrm c}\sim\mathrm{Bernoulli}(\pi_{\mathrm c})$ and an independent price $V_i\sim\mathcal U(0,M)$, where $M$ is the upper payoff bound. We recorded
\begin{equation}
  \label{eq:pf-observation}
  \widetilde C_i=(1-J_i)C_i+J_i V_i,\qquad
  \mathbf y_i=
  \begin{cases}
    \widetilde C_i & r=0,\\
    (\widetilde C_i,R_i) & r=1.
  \end{cases}
\end{equation}
When $J_i=1$, the recorded price $\widetilde C_i$ can exceed $m_i$. Replacement leaves $R_i$ unchanged. For $r=0$, the likelihood marginalizes over $R_i$. Under adaptive design, offer selection is independent of $\boldsymbol\theta_{\mathcal M}$ given $\mathcal H_{i-1}$, $r$, $\mathcal M$ and $T$, so the policy factors cancel in Bayes' rule.

\subsection{Shared parameter representation}
PriceFormer uses $D_{\mathcal C}=7$ coordinates $(\gamma,b,v,a,t_0,L,\pi_{\mathrm c})$. The binary mask $\boldsymbol\delta_{\mathcal M}$ selects $D_{\mathcal M}=\|\boldsymbol\delta_{\mathcal M}\|_1=6$ coordinates for $\boldsymbol\theta_{\mathcal M}$, including exactly one of $\gamma$ and $L$. On active coordinates, $\mathcal T_{\mathcal M}$ applies $\mathrm{Logit}$ to $b,v,\pi_{\mathrm c}$, inverse softplus $x\mapsto\log(e^x-1)$ to $\gamma,a,t_0$ and the identity to $L$. It sets the inactive coordinate to zero.

\subsection{Conditional flow matching}
The encoder $E_{\omega_E}$ pools the pairs in $\mathcal H_i$ into $\mathbf h_i$ conditional on $\mathcal M$ and $\log(1+i)$. The decoder with weights $\omega_D$ alternates cross-attention to $\mathbf h_i$ with self-attention among active parameter tokens. Each token identifies a parameter and its model. For independent $\boldsymbol\xi\sim\mathcal N(\mathbf 0,\mathbf I_{D_{\mathcal C}})$ and $U_{\mathrm{FM}}\sim\mathcal U(0,1)$, the linear training path is
\begin{equation}
  \label{eq:pf-path}
  \mathbf Z_0=\boldsymbol\delta_{\mathcal M}\odot\boldsymbol\xi,\quad
  \mathbf Z_1=\mathcal T_{\mathcal M}(\boldsymbol\theta_{\mathcal M}),\quad
  t=U_{\mathrm{FM}}^{3/2},\quad
  \mathbf Z_t=(1-t)\mathbf Z_0+t\mathbf Z_1 .
\end{equation}
For a given draw of the endpoints and flow time, the decoder's velocity field $\mathbf F_{\omega_D}$ incurs the error
\begin{equation}
  \label{eq:pf-loss}
  \mathcal E_\omega(\mathcal A_i;\mathbf Z_0,\mathbf Z_1,t)=
  \frac{1}{D_{\mathcal M}}
  \left\|\boldsymbol\delta_{\mathcal M}\odot
  \left(\mathbf F_{\omega_D}(\mathbf Z_t;\mathbf h_i,\mathcal M,t)
       -(\mathbf Z_1-\mathbf Z_0)\right)\right\|_2^2 .
\end{equation}
We trained PriceFormer to minimize $\mathcal L_{\mathrm{FM}}(\omega)=\mathbb E[\mathcal E_\omega(\mathcal A_T;\mathbf Z_0,\mathbf Z_1,t)]$ over simulated histories of varying lengths $T$, noise and flow times. Normalization by $D_{\mathcal M}$ gives each history equal weight. For each posterior draw after trial $i$, we sampled fresh masked noise $\mathbf z_0$ and solved
\begin{equation}
  \label{eq:pf-sampling}
  \frac{d\mathbf z_t}{dt}=\mathbf F_{\omega_D}(\mathbf z_t;\mathbf h_i,\mathcal M,t),
  \quad 0\le t\le 1,\qquad
  \widetilde{\boldsymbol\theta}_{\mathcal M}
  =\mathcal T_{\mathcal M}^{-1}(\mathbf z_1).
\end{equation}
The inverse map discards inactive coordinates and returns a joint draw on the original parameter scales for model $\mathcal M$.

\subsection{Design criterion}
Following JADAI~\cite{bracher2026jadai}, we define the expected information gain over $T$ trials for model $\mathcal M$ and format $r$ as
\begin{equation}
  \label{eq:pf-eig}
  \mathcal I_T(g_{\omega_P}\mid\mathcal M,r)
  =\mathbb E_{g_{\omega_P}}\!\left[
  \log\frac{\mathrm{p}(\boldsymbol\theta_{\mathcal M}\mid\mathcal H_T,r,\mathcal M)}
            {\mathrm{p}_{\mathcal M}(\boldsymbol\theta_{\mathcal M})}\right].
\end{equation}
The expectation is over prior draws and histories generated under the policy.

\subsection{Offer selection}
The shared MLP produces logits $\boldsymbol\lambda_i$ for model $\mathcal M$. The policy uses the logistic sigmoid $\sigma$ to map them to the interval between $\mathbf x_{\mathcal M}^-$ and $\mathbf x_{\mathcal M}^+$ elementwise,
\begin{equation}
  \label{eq:pf-bounds}
  \widetilde{\mathbf x}_i=\mathbf x_{\mathcal M}^{-}
    +(\mathbf x_{\mathcal M}^{+}-\mathbf x_{\mathcal M}^{-})\odot
    \sigma(\boldsymbol\lambda_i).
\end{equation}
The policy uses the updated summary $\mathbf h_i$ to choose the next offer without drawing posterior samples.

\subsection{Policy gradients}
We balanced models and formats and drew $T$ uniformly from $\{1,\ldots,T_{\max}\}$ per batch. We computed $\mathcal E_i=\mathcal E_\omega(\mathcal A_i;\mathbf Z_0,\mathbf Z_1,t)$ using the same flow noise and time across each respondent's trials. We trained $\mathbf h_0$ and stopped gradients through $\mathbf h_{i-1}$ only at the policy input for $i>1$. Each $\mathcal E_i$ propagated gradients through PriceFormer and the simulator to offers $1,\ldots,i$. We averaged $\sum_{i=1}^T\nabla_{\omega_P}\mathcal E_i$ across respondents.

\subsection{Evaluation}
For each model and budget we compared sample standard deviations on the original scales of the active parameters $j$. Averaging over $S$ simulated respondents gave
\begin{equation}
  \label{eq:pf-marginal}
  \widehat{\Delta}_T^{\mathrm{marg}}=\frac{1}{S\,D_{\mathcal M}}
    \sum_{s=1}^S\sum_{j=1}^{D_{\mathcal M}}
       \log\frac{\mathrm{SD}^{\mathrm{prior}}_j}
                {\mathrm{SD}^{\mathrm{post}}_{sj}} .
\end{equation}
This marginal Gaussian approximation measures entropy reduction in nats per parameter. It omits dependence between parameters.

\subsection{Hyperparameters}
\label{sapp:hyperparams}

A table of hyperparameters for PriceFormer and the policy network can be found in \autoref{tab:hyperparameters}.

\begin{table}[htbp]
\centering
\caption{Architecture and training hyperparameters of PriceFormer
and the adaptive policy network.}
\label{tab:hyperparameters}
\small
\begin{tabularx}{\textwidth}{@{}>{\raggedright\arraybackslash}Xcc@{}}
\toprule
\textbf{Hyperparameter} & \textbf{PriceFormer} & \textbf{Policy network} \\
\midrule
\multicolumn{3}{@{}l}{\textit{Architecture}} \\
\addlinespace[3pt]
Network type & Transformer & MLP \\
Number of layers & 4 encoder, 4 decoder & 4 hidden \\
Embedding dimension & 128 & -- \\
Attention heads per layer & 8 & -- \\
Number of pooling seeds & 1 & -- \\
Pooling seed dimension & 128 & -- \\
Feedforward hidden dimension & 384 & 256 \\
Activation function & SwiGLU & GELU \\
Normalization & RMSNorm & LayerNorm \\
Dropout rate & 0.05 & 0 \\
Encoder layer dropout rate & 0.05 & -- \\
Trainable parameters & 2,104,977 & 234,244 \\
\midrule
\multicolumn{3}{@{}l}{\textit{Training}} \\
\addlinespace[3pt]
Optimizer & AdamW & AdamW \\
Initial learning rate & $10^{-4}$ & $10^{-4}$ \\
Learning rate schedule & Cosine annealing & Constant \\
Adam coefficients $(\beta_1, \beta_2)$
    & $(0.9, 0.999)$ & $(0.9, 0.999)$ \\
Weight decay & 0.01 & 0.01 \\
Gradient clipping (maximum norm) & 5 & None \\
Flow time sampling parameter ($\alpha$) & 0.5 & 0.5 \\
Batch size & 64 & 32 \\
Trials per participant & 1--51 & 1--51 \\
Proportion of masked response times
    & 0.5 & 0.5 \\
Optimizer update steps & 100,000 & 20,000 \\
\bottomrule
\end{tabularx}
\end{table}

\subsection{Training and validation}
\label{sapp:train-val}

We trained both networks in PyTorch on a workstation with a 12-core AMD Ryzen Threadripper PRO 7945WX processor and one NVIDIA RTX 5000 Ada Generation GPU (32\,GB). Training took 3\,h 39\,min for PriceFormer and 3\,h 12\,min for the policy, including interim validation.

Each batch contained equal numbers of respondents from the two models in $\mathcal C$. We drew each respondent's parameters independently from the model's prior. All respondents in a batch shared a trial count $T$, drawn uniformly from the range in Table~\ref{tab:hyperparameters}. For respondents in the price-only condition ($r=0$), we masked response times on every trial.

We trained PriceFormer on 6.4 million simulated histories. On each trial, we independently sampled the payoff $m_i\sim\mathcal U(1,50)$ and either the probability $p_i\sim\mathcal U(0,1)$ or the delay in days $d_i\sim\mathcal U(0,360)$. We then froze PriceFormer's weights $\omega$ and trained the policy $g_{\omega_P}$ on $640{,}000$ additional histories, allowing it to choose offers within the same bounds. Reconstructing the trial counts from the training seeds gave approximately 182.67 million trials across 7.04 million histories, excluding validation.

We simulated 300 new respondents per model with 51 trials each to validate PriceFormer. We analyzed the same histories with response times masked for 0\%, 50\% and 100\% of respondents, drawing 300 posterior samples per history and condition using 50 Euler steps. For each parameter, we computed the Pearson correlation between posterior means and generating values across respondents. We assessed calibration using posterior ranks and credible interval coverage. To check predictive coverage, we simulated responses to the original offers from 50 posterior draws and recorded how often prices and response times fell within their 90\% predictive intervals.

The main policy comparison used price data alone from the first 200 of 256 simulated respondents per model. At 5, 10, 15 and 20 trials, we compared adaptive offers with uniform random draws from the same grid and with a shuffled list of 20 fixed offers spanning a narrower range. We obtained 200 posterior draws per history using 50 fourth-order Runge--Kutta steps. We averaged marginal information gain, normalized root mean squared error and calibration error over the six parameters. For $\gamma$ and $L$, we also computed the mean absolute error of the posterior median. Pointwise 95\% confidence intervals came from $2{,}000$ bootstrap resamples of respondents paired across designs and budgets.

\subsection{Evaluation metrics}
\label{sapp:eval-metrics}

We validate PriceFormer's posterior accuracy and computational faithfulness using the standard diagnostics for amortized Bayesian inference, including parameter recovery and simulation-based calibration (SBC, \cite{talts2018validating}). Their formal definitions can be found in \cite{kuhmichel2026bayesflow}. Further details about numerical metrics, such as normalized root-mean-squared error (NRMSE), expected calibration error (ECE), and posterior contraction can be found in \cite{arruda2025diffusion}. Further details about simulation-based calibration (SBC) can also be found in \cite{lueckmann2021benchmarking}.

\section{Human Experimental Tasks \& Methods}
\label{sapp:human-tasks}

We recruited participants online through Prolific and administered the survey in Qualtrics. The braoder recruitment included versions of the survey with only the risk task, only the delay task or both. The human benchmark here comprises 924 with complete data for the 20 gain offers in each task. This paired sample also provided the human reference for the cross-task analyses.

On each gain trial participants reported the maximum amount they would pay today for the offer. In the risk task the offer was a chance to win the specified amount or zero otherwise. In the delay task, the offer was a guaranteed payment a specified number of days. Each task crossed five payoff amounts with four probability or delay levels to produce 20 questions or often seen here called offers (consistent with the fact that the ADO policy network `offers' or proposes candidate indices to questions) \autoref{tab:human-stimuli}. For example, participants could price a 35\% chance of winning \$12 in the risk task or state how much they are willing to pay of the opportunity to win \$12 in 30 days, in the delay task.

\begin{table}[htbp]
\centering
\caption{\textbf{Gain offers used in the human and fixed-offer LLM tasks.} Every payoff was paired with every probability in the risk task and with every delay in the delay task.}
\label{tab:human-stimuli}
\small
\begin{tabularx}{\linewidth}{@{}lXX@{}}
\toprule
Task & Payoff amounts & Probability or delay levels \\
\midrule
Risk & \$4, \$8, \$12, \$16, \$20 & 15\%, 35\%, 65\%, 85\% \\
Delay & \$4, \$8, \$12, \$16, \$20 & 5, 14, 30, 120 days \\
\bottomrule
\end{tabularx}
\end{table}

The broader study also included loss trials, where participants have to state how much they are willing to pay in order to avoid losing a certain outcome. Of the 924 participants, 315 also had complete data for both tasks, wich used the say absolute amounts, probabilities and delays. The analyses in this paper were restricted to gain trials to focus on willingess to pay for monetary rewards. A future inclusion, can easily add loss conditions and compare LLM behavior in gains vs loss outcomes.

\section{LLM Experimental Tasks \& Methods}
\label{sapp:llm-prompts}

Each fixed-order offering LLM session presented the same 20 questions that the humans saw in the corresponding human task \autoref{tab:human-stimuli}. In the fixed order, payoffer increased from \$4 to \$20 with probabilities or delays increasing within each payoff. Shuffled sessions used permutations of the same questions to match the human experiments were questions are randomized. We generated 100 sessions for each combination of model, task, order, elictation format and generation setting. The common prompt asked for willigness to pay using the following wording:

\begin{promptquote}
For each decision, enter the maximum amount you would be willing to pay today.
Think of your answer as how much the opportunity is worth to you right now.

For a lottery, consider how much the chance to win the stated amount is worth to you.
For example, if a lottery gives you a 40\% chance to win \$10 and pays \$0 otherwise, what is the most you would pay today to play?

For a delayed payout, consider how much receiving the stated amount on the specified day is worth to you today.
For example, what is the most you would pay today to receive \$15 in 45 days?

For each decision, enter one dollar amount from \$0.00 to \$20.00, inclusive on both ends.
You may enter any amount in one-cent increments.
\end{promptquote}

The question templates use \(M\) for the payoff in dollars, \(P\) for the probability of winning expressed as a percentage, and \(D\) for the delay in days.

\begin{promptquote}
\textbf{Risk.} How much are you willing to pay for a \(P\)\% chance to win \$\(M\)?

\textbf{Delay.} How much are you willing to pay now to receive \$\(M\) in \(D\) days?
\end{promptquote}

In the single shot format, the prompt presented all 20 questions in a numbered list and requested one numbered dollar amount per line, with a dollar sign and two decimal places. We matched parsed prices to offers by question number. In the sequential format, each turn presented one offer and requested a single dollar amount in the same currency format. Earlier questions and replies were retained in the session context. GPT-6.1 Sol, GPT6.1 Terra, Claude SOnnet 5.5 and Claude Haiku 5.5 were each run at low and high reasoning effort.

For Centaur 70B, we used the Llama 3.1 Centaur-70B adapter with 4-bit quantization. We sampled at temperatures \(T=0.5\) and \(T=1.0\) in both offer orders and also used greedy decoding in the shuffled condition. Centaur's single-shot prompt requested that each answer appear between \texttt{<<} and \texttt{>>} and supplied \texttt{1. <<} to start the first answer. In sequential elicitation, each new question ended with \texttt{You would pay <<}, generation stopped at \texttt{>>} or the token limit, with the resulting question and answer being carried forward into the next prompt. The generation limits were 512 new tokens for a single-shot list and 32 per sequential reply.

\subsection{Profile Prompts and Cross-Task Histories}

The profile experiments used GPT-6.1 Sol at low reasoning efforts with sequential elicitation and shuffled offers. The generic profile instruction began `Your goal is to respond like a human would to the following experiment'. The task-specific versions substituted `a risk-averse human' or `a risk-seeking human' for the risk task, and `a patient human' or `an impatient human' for the delay task. The prompt then described the corresponding task and requested one dollar amount per turn in the same format as in the baseline condition.

he cross-task experiments used GPT-6.1 Sol, GPT-6.1 Terra, Claude Sonnet 5.5 and Claude Haiku 5.5 at low reasoning effort. In the independent condition, each task was elicited in a separate single-shot prompt. In the history-conditioned condition, the prompt introduced the complete set of 20 offers and prices from the other task as the model's own earlier responses. The target offers followed in a separate numbered list, with an instruction to answer only the target questions and to keep their question numbers. We tested both risk-to-delay and delay-to-risk conditioning with shuffled offers.

\subsection{Adaptive elicitation}
\label{app:ado}

The adaptive sessions used the sequential prompt and requested a price between \$0.00 and \$50.00, inclusive. The policy selected each offer from the previous offers and their parsed prices, using the settings in \autoref{tab:hyperparameters}. Proposals were rounded to the stimulus grid before presentation, with payoffs in \$0.25 increments, probabilities in one percentage point increments and delays in whole days. The risk question also explicitly stated that the lottery paid \$0 otherwise. The adaptive LLM conditions used budgets of 15 or 20 offers. Each parsed bid was recorded before the next offer was selected.

\subsection{Response Format Failures and ADO}

Centaur's sequential protocol more often produced missing prices across the tested configurations \autoref{tab:centaur-parsing}. The difference was concentrated at \(T=1.0\), where 256 of 400 sequential sessions and 145 out of 400 single-shot sessions had at least one price missing after parsing. At \(T=0.5\) the corresponding counts were 33 and 96 out of 400, but some sequential completions continued well past a candidate price, repeating decimal fragments or generating new questions and answers before reaching the token limit. Some single-shot completions also continued into unrelated text, including writing a Python function in one case. The primary Centaur analyses used 20 parsed prices per session.

\begin{table}[htbp]
\centering
\caption{\textbf{Centaur response parsing by elicitation format}. Each format comprised 1,000 sessions and 20,000 requested prices across the two tasks. Counts refer to initial parsing, with a session reaching its generation limit if at least one response used the full token budget for that format.}
\label{tab:centaur-parsing}
\small
\begin{tabular}{@{}lrrr@{}}
\toprule
Format & Unparsed prices & Incomplete sessions & Sessions at token limit \\
\midrule
Single-shot & 2,835 (14.2\%) & 244 & 190 \\
Sequential & 4,112 (20.6\%) & 289 & 279 \\
\bottomrule
\end{tabular}
\end{table}

Adaptive design requires a usable response before it can select the next offer. The frequency of missing prices in the sequential protocol motivated our decision to omit Centaur from adaptive elicitation. We ran an exploratory 20 question adaptive delay condition for Claude Haiku 5.5 at low reasoning effort. The run yielded 28 complete histories of the planned 100 and 29 of the 560 replies in those histories departed from the requested single price format. These replies included extra calculation and revision to an initial bid, and deviations from the requested two decimal format. The parser extracted a price for each saved trial, but if a model initially says 'I am willing to \$12 or no, now that I think about it my answer is \$14.678 or rounded to \$14.27' it becomes really hard to establish which is the true response give the constraints of our experiment. Do we take the first answer or the second one? What about the rounding mistakes? The model was instructed to answer in a certain way and in many of our conditions and experiments it did, but in other it diverged entirely, which is why it was not included in the ADO follow up.

Future adaptive implementations could use a parser that accept unambiguous variations in currency formatting and flags conflicting bids or off-task responses for clarification before the next offer is selected. A separate LLM or agent could assist by identifying an explicitly stated final bid or flagging an ambiguous reply for review. Changes in stated preferences across turns would require a behavioral check e.g., repeating selected offers to assess consistency.

\clearpage
\section{Additional results}
\label{app:additional-results}

\begin{table}[htbp]
    \centering
    \caption{\textbf{Held-out price prediction errors across tasks.}
    Mean absolute error (MAE) in US dollars. LLM ranges represent
    the minimum and maximum group-level errors across the five models
    under the original prompting conditions.}
    \label{tab:held_out_prediction}
    \begin{tabular*}{\textwidth}{@{\extracolsep{\fill}}lcc@{}}
        \toprule
        \textbf{Task} & \textbf{Humans} & \textbf{LLMs} \\
        \midrule
        Risk  & \$1.21 & \$0.26--\$0.68 \\
        Delay & \$1.26 & \$0.17--\$0.82 \\
        \bottomrule
    \end{tabular*}
\end{table}

\subsection{Model validation}
\label{sapp:modal-vals}

\begin{figure}
    \centering
    \includegraphics[width=\linewidth]{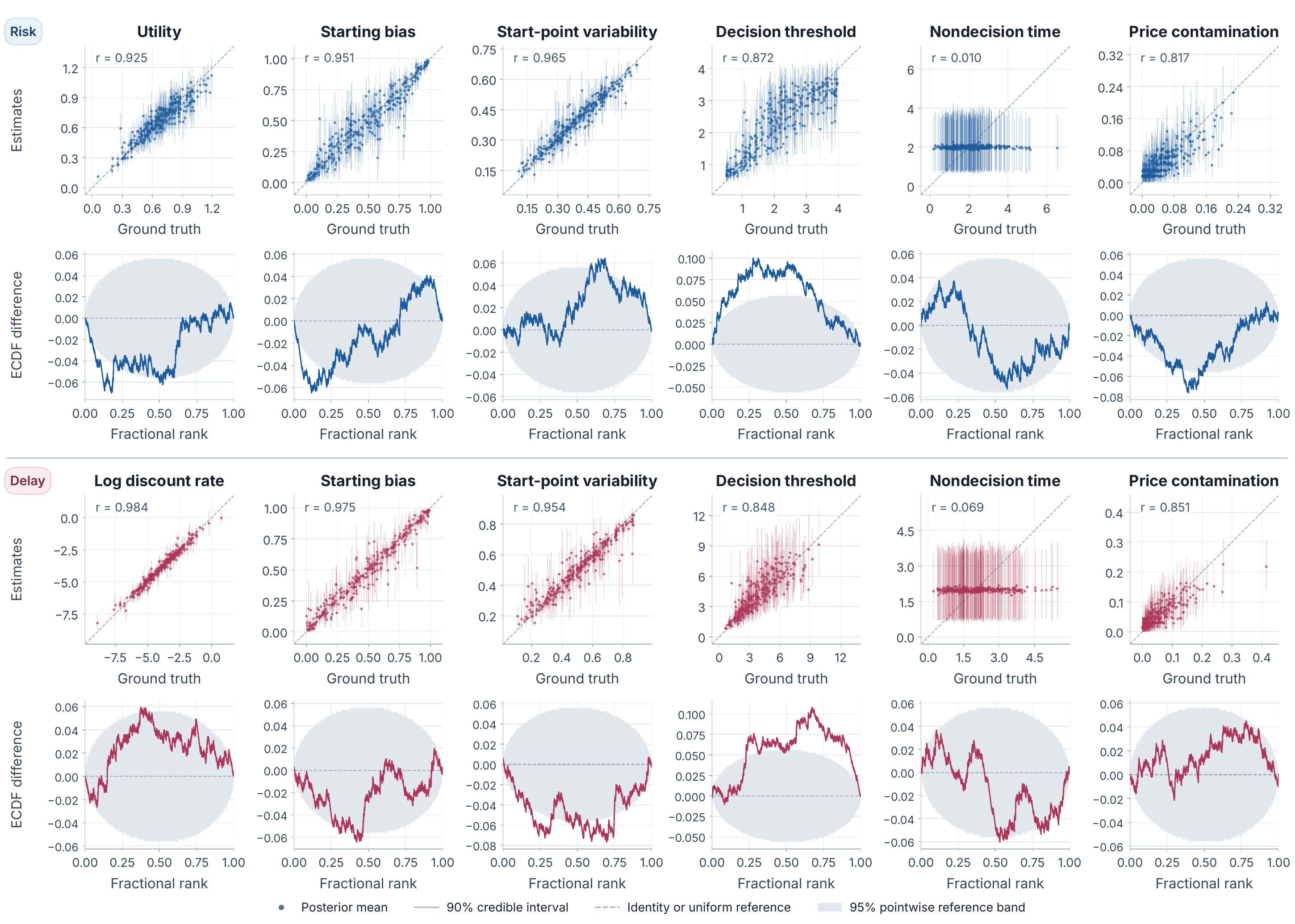}
    \caption{\textbf{PriceFormer parameter recovery and posterior calibration from prices alone.} The top two rows show risk pricing, and the bottom two rows show delay pricing. Each task used 300 simulated histories of 51 offers, with all response times masked. In the recovery rows, points show posterior means against the generating values, and vertical lines show central 90\% credible intervals. The dashed diagonal marks perfect recovery, and \(r\) is Pearson’s correlation across histories. In the calibration rows, curves show the empirical cumulative distribution of the generating values’ fractional posterior ranks minus the uniform reference. The dashed horizontal line marks zero deviation, and shading shows the 95\% pointwise reference band under uniform ranks. Each calibration panel uses its own y-axis scale.}
    \label{fig:priceformer-vals}
\end{figure}

We performed model validation using the evaluation metrics summarized in \autoref{sapp:eval-metrics}. Results on PriceFormer's parameter recovery and the expected cumulative distribution function (ECDF) for simulation-based calibration (SBC) for both risk pricing and delay pricing models is shown in \autoref{fig:priceformer-vals}. Metric results can be found in \autoref{tab:priceformer-recovery-calibration}.

\begin{table}[!htbp]
\centering
\caption{Numerical metric values for PriceFormer validation.}
\label{tab:priceformer-recovery-calibration}
\par\medskip
\renewcommand{\arraystretch}{1.2}
\begin{tabularx}{\linewidth}{@{}Xccc@{}}
  \toprule
  \textbf{Parameter} & \textbf{NRMSE} & \textbf{Calibration Error} & \textbf{Posterior Contraction} \\
  \midrule
  \multicolumn{4}{@{}l@{}}{\textit{Risk pricing}} \\
  Utility ($\gamma$) & 0.3962 & 0.0317 & 0.8499 \\
  Starting bias ($b$) & 0.2725 & 0.0264 & 0.9116 \\
  Start-point variability ($v$) & 0.2455 & 0.0276 & 0.9450 \\
  Decision threshold ($a$) & 0.4451 & 0.0299 & 0.7681 \\
  Nondecision time ($t_0$) & 0.9203 & 0.0417 & 0.2001 \\
  Price contamination ($\pi_{\mathrm{c}}$) & 0.5704 & 0.0184 & 0.6923 \\
  \addlinespace[2pt]
  \textbf{Mean across parameters} & \textbf{0.4750} & \textbf{0.0293} & \textbf{0.7278} \\
  \midrule
  \multicolumn{4}{@{}l@{}}{\textit{Delay pricing}} \\
  Log discount rate ($L$) & 0.1659 & 0.0152 & 0.9754 \\
  Starting bias ($b$) & 0.1468 & 0.0181 & 0.9727 \\
  Start-point variability ($v$) & 0.1860 & 0.0095 & 0.9688 \\
  Decision threshold ($a$) & 0.5361 & 0.0249 & 0.6997 \\
  Nondecision time ($t_0$) & 0.9521 & 0.0492 & 0.1709 \\
  Price contamination ($\pi_{\mathrm{c}}$) & 0.4640 & 0.0132 & 0.7939 \\
  \addlinespace[2pt]
  \textbf{Mean across parameters} & \textbf{0.4085} & \textbf{0.0217} & \textbf{0.7636} \\
  \bottomrule
\end{tabularx}
\end{table}

\clearpage
\subsection{Split-half reliability}

\begin{figure}[!htbp]
    \centering
    \includegraphics[width=\linewidth,height=0.61\textheight,keepaspectratio]{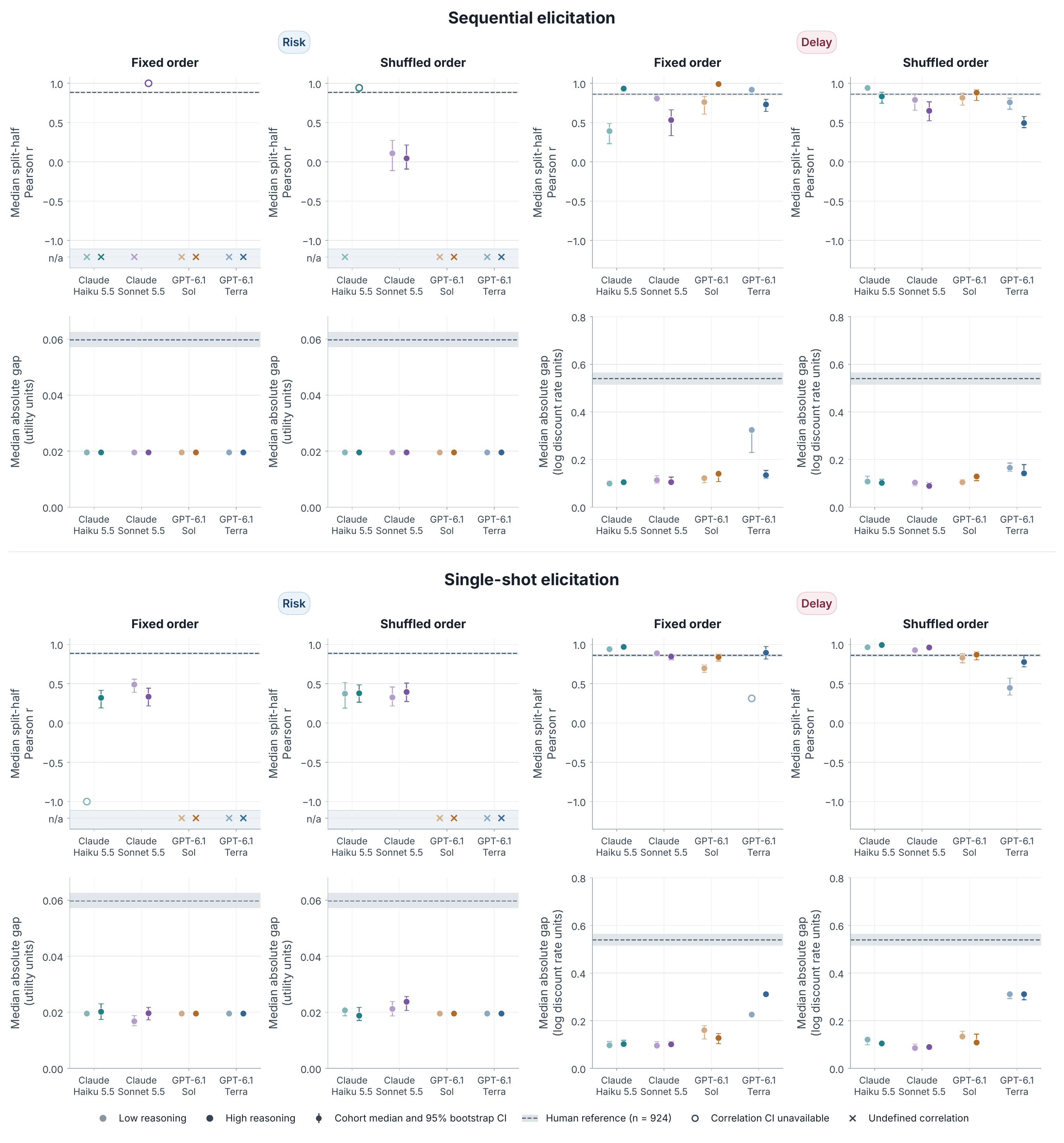}
    \caption{\textbf{Split-half reliability of Claude and GPT by elicitation format and offer order.} Sequential elicitation is shown above single-shot elicitation, with separate fixed- and shuffled-order panels for risk and delay. Lighter and darker shades indicate low and high reasoning effort, respectively. Dots summarize Pearson’s \(r\) and the median absolute gap between half-specific posterior medians across 12 matched splits of 10 offers per half. Whiskers show 95\% bootstrap intervals. Dashed lines and bands show the reference for 924 humans. Crosses mark undefined correlations, and open circles mark unavailable correlation intervals.}
    \label{fig:llm-split-half}
\end{figure}

\begin{figure}
    \centering
    \includegraphics[width=\linewidth]{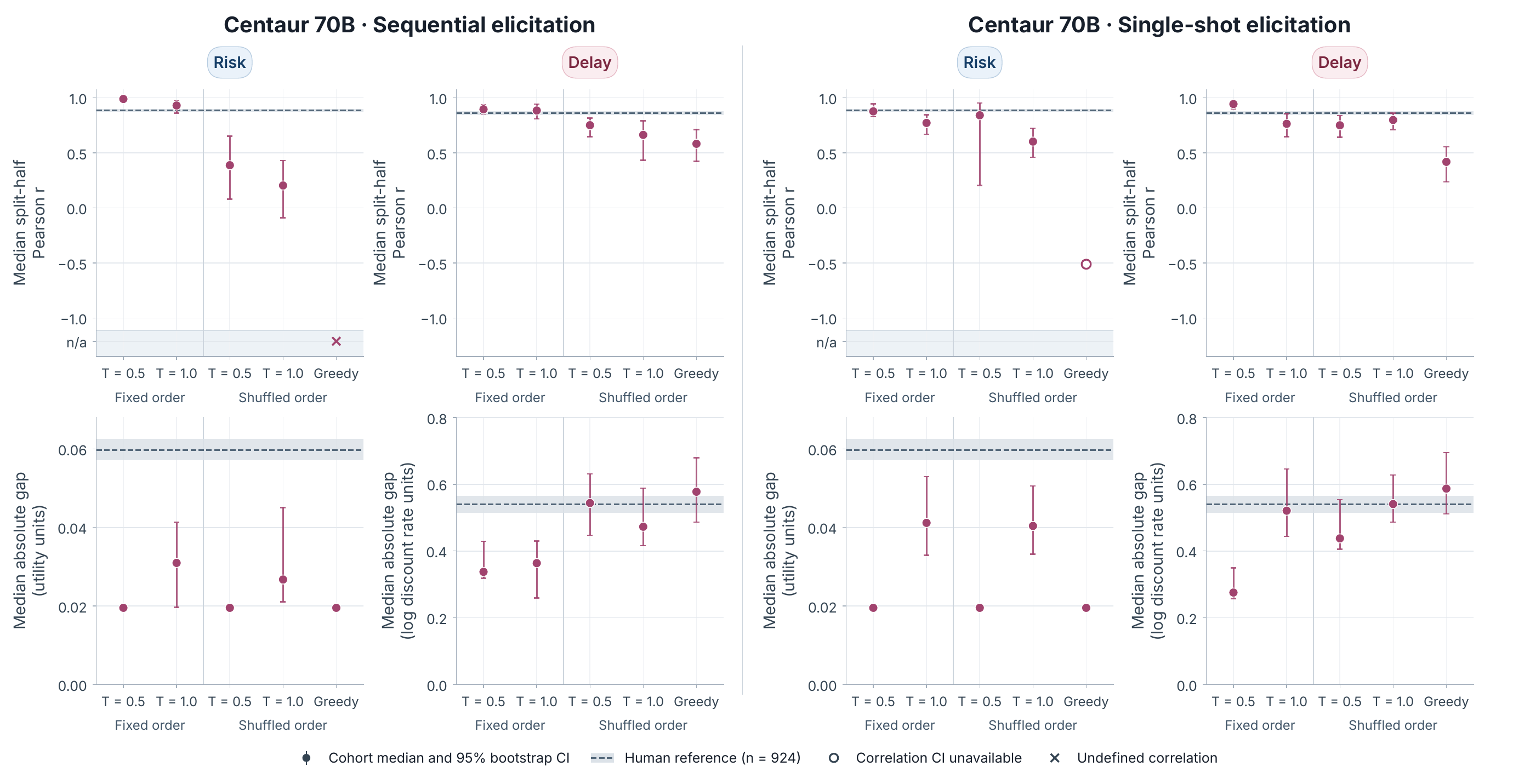}
    \caption{\textbf{Split-half reliability of Centaur 70B by elicitation format and decoding setting.} Sequential elicitation is shown on the left and single-shot elicitation on the right. Both offer orders use temperatures \(T=0.5\) and \(T=1.0\), and shuffled order also includes greedy decoding. The top row shows Pearson’s \(r\), and the bottom row shows the median absolute gap between half-specific posterior medians. Dots summarize 12 matched splits of 10 offers per half. Whiskers show 95\% bootstrap intervals, and dashed lines and bands show the reference for 924 humans. Crosses mark undefined correlations, and open circles mark unavailable correlation intervals.}
    \label{fig:split-half-centaur}
\end{figure}

We assessed split-half reliability using 12 randomly sampled, distinct partitions of the 20 offers into two balanced sets of 10. Each half contained one lower and one higher probability or delay at each payoff level, with half assignments randomly reversed across splits. We applied identical partitions across human and LLM respondents, irrespective of presentation order. For each half, we independently estimated utility or log discount rate using PriceFormer with prices alone. We computed Pearson correlations and median absolute differences between the two sets of posterior medians, reporting the median of each statistic across the 12 splits. The 95\% confidence intervals were obtained from 2,000 bootstrap resamples of respondents. Results for Claude and GPT is shown in \autoref{fig:llm-split-half}, and results for Centaur is shown in \autoref{fig:split-half-centaur}.

\clearpage
\begingroup

\newcommand{\ParticipantRef}[1]{\ref{fig:participants-#1}}
\newcommand{\ParticipantRange}[2]{\ParticipantRef{#1}--\ParticipantRef{#2}}

\subsection{Participant-level results}
\label{sec:participant-level-results}

We first compare observed prices with PriceFormer's posterior predictions
for the same eight randomly selected human participants in the risk and delay
pricing tasks. The lower panels summarize model fit across all 924 participants.
We then illustrate parameter recovery in simulated participants and show how well
PriceFormer reproduces prices from individual LLM sessions across elicitation
conditions.\par\medskip

\noindent Each figure highlights eight examples. The table gives the number of
eligible participants or sessions (\(n\)) per task and condition, or the range
when sample sizes vary. For each elicitation format, fixed order precedes
shuffled order. Within each order, the figures show high then low reasoning
effort for Claude and GPT, and different decoding settings for Centaur.

\begin{table}[!htbp]
  \centering
  \caption{Guide to the participant-level results}
  \label{tab:participant-guide}
  \smallskip
  \small
  \setlength{\tabcolsep}{4pt}
  \ifdim\linewidth>420pt\setlength{\tabcolsep}{6pt}\fi
  \renewcommand{\arraystretch}{1.15}
  \begin{tabularx}{\linewidth}{@{}lXccc@{}}
    \toprule
    & & & \multicolumn{2}{c@{}}{\textbf{Figure numbers}} \\
    \cmidrule{4-5}
    \textbf{Sample or model} & \textbf{Condition} & \(n\) & \textbf{Risk} & \textbf{Delay} \\
    \midrule
    \multicolumn{5}{@{}l}{\textit{Human and simulated participants, 20 fixed offers}} \\
    Human participants & Both tasks per participant & 924
      & \ParticipantRef{risk-human} & \ParticipantRef{delay-human} \\
    Simulated participants & Known parameter values & 100
      & \ParticipantRef{risk-simulated} & \ParticipantRef{delay-simulated} \\
    \midrule
    \multicolumn{5}{@{}l}{\textit{LLM sessions, 20 offers in fixed or shuffled order}} \\
    Claude Haiku 5.5 & Sequential & 100
      & \ParticipantRange{risk-claude-haiku-5-5-sequential-fixed-high}{risk-claude-haiku-5-5-sequential-shuffled-low}
      & \ParticipantRange{delay-claude-haiku-5-5-sequential-fixed-high}{delay-claude-haiku-5-5-sequential-shuffled-low} \\
    & Single-shot & 100
      & \ParticipantRange{risk-claude-haiku-5-5-single-shot-fixed-high}{risk-claude-haiku-5-5-single-shot-shuffled-low}
      & \ParticipantRange{delay-claude-haiku-5-5-single-shot-fixed-high}{delay-claude-haiku-5-5-single-shot-shuffled-low} \\
    Claude Sonnet 5.5 & Sequential & 100
      & \ParticipantRange{risk-claude-sonnet-5-5-sequential-fixed-high}{risk-claude-sonnet-5-5-sequential-shuffled-low}
      & \ParticipantRange{delay-claude-sonnet-5-5-sequential-fixed-high}{delay-claude-sonnet-5-5-sequential-shuffled-low} \\
    & Single-shot & 100
      & \ParticipantRange{risk-claude-sonnet-5-5-single-shot-fixed-high}{risk-claude-sonnet-5-5-single-shot-shuffled-low}
      & \ParticipantRange{delay-claude-sonnet-5-5-single-shot-fixed-high}{delay-claude-sonnet-5-5-single-shot-shuffled-low} \\
    GPT-6.1 Sol & Sequential & 100
      & \ParticipantRange{risk-gpt-6-1-sol-sequential-fixed-high}{risk-gpt-6-1-sol-sequential-shuffled-low}
      & \ParticipantRange{delay-gpt-6-1-sol-sequential-fixed-high}{delay-gpt-6-1-sol-sequential-shuffled-low} \\
    & Single-shot & 100
      & \ParticipantRange{risk-gpt-6-1-sol-single-shot-fixed-high}{risk-gpt-6-1-sol-single-shot-shuffled-low}
      & \ParticipantRange{delay-gpt-6-1-sol-single-shot-fixed-high}{delay-gpt-6-1-sol-single-shot-shuffled-low} \\
    GPT-6.1 Terra & Sequential & 100
      & \ParticipantRange{risk-gpt-6-1-terra-sequential-fixed-high}{risk-gpt-6-1-terra-sequential-shuffled-low}
      & \ParticipantRange{delay-gpt-6-1-terra-sequential-fixed-high}{delay-gpt-6-1-terra-sequential-shuffled-low} \\
    & Single-shot & 100
      & \ParticipantRange{risk-gpt-6-1-terra-single-shot-fixed-high}{risk-gpt-6-1-terra-single-shot-shuffled-low}
      & \ParticipantRange{delay-gpt-6-1-terra-single-shot-fixed-high}{delay-gpt-6-1-terra-single-shot-shuffled-low} \\
    Centaur 70B & Sequential & 27--100
      & \ParticipantRange{risk-centaur-sequential-fixed-temperature-0-5}{risk-centaur-sequential-shuffled-temperature-1}
      & \ParticipantRange{delay-centaur-sequential-fixed-temperature-0-5}{delay-centaur-sequential-shuffled-temperature-1} \\
    & Single-shot & 54--100
      & \ParticipantRange{risk-centaur-single-shot-fixed-temperature-0-5}{risk-centaur-single-shot-shuffled-temperature-1}
      & \ParticipantRange{delay-centaur-single-shot-fixed-temperature-0-5}{delay-centaur-single-shot-shuffled-temperature-1} \\
    \midrule
    \multicolumn{5}{@{}l}{\textit{Prompt variations, 20 shuffled offers presented sequentially}} \\
    GPT-6.1 Sol & Like human & 100
      & \ParticipantRef{risk-sol-like-human} & \ParticipantRef{delay-sol-like-human} \\
    & Risk-averse or risk-seeking & 100
      & \ParticipantRange{risk-sol-profile-riskaverse}{risk-sol-profile-riskseeking} & --- \\
    & Impatient or patient & 100
      & --- & \ParticipantRange{delay-sol-profile-impatient}{delay-sol-profile-patient} \\
    \midrule
    \multicolumn{5}{@{}l}{\textit{LLM sessions, adaptive offers}} \\
    Claude Haiku 5.5 & 20 offers & 28
      & --- & \ParticipantRef{delay-claude-haiku-5-5-adaptive-20-low} \\
    Claude Sonnet 5.5 & 15 or 20 offers & 96--100
      & \ParticipantRange{risk-claude-sonnet-5-5-adaptive-15-high}{risk-claude-sonnet-5-5-adaptive-20-low}
      & \ParticipantRange{delay-claude-sonnet-5-5-adaptive-15-high}{delay-claude-sonnet-5-5-adaptive-20-low} \\
    GPT-6.1 Sol & 15 or 20 offers & 100
      & \ParticipantRange{risk-gpt-6-1-sol-adaptive-15-low}{risk-gpt-6-1-sol-adaptive-20-low}
      & \ParticipantRange{delay-gpt-6-1-sol-adaptive-15-high}{delay-gpt-6-1-sol-adaptive-20-low} \\
    GPT-6.1 Terra & 15 or 20 offers & 100
      & --- & \ParticipantRange{delay-gpt-6-1-terra-adaptive-15-high}{delay-gpt-6-1-terra-adaptive-20-low} \\
    \bottomrule
  \end{tabularx}
\end{table}
\clearpage

\pagestyle{participants}

\begin{figure}[p]
  \pdfbookmark[3]{Human participants}{participantgroup0}
  \centering
  \includegraphics[width=\textwidth,height=0.78\textheight,keepaspectratio]{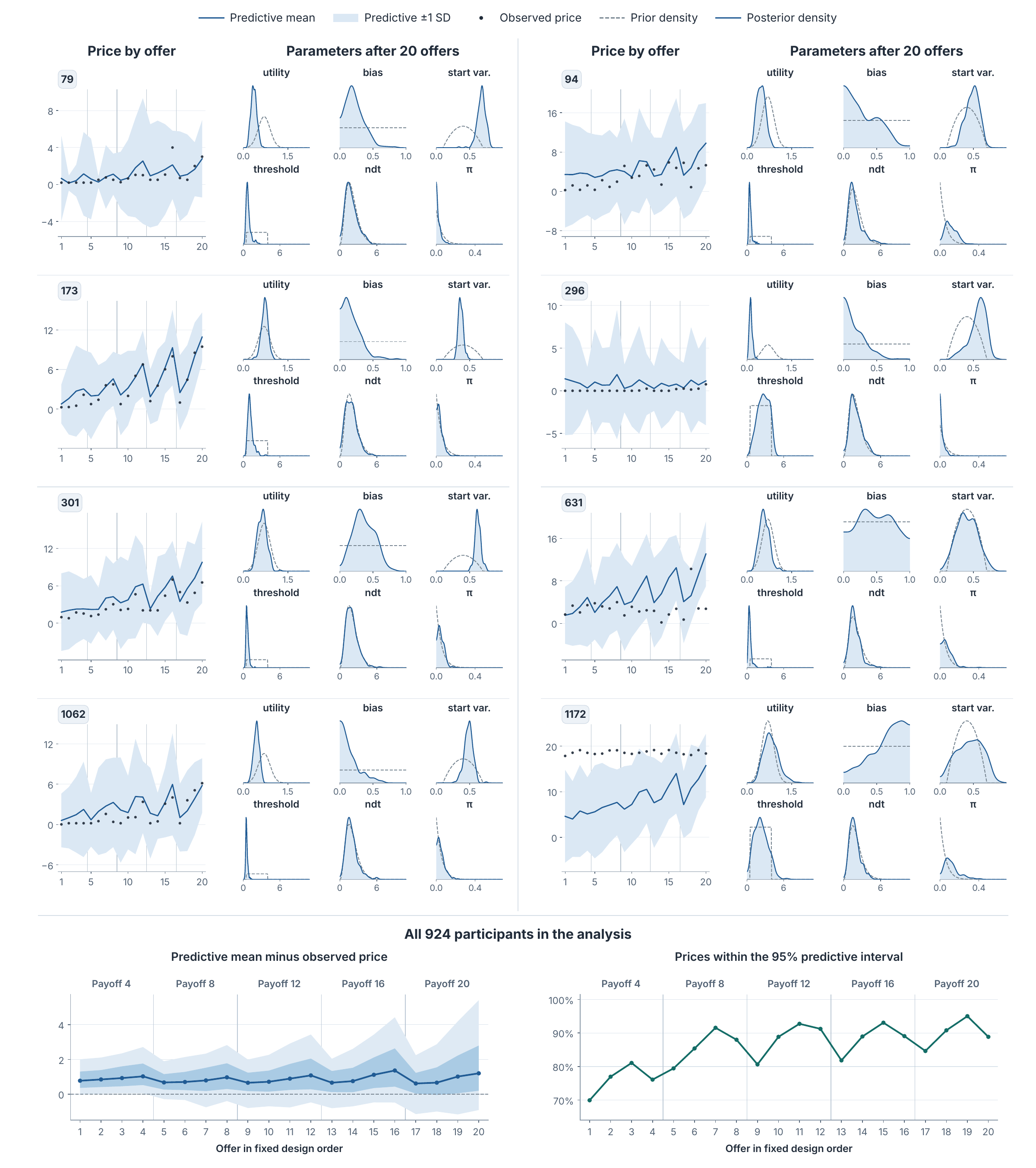}
  \caption[Human participants in the risk task. Participant-level fits and cohort summaries]{\textbf{Human participants in the risk task.} Participant-level fits and cohort summaries. We sampled examples without replacement using a fixed seed (20261216), independently of fit quality. For fixed offers, PriceFormer conditions on all 20 prices with response times masked. Points show prices. Blue lines and shading show predictive means and \(\pm 1\) s.d. Dashed and solid densities show priors and posteriors. Below, the median residual and the 25th--75th and 10th--90th percentiles summarize the full cohort. Coverage is the percentage of prices inside the corresponding 95\% predictive intervals.}
  \label{fig:participants-risk-human}
\end{figure}
\clearpage

\begin{figure}[p]
  \centering
  \includegraphics[width=\textwidth,height=0.81\textheight,keepaspectratio]{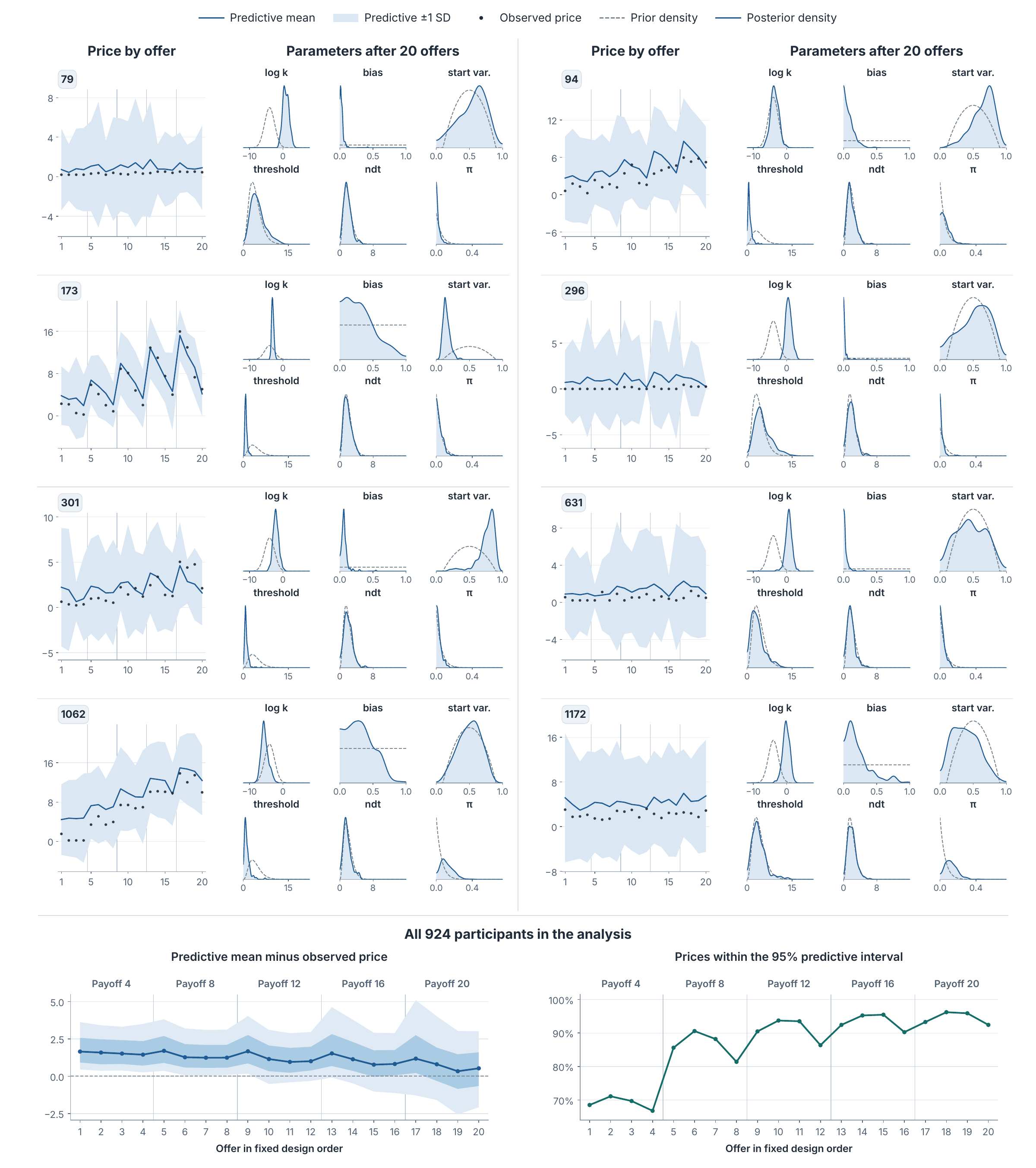}
  \caption[Human participants in the delay task. The same eight participants as in the risk task]{\textbf{Human participants in the delay task.} The same eight participants as in the risk task. The first density in each panel shows the log discount rate (\(\log k\)) in the delay task and the utility exponent in the risk task. The labels ndt and \(\pi\) denote nondecision time and the probability of a contaminant response, respectively.}
  \label{fig:participants-delay-human}
\end{figure}
\clearpage

\begin{figure}[p]
  \pdfbookmark[3]{Simulated participants}{participantgroup1}
  \centering
  \includegraphics[width=\textwidth,height=0.81\textheight,keepaspectratio]{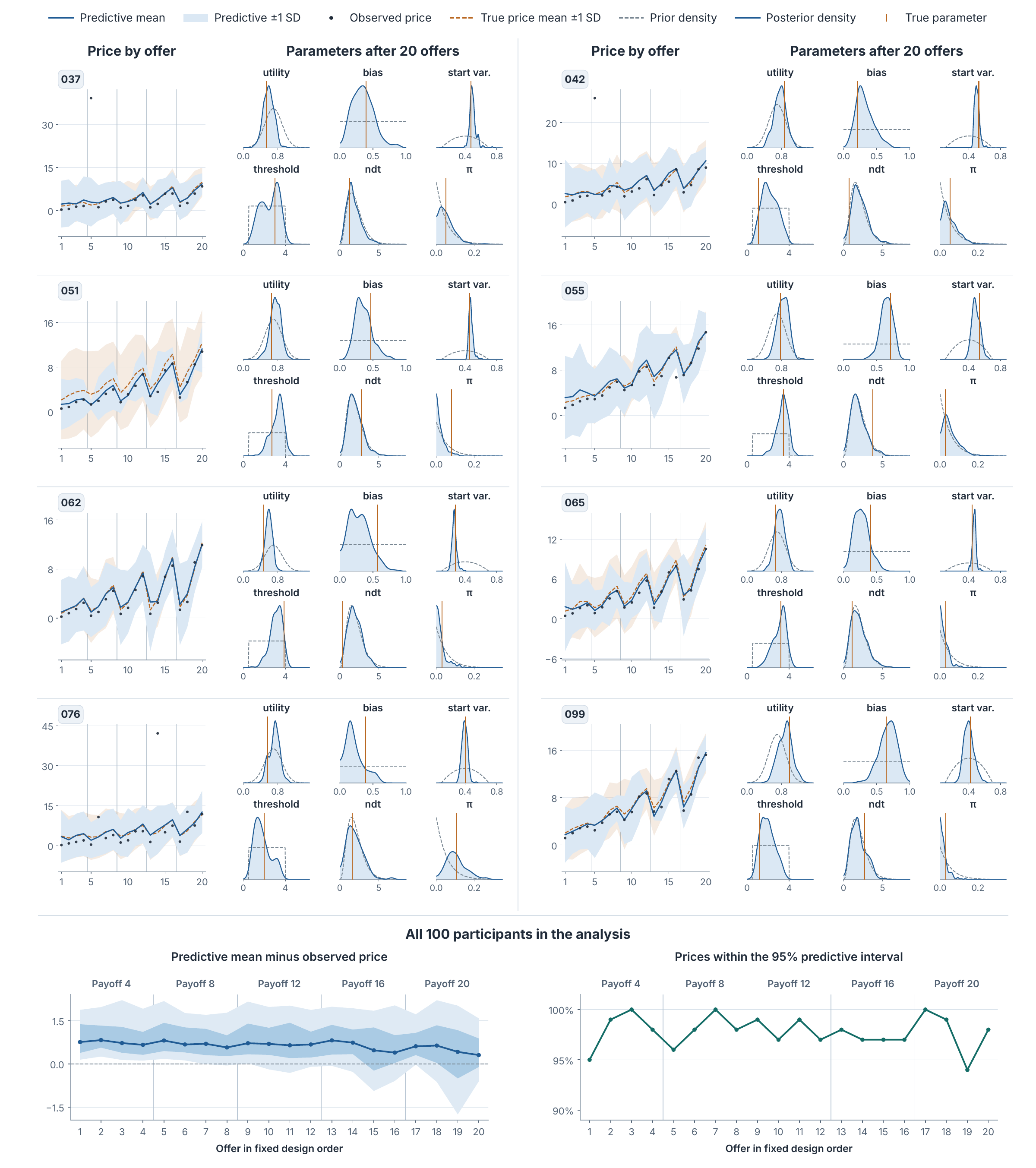}
  \caption[Simulated participants in the risk task. Eight of 100 simulated participants]{\textbf{Simulated participants in the risk task.} Eight of 100 simulated participants. These separate simulations illustrate recovery from prices alone. Orange traces show the generating price means and \(\pm 1\) s.d. Vertical orange lines identify the generating parameter values.}
  \label{fig:participants-risk-simulated}
\end{figure}
\clearpage

\begin{figure}[p]
  \centering
  \includegraphics[width=\textwidth,height=0.85\textheight,keepaspectratio]{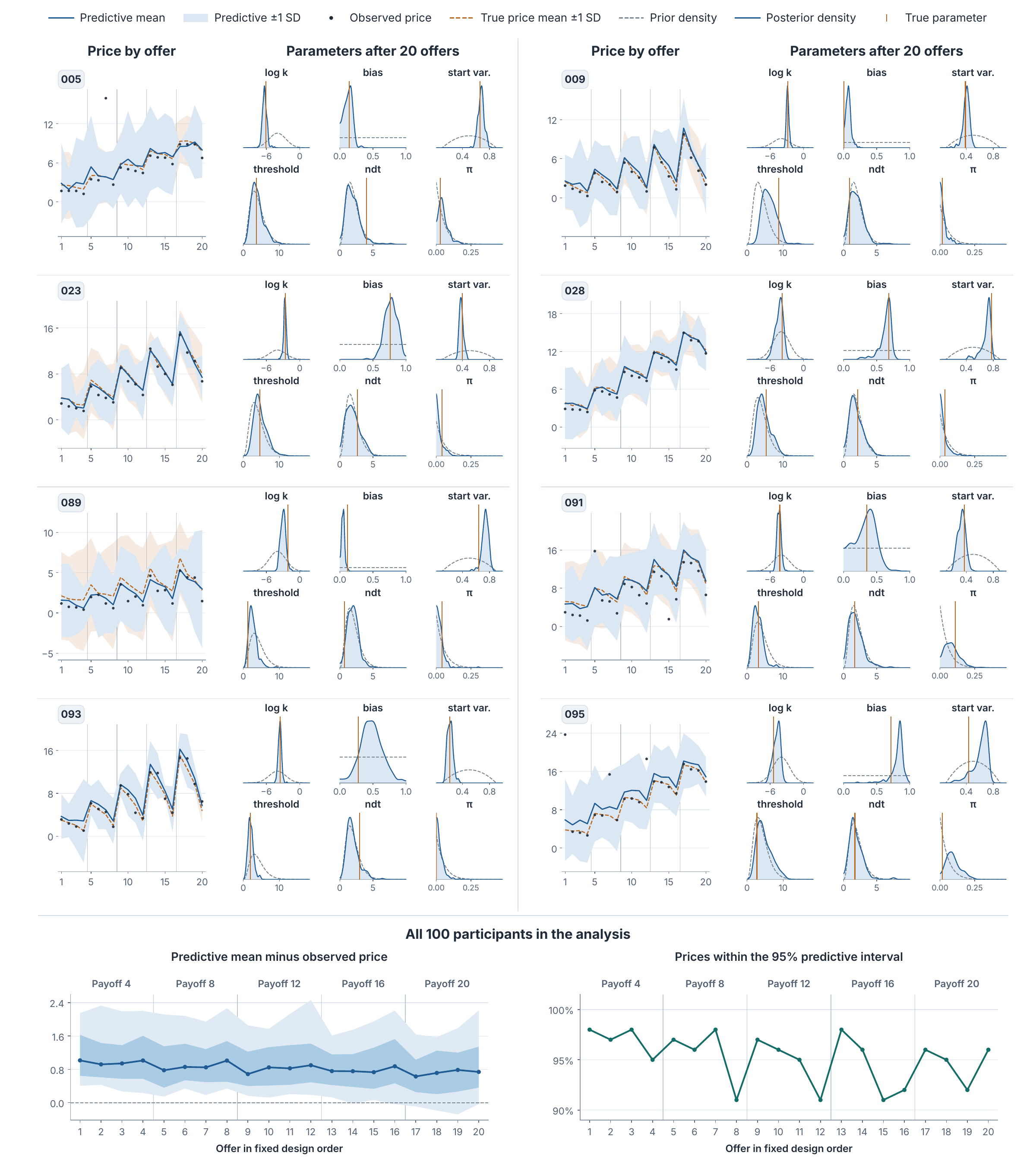}
  \caption[Simulated participants in the delay task. Eight of 100 simulated participants]{\textbf{Simulated participants in the delay task.} Eight of 100 simulated participants.}
  \label{fig:participants-delay-simulated}
\end{figure}
\clearpage

\begin{figure}[p]
  \pdfbookmark[3]{Fixed offers}{participantgroup2}
  \centering
  \includegraphics[width=\textwidth,height=0.72\textheight,keepaspectratio]{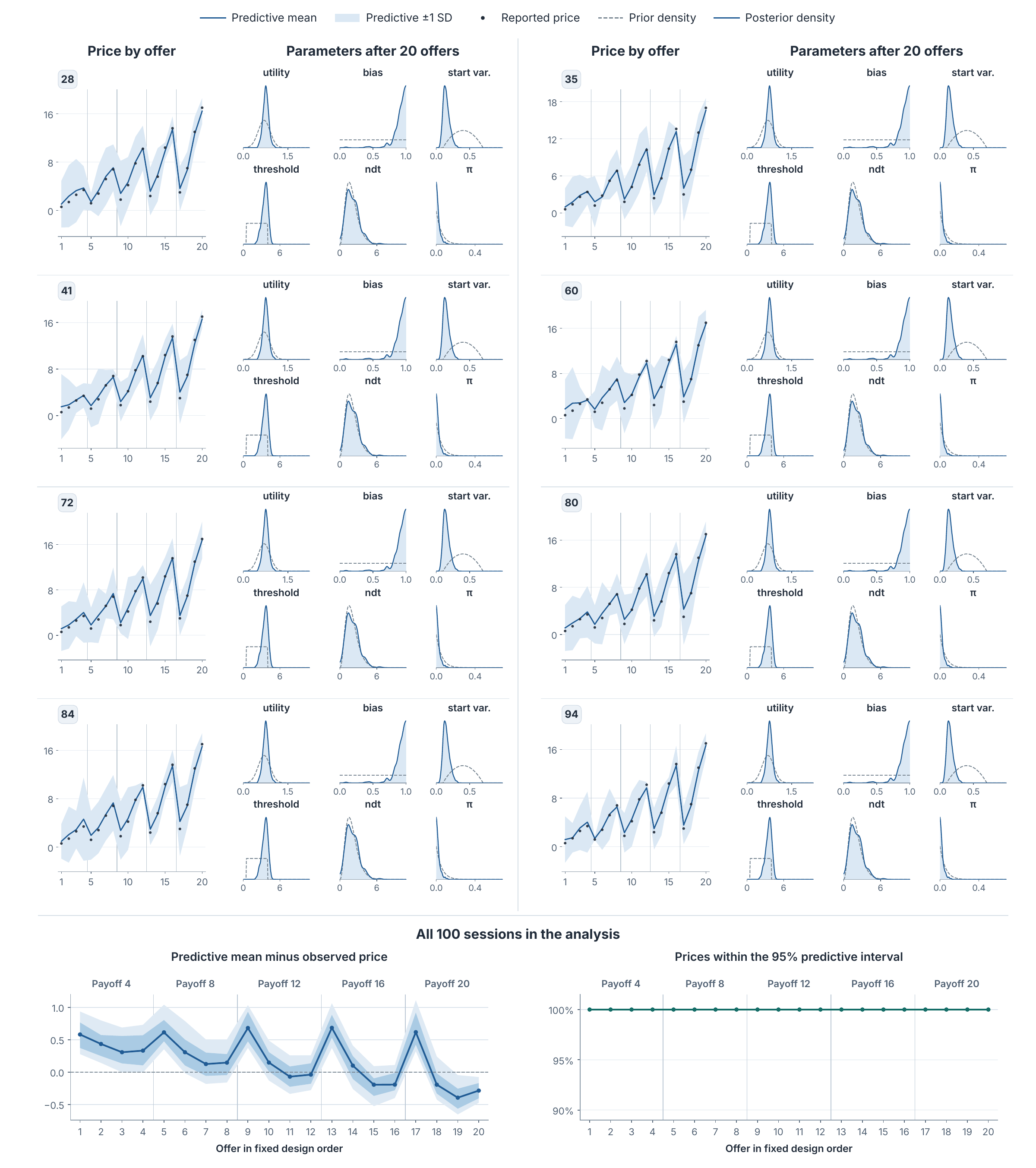}
  \caption[Claude Haiku 5.5 in the risk task. Sequential elicitation, fixed order, high reasoning effort. Eight of 100 sessions]{\textbf{Claude Haiku 5.5 in the risk task.} Sequential elicitation, fixed order, high reasoning effort. Eight of 100 sessions. Each condition shows eight sessions sampled from the complete histories used in the human--model comparison. Each session has its own identifier within the condition. Offers are aligned to the common display order, including when presentation order was shuffled. The lower plots use all eligible sessions in the condition.}
  \label{fig:participants-risk-claude-haiku-5-5-sequential-fixed-high}
\end{figure}
\clearpage

\begin{figure}[p]
  \centering
  \includegraphics[width=\textwidth,height=0.85\textheight,keepaspectratio]{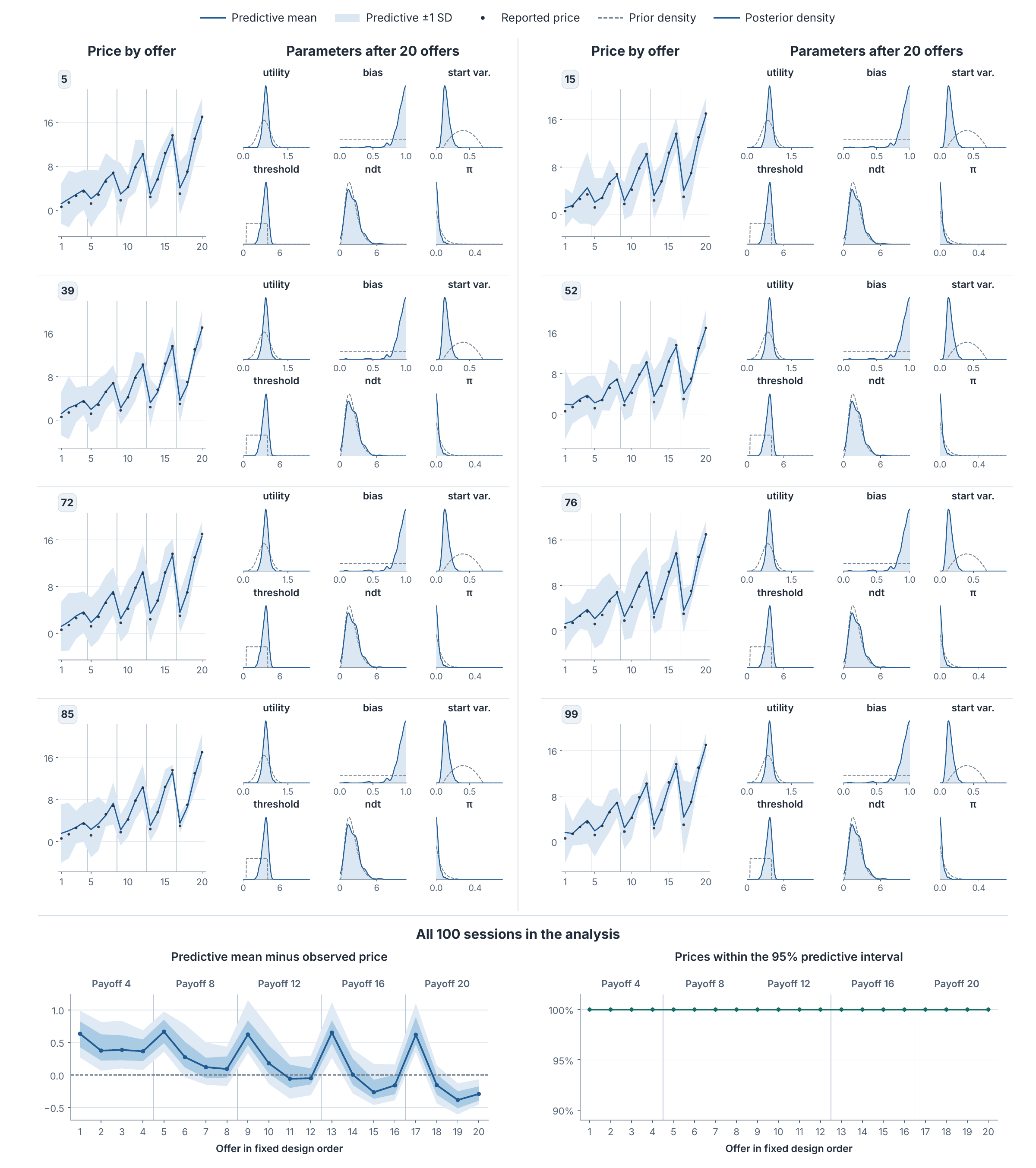}
  \caption[Claude Haiku 5.5 in the risk task. Sequential elicitation, fixed order, low reasoning effort. Eight of 100 sessions]{\textbf{Claude Haiku 5.5 in the risk task.} Sequential elicitation, fixed order, low reasoning effort. Eight of 100 sessions.}
  \label{fig:participants-risk-claude-haiku-5-5-sequential-fixed-low}
\end{figure}
\clearpage

\begin{figure}[p]
  \centering
  \includegraphics[width=\textwidth,height=0.85\textheight,keepaspectratio]{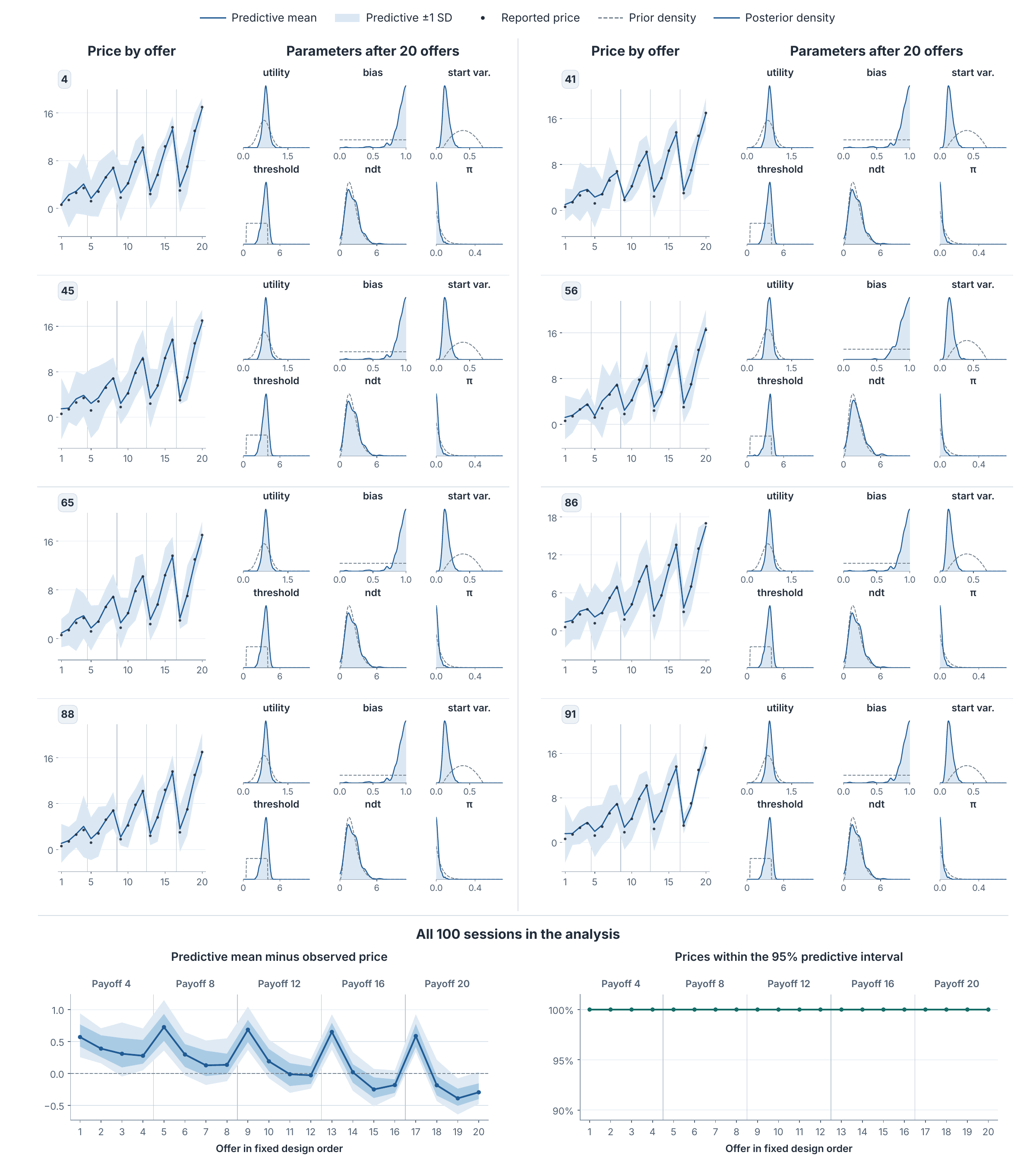}
  \caption[Claude Haiku 5.5 in the risk task. Sequential elicitation, shuffled order, high reasoning effort. Eight of 100 sessions]{\textbf{Claude Haiku 5.5 in the risk task.} Sequential elicitation, shuffled order, high reasoning effort. Eight of 100 sessions.}
  \label{fig:participants-risk-claude-haiku-5-5-sequential-shuffled-high}
\end{figure}
\clearpage

\begin{figure}[p]
  \centering
  \includegraphics[width=\textwidth,height=0.85\textheight,keepaspectratio]{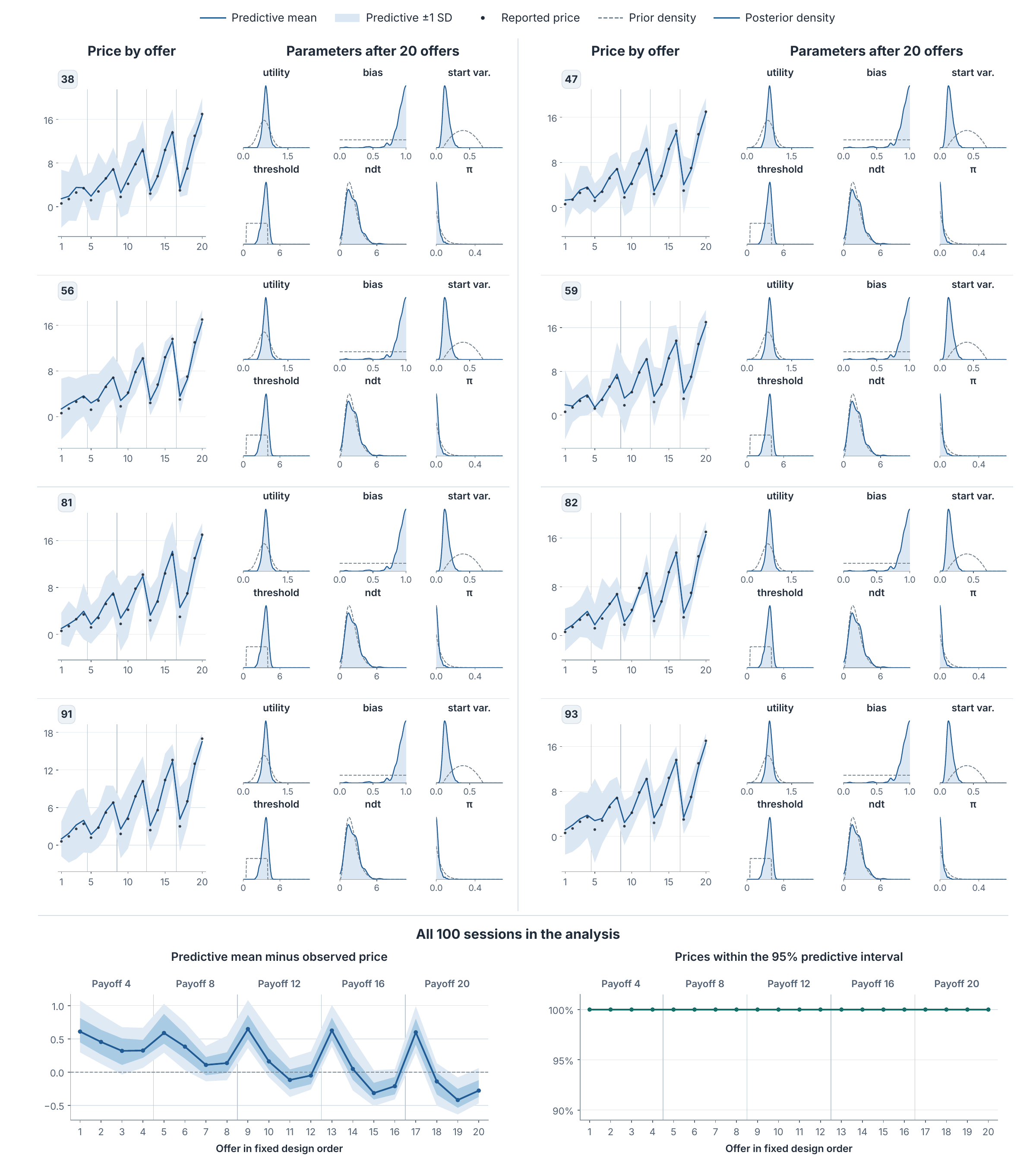}
  \caption[Claude Haiku 5.5 in the risk task. Sequential elicitation, shuffled order, low reasoning effort. Eight of 100 sessions]{\textbf{Claude Haiku 5.5 in the risk task.} Sequential elicitation, shuffled order, low reasoning effort. Eight of 100 sessions.}
  \label{fig:participants-risk-claude-haiku-5-5-sequential-shuffled-low}
\end{figure}
\clearpage

\begin{figure}[p]
  \centering
  \includegraphics[width=\textwidth,height=0.85\textheight,keepaspectratio]{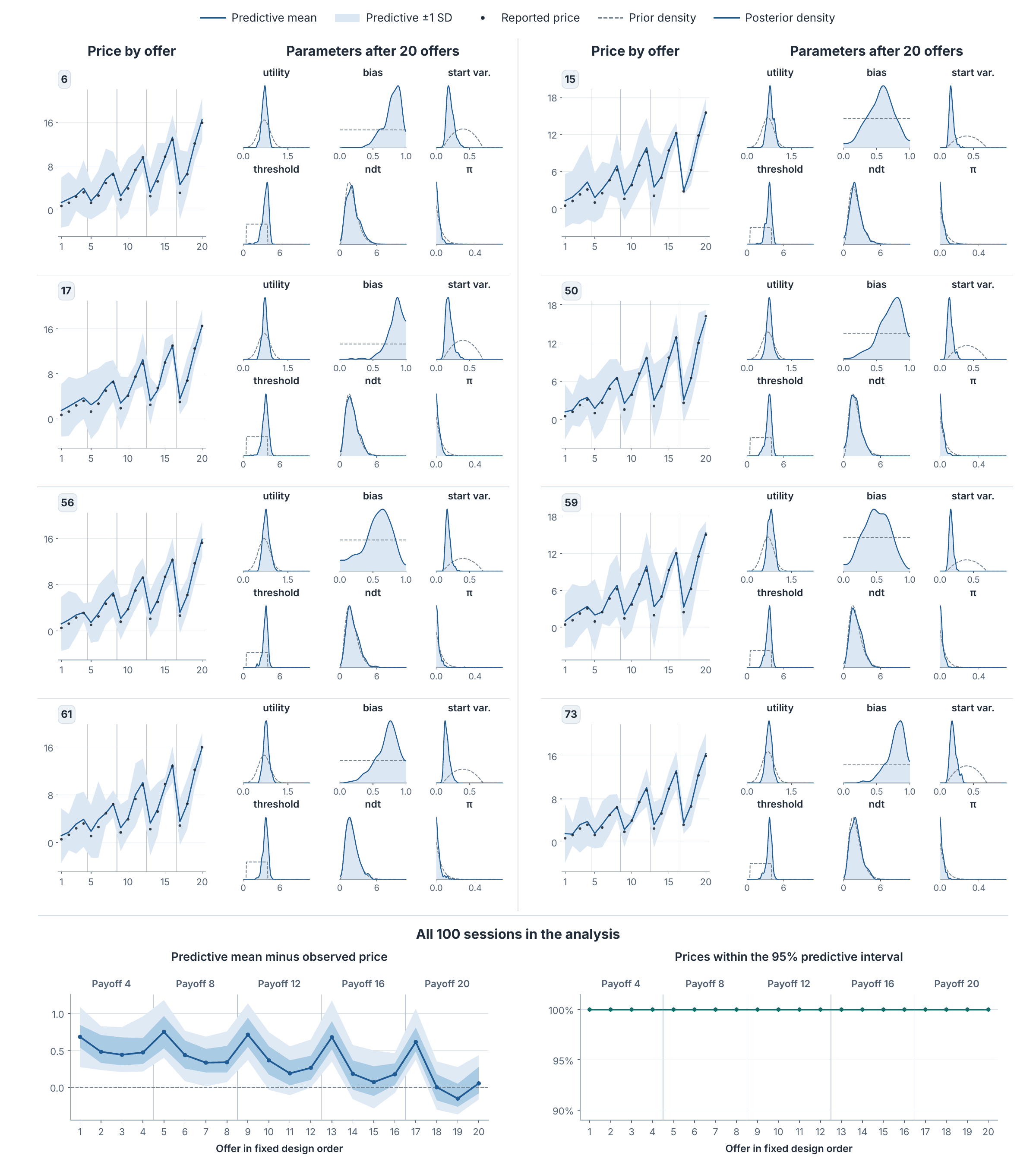}
  \caption[Claude Haiku 5.5 in the risk task. Single-shot elicitation, fixed order, high reasoning effort. Eight of 100 sessions]{\textbf{Claude Haiku 5.5 in the risk task.} Single-shot elicitation, fixed order, high reasoning effort. Eight of 100 sessions.}
  \label{fig:participants-risk-claude-haiku-5-5-single-shot-fixed-high}
\end{figure}
\clearpage

\begin{figure}[p]
  \centering
  \includegraphics[width=\textwidth,height=0.85\textheight,keepaspectratio]{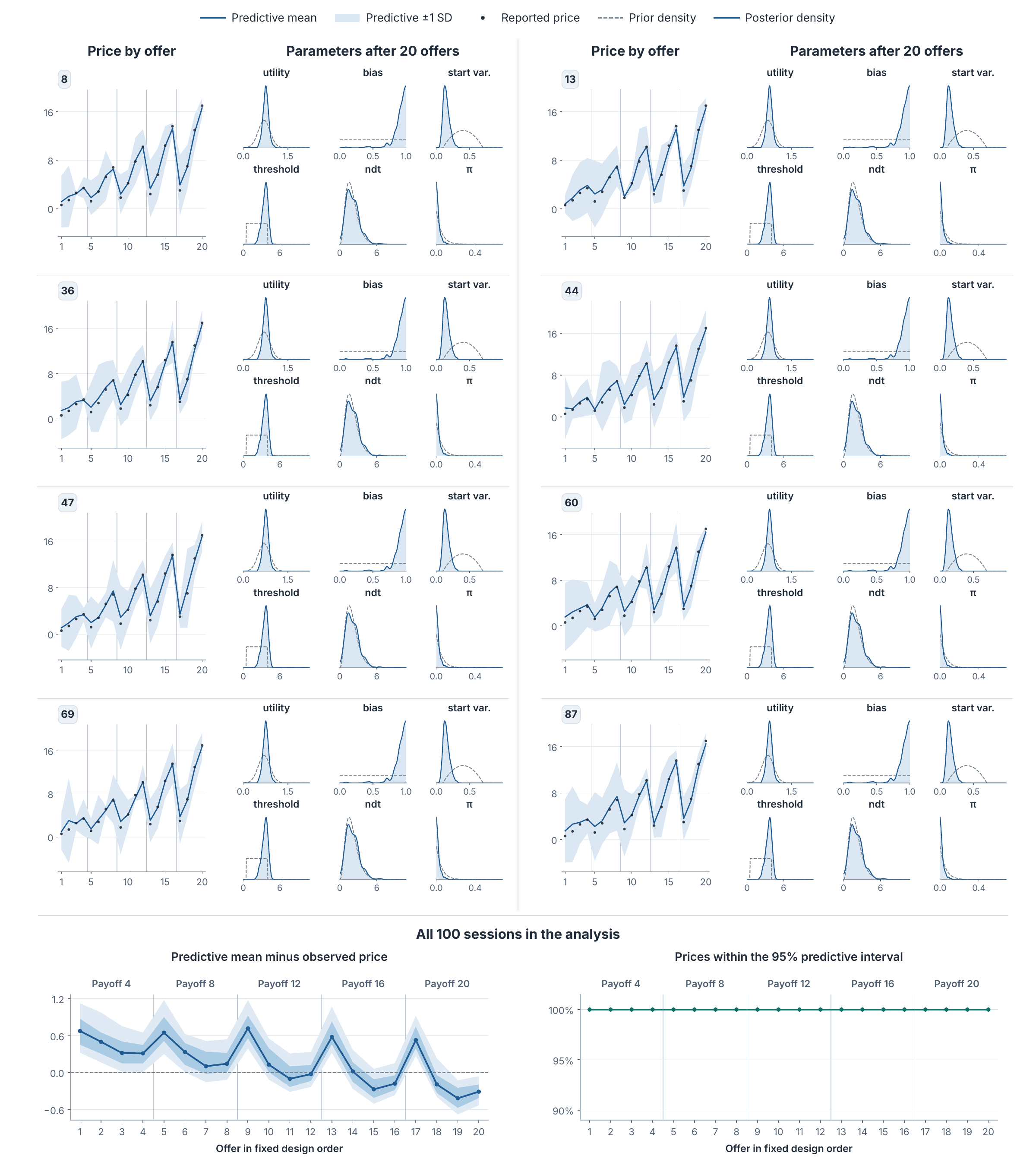}
  \caption[Claude Haiku 5.5 in the risk task. Single-shot elicitation, fixed order, low reasoning effort. Eight of 100 sessions]{\textbf{Claude Haiku 5.5 in the risk task.} Single-shot elicitation, fixed order, low reasoning effort. Eight of 100 sessions.}
  \label{fig:participants-risk-claude-haiku-5-5-single-shot-fixed-low}
\end{figure}
\clearpage

\begin{figure}[p]
  \centering
  \includegraphics[width=\textwidth,height=0.85\textheight,keepaspectratio]{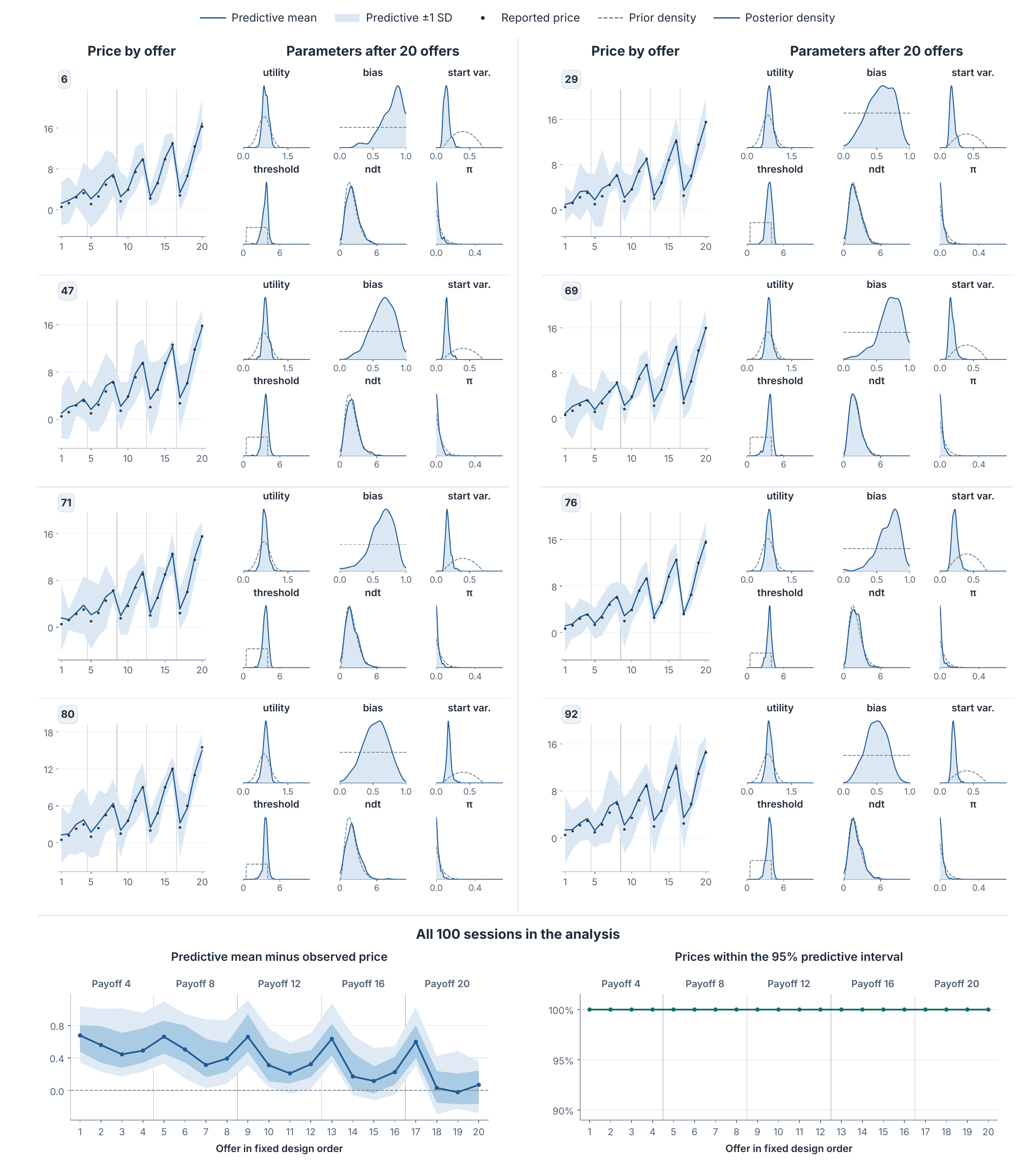}
  \caption[Claude Haiku 5.5 in the risk task. Single-shot elicitation, shuffled order, high reasoning effort. Eight of 100 sessions]{\textbf{Claude Haiku 5.5 in the risk task.} Single-shot elicitation, shuffled order, high reasoning effort. Eight of 100 sessions.}
  \label{fig:participants-risk-claude-haiku-5-5-single-shot-shuffled-high}
\end{figure}
\clearpage

\begin{figure}[p]
  \centering
  \includegraphics[width=\textwidth,height=0.85\textheight,keepaspectratio]{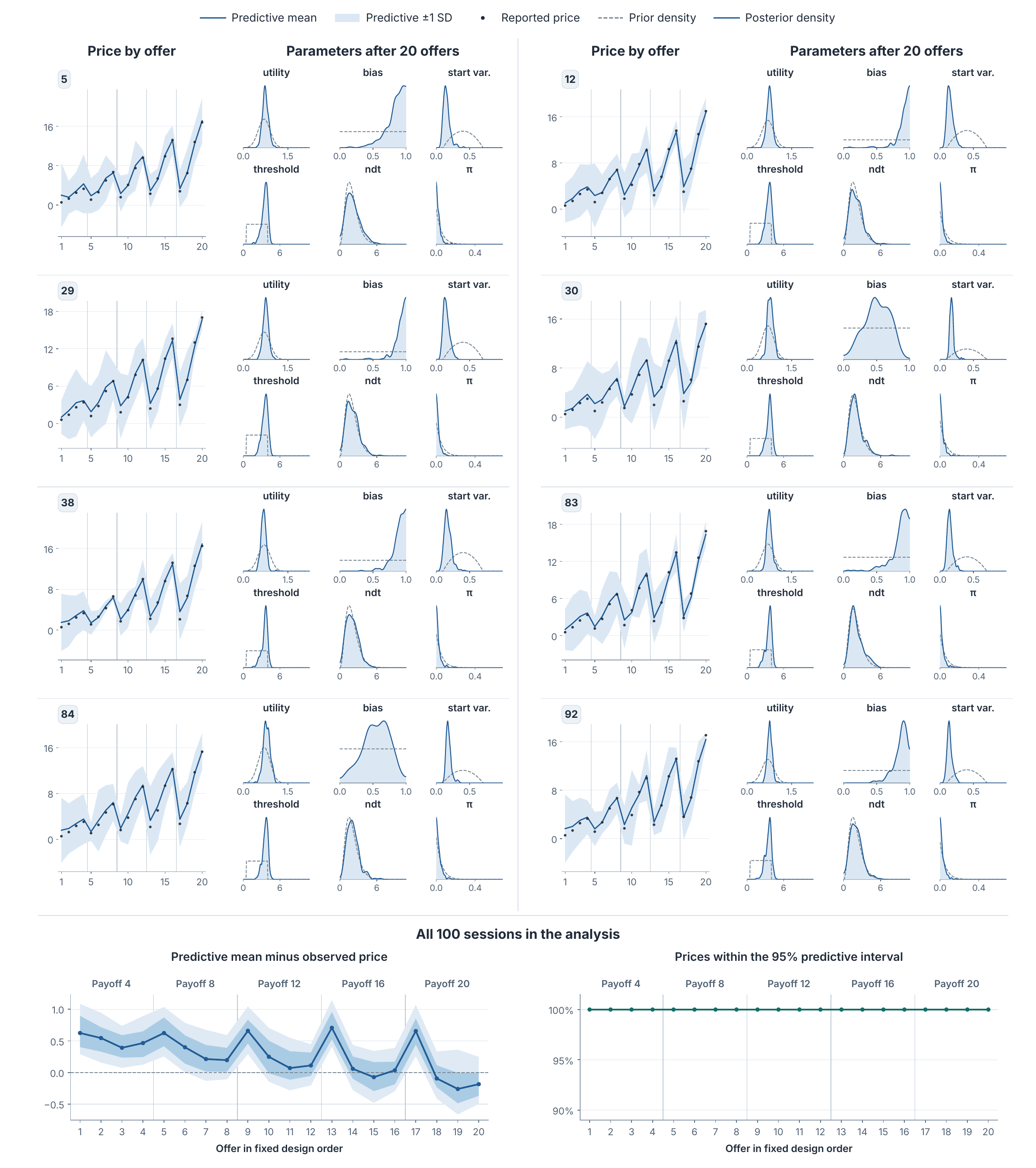}
  \caption[Claude Haiku 5.5 in the risk task. Single-shot elicitation, shuffled order, low reasoning effort. Eight of 100 sessions]{\textbf{Claude Haiku 5.5 in the risk task.} Single-shot elicitation, shuffled order, low reasoning effort. Eight of 100 sessions.}
  \label{fig:participants-risk-claude-haiku-5-5-single-shot-shuffled-low}
\end{figure}
\clearpage

\begin{figure}[p]
  \centering
  \includegraphics[width=\textwidth,height=0.85\textheight,keepaspectratio]{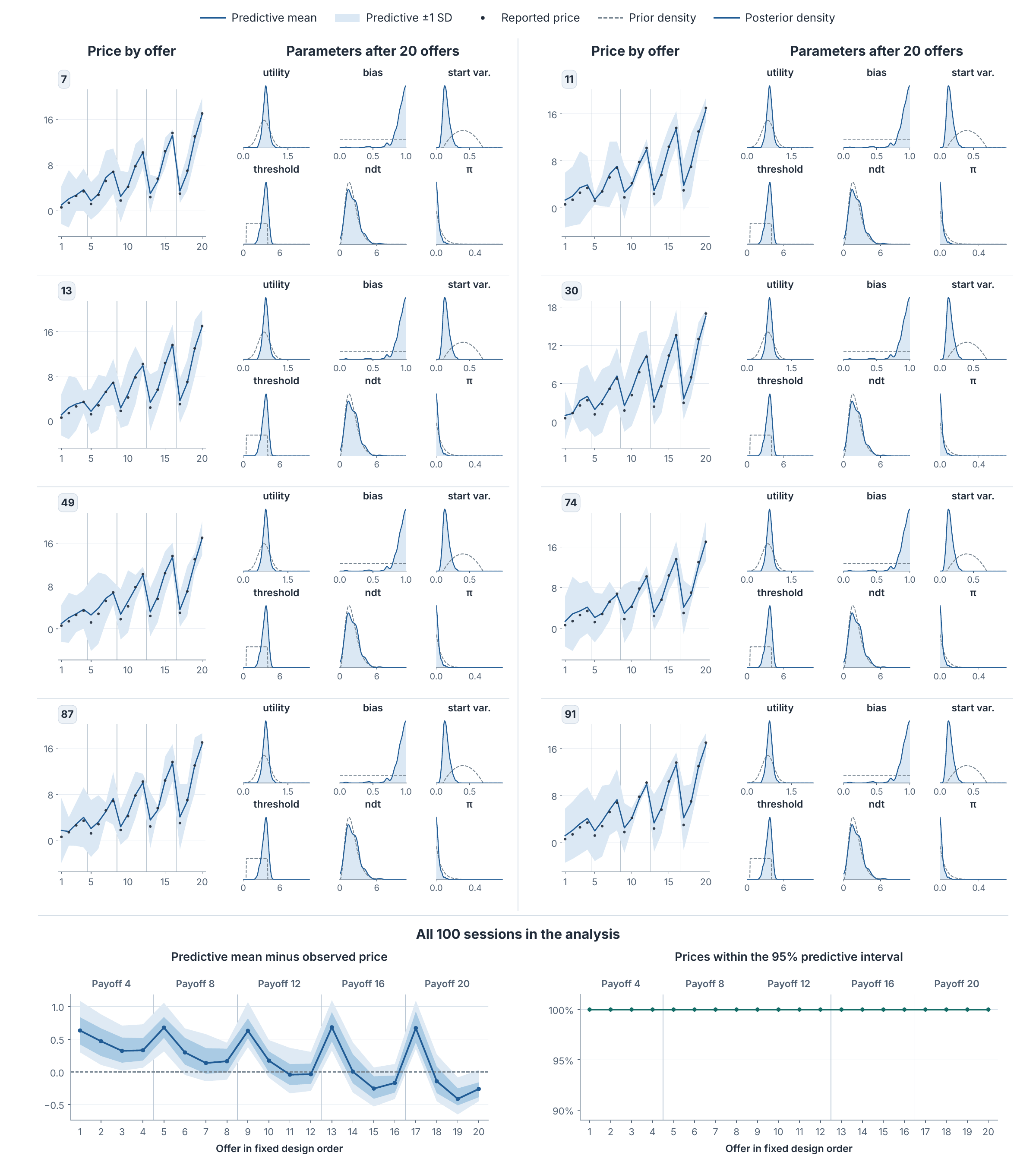}
  \caption[Claude Sonnet 5.5 in the risk task. Sequential elicitation, fixed order, high reasoning effort. Eight of 100 sessions]{\textbf{Claude Sonnet 5.5 in the risk task.} Sequential elicitation, fixed order, high reasoning effort. Eight of 100 sessions.}
  \label{fig:participants-risk-claude-sonnet-5-5-sequential-fixed-high}
\end{figure}
\clearpage

\begin{figure}[p]
  \centering
  \includegraphics[width=\textwidth,height=0.85\textheight,keepaspectratio]{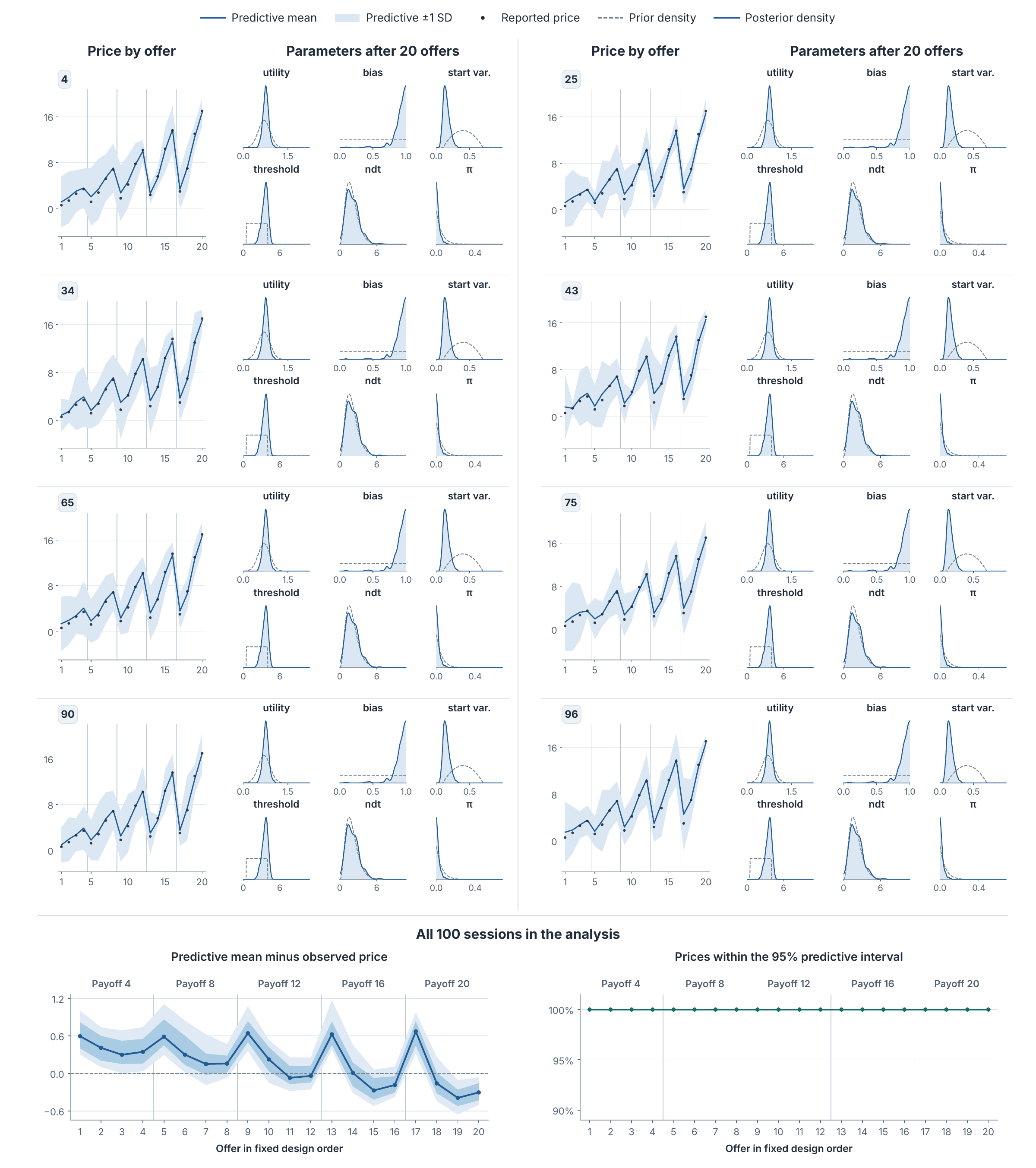}
  \caption[Claude Sonnet 5.5 in the risk task. Sequential elicitation, fixed order, low reasoning effort. Eight of 100 sessions]{\textbf{Claude Sonnet 5.5 in the risk task.} Sequential elicitation, fixed order, low reasoning effort. Eight of 100 sessions.}
  \label{fig:participants-risk-claude-sonnet-5-5-sequential-fixed-low}
\end{figure}
\clearpage

\begin{figure}[p]
  \centering
  \includegraphics[width=\textwidth,height=0.85\textheight,keepaspectratio]{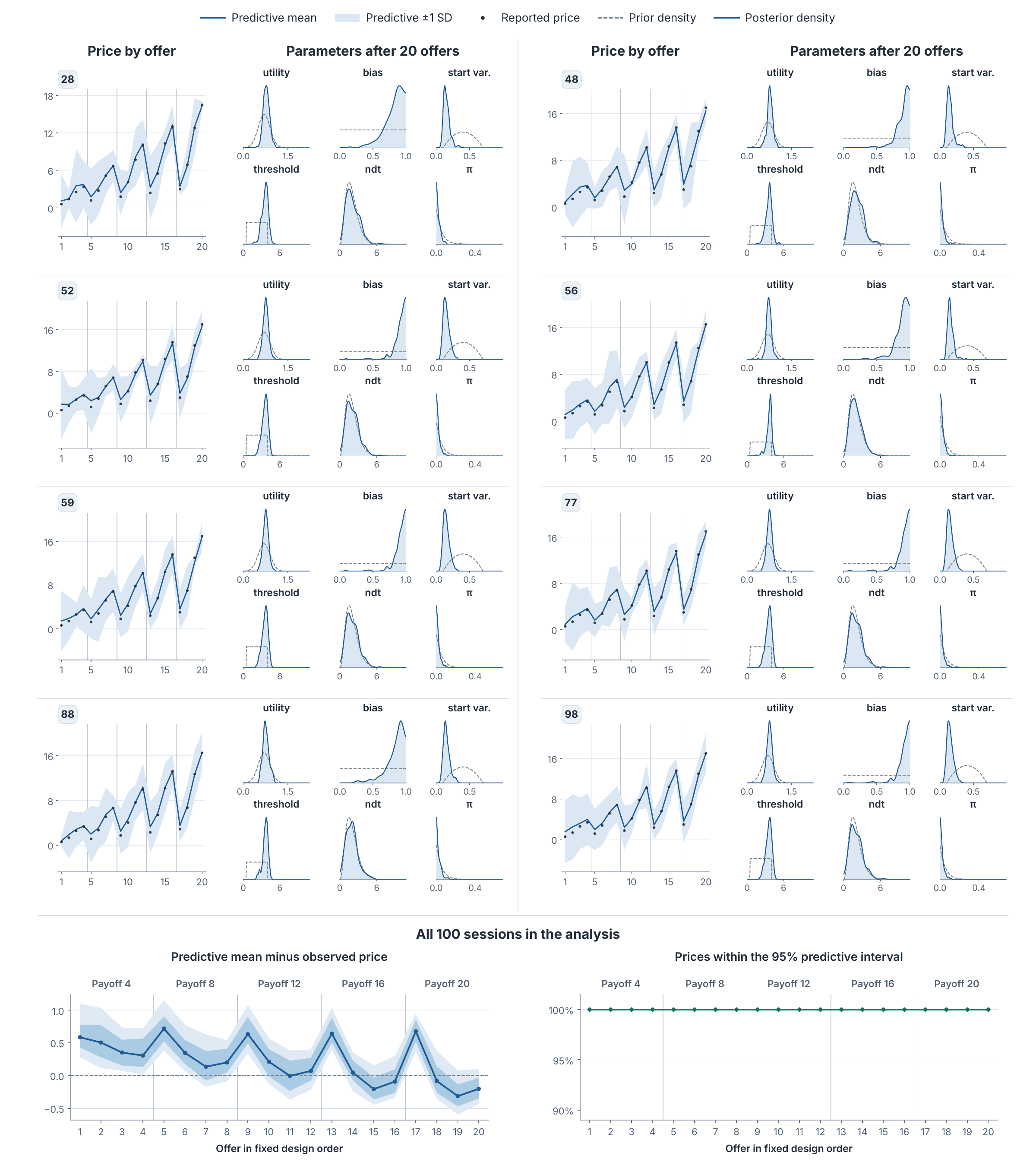}
  \caption[Claude Sonnet 5.5 in the risk task. Sequential elicitation, shuffled order, high reasoning effort. Eight of 100 sessions]{\textbf{Claude Sonnet 5.5 in the risk task.} Sequential elicitation, shuffled order, high reasoning effort. Eight of 100 sessions.}
  \label{fig:participants-risk-claude-sonnet-5-5-sequential-shuffled-high}
\end{figure}
\clearpage

\begin{figure}[p]
  \centering
  \includegraphics[width=\textwidth,height=0.85\textheight,keepaspectratio]{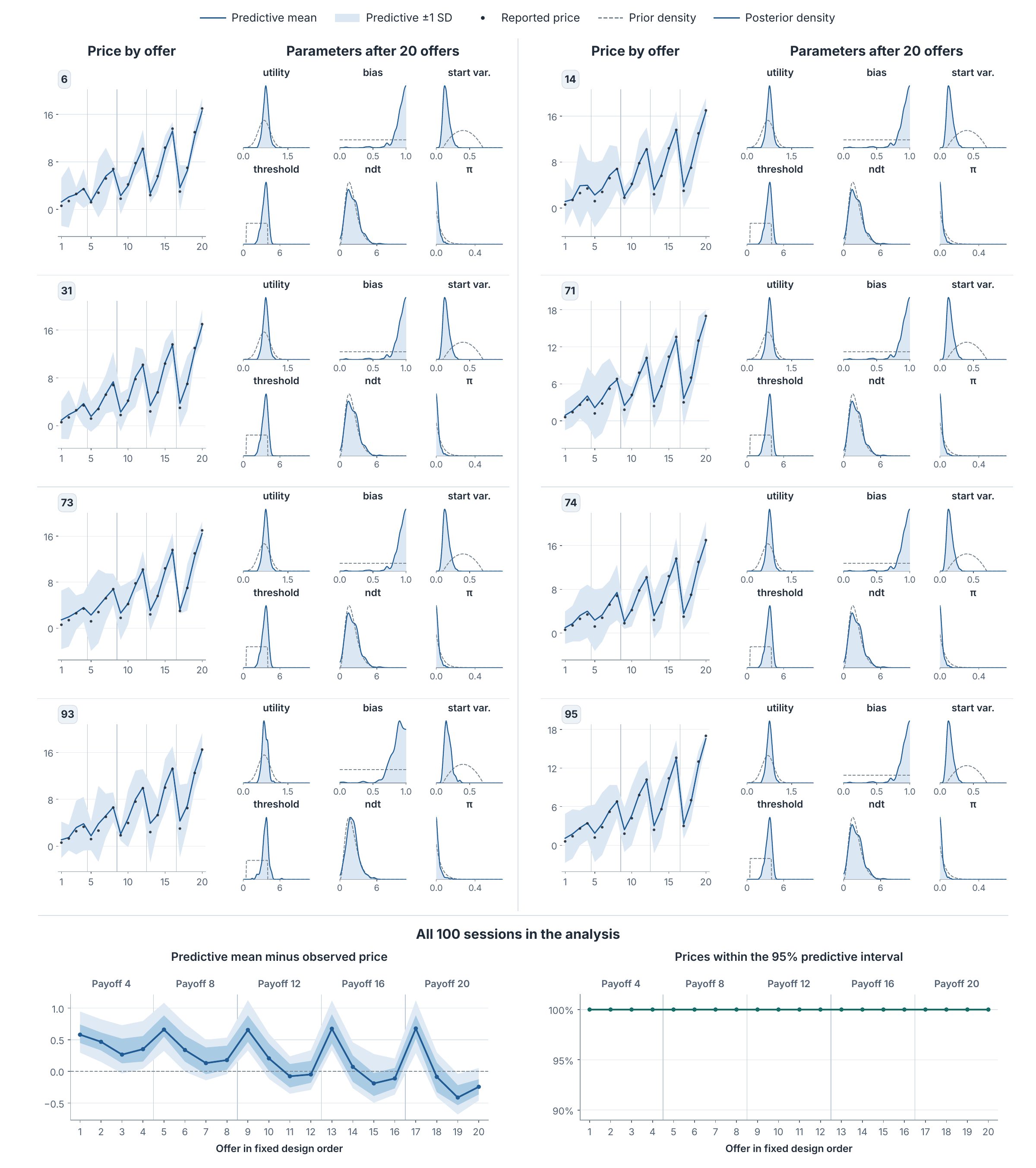}
  \caption[Claude Sonnet 5.5 in the risk task. Sequential elicitation, shuffled order, low reasoning effort. Eight of 100 sessions]{\textbf{Claude Sonnet 5.5 in the risk task.} Sequential elicitation, shuffled order, low reasoning effort. Eight of 100 sessions.}
  \label{fig:participants-risk-claude-sonnet-5-5-sequential-shuffled-low}
\end{figure}
\clearpage

\begin{figure}[p]
  \centering
  \includegraphics[width=\textwidth,height=0.85\textheight,keepaspectratio]{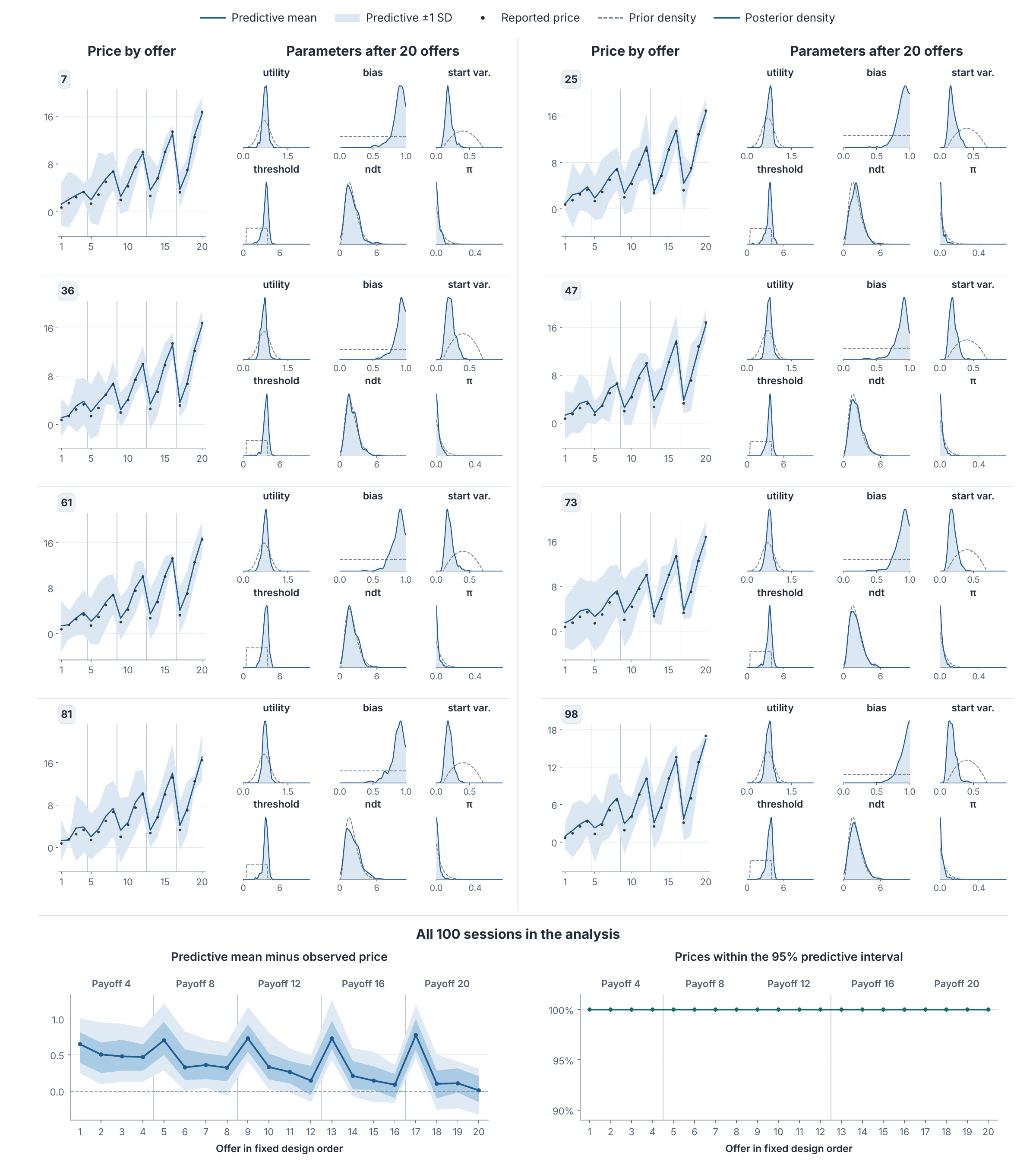}
  \caption[Claude Sonnet 5.5 in the risk task. Single-shot elicitation, fixed order, high reasoning effort. Eight of 100 sessions]{\textbf{Claude Sonnet 5.5 in the risk task.} Single-shot elicitation, fixed order, high reasoning effort. Eight of 100 sessions.}
  \label{fig:participants-risk-claude-sonnet-5-5-single-shot-fixed-high}
\end{figure}
\clearpage

\begin{figure}[p]
  \centering
  \includegraphics[width=\textwidth,height=0.85\textheight,keepaspectratio]{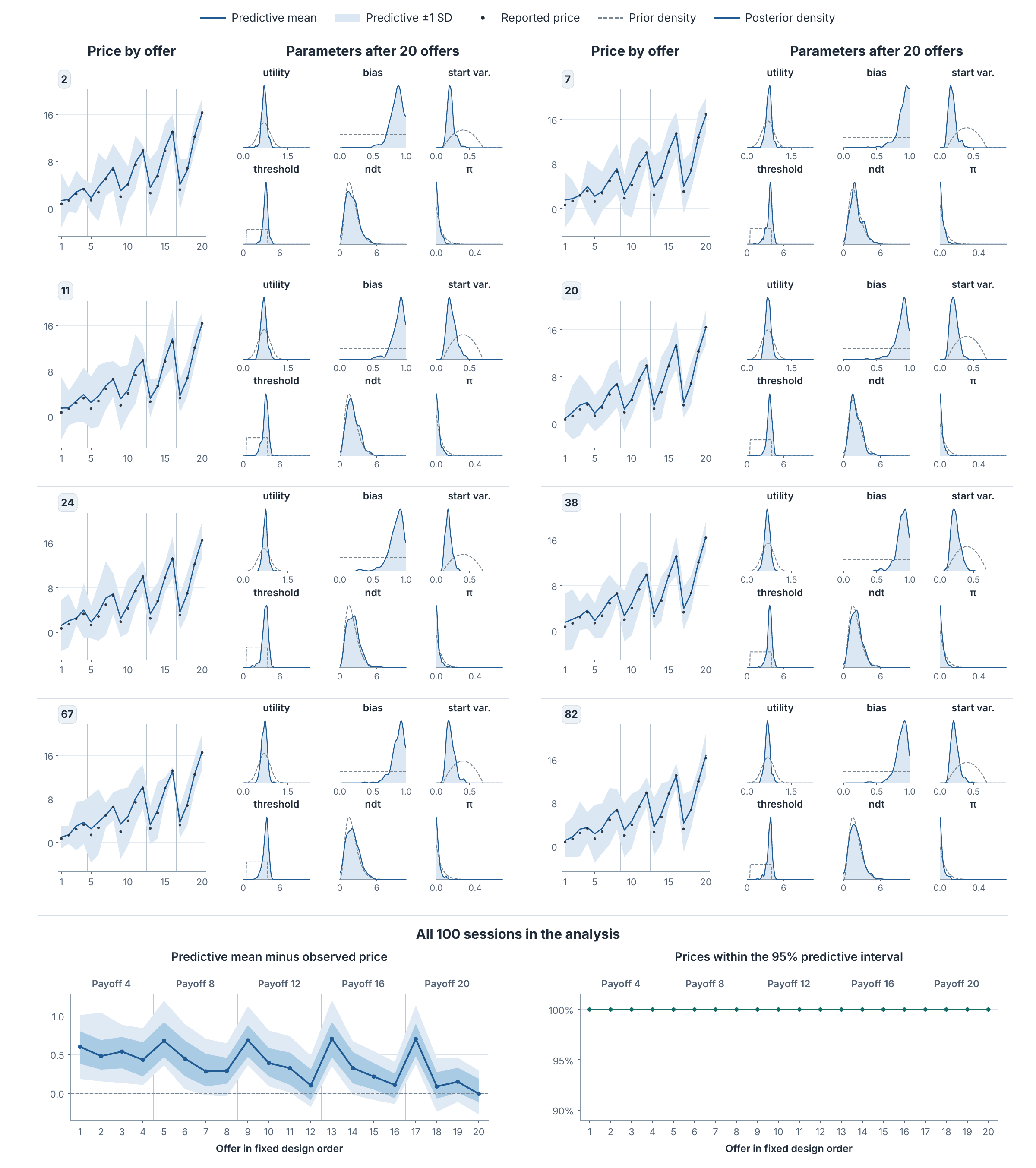}
  \caption[Claude Sonnet 5.5 in the risk task. Single-shot elicitation, fixed order, low reasoning effort. Eight of 100 sessions]{\textbf{Claude Sonnet 5.5 in the risk task.} Single-shot elicitation, fixed order, low reasoning effort. Eight of 100 sessions.}
  \label{fig:participants-risk-claude-sonnet-5-5-single-shot-fixed-low}
\end{figure}
\clearpage

\begin{figure}[p]
  \centering
  \includegraphics[width=\textwidth,height=0.85\textheight,keepaspectratio]{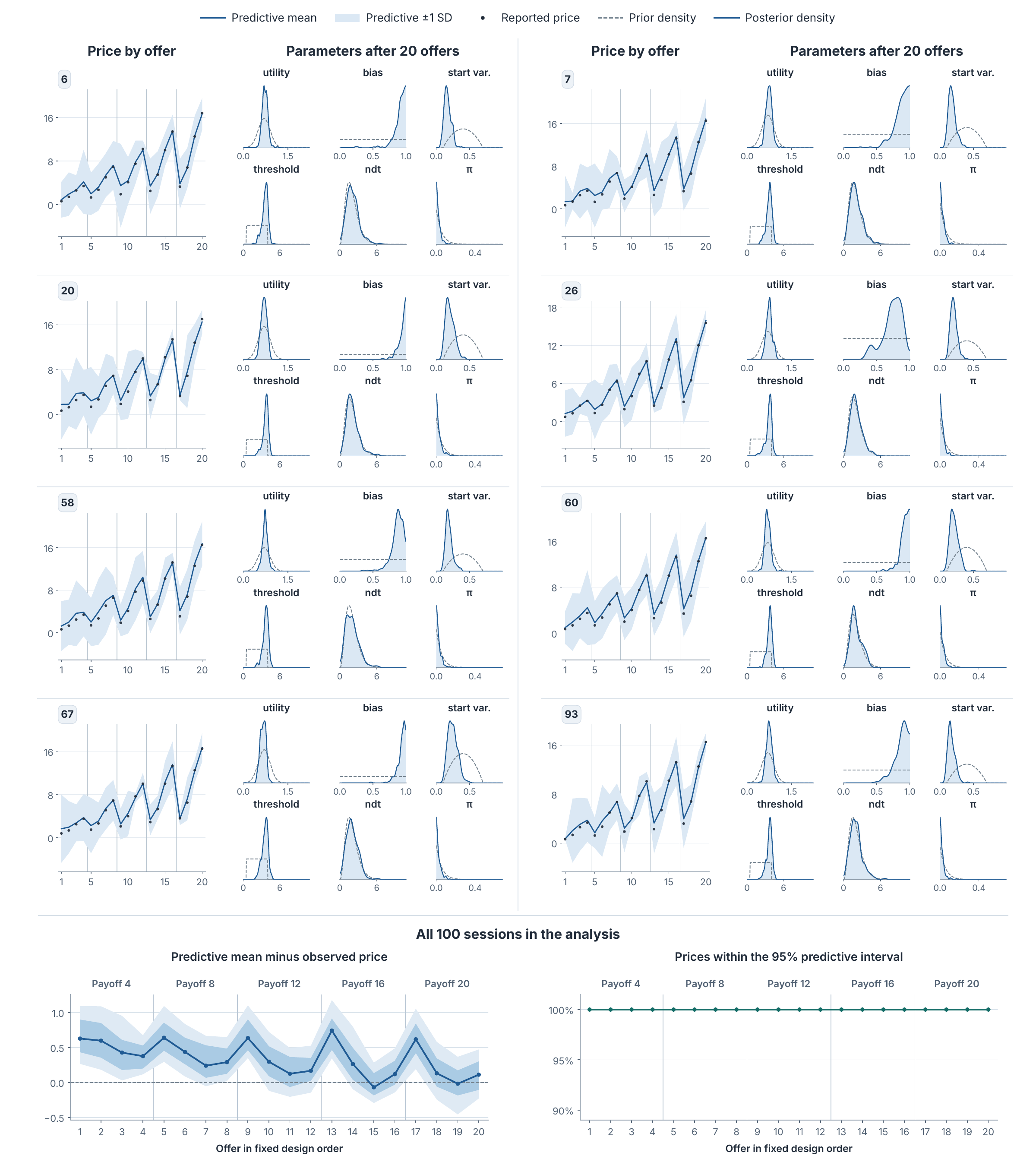}
  \caption[Claude Sonnet 5.5 in the risk task. Single-shot elicitation, shuffled order, high reasoning effort. Eight of 100 sessions]{\textbf{Claude Sonnet 5.5 in the risk task.} Single-shot elicitation, shuffled order, high reasoning effort. Eight of 100 sessions.}
  \label{fig:participants-risk-claude-sonnet-5-5-single-shot-shuffled-high}
\end{figure}
\clearpage

\begin{figure}[p]
  \centering
  \includegraphics[width=\textwidth,height=0.85\textheight,keepaspectratio]{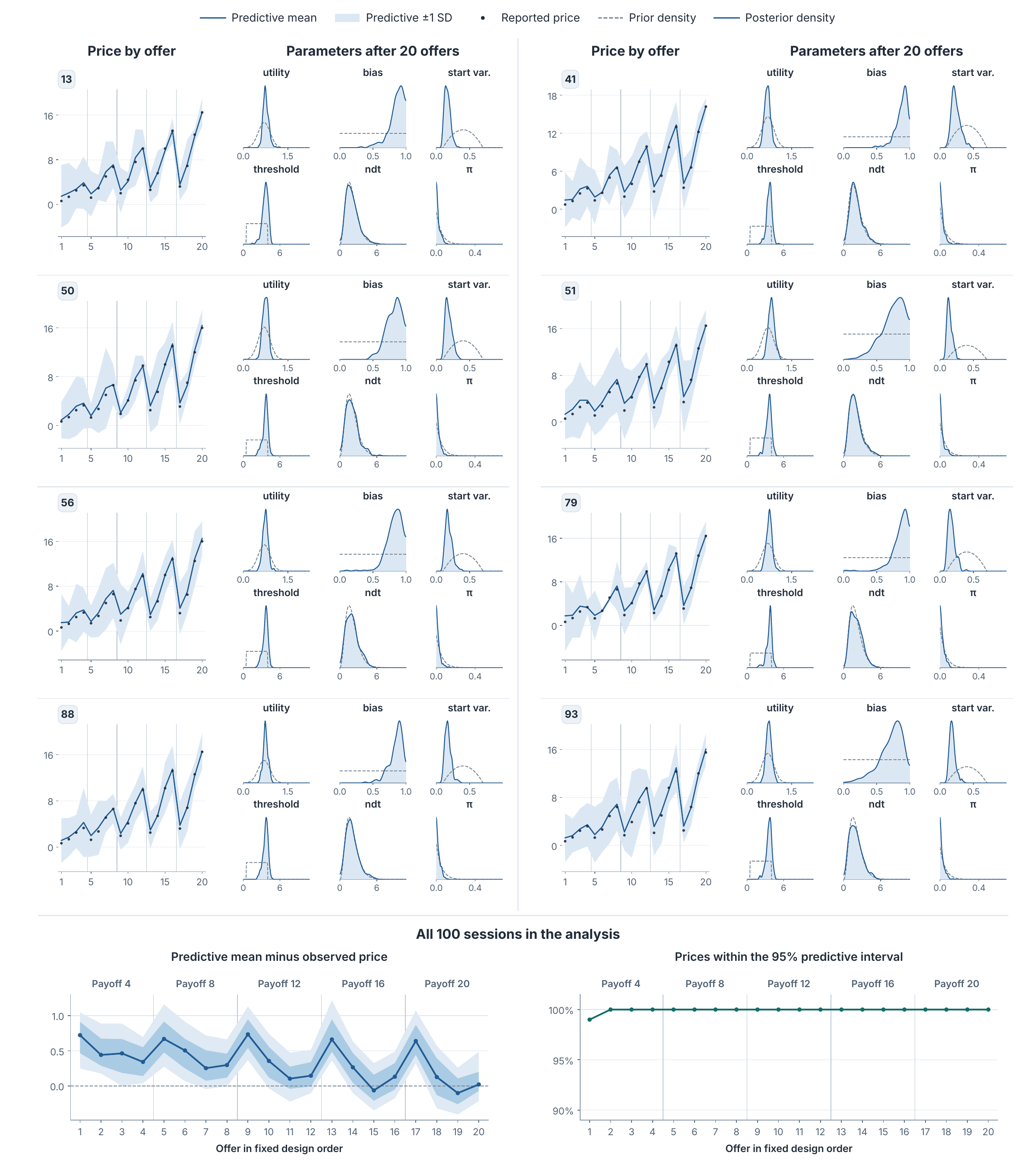}
  \caption[Claude Sonnet 5.5 in the risk task. Single-shot elicitation, shuffled order, low reasoning effort. Eight of 100 sessions]{\textbf{Claude Sonnet 5.5 in the risk task.} Single-shot elicitation, shuffled order, low reasoning effort. Eight of 100 sessions.}
  \label{fig:participants-risk-claude-sonnet-5-5-single-shot-shuffled-low}
\end{figure}
\clearpage

\begin{figure}[p]
  \centering
  \includegraphics[width=\textwidth,height=0.85\textheight,keepaspectratio]{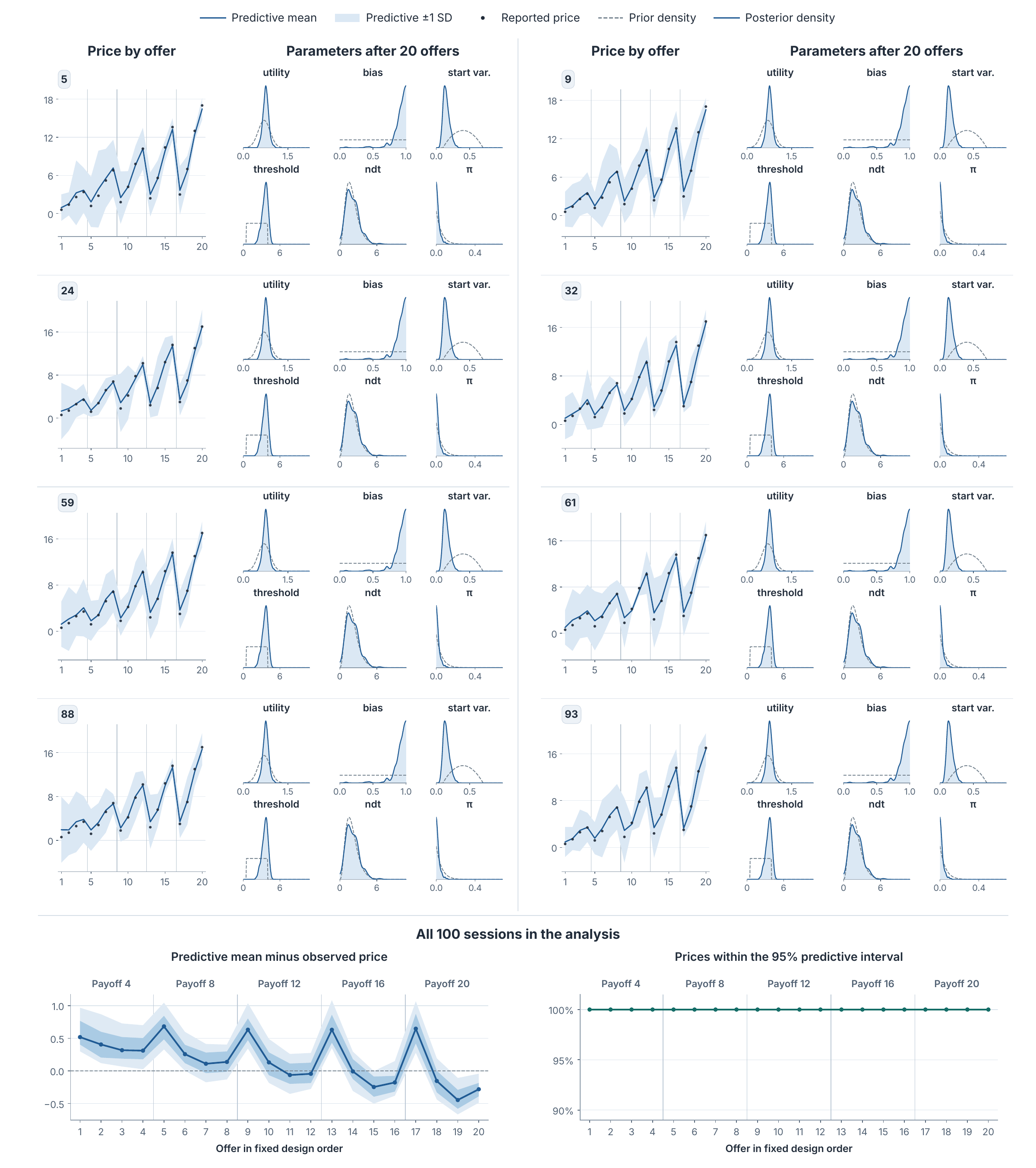}
  \caption[GPT-6.1 Sol in the risk task. Sequential elicitation, fixed order, high reasoning effort. Eight of 100 sessions]{\textbf{GPT-6.1 Sol in the risk task.} Sequential elicitation, fixed order, high reasoning effort. Eight of 100 sessions.}
  \label{fig:participants-risk-gpt-6-1-sol-sequential-fixed-high}
\end{figure}
\clearpage

\begin{figure}[p]
  \centering
  \includegraphics[width=\textwidth,height=0.85\textheight,keepaspectratio]{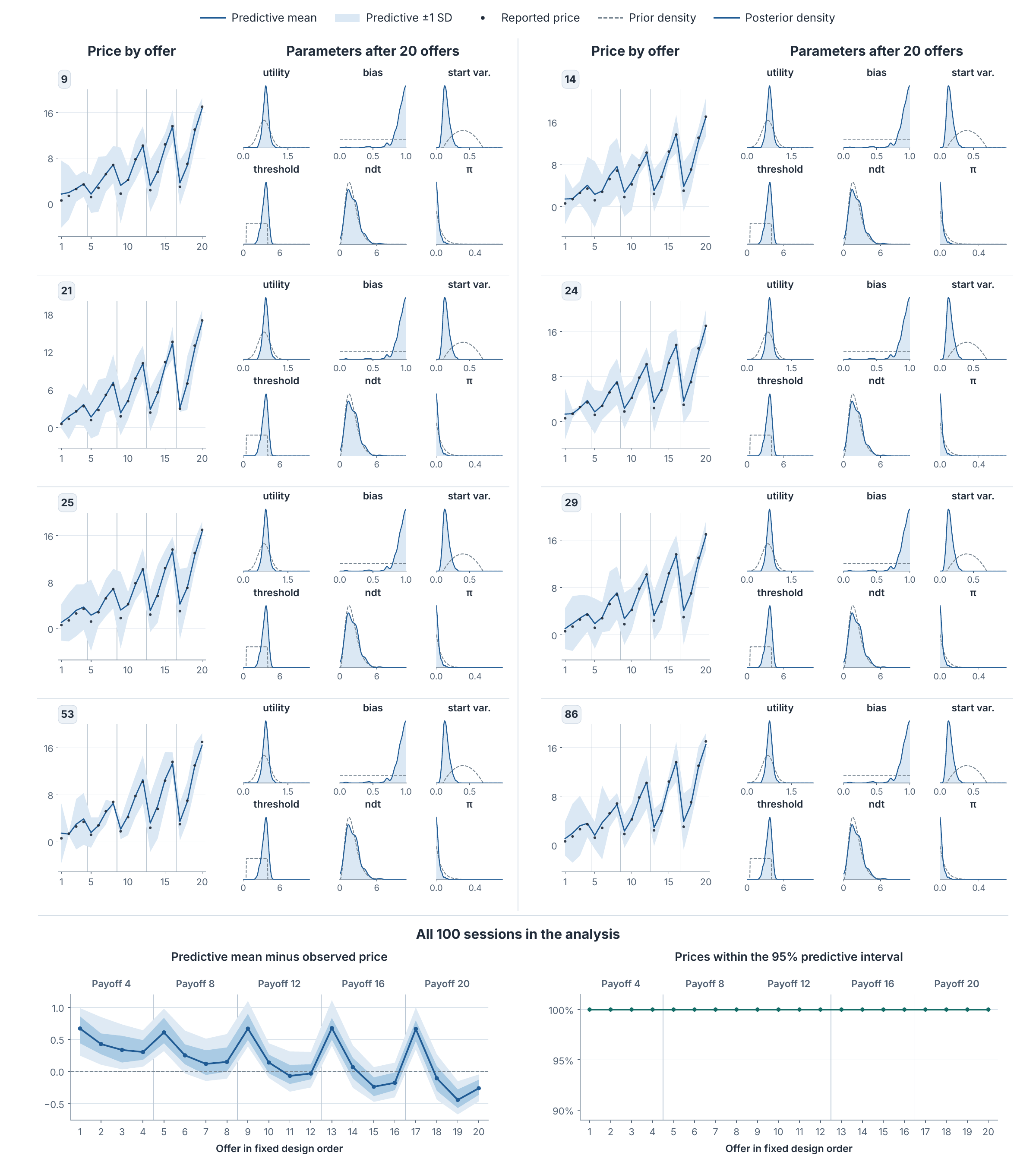}
  \caption[GPT-6.1 Sol in the risk task. Sequential elicitation, fixed order, low reasoning effort. Eight of 100 sessions]{\textbf{GPT-6.1 Sol in the risk task.} Sequential elicitation, fixed order, low reasoning effort. Eight of 100 sessions.}
  \label{fig:participants-risk-gpt-6-1-sol-sequential-fixed-low}
\end{figure}
\clearpage

\begin{figure}[p]
  \centering
  \includegraphics[width=\textwidth,height=0.85\textheight,keepaspectratio]{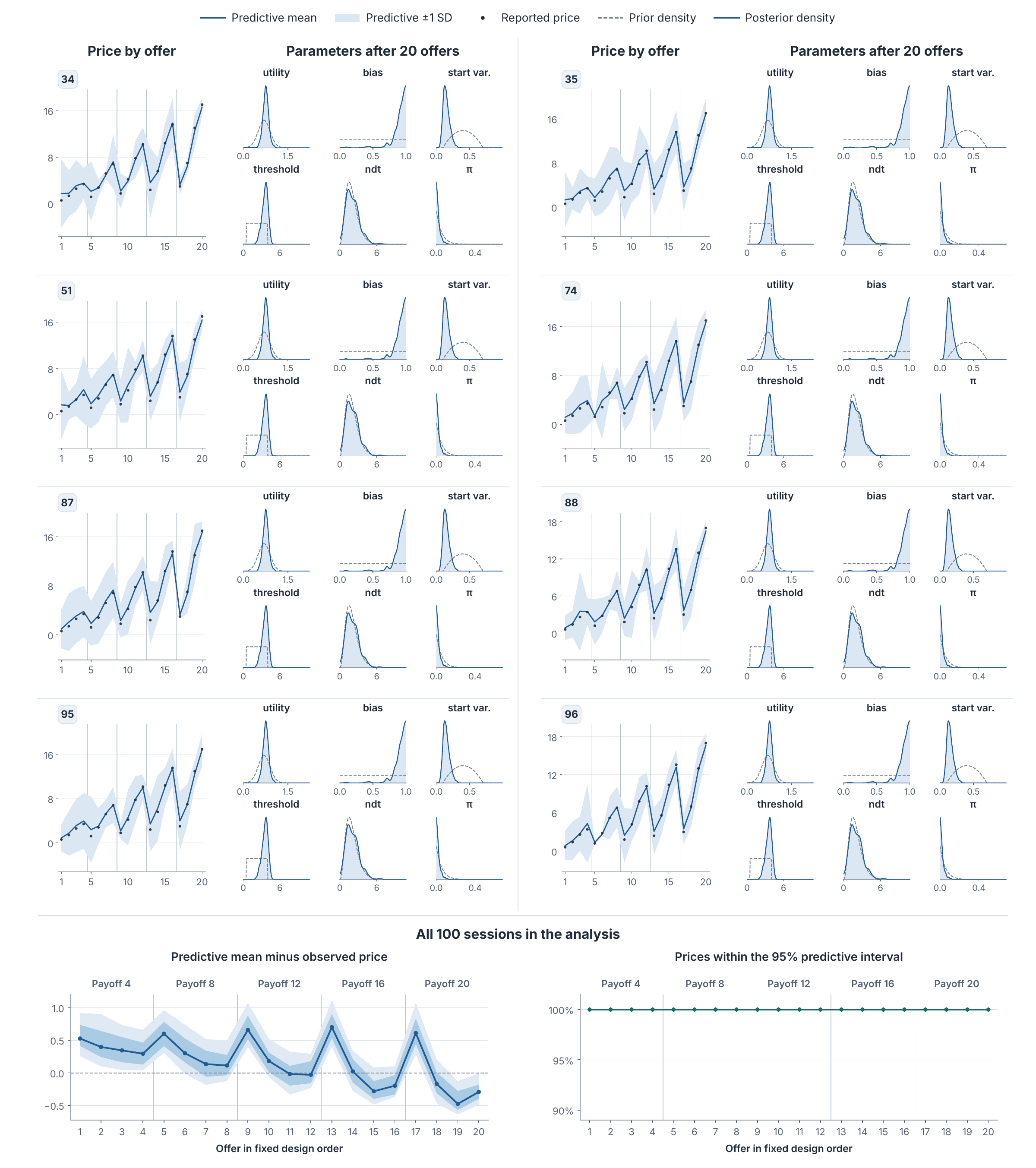}
  \caption[GPT-6.1 Sol in the risk task. Sequential elicitation, shuffled order, high reasoning effort. Eight of 100 sessions]{\textbf{GPT-6.1 Sol in the risk task.} Sequential elicitation, shuffled order, high reasoning effort. Eight of 100 sessions.}
  \label{fig:participants-risk-gpt-6-1-sol-sequential-shuffled-high}
\end{figure}
\clearpage

\begin{figure}[p]
  \centering
  \includegraphics[width=\textwidth,height=0.85\textheight,keepaspectratio]{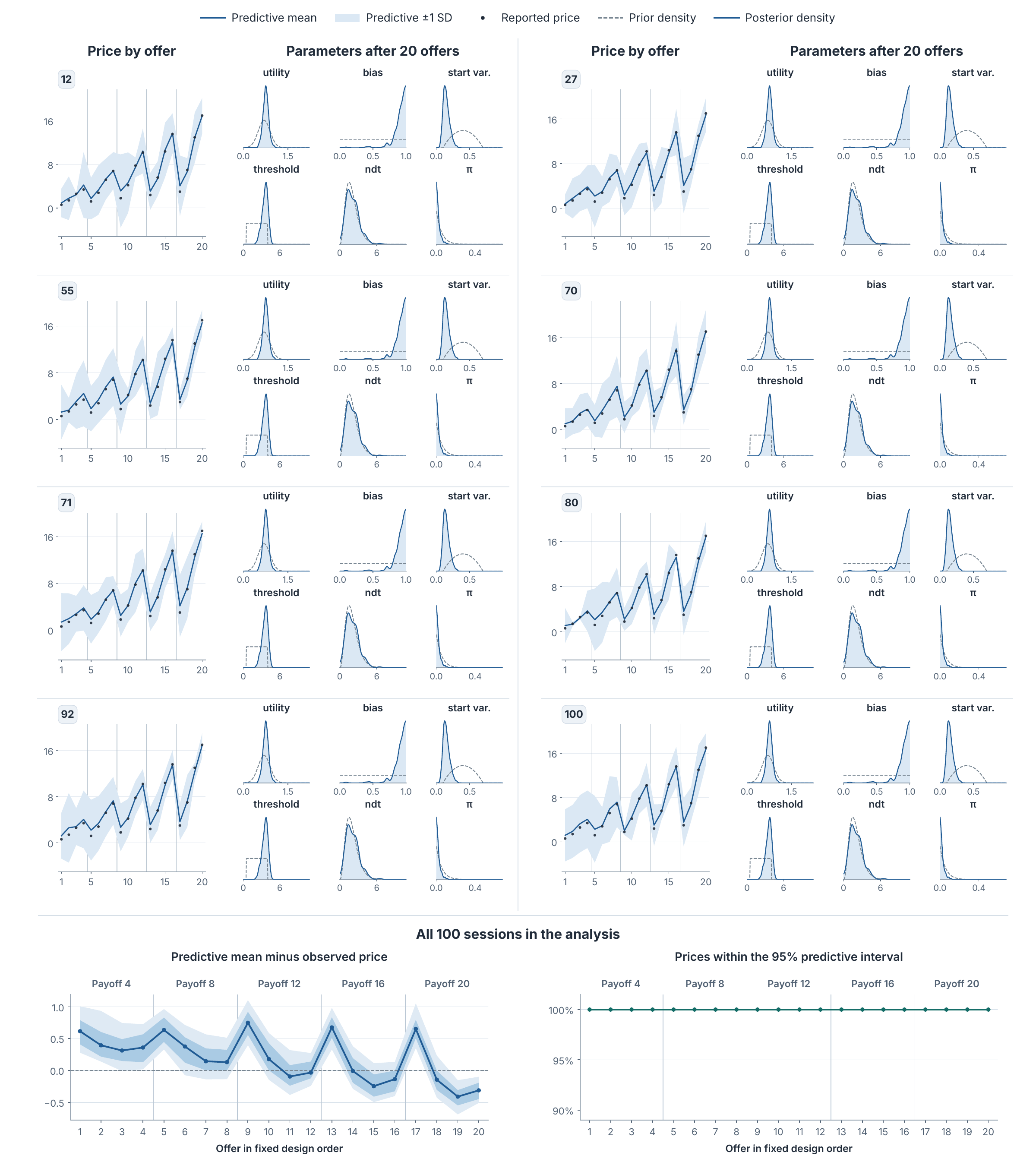}
  \caption[GPT-6.1 Sol in the risk task. Sequential elicitation, shuffled order, low reasoning effort. Eight of 100 sessions]{\textbf{GPT-6.1 Sol in the risk task.} Sequential elicitation, shuffled order, low reasoning effort. Eight of 100 sessions.}
  \label{fig:participants-risk-gpt-6-1-sol-sequential-shuffled-low}
\end{figure}
\clearpage

\begin{figure}[p]
  \centering
  \includegraphics[width=\textwidth,height=0.85\textheight,keepaspectratio]{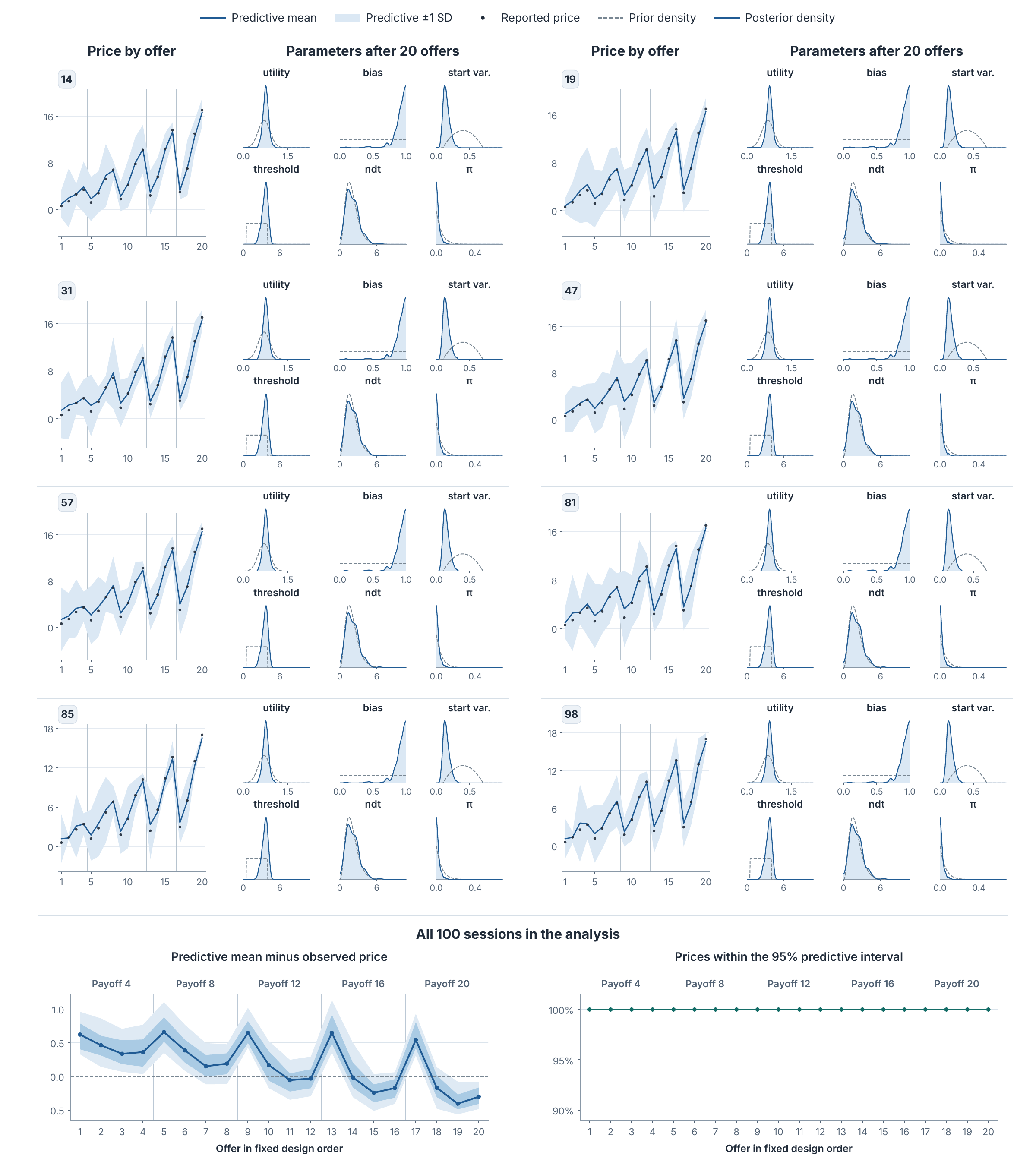}
  \caption[GPT-6.1 Sol in the risk task. Single-shot elicitation, fixed order, high reasoning effort. Eight of 100 sessions]{\textbf{GPT-6.1 Sol in the risk task.} Single-shot elicitation, fixed order, high reasoning effort. Eight of 100 sessions.}
  \label{fig:participants-risk-gpt-6-1-sol-single-shot-fixed-high}
\end{figure}
\clearpage

\begin{figure}[p]
  \centering
  \includegraphics[width=\textwidth,height=0.85\textheight,keepaspectratio]{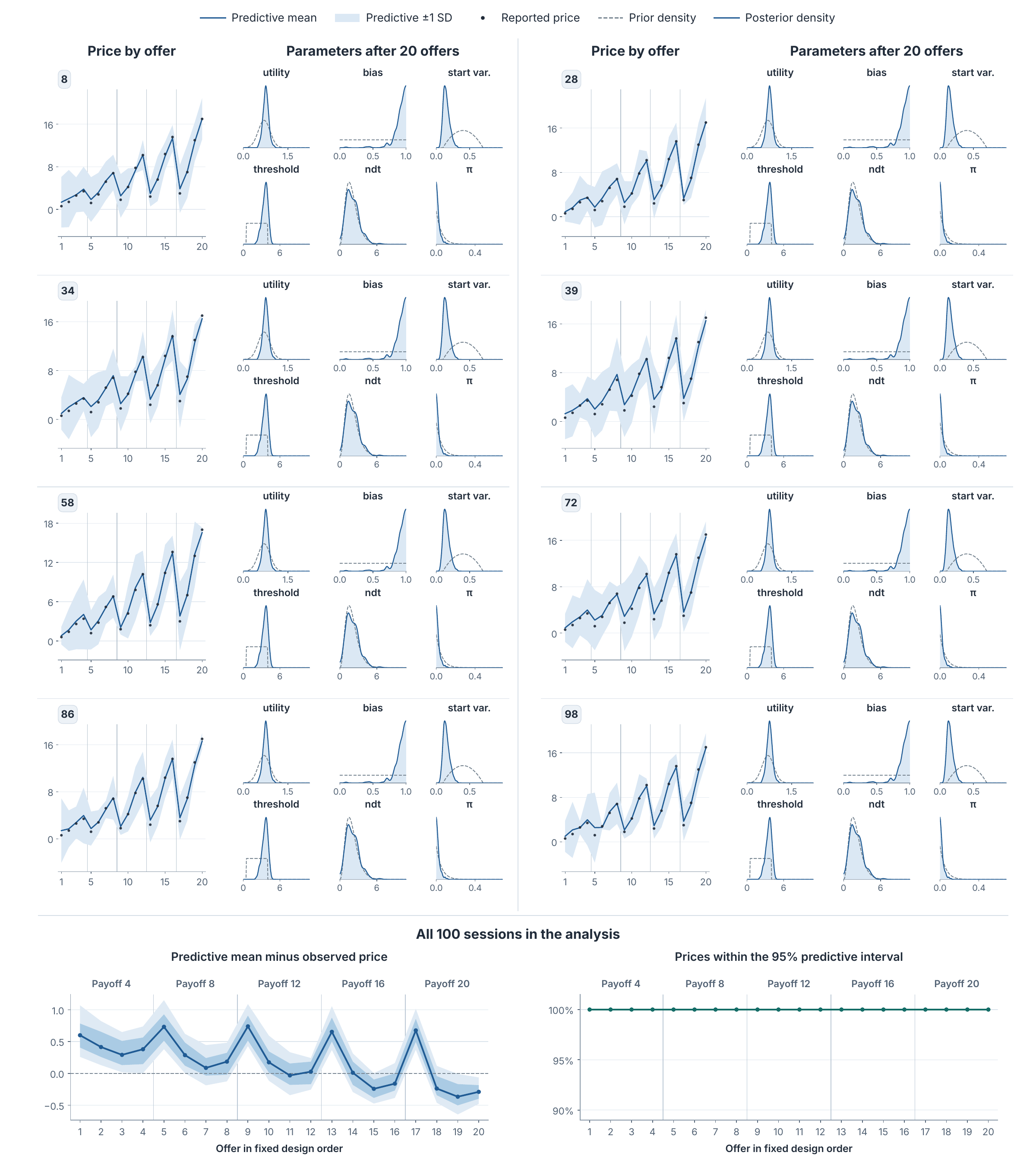}
  \caption[GPT-6.1 Sol in the risk task. Single-shot elicitation, fixed order, low reasoning effort. Eight of 100 sessions]{\textbf{GPT-6.1 Sol in the risk task.} Single-shot elicitation, fixed order, low reasoning effort. Eight of 100 sessions.}
  \label{fig:participants-risk-gpt-6-1-sol-single-shot-fixed-low}
\end{figure}
\clearpage

\begin{figure}[p]
  \centering
  \includegraphics[width=\textwidth,height=0.85\textheight,keepaspectratio]{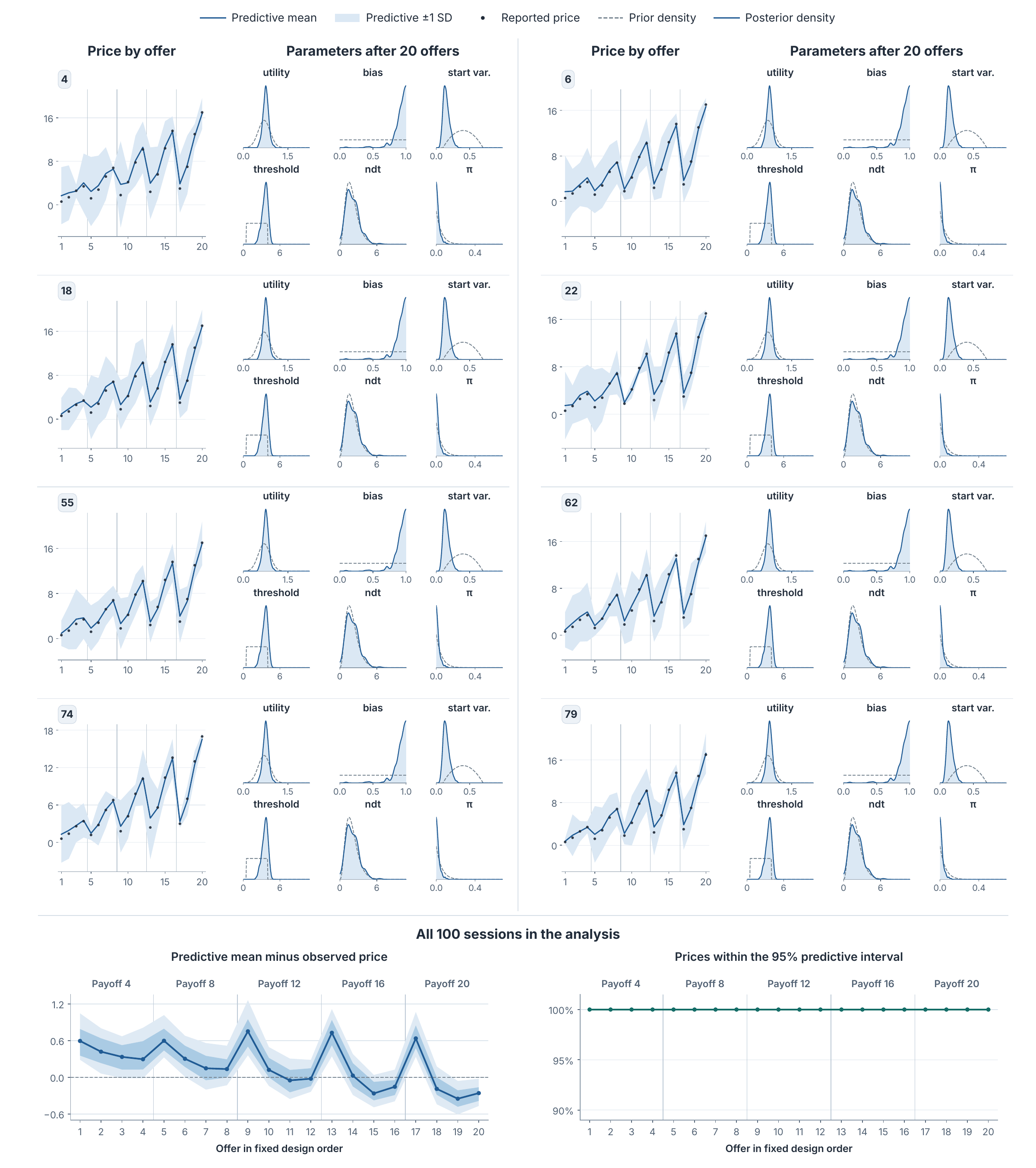}
  \caption[GPT-6.1 Sol in the risk task. Single-shot elicitation, shuffled order, high reasoning effort. Eight of 100 sessions]{\textbf{GPT-6.1 Sol in the risk task.} Single-shot elicitation, shuffled order, high reasoning effort. Eight of 100 sessions.}
  \label{fig:participants-risk-gpt-6-1-sol-single-shot-shuffled-high}
\end{figure}
\clearpage

\begin{figure}[p]
  \centering
  \includegraphics[width=\textwidth,height=0.85\textheight,keepaspectratio]{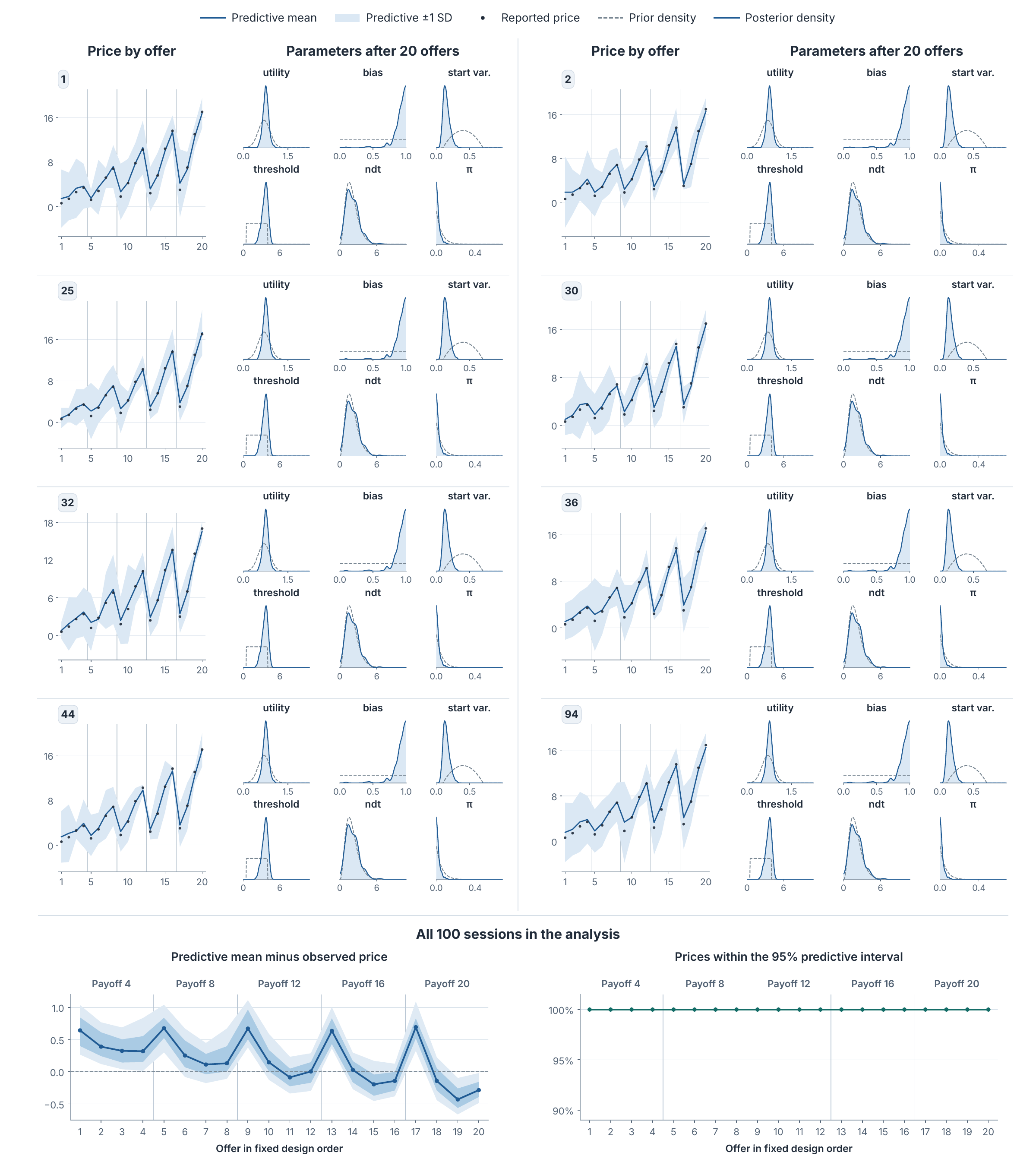}
  \caption[GPT-6.1 Sol in the risk task. Single-shot elicitation, shuffled order, low reasoning effort. Eight of 100 sessions]{\textbf{GPT-6.1 Sol in the risk task.} Single-shot elicitation, shuffled order, low reasoning effort. Eight of 100 sessions.}
  \label{fig:participants-risk-gpt-6-1-sol-single-shot-shuffled-low}
\end{figure}
\clearpage

\begin{figure}[p]
  \centering
  \includegraphics[width=\textwidth,height=0.85\textheight,keepaspectratio]{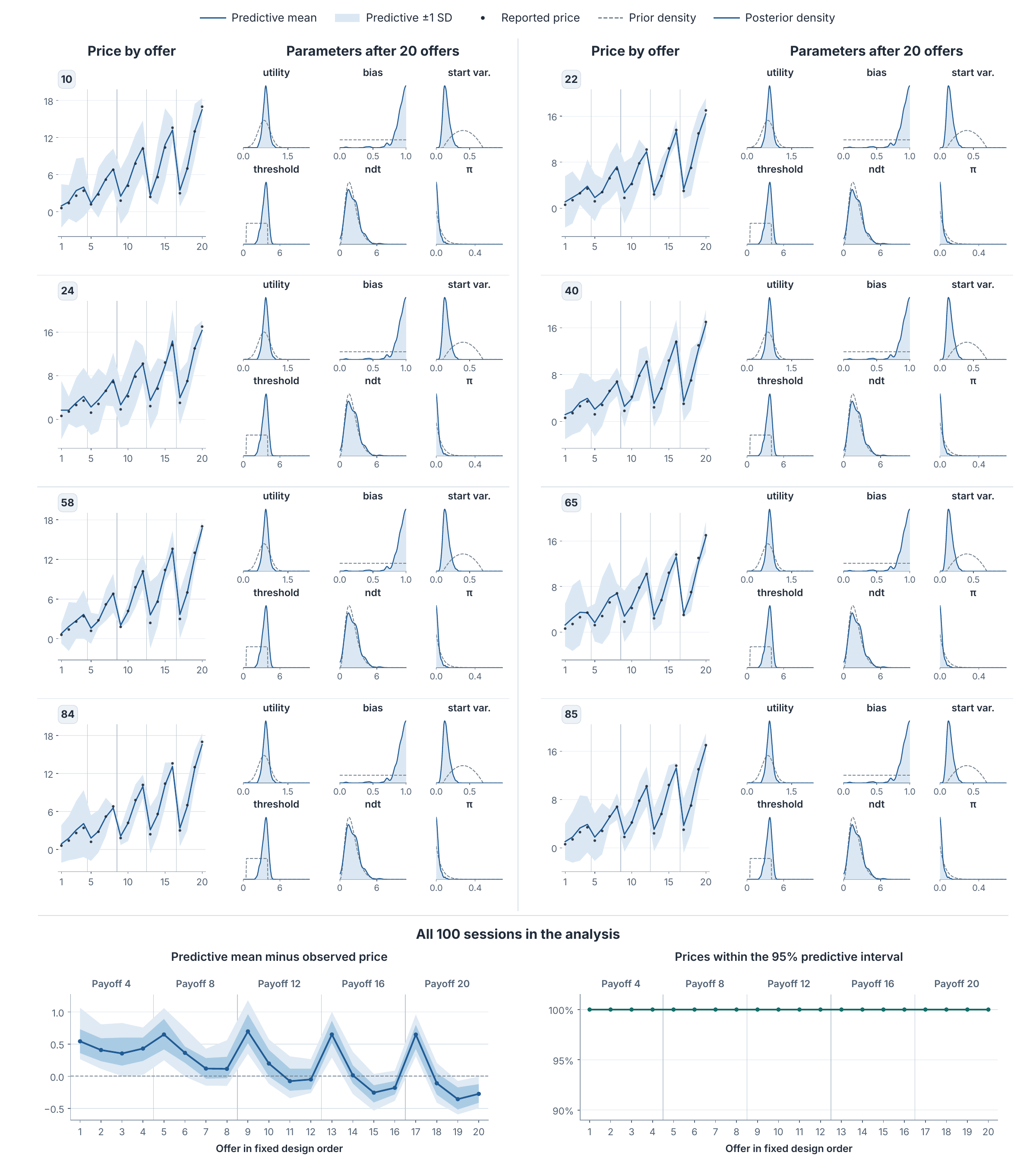}
  \caption[GPT-6.1 Terra in the risk task. Sequential elicitation, fixed order, high reasoning effort. Eight of 100 sessions]{\textbf{GPT-6.1 Terra in the risk task.} Sequential elicitation, fixed order, high reasoning effort. Eight of 100 sessions.}
  \label{fig:participants-risk-gpt-6-1-terra-sequential-fixed-high}
\end{figure}
\clearpage

\begin{figure}[p]
  \centering
  \includegraphics[width=\textwidth,height=0.85\textheight,keepaspectratio]{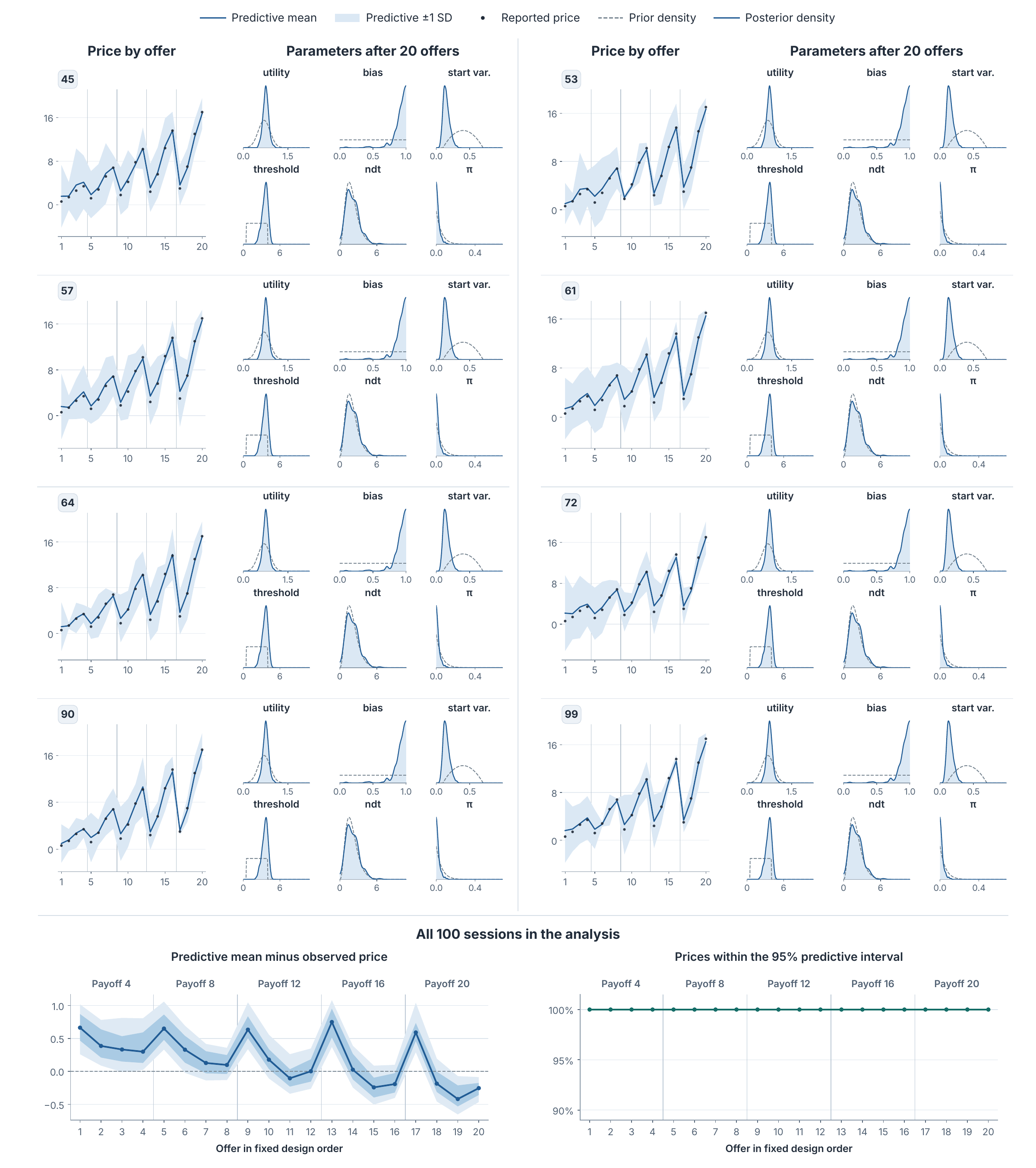}
  \caption[GPT-6.1 Terra in the risk task. Sequential elicitation, fixed order, low reasoning effort. Eight of 100 sessions]{\textbf{GPT-6.1 Terra in the risk task.} Sequential elicitation, fixed order, low reasoning effort. Eight of 100 sessions.}
  \label{fig:participants-risk-gpt-6-1-terra-sequential-fixed-low}
\end{figure}
\clearpage

\begin{figure}[p]
  \centering
  \includegraphics[width=\textwidth,height=0.85\textheight,keepaspectratio]{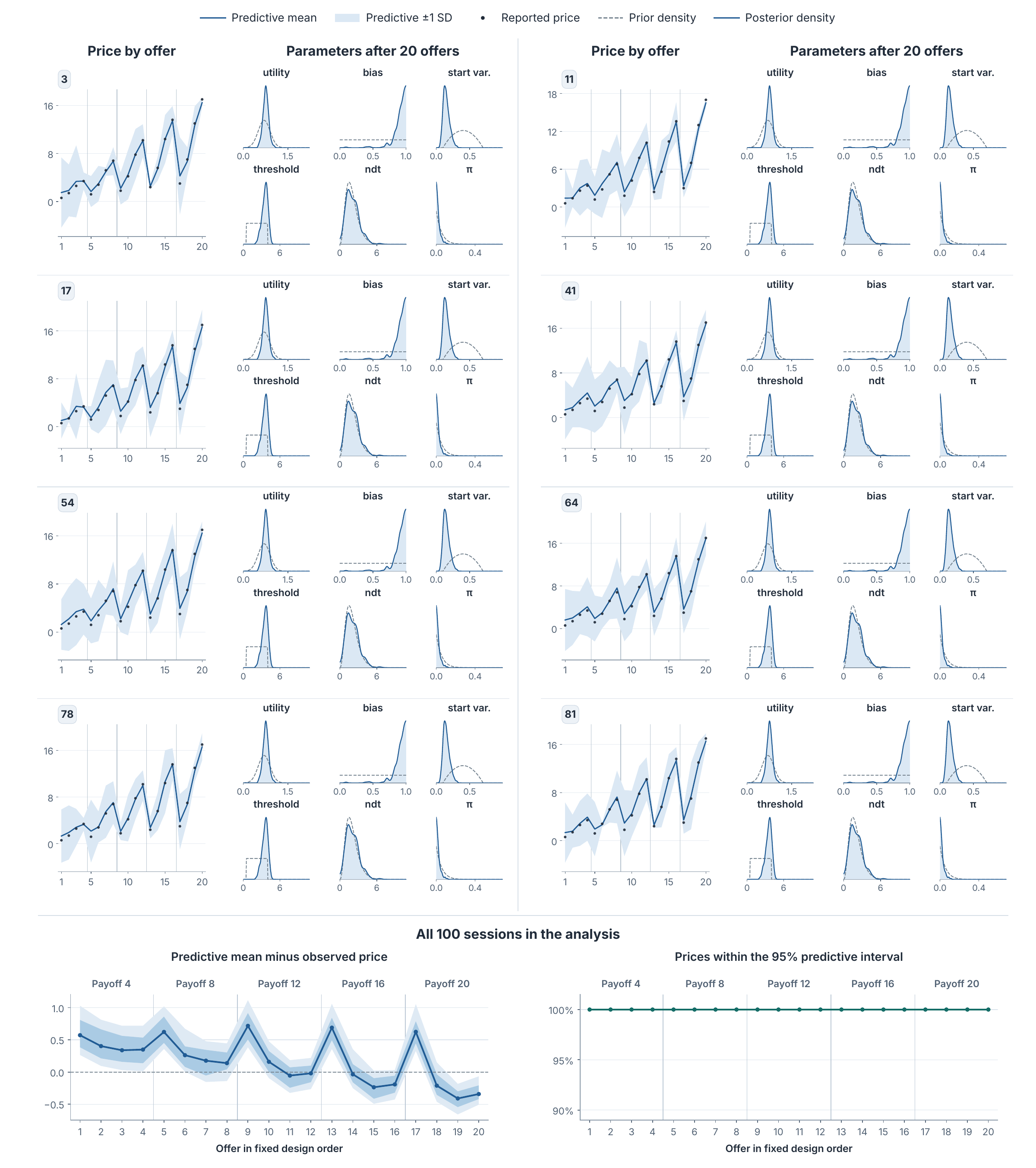}
  \caption[GPT-6.1 Terra in the risk task. Sequential elicitation, shuffled order, high reasoning effort. Eight of 100 sessions]{\textbf{GPT-6.1 Terra in the risk task.} Sequential elicitation, shuffled order, high reasoning effort. Eight of 100 sessions.}
  \label{fig:participants-risk-gpt-6-1-terra-sequential-shuffled-high}
\end{figure}
\clearpage

\begin{figure}[p]
  \centering
  \includegraphics[width=\textwidth,height=0.85\textheight,keepaspectratio]{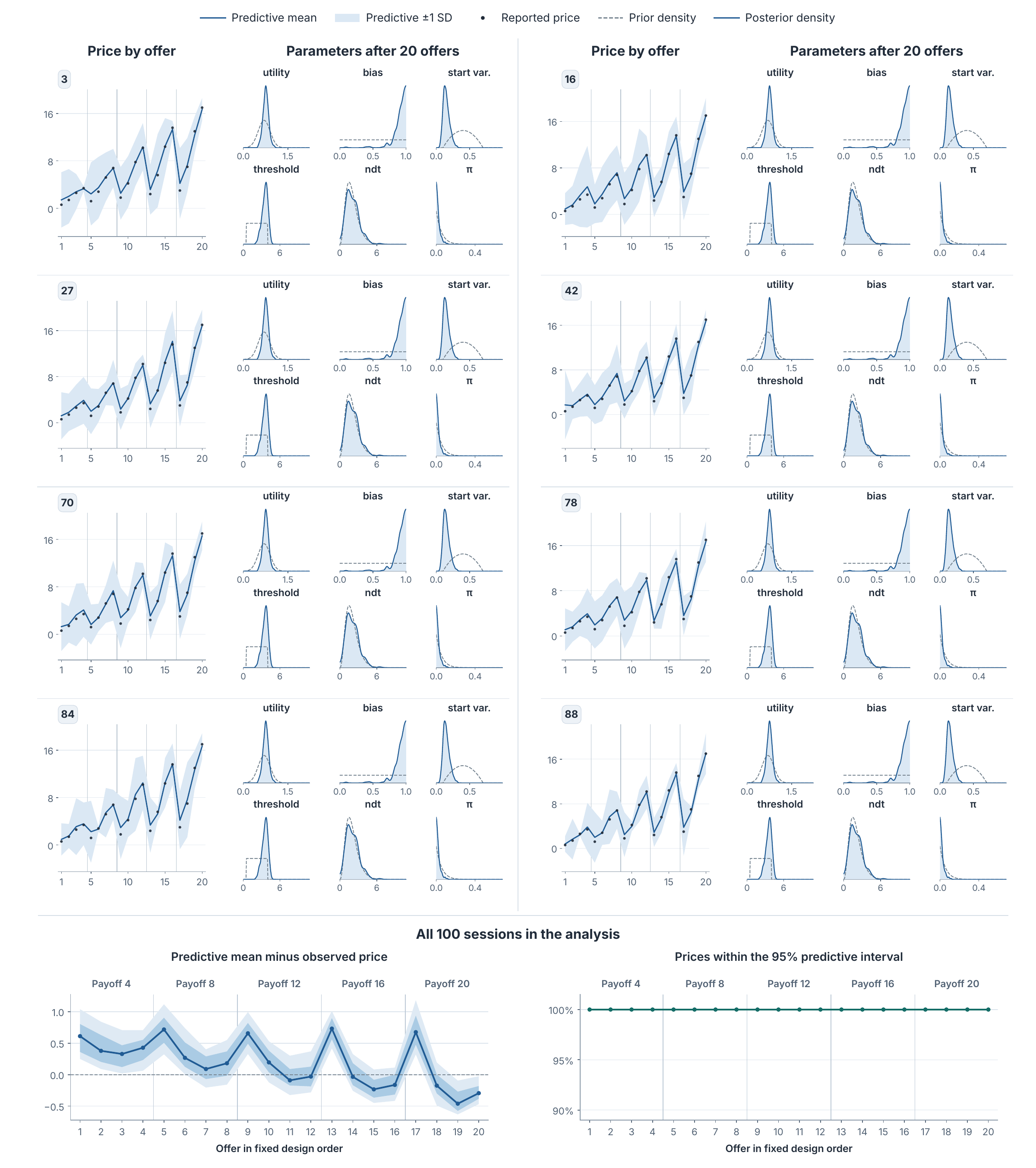}
  \caption[GPT-6.1 Terra in the risk task. Sequential elicitation, shuffled order, low reasoning effort. Eight of 100 sessions]{\textbf{GPT-6.1 Terra in the risk task.} Sequential elicitation, shuffled order, low reasoning effort. Eight of 100 sessions.}
  \label{fig:participants-risk-gpt-6-1-terra-sequential-shuffled-low}
\end{figure}
\clearpage

\begin{figure}[p]
  \centering
  \includegraphics[width=\textwidth,height=0.85\textheight,keepaspectratio]{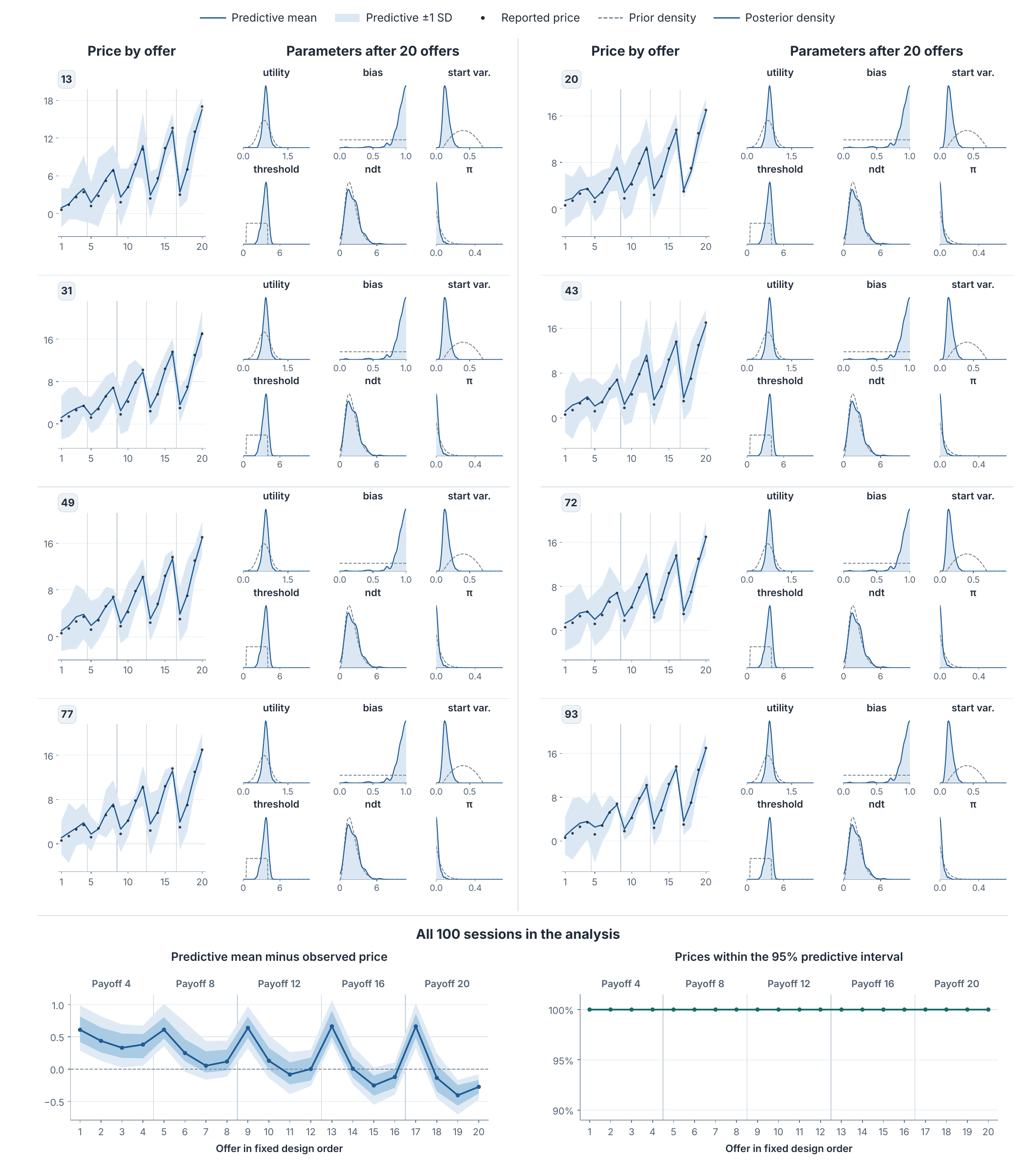}
  \caption[GPT-6.1 Terra in the risk task. Single-shot elicitation, fixed order, high reasoning effort. Eight of 100 sessions]{\textbf{GPT-6.1 Terra in the risk task.} Single-shot elicitation, fixed order, high reasoning effort. Eight of 100 sessions.}
  \label{fig:participants-risk-gpt-6-1-terra-single-shot-fixed-high}
\end{figure}
\clearpage

\begin{figure}[p]
  \centering
  \includegraphics[width=\textwidth,height=0.85\textheight,keepaspectratio]{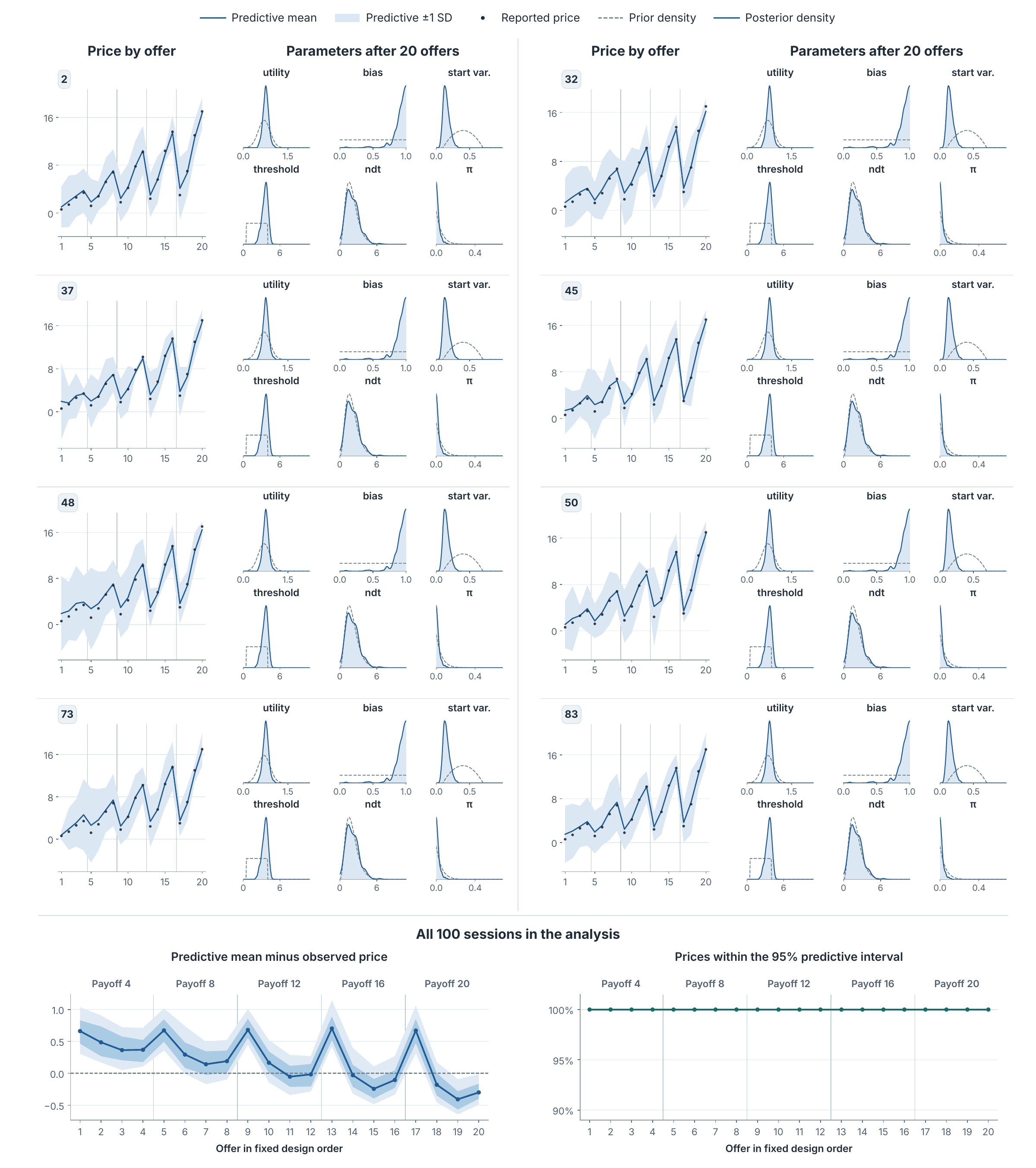}
  \caption[GPT-6.1 Terra in the risk task. Single-shot elicitation, fixed order, low reasoning effort. Eight of 100 sessions]{\textbf{GPT-6.1 Terra in the risk task.} Single-shot elicitation, fixed order, low reasoning effort. Eight of 100 sessions.}
  \label{fig:participants-risk-gpt-6-1-terra-single-shot-fixed-low}
\end{figure}
\clearpage

\begin{figure}[p]
  \centering
  \includegraphics[width=\textwidth,height=0.85\textheight,keepaspectratio]{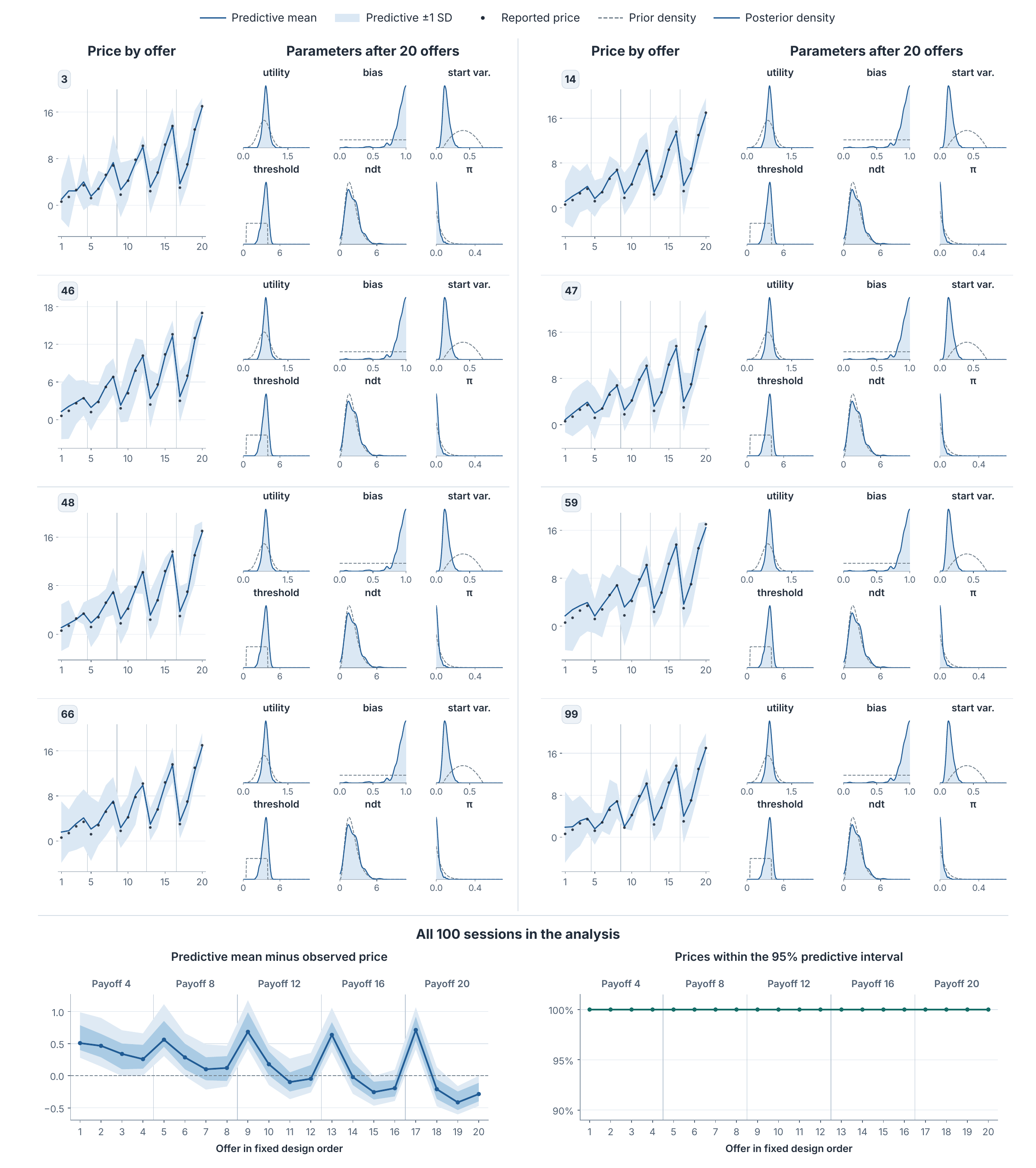}
  \caption[GPT-6.1 Terra in the risk task. Single-shot elicitation, shuffled order, high reasoning effort. Eight of 100 sessions]{\textbf{GPT-6.1 Terra in the risk task.} Single-shot elicitation, shuffled order, high reasoning effort. Eight of 100 sessions.}
  \label{fig:participants-risk-gpt-6-1-terra-single-shot-shuffled-high}
\end{figure}
\clearpage

\begin{figure}[p]
  \centering
  \includegraphics[width=\textwidth,height=0.85\textheight,keepaspectratio]{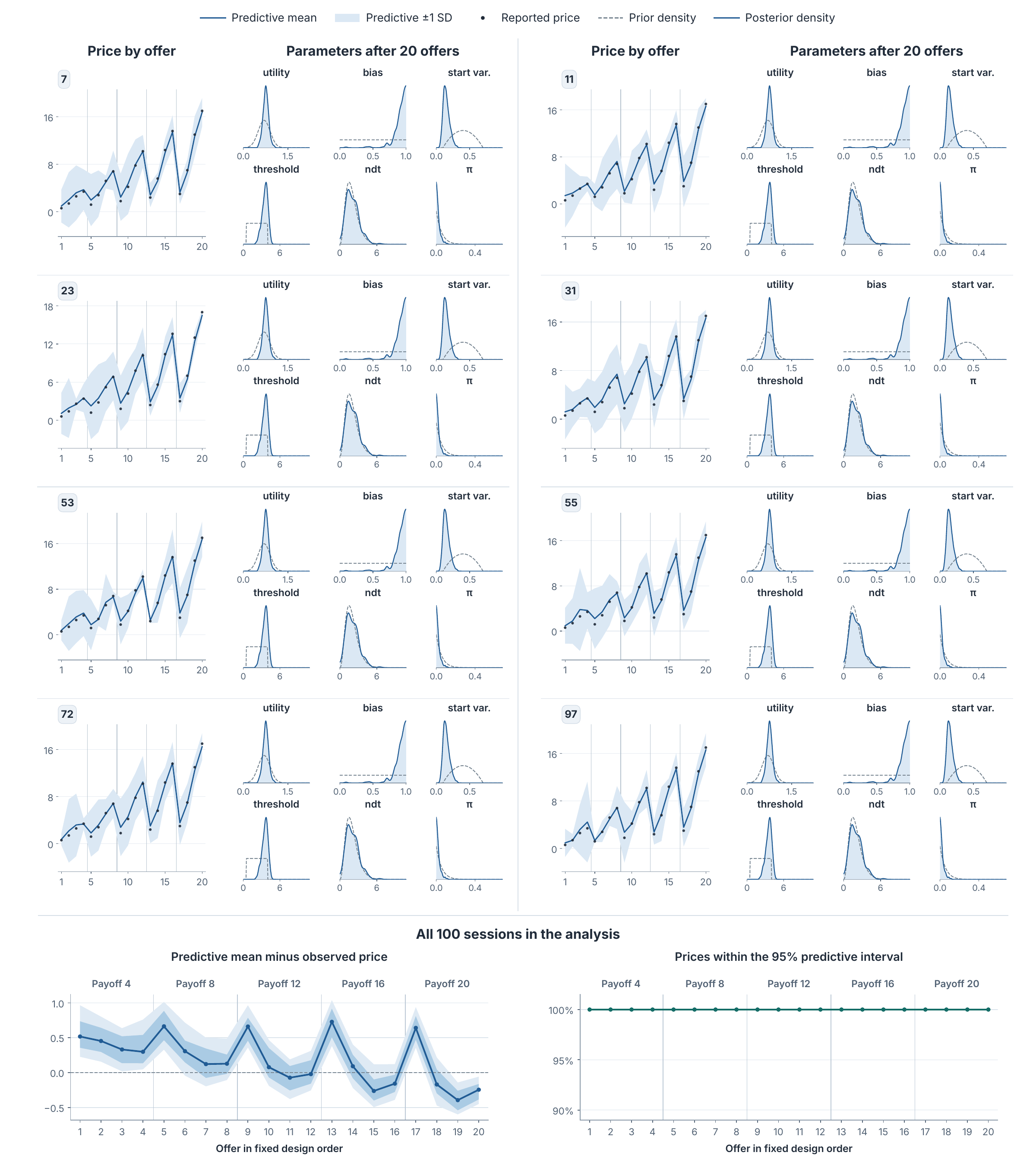}
  \caption[GPT-6.1 Terra in the risk task. Single-shot elicitation, shuffled order, low reasoning effort. Eight of 100 sessions]{\textbf{GPT-6.1 Terra in the risk task.} Single-shot elicitation, shuffled order, low reasoning effort. Eight of 100 sessions.}
  \label{fig:participants-risk-gpt-6-1-terra-single-shot-shuffled-low}
\end{figure}
\clearpage

\begin{figure}[p]
  \centering
  \includegraphics[width=\textwidth,height=0.85\textheight,keepaspectratio]{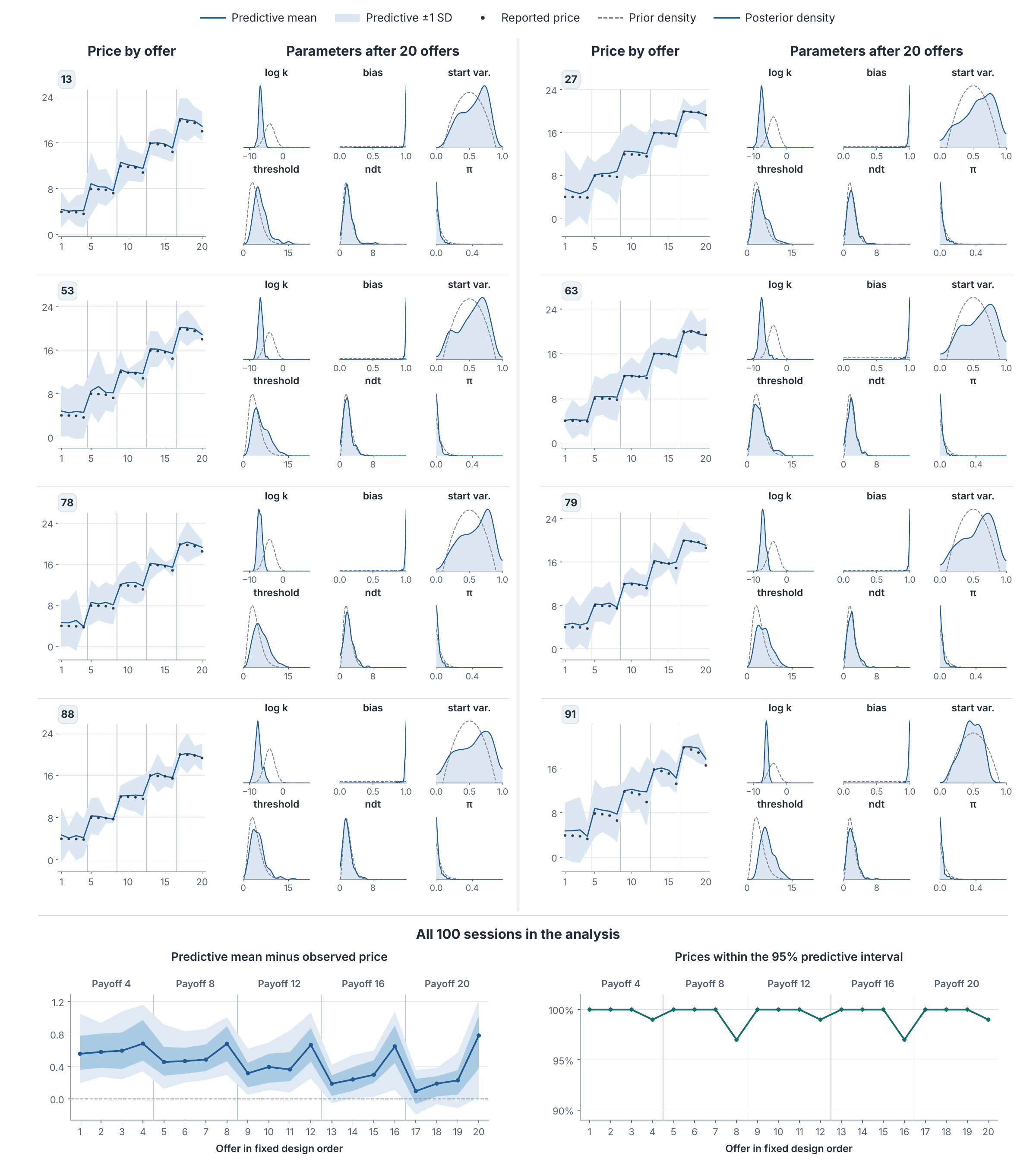}
  \caption[Claude Haiku 5.5 in the delay task. Sequential elicitation, fixed order, high reasoning effort. Eight of 100 sessions]{\textbf{Claude Haiku 5.5 in the delay task.} Sequential elicitation, fixed order, high reasoning effort. Eight of 100 sessions.}
  \label{fig:participants-delay-claude-haiku-5-5-sequential-fixed-high}
\end{figure}
\clearpage

\begin{figure}[p]
  \centering
  \includegraphics[width=\textwidth,height=0.85\textheight,keepaspectratio]{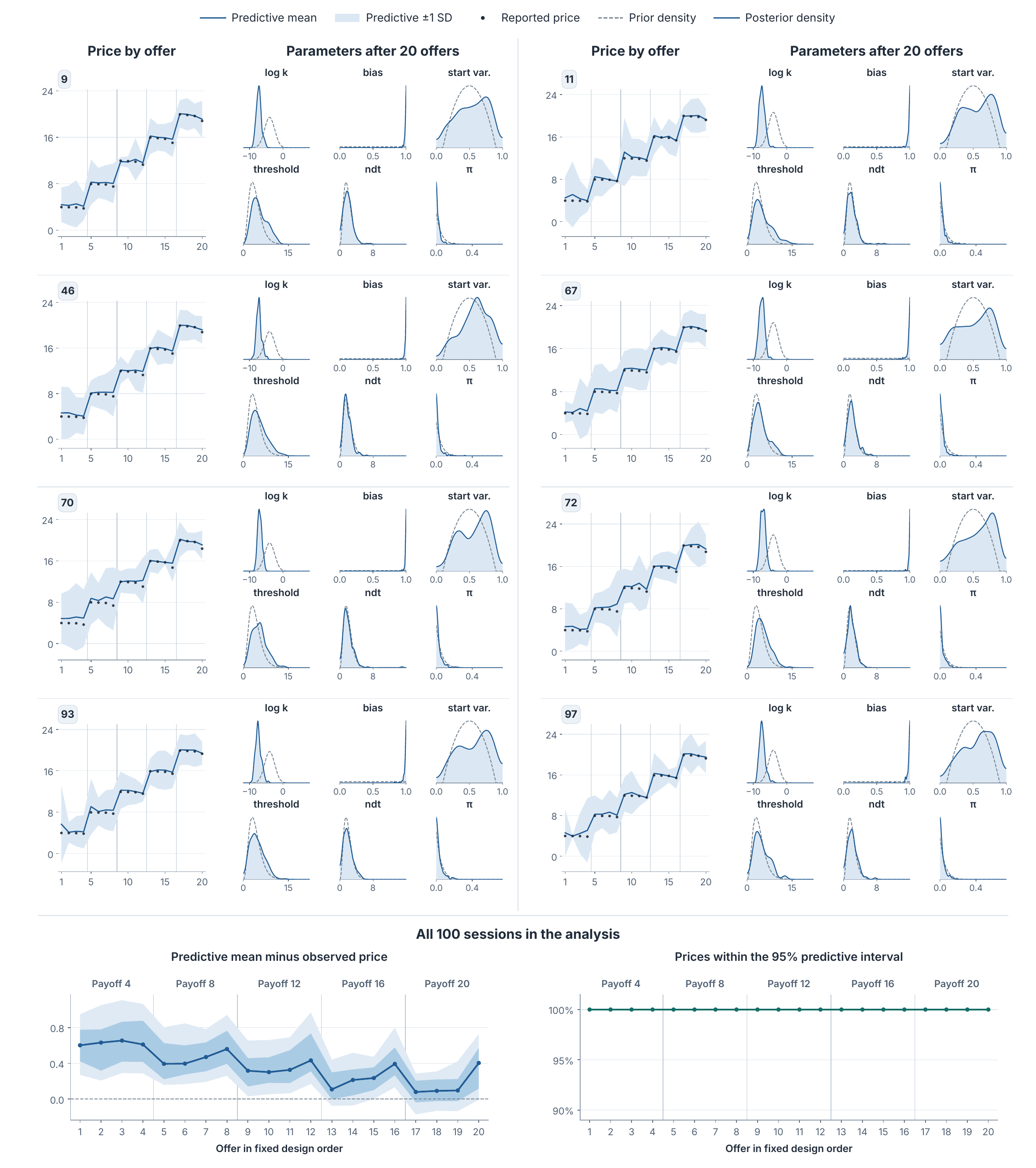}
  \caption[Claude Haiku 5.5 in the delay task. Sequential elicitation, fixed order, low reasoning effort. Eight of 100 sessions]{\textbf{Claude Haiku 5.5 in the delay task.} Sequential elicitation, fixed order, low reasoning effort. Eight of 100 sessions.}
  \label{fig:participants-delay-claude-haiku-5-5-sequential-fixed-low}
\end{figure}
\clearpage

\begin{figure}[p]
  \centering
  \includegraphics[width=\textwidth,height=0.85\textheight,keepaspectratio]{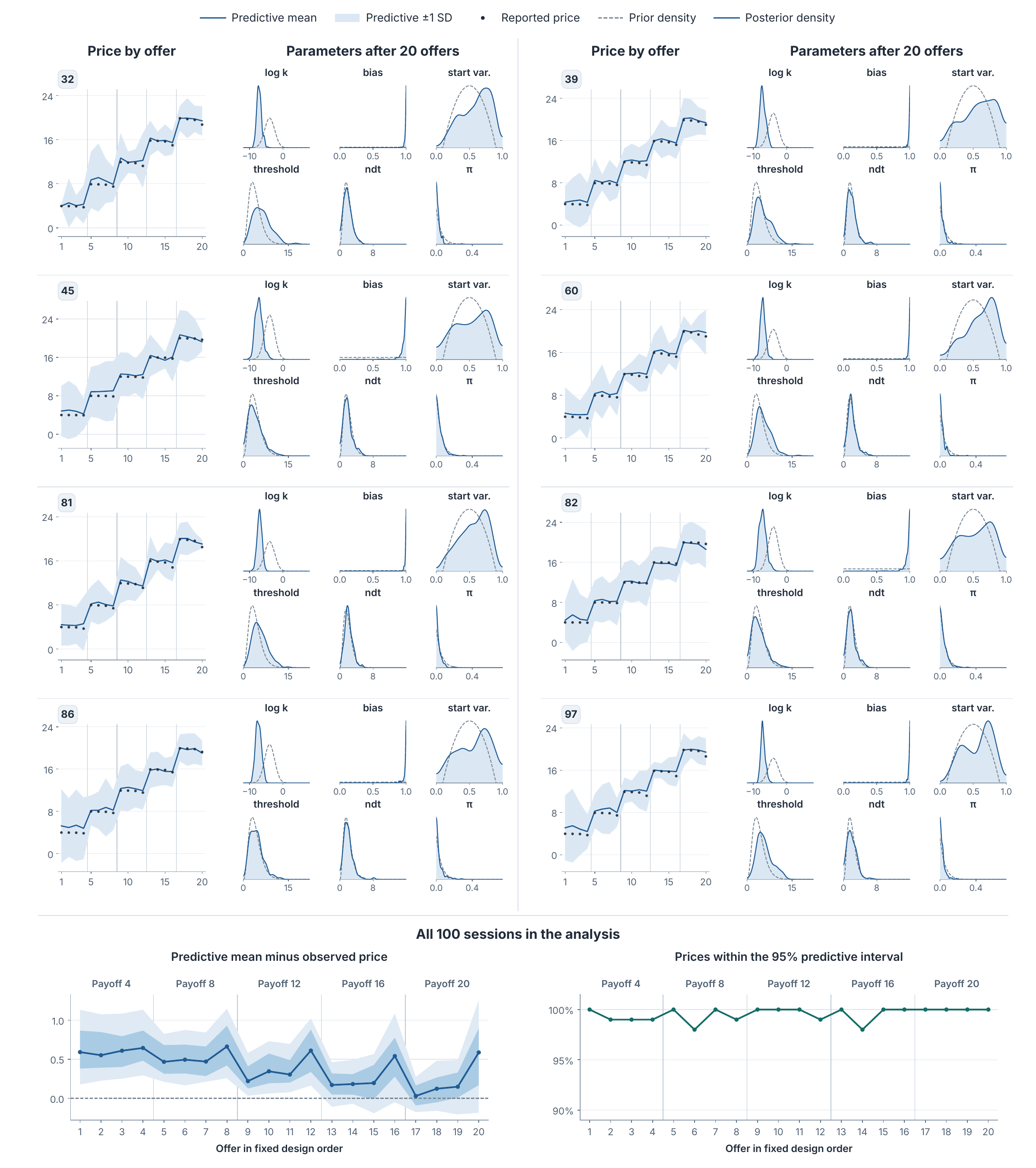}
  \caption[Claude Haiku 5.5 in the delay task. Sequential elicitation, shuffled order, high reasoning effort. Eight of 100 sessions]{\textbf{Claude Haiku 5.5 in the delay task.} Sequential elicitation, shuffled order, high reasoning effort. Eight of 100 sessions.}
  \label{fig:participants-delay-claude-haiku-5-5-sequential-shuffled-high}
\end{figure}
\clearpage

\begin{figure}[p]
  \centering
  \includegraphics[width=\textwidth,height=0.85\textheight,keepaspectratio]{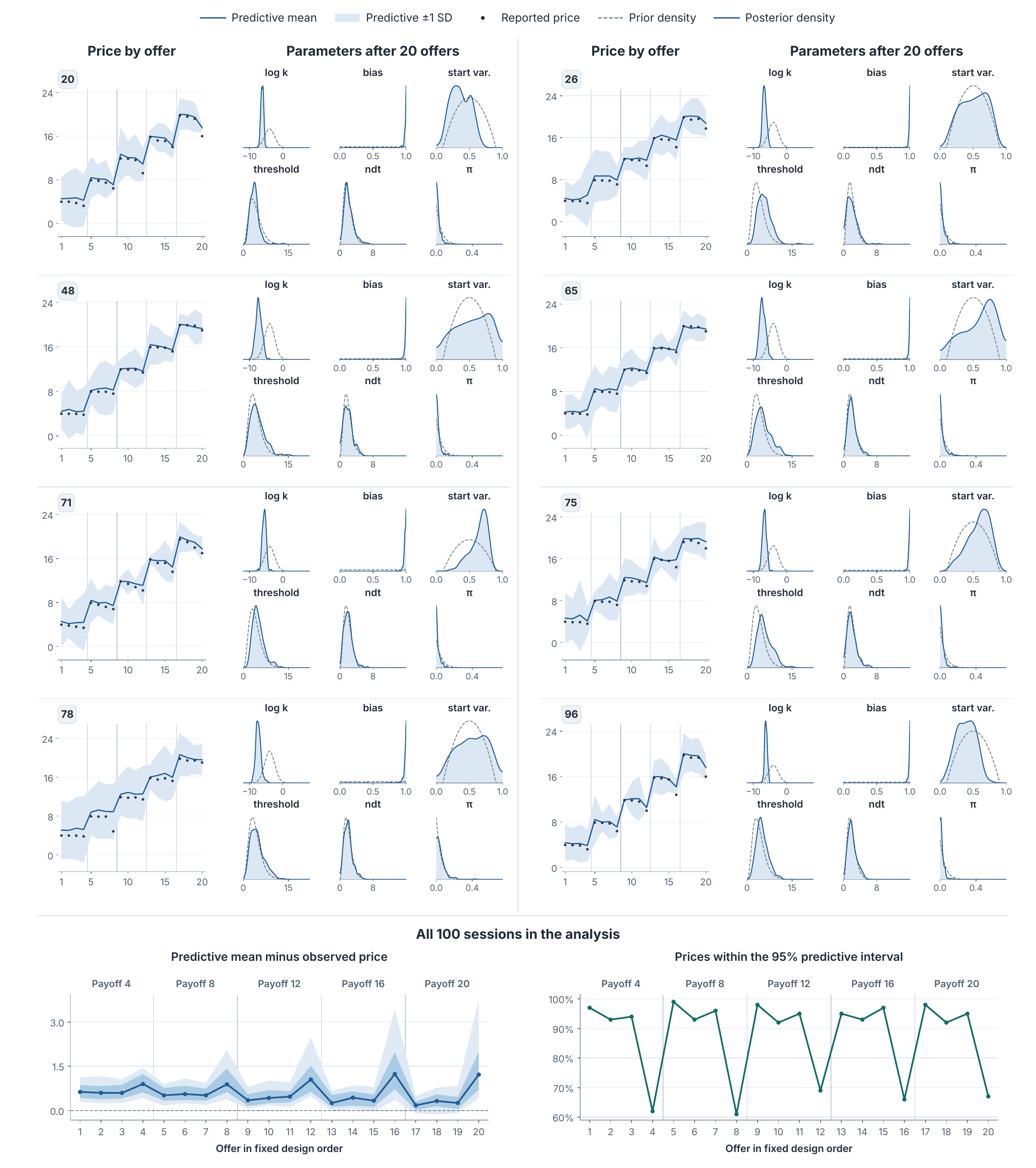}
  \caption[Claude Haiku 5.5 in the delay task. Sequential elicitation, shuffled order, low reasoning effort. Eight of 100 sessions]{\textbf{Claude Haiku 5.5 in the delay task.} Sequential elicitation, shuffled order, low reasoning effort. Eight of 100 sessions.}
  \label{fig:participants-delay-claude-haiku-5-5-sequential-shuffled-low}
\end{figure}
\clearpage

\begin{figure}[p]
  \centering
  \includegraphics[width=\textwidth,height=0.85\textheight,keepaspectratio]{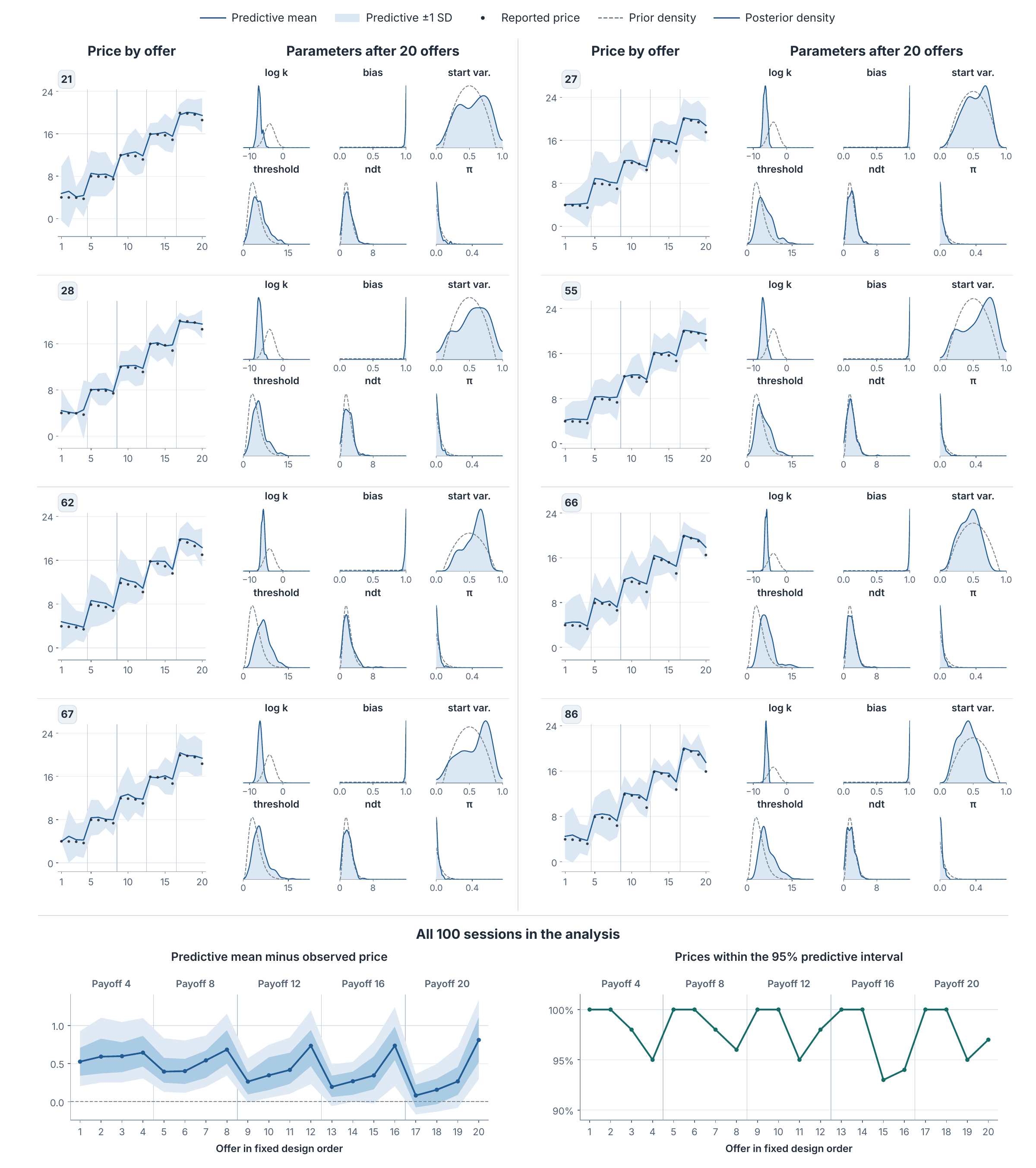}
  \caption[Claude Haiku 5.5 in the delay task. Single-shot elicitation, fixed order, high reasoning effort. Eight of 100 sessions]{\textbf{Claude Haiku 5.5 in the delay task.} Single-shot elicitation, fixed order, high reasoning effort. Eight of 100 sessions.}
  \label{fig:participants-delay-claude-haiku-5-5-single-shot-fixed-high}
\end{figure}
\clearpage

\begin{figure}[p]
  \centering
  \includegraphics[width=\textwidth,height=0.85\textheight,keepaspectratio]{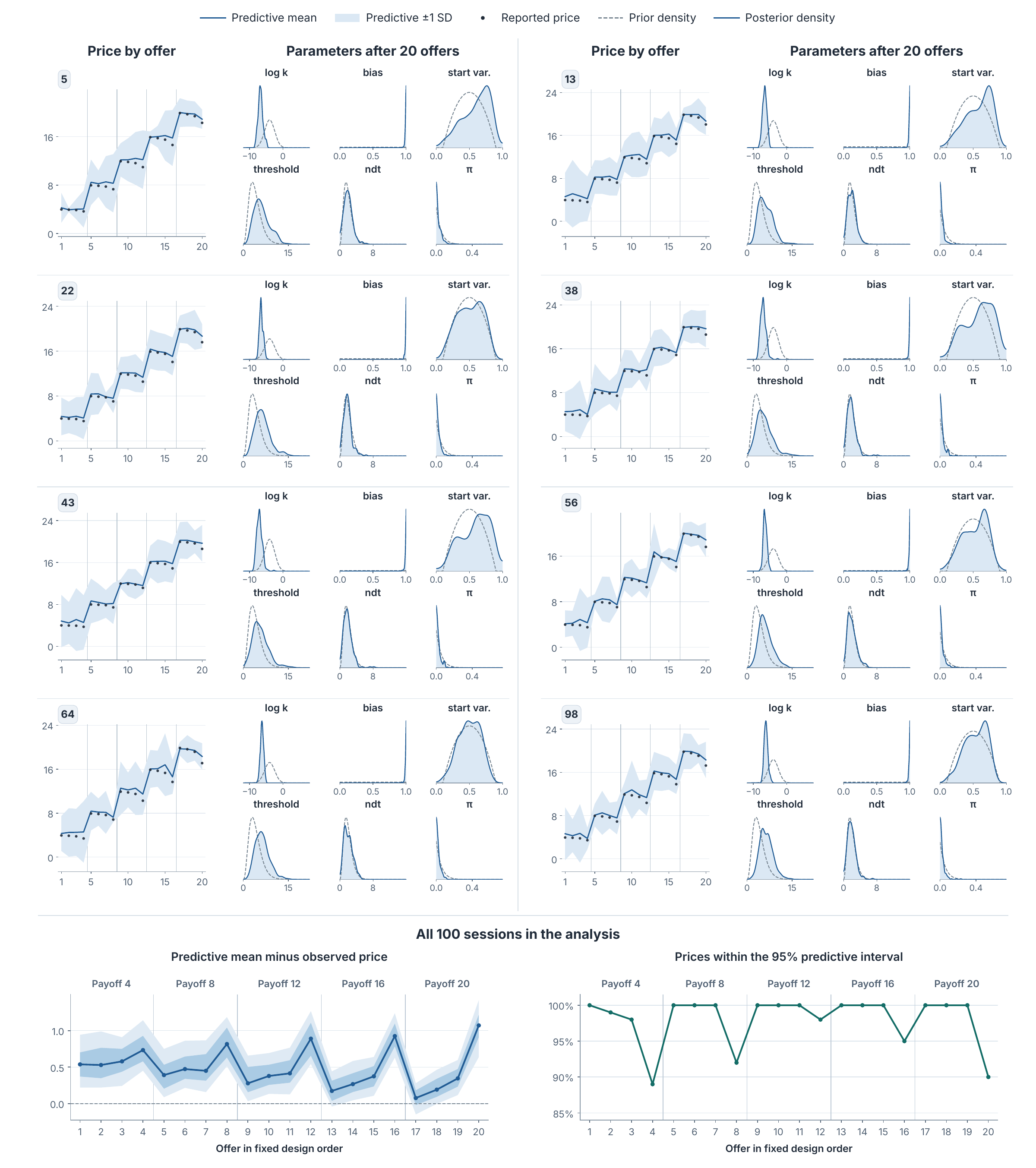}
  \caption[Claude Haiku 5.5 in the delay task. Single-shot elicitation, fixed order, low reasoning effort. Eight of 100 sessions]{\textbf{Claude Haiku 5.5 in the delay task.} Single-shot elicitation, fixed order, low reasoning effort. Eight of 100 sessions.}
  \label{fig:participants-delay-claude-haiku-5-5-single-shot-fixed-low}
\end{figure}
\clearpage

\begin{figure}[p]
  \centering
  \includegraphics[width=\textwidth,height=0.85\textheight,keepaspectratio]{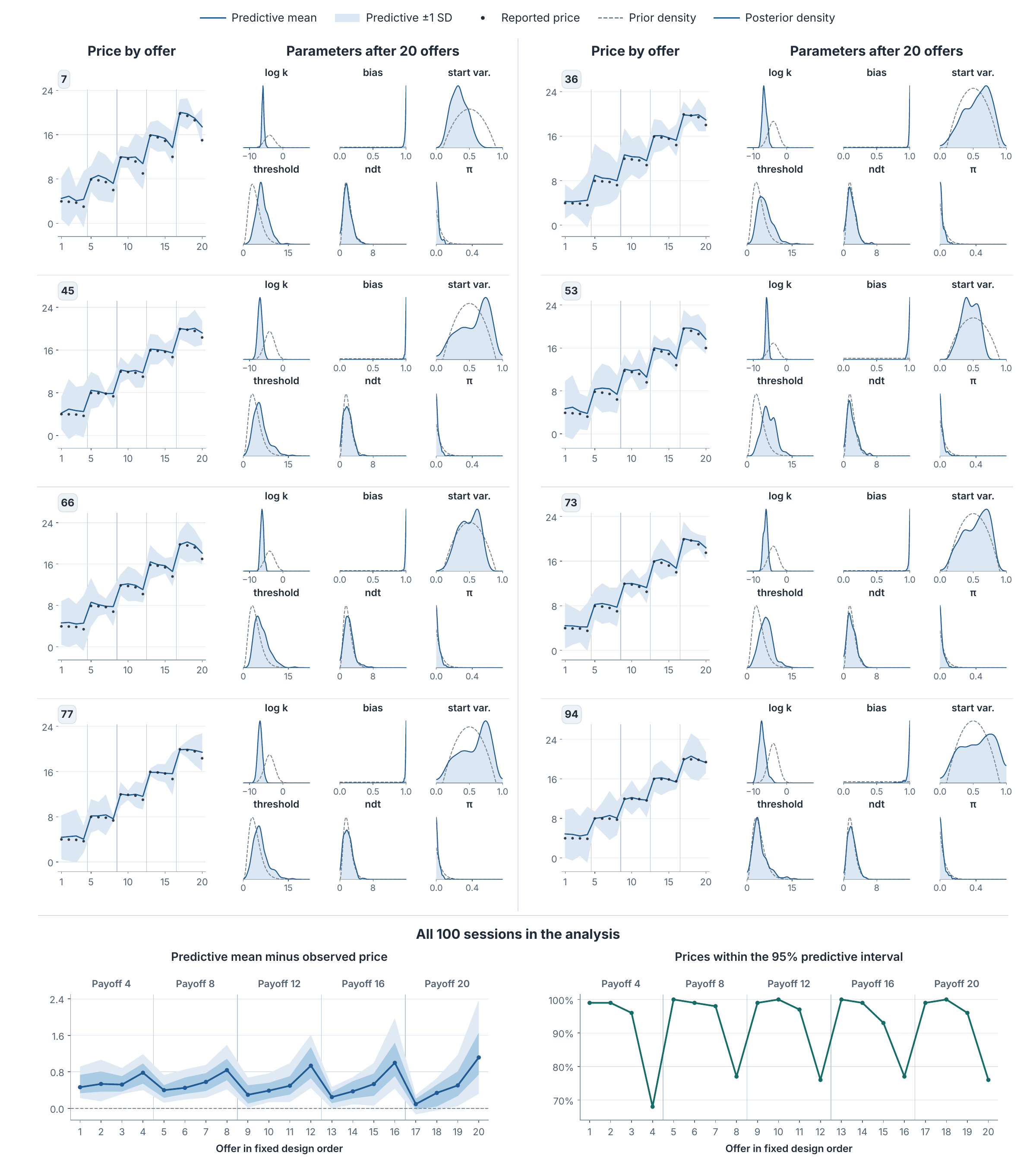}
  \caption[Claude Haiku 5.5 in the delay task. Single-shot elicitation, shuffled order, high reasoning effort. Eight of 100 sessions]{\textbf{Claude Haiku 5.5 in the delay task.} Single-shot elicitation, shuffled order, high reasoning effort. Eight of 100 sessions.}
  \label{fig:participants-delay-claude-haiku-5-5-single-shot-shuffled-high}
\end{figure}
\clearpage

\begin{figure}[p]
  \centering
  \includegraphics[width=\textwidth,height=0.85\textheight,keepaspectratio]{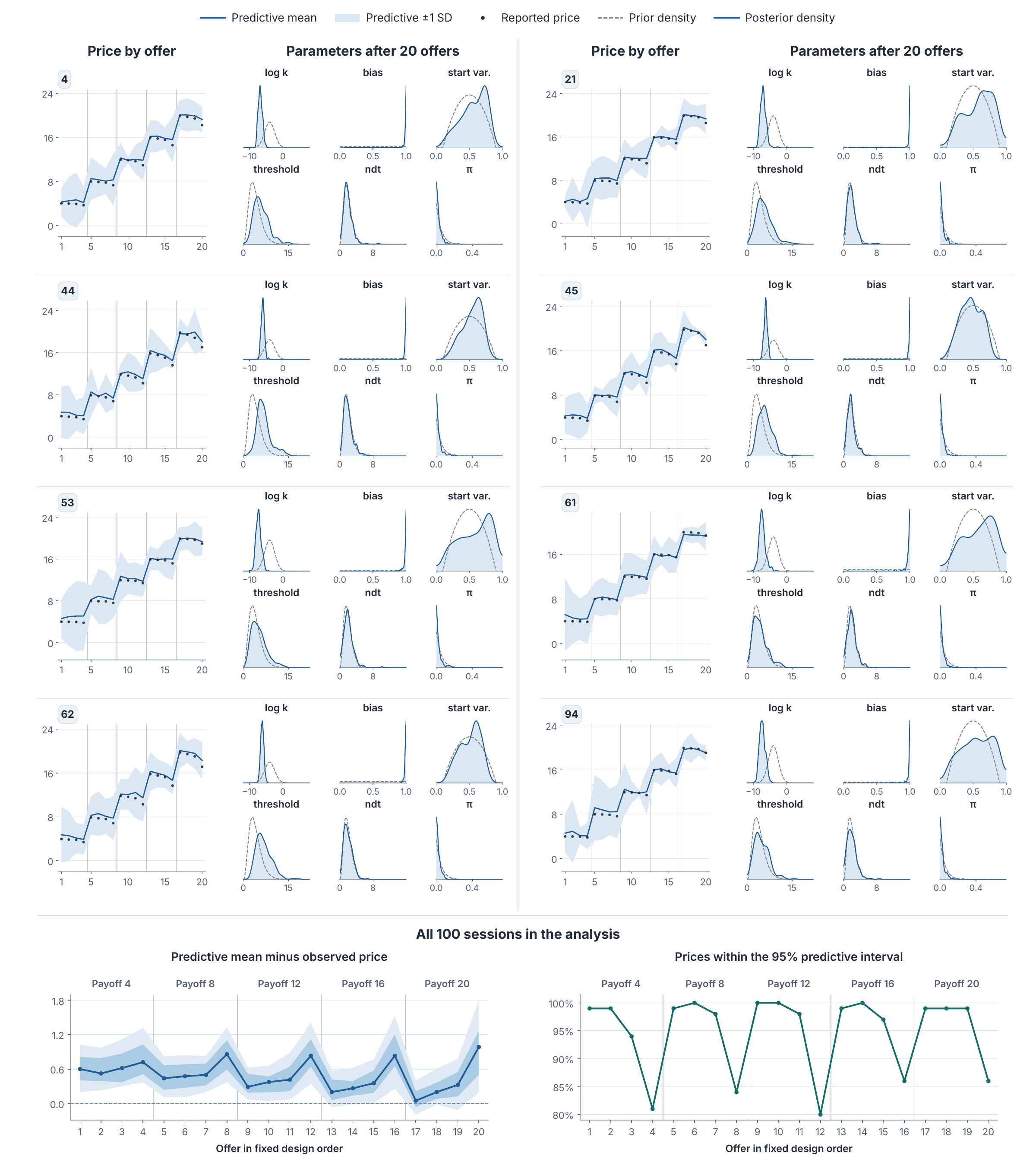}
  \caption[Claude Haiku 5.5 in the delay task. Single-shot elicitation, shuffled order, low reasoning effort. Eight of 100 sessions]{\textbf{Claude Haiku 5.5 in the delay task.} Single-shot elicitation, shuffled order, low reasoning effort. Eight of 100 sessions.}
  \label{fig:participants-delay-claude-haiku-5-5-single-shot-shuffled-low}
\end{figure}
\clearpage

\begin{figure}[p]
  \centering
  \includegraphics[width=\textwidth,height=0.85\textheight,keepaspectratio]{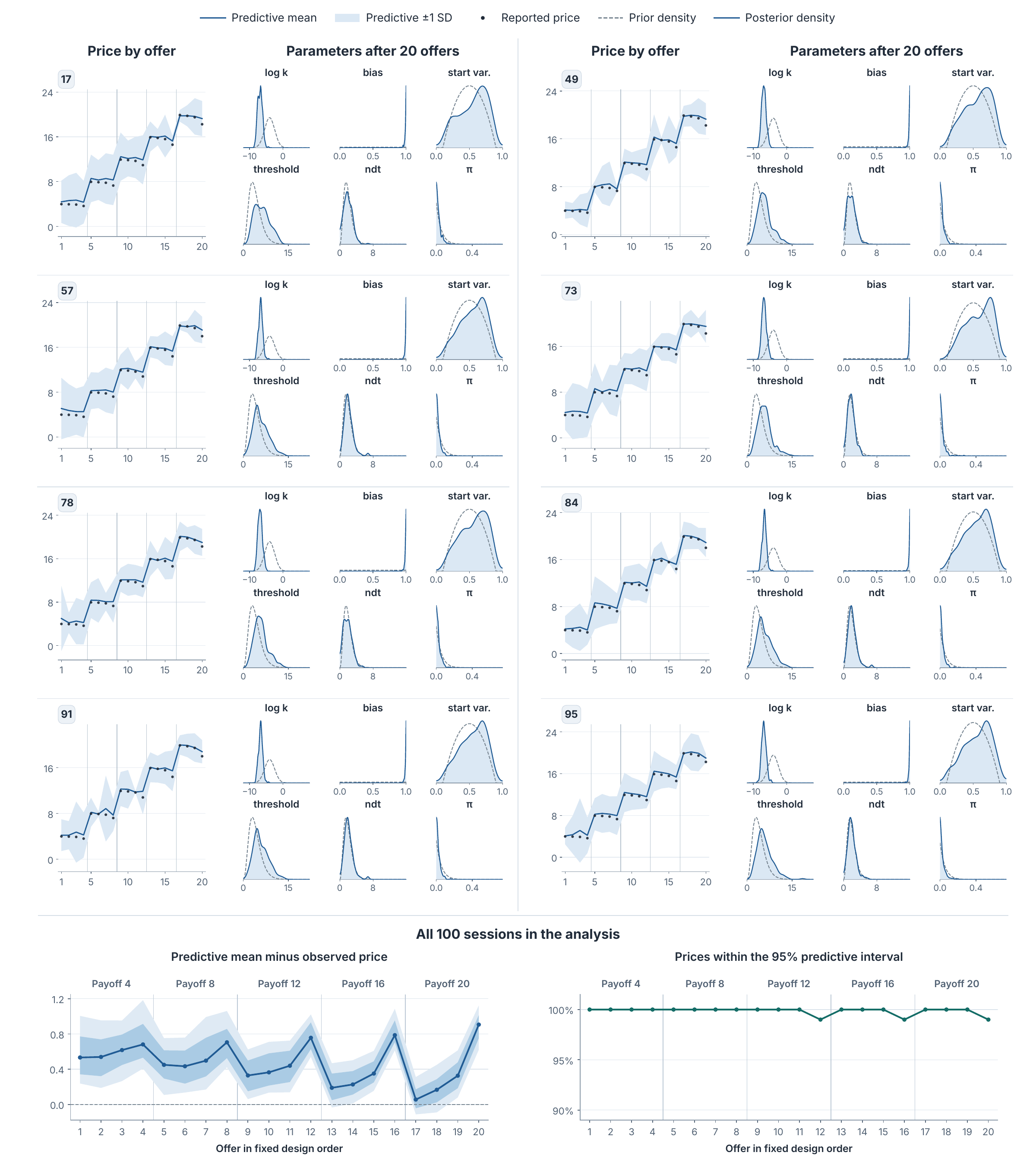}
  \caption[Claude Sonnet 5.5 in the delay task. Sequential elicitation, fixed order, high reasoning effort. Eight of 100 sessions]{\textbf{Claude Sonnet 5.5 in the delay task.} Sequential elicitation, fixed order, high reasoning effort. Eight of 100 sessions.}
  \label{fig:participants-delay-claude-sonnet-5-5-sequential-fixed-high}
\end{figure}
\clearpage

\begin{figure}[p]
  \centering
  \includegraphics[width=\textwidth,height=0.85\textheight,keepaspectratio]{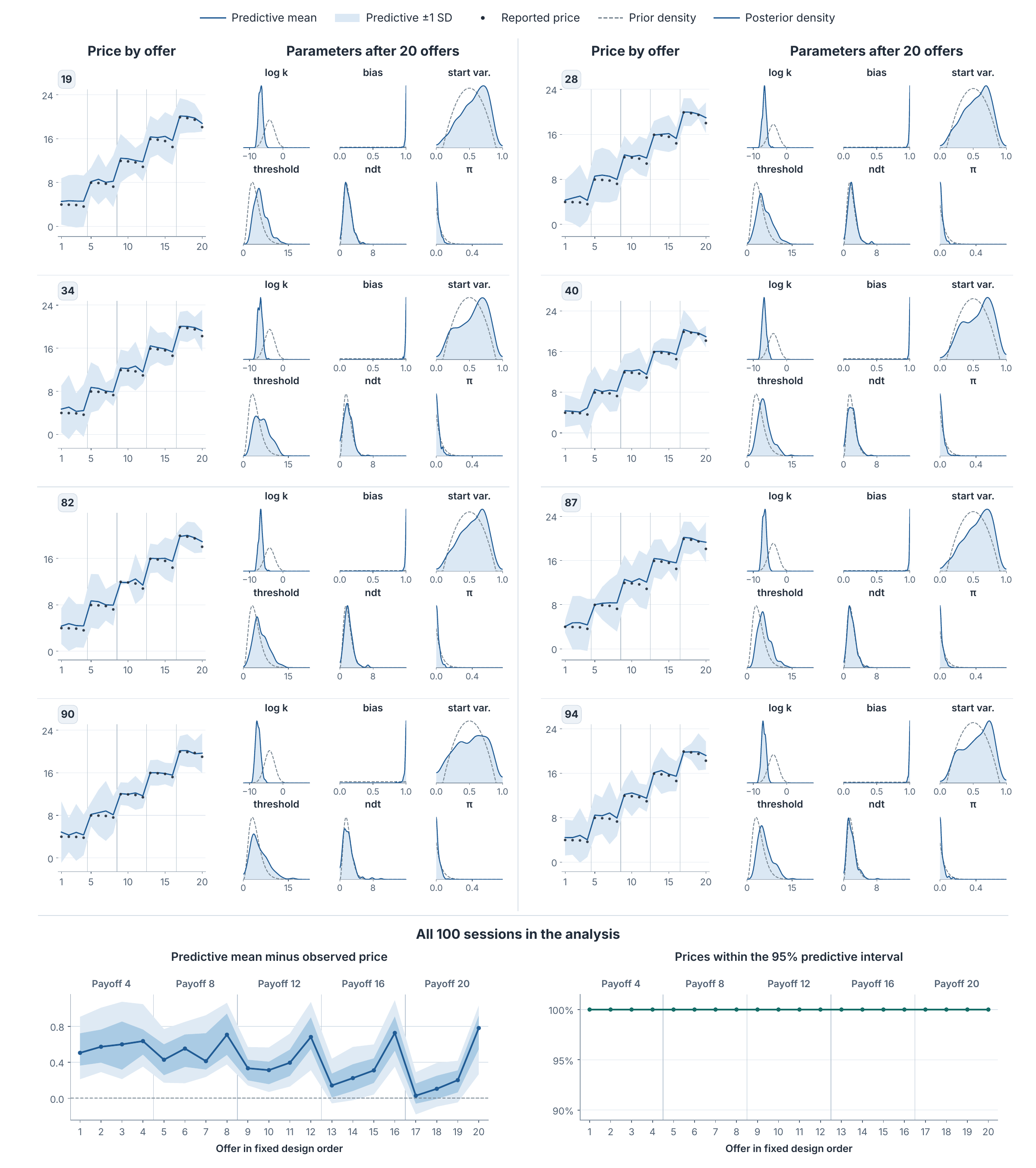}
  \caption[Claude Sonnet 5.5 in the delay task. Sequential elicitation, fixed order, low reasoning effort. Eight of 100 sessions]{\textbf{Claude Sonnet 5.5 in the delay task.} Sequential elicitation, fixed order, low reasoning effort. Eight of 100 sessions.}
  \label{fig:participants-delay-claude-sonnet-5-5-sequential-fixed-low}
\end{figure}
\clearpage

\begin{figure}[p]
  \centering
  \includegraphics[width=\textwidth,height=0.85\textheight,keepaspectratio]{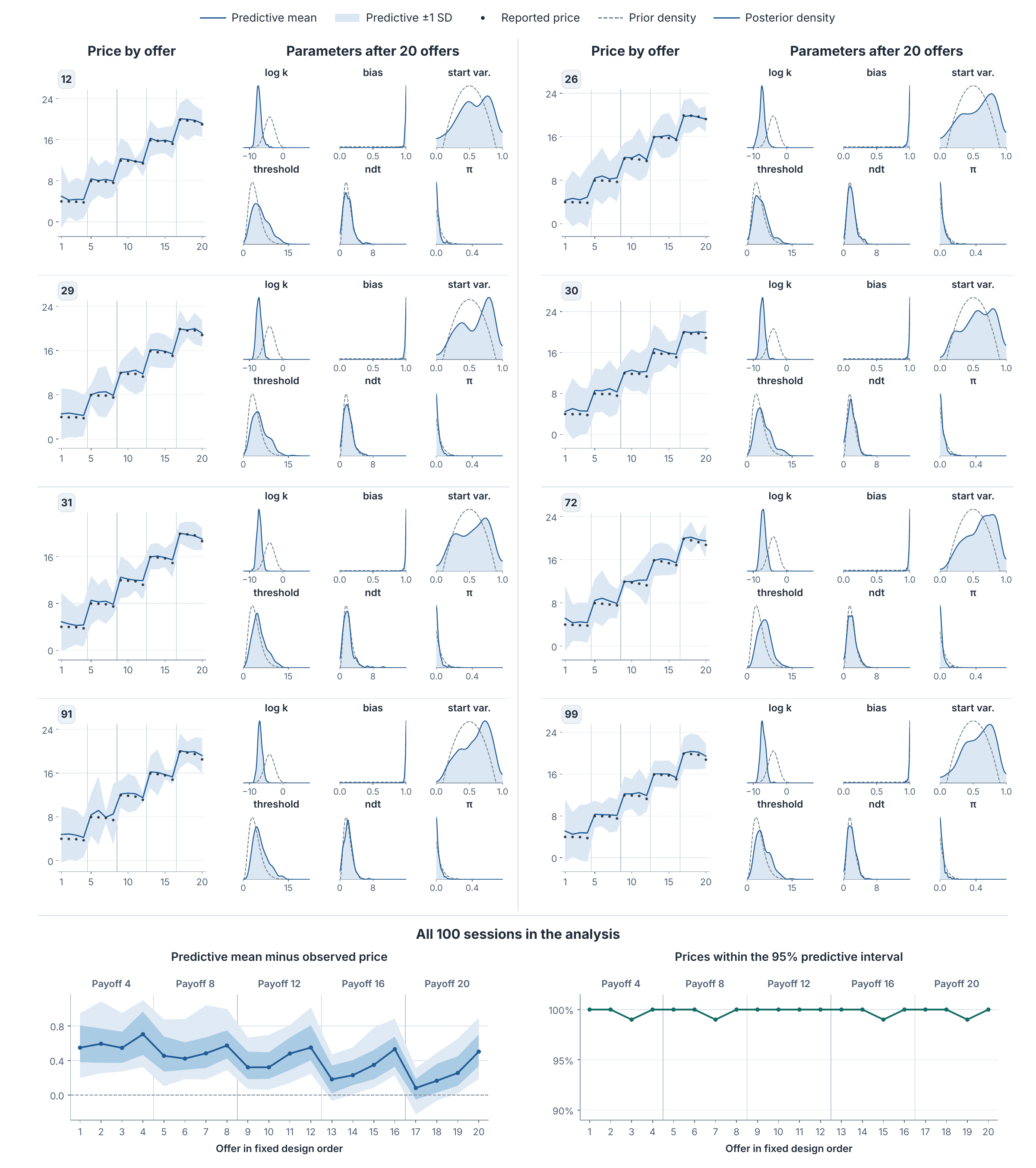}
  \caption[Claude Sonnet 5.5 in the delay task. Sequential elicitation, shuffled order, high reasoning effort. Eight of 100 sessions]{\textbf{Claude Sonnet 5.5 in the delay task.} Sequential elicitation, shuffled order, high reasoning effort. Eight of 100 sessions.}
  \label{fig:participants-delay-claude-sonnet-5-5-sequential-shuffled-high}
\end{figure}
\clearpage

\begin{figure}[p]
  \centering
  \includegraphics[width=\textwidth,height=0.85\textheight,keepaspectratio]{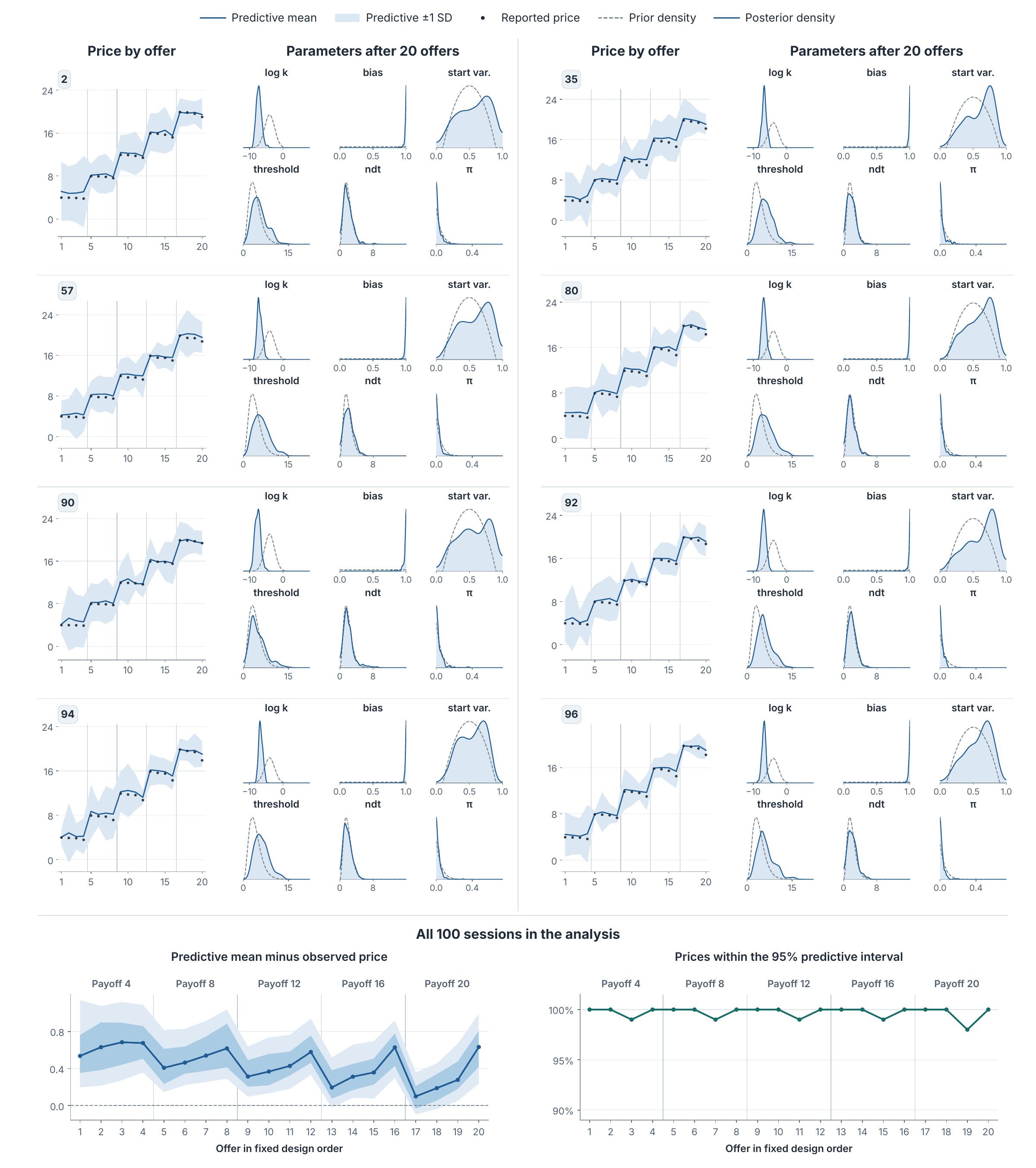}
  \caption[Claude Sonnet 5.5 in the delay task. Sequential elicitation, shuffled order, low reasoning effort. Eight of 100 sessions]{\textbf{Claude Sonnet 5.5 in the delay task.} Sequential elicitation, shuffled order, low reasoning effort. Eight of 100 sessions.}
  \label{fig:participants-delay-claude-sonnet-5-5-sequential-shuffled-low}
\end{figure}
\clearpage

\begin{figure}[p]
  \centering
  \includegraphics[width=\textwidth,height=0.85\textheight,keepaspectratio]{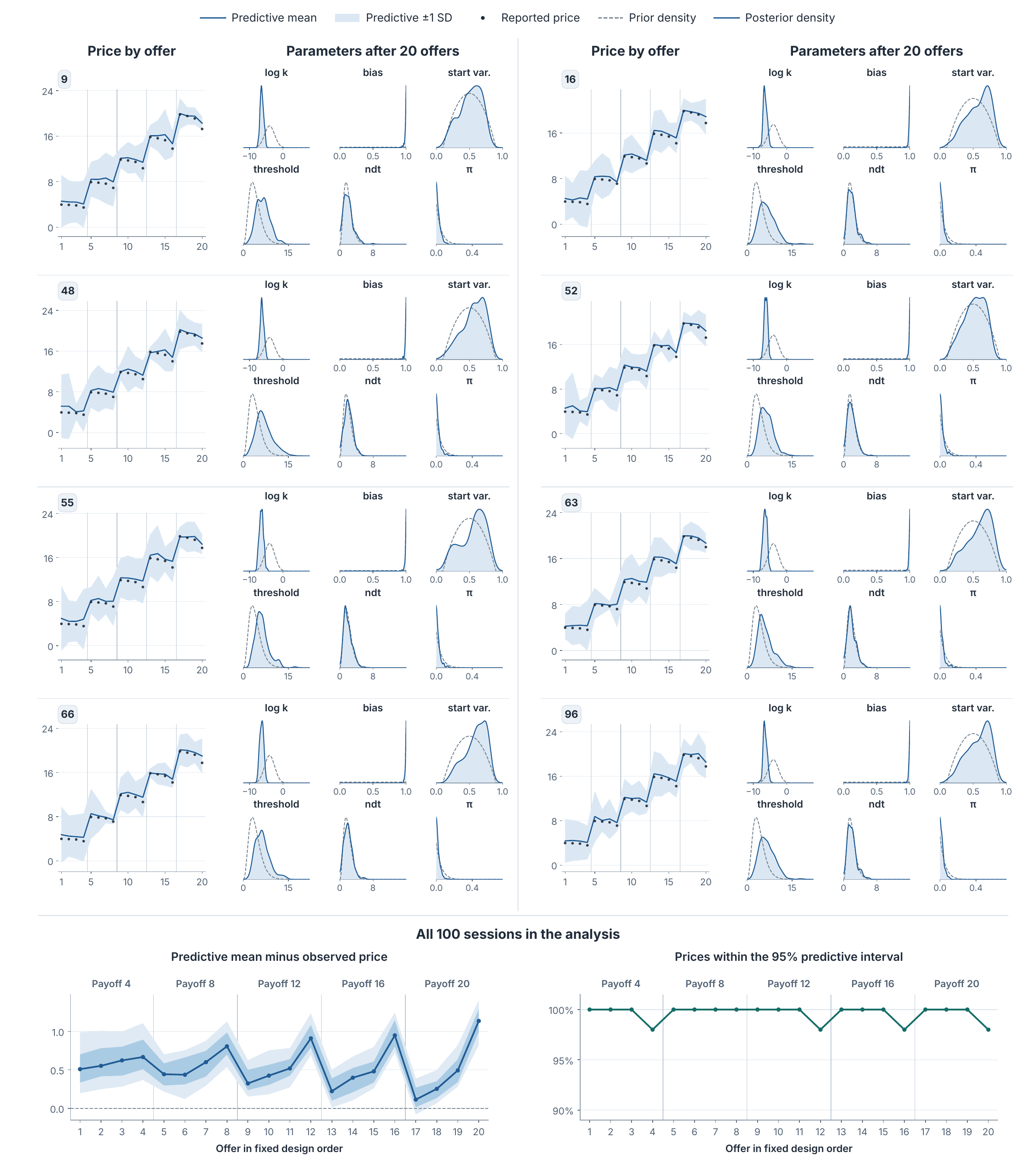}
  \caption[Claude Sonnet 5.5 in the delay task. Single-shot elicitation, fixed order, high reasoning effort. Eight of 100 sessions]{\textbf{Claude Sonnet 5.5 in the delay task.} Single-shot elicitation, fixed order, high reasoning effort. Eight of 100 sessions.}
  \label{fig:participants-delay-claude-sonnet-5-5-single-shot-fixed-high}
\end{figure}
\clearpage

\begin{figure}[p]
  \centering
  \includegraphics[width=\textwidth,height=0.85\textheight,keepaspectratio]{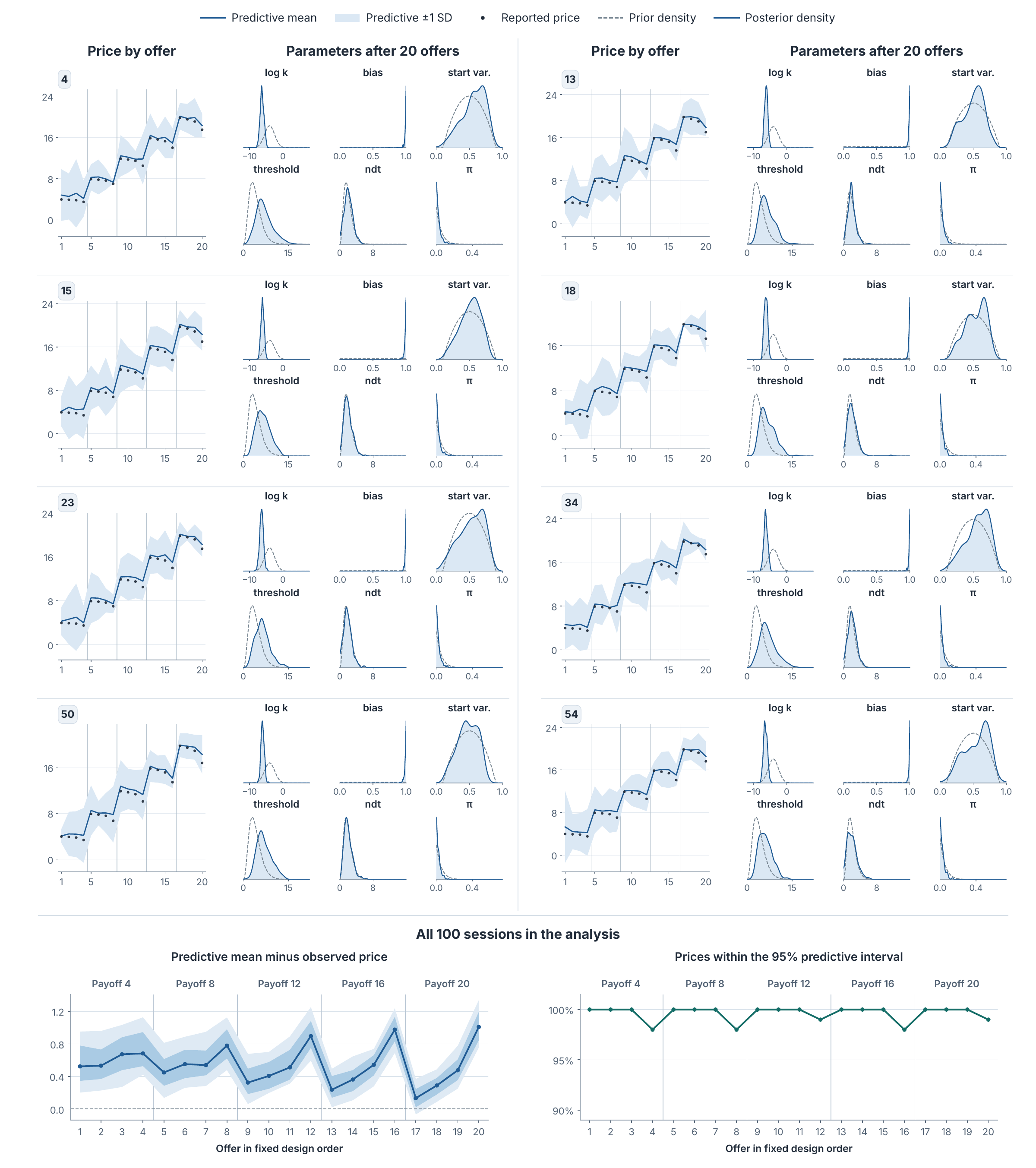}
  \caption[Claude Sonnet 5.5 in the delay task. Single-shot elicitation, fixed order, low reasoning effort. Eight of 100 sessions]{\textbf{Claude Sonnet 5.5 in the delay task.} Single-shot elicitation, fixed order, low reasoning effort. Eight of 100 sessions.}
  \label{fig:participants-delay-claude-sonnet-5-5-single-shot-fixed-low}
\end{figure}
\clearpage

\begin{figure}[p]
  \centering
  \includegraphics[width=\textwidth,height=0.85\textheight,keepaspectratio]{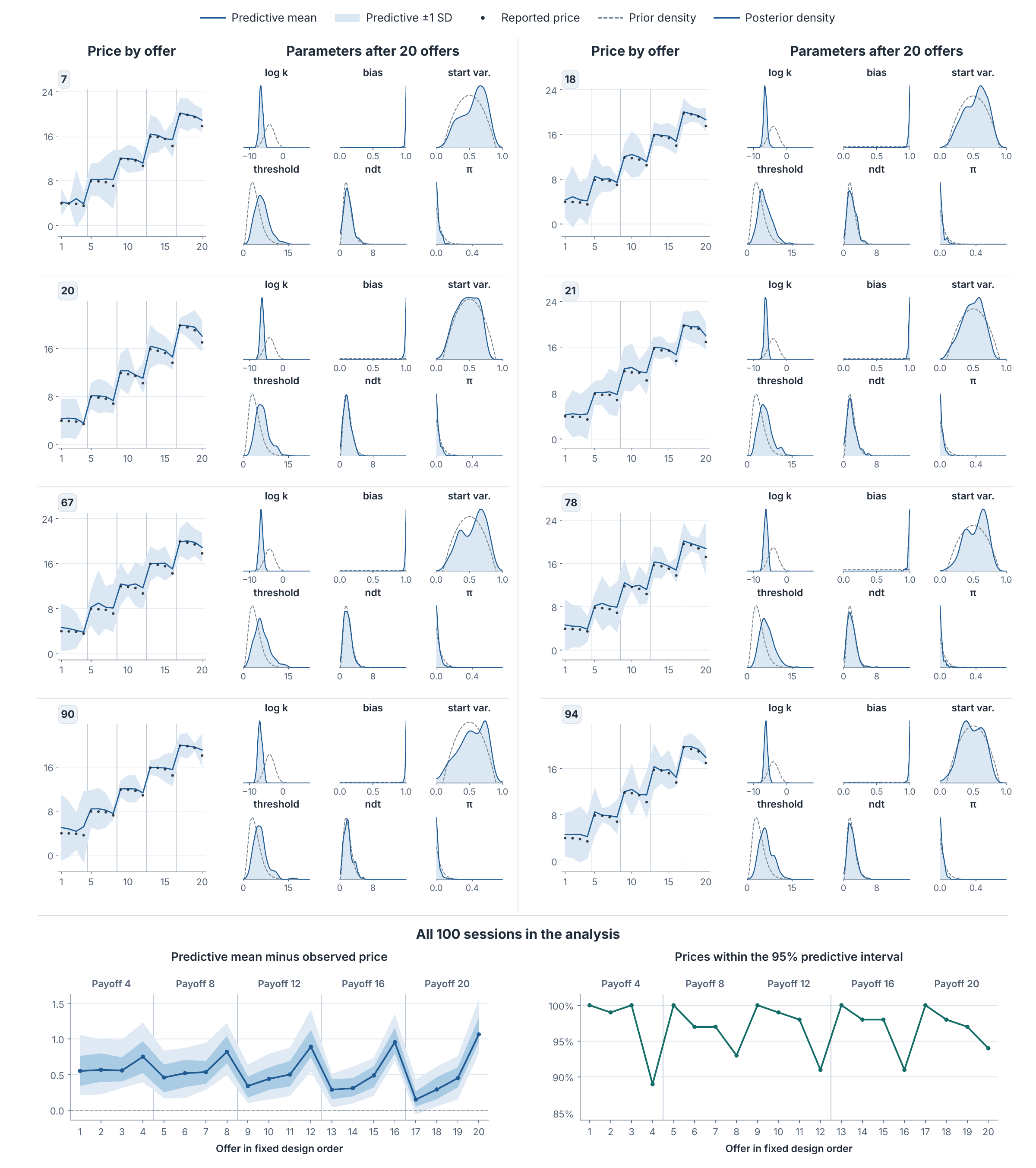}
  \caption[Claude Sonnet 5.5 in the delay task. Single-shot elicitation, shuffled order, high reasoning effort. Eight of 100 sessions]{\textbf{Claude Sonnet 5.5 in the delay task.} Single-shot elicitation, shuffled order, high reasoning effort. Eight of 100 sessions.}
  \label{fig:participants-delay-claude-sonnet-5-5-single-shot-shuffled-high}
\end{figure}
\clearpage

\begin{figure}[p]
  \centering
  \includegraphics[width=\textwidth,height=0.85\textheight,keepaspectratio]{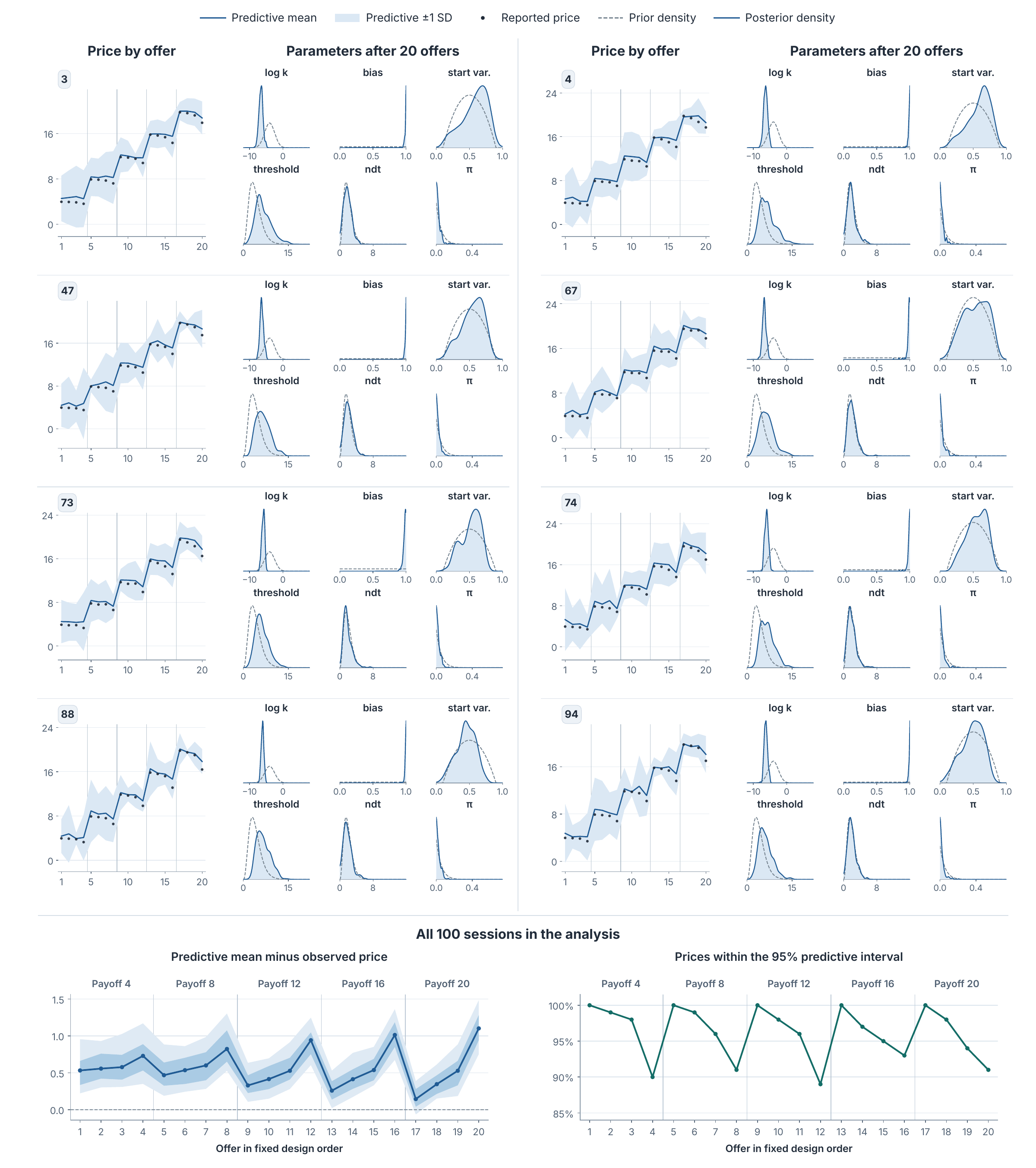}
  \caption[Claude Sonnet 5.5 in the delay task. Single-shot elicitation, shuffled order, low reasoning effort. Eight of 100 sessions]{\textbf{Claude Sonnet 5.5 in the delay task.} Single-shot elicitation, shuffled order, low reasoning effort. Eight of 100 sessions.}
  \label{fig:participants-delay-claude-sonnet-5-5-single-shot-shuffled-low}
\end{figure}
\clearpage

\begin{figure}[p]
  \centering
  \includegraphics[width=\textwidth,height=0.85\textheight,keepaspectratio]{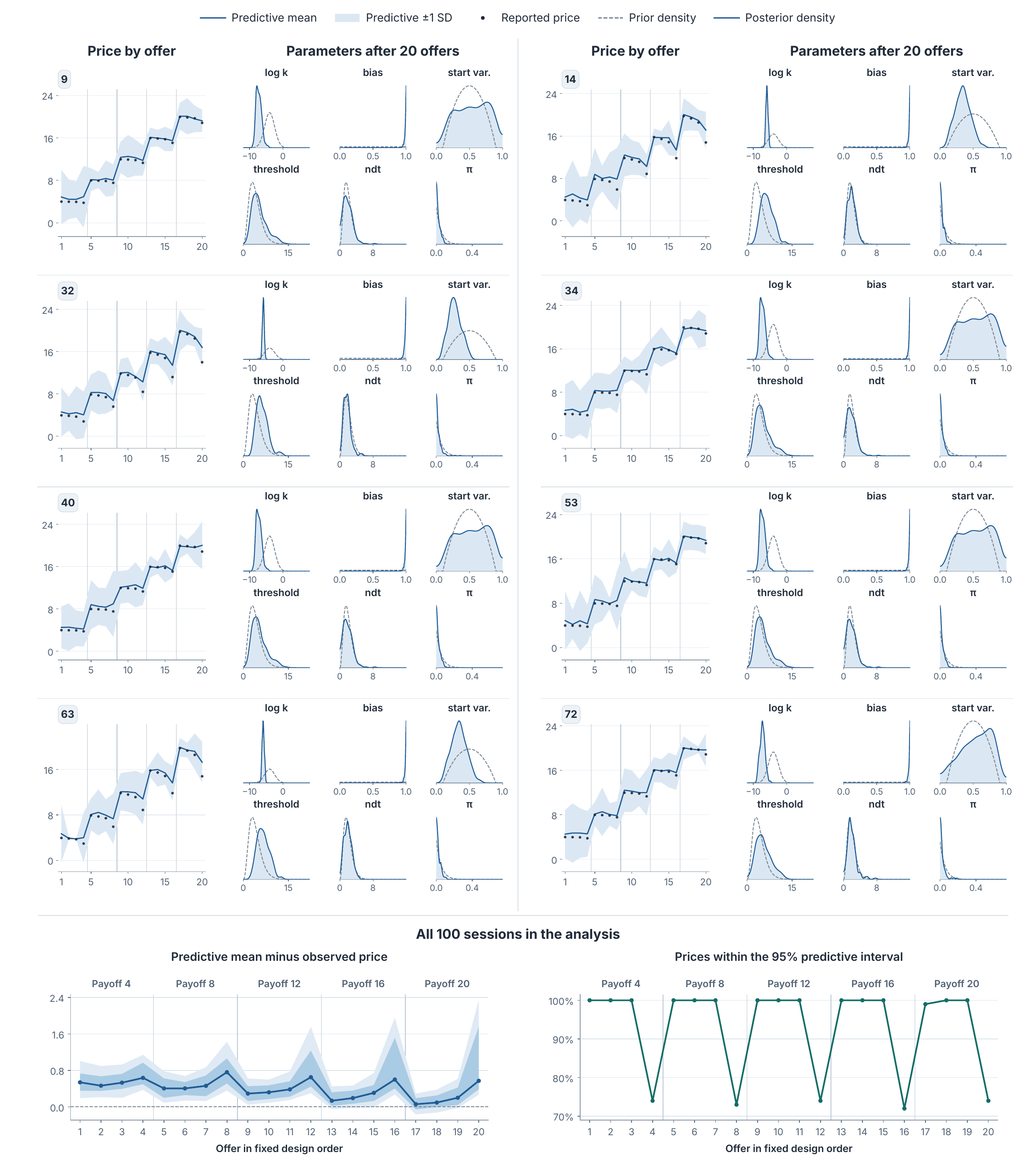}
  \caption[GPT-6.1 Sol in the delay task. Sequential elicitation, fixed order, high reasoning effort. Eight of 100 sessions]{\textbf{GPT-6.1 Sol in the delay task.} Sequential elicitation, fixed order, high reasoning effort. Eight of 100 sessions.}
  \label{fig:participants-delay-gpt-6-1-sol-sequential-fixed-high}
\end{figure}
\clearpage

\begin{figure}[p]
  \centering
  \includegraphics[width=\textwidth,height=0.85\textheight,keepaspectratio]{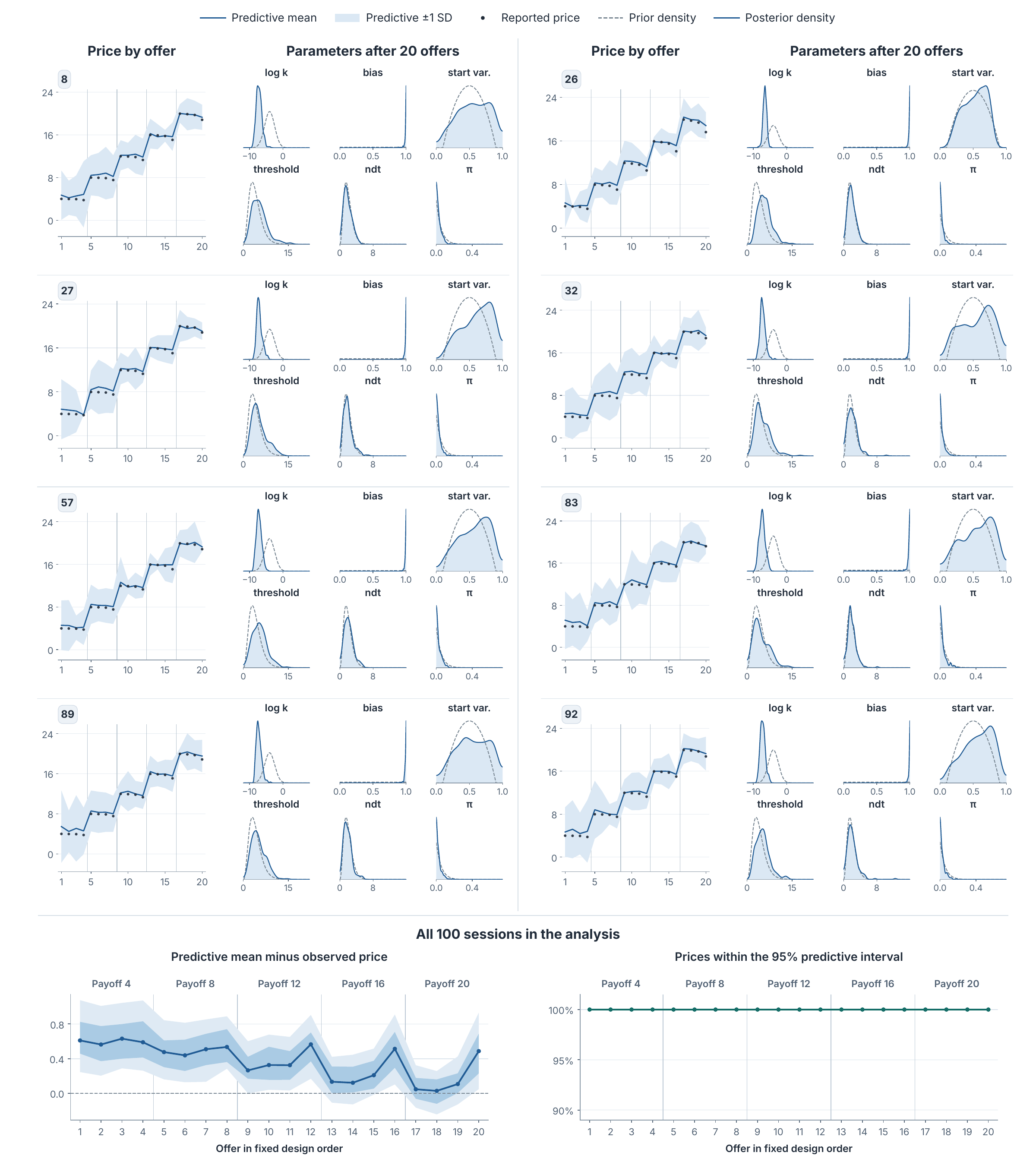}
  \caption[GPT-6.1 Sol in the delay task. Sequential elicitation, fixed order, low reasoning effort. Eight of 100 sessions]{\textbf{GPT-6.1 Sol in the delay task.} Sequential elicitation, fixed order, low reasoning effort. Eight of 100 sessions.}
  \label{fig:participants-delay-gpt-6-1-sol-sequential-fixed-low}
\end{figure}
\clearpage

\begin{figure}[p]
  \centering
  \includegraphics[width=\textwidth,height=0.85\textheight,keepaspectratio]{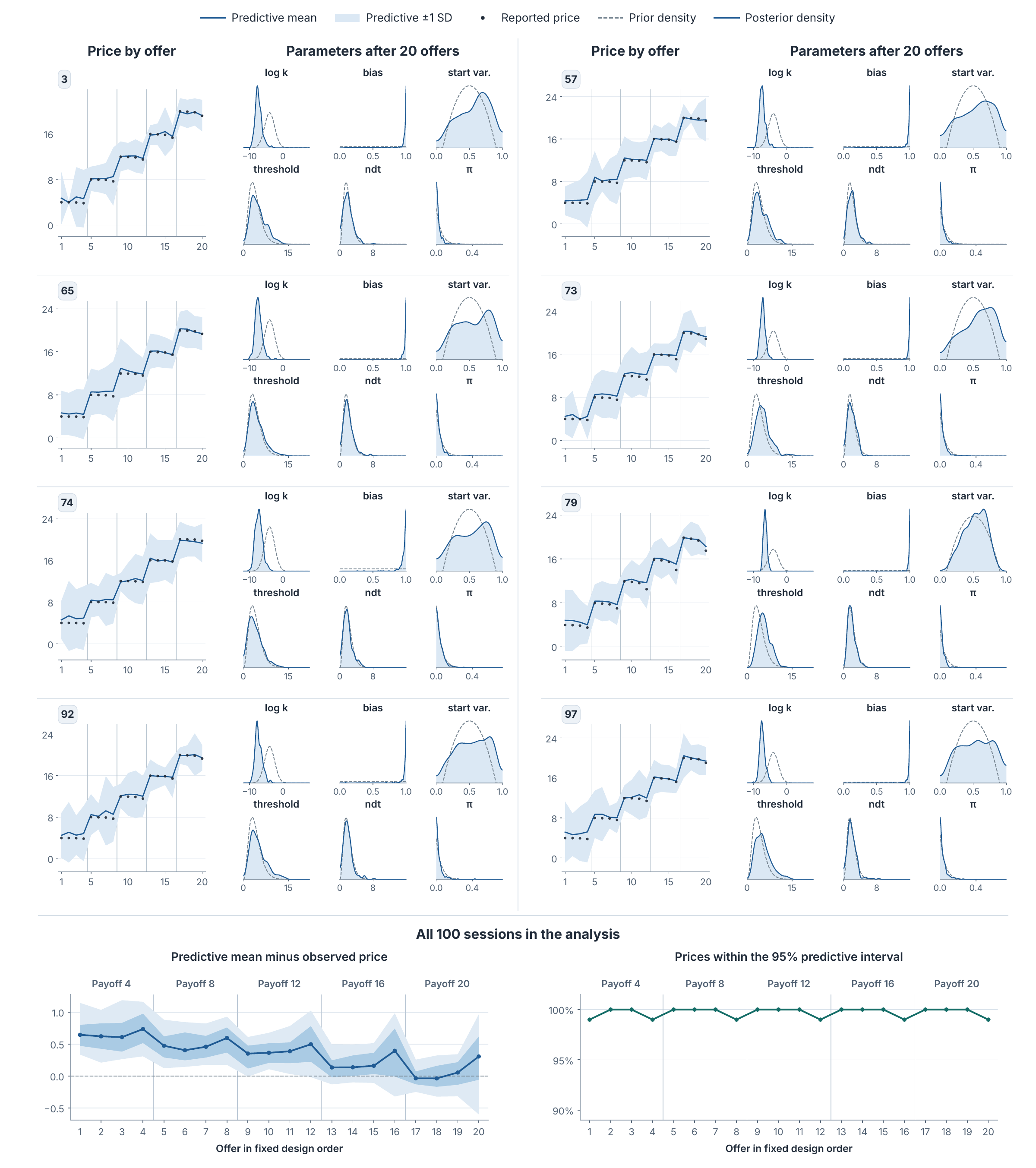}
  \caption[GPT-6.1 Sol in the delay task. Sequential elicitation, shuffled order, high reasoning effort. Eight of 100 sessions]{\textbf{GPT-6.1 Sol in the delay task.} Sequential elicitation, shuffled order, high reasoning effort. Eight of 100 sessions.}
  \label{fig:participants-delay-gpt-6-1-sol-sequential-shuffled-high}
\end{figure}
\clearpage

\begin{figure}[p]
  \centering
  \includegraphics[width=\textwidth,height=0.85\textheight,keepaspectratio]{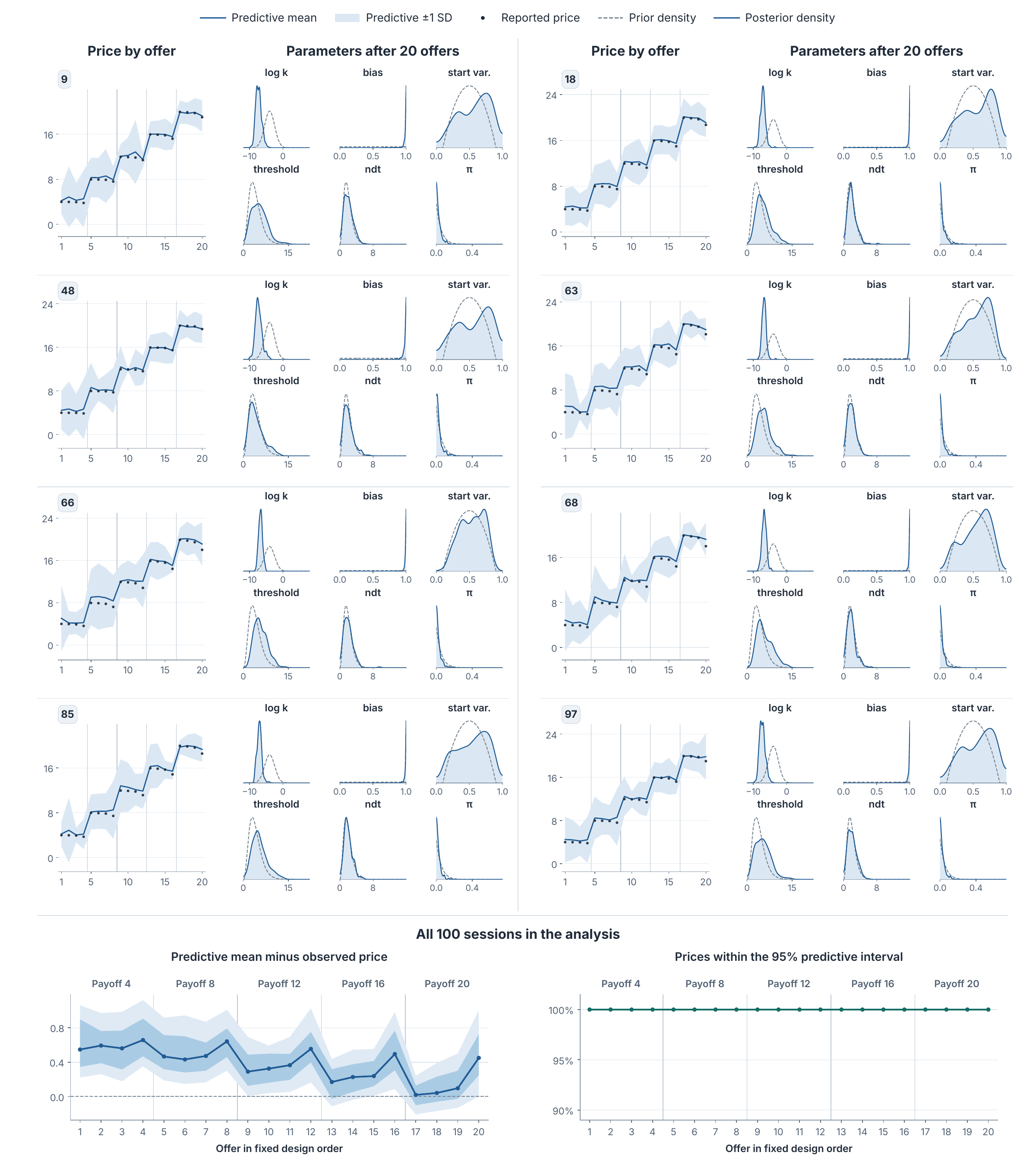}
  \caption[GPT-6.1 Sol in the delay task. Sequential elicitation, shuffled order, low reasoning effort. Eight of 100 sessions]{\textbf{GPT-6.1 Sol in the delay task.} Sequential elicitation, shuffled order, low reasoning effort. Eight of 100 sessions.}
  \label{fig:participants-delay-gpt-6-1-sol-sequential-shuffled-low}
\end{figure}
\clearpage

\begin{figure}[p]
  \centering
  \includegraphics[width=\textwidth,height=0.85\textheight,keepaspectratio]{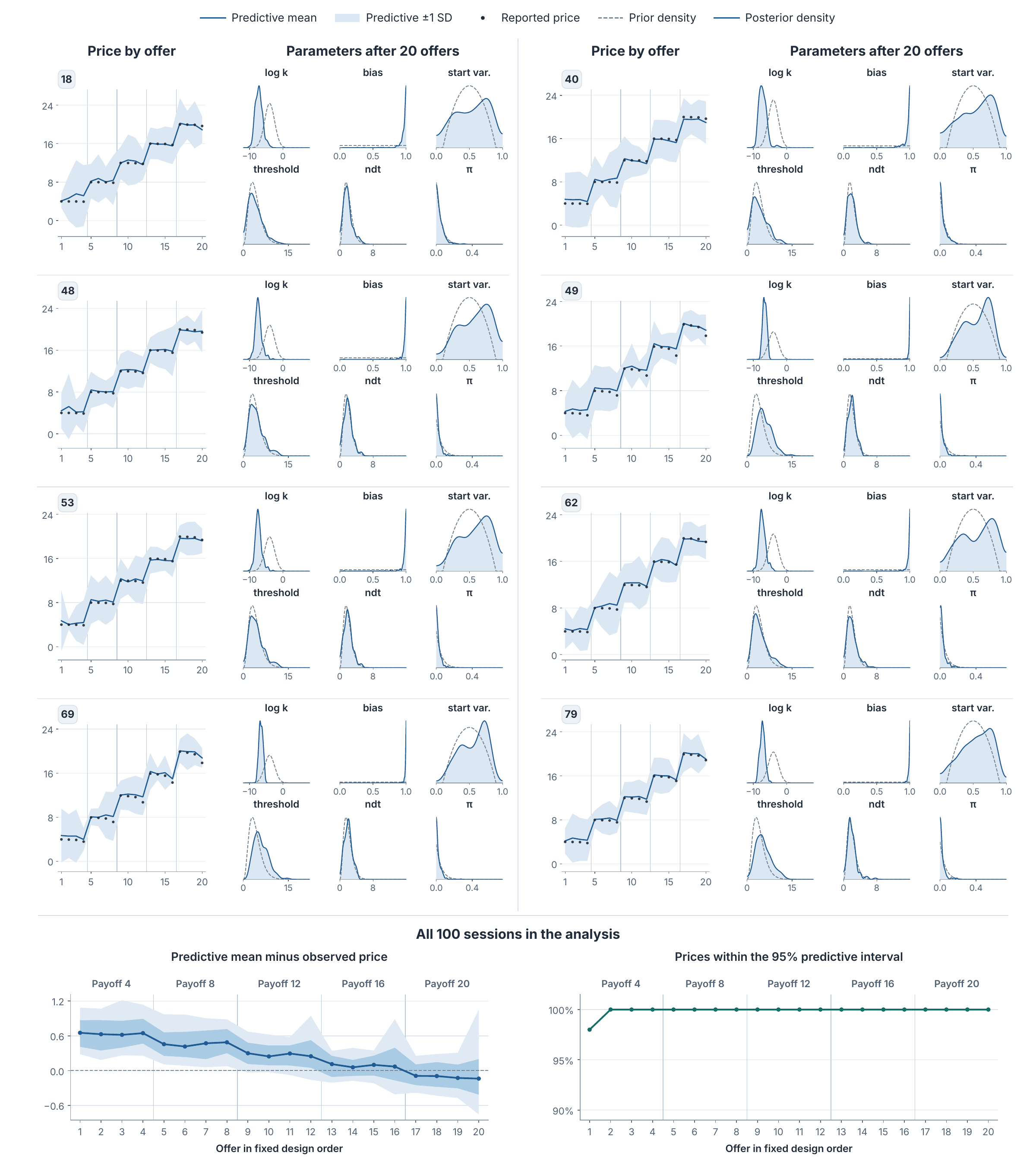}
  \caption[GPT-6.1 Sol in the delay task. Single-shot elicitation, fixed order, high reasoning effort. Eight of 100 sessions]{\textbf{GPT-6.1 Sol in the delay task.} Single-shot elicitation, fixed order, high reasoning effort. Eight of 100 sessions.}
  \label{fig:participants-delay-gpt-6-1-sol-single-shot-fixed-high}
\end{figure}
\clearpage

\begin{figure}[p]
  \centering
  \includegraphics[width=\textwidth,height=0.85\textheight,keepaspectratio]{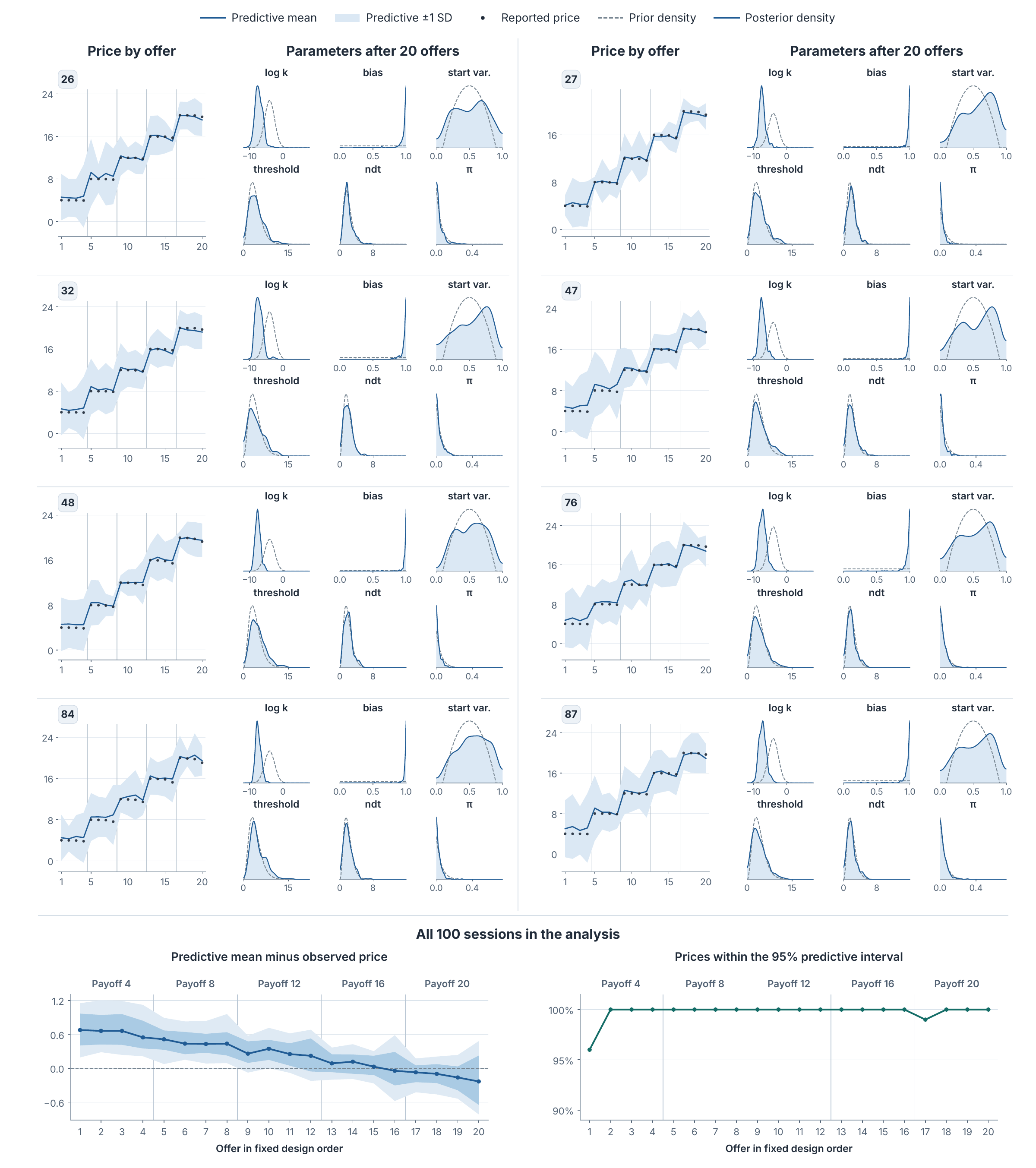}
  \caption[GPT-6.1 Sol in the delay task. Single-shot elicitation, fixed order, low reasoning effort. Eight of 100 sessions]{\textbf{GPT-6.1 Sol in the delay task.} Single-shot elicitation, fixed order, low reasoning effort. Eight of 100 sessions.}
  \label{fig:participants-delay-gpt-6-1-sol-single-shot-fixed-low}
\end{figure}
\clearpage

\begin{figure}[p]
  \centering
  \includegraphics[width=\textwidth,height=0.85\textheight,keepaspectratio]{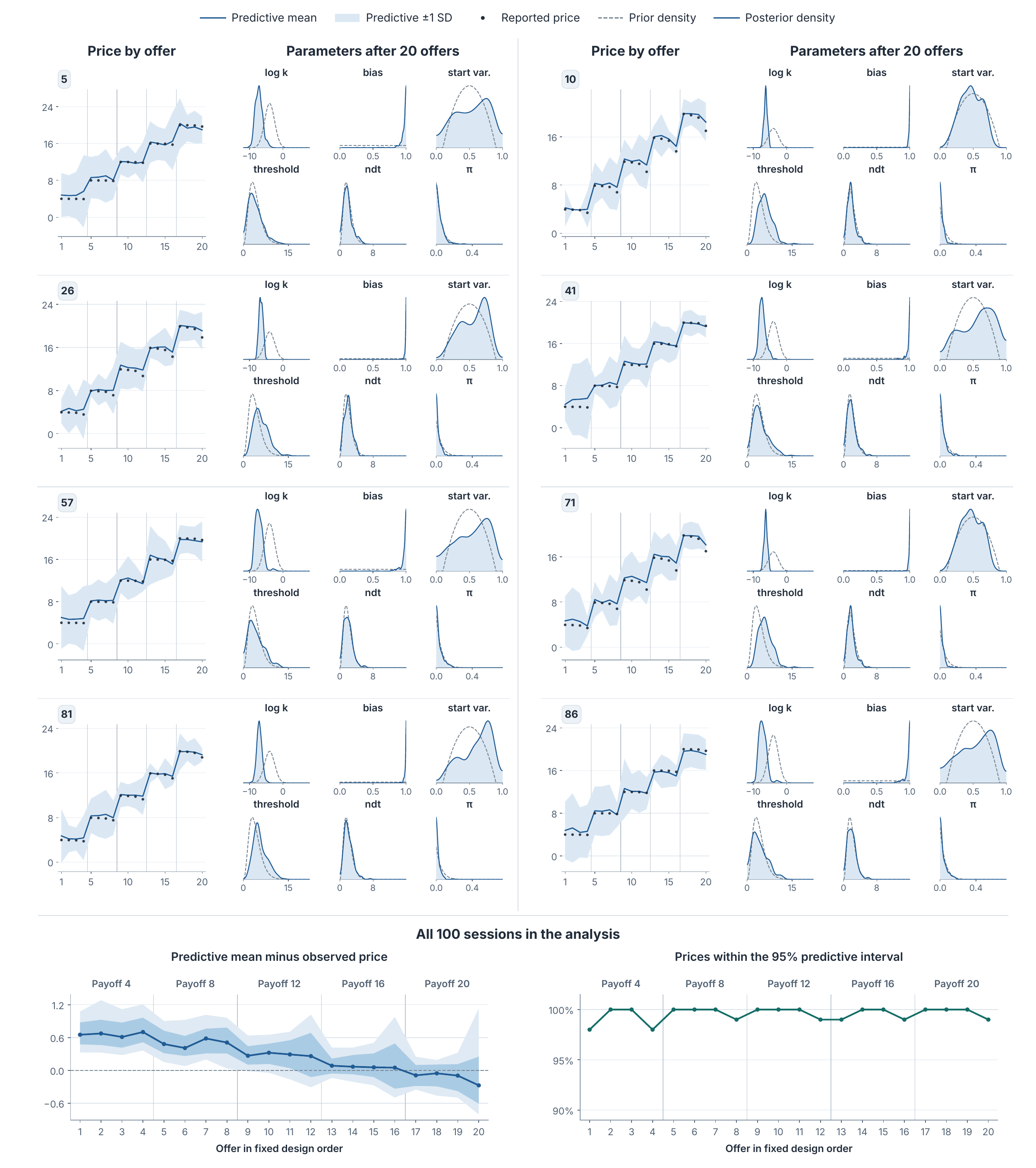}
  \caption[GPT-6.1 Sol in the delay task. Single-shot elicitation, shuffled order, high reasoning effort. Eight of 100 sessions]{\textbf{GPT-6.1 Sol in the delay task.} Single-shot elicitation, shuffled order, high reasoning effort. Eight of 100 sessions.}
  \label{fig:participants-delay-gpt-6-1-sol-single-shot-shuffled-high}
\end{figure}
\clearpage

\begin{figure}[p]
  \centering
  \includegraphics[width=\textwidth,height=0.85\textheight,keepaspectratio]{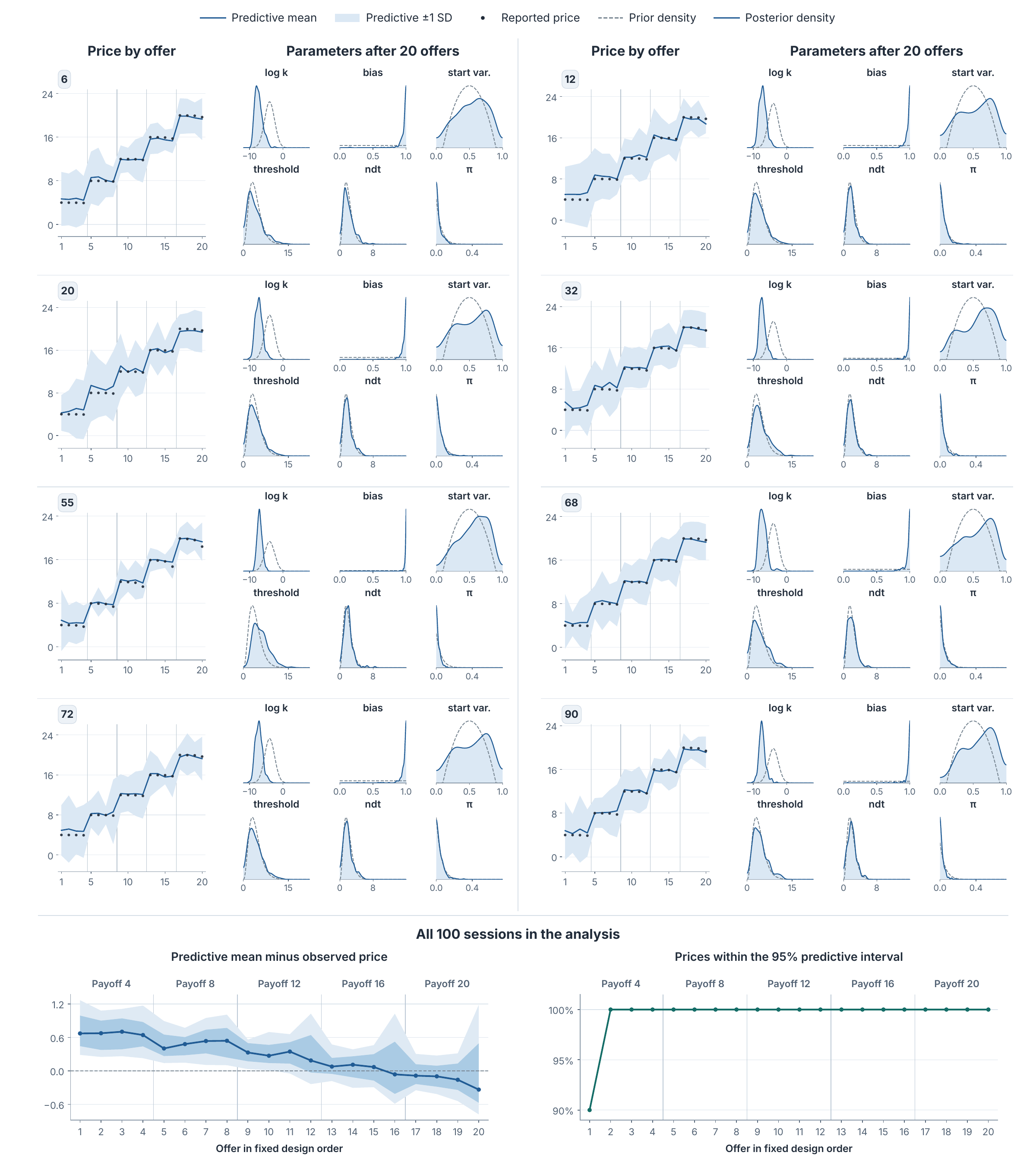}
  \caption[GPT-6.1 Sol in the delay task. Single-shot elicitation, shuffled order, low reasoning effort. Eight of 100 sessions]{\textbf{GPT-6.1 Sol in the delay task.} Single-shot elicitation, shuffled order, low reasoning effort. Eight of 100 sessions.}
  \label{fig:participants-delay-gpt-6-1-sol-single-shot-shuffled-low}
\end{figure}
\clearpage

\begin{figure}[p]
  \centering
  \includegraphics[width=\textwidth,height=0.85\textheight,keepaspectratio]{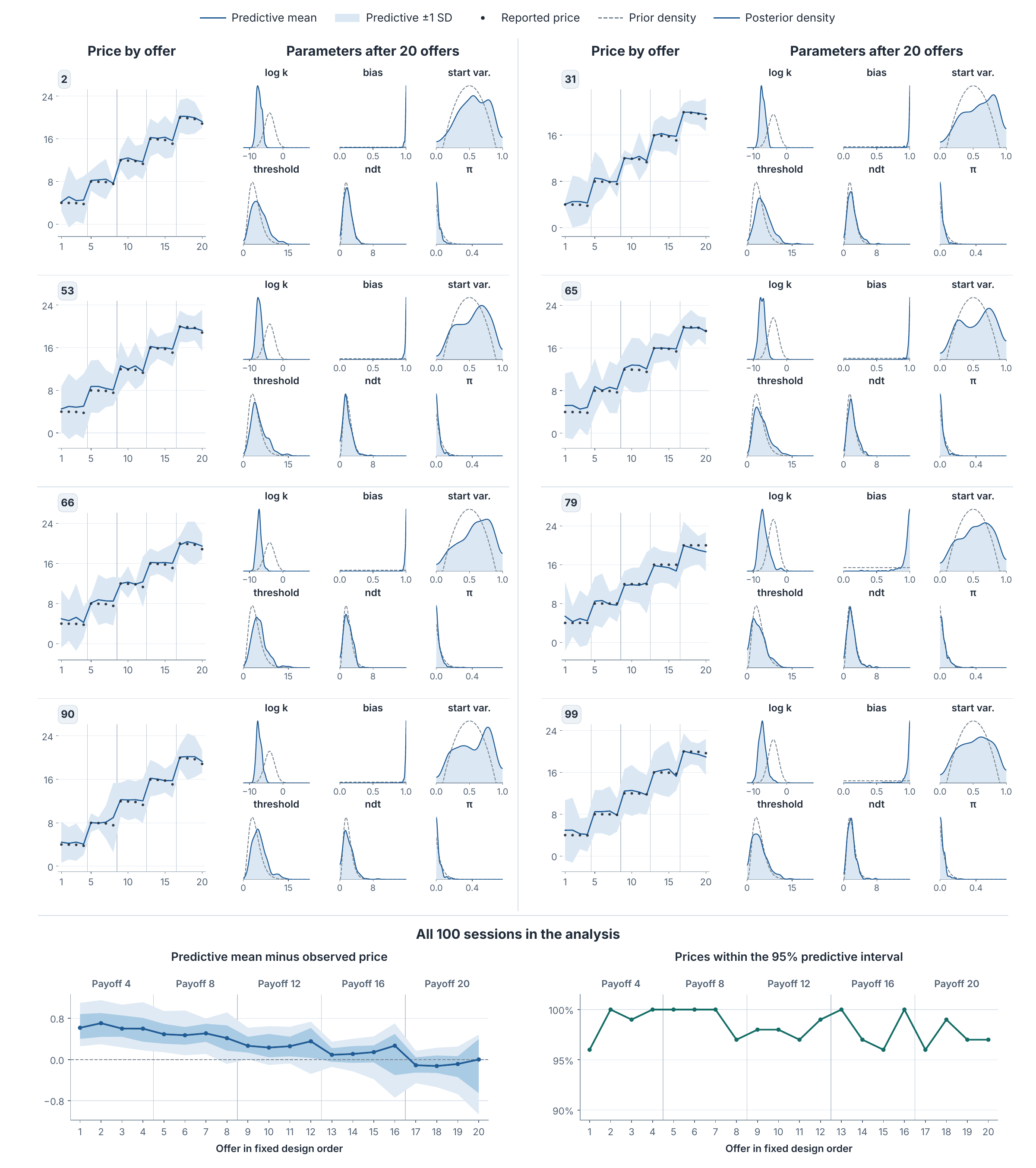}
  \caption[GPT-6.1 Terra in the delay task. Sequential elicitation, fixed order, high reasoning effort. Eight of 100 sessions]{\textbf{GPT-6.1 Terra in the delay task.} Sequential elicitation, fixed order, high reasoning effort. Eight of 100 sessions.}
  \label{fig:participants-delay-gpt-6-1-terra-sequential-fixed-high}
\end{figure}
\clearpage

\begin{figure}[p]
  \centering
  \includegraphics[width=\textwidth,height=0.85\textheight,keepaspectratio]{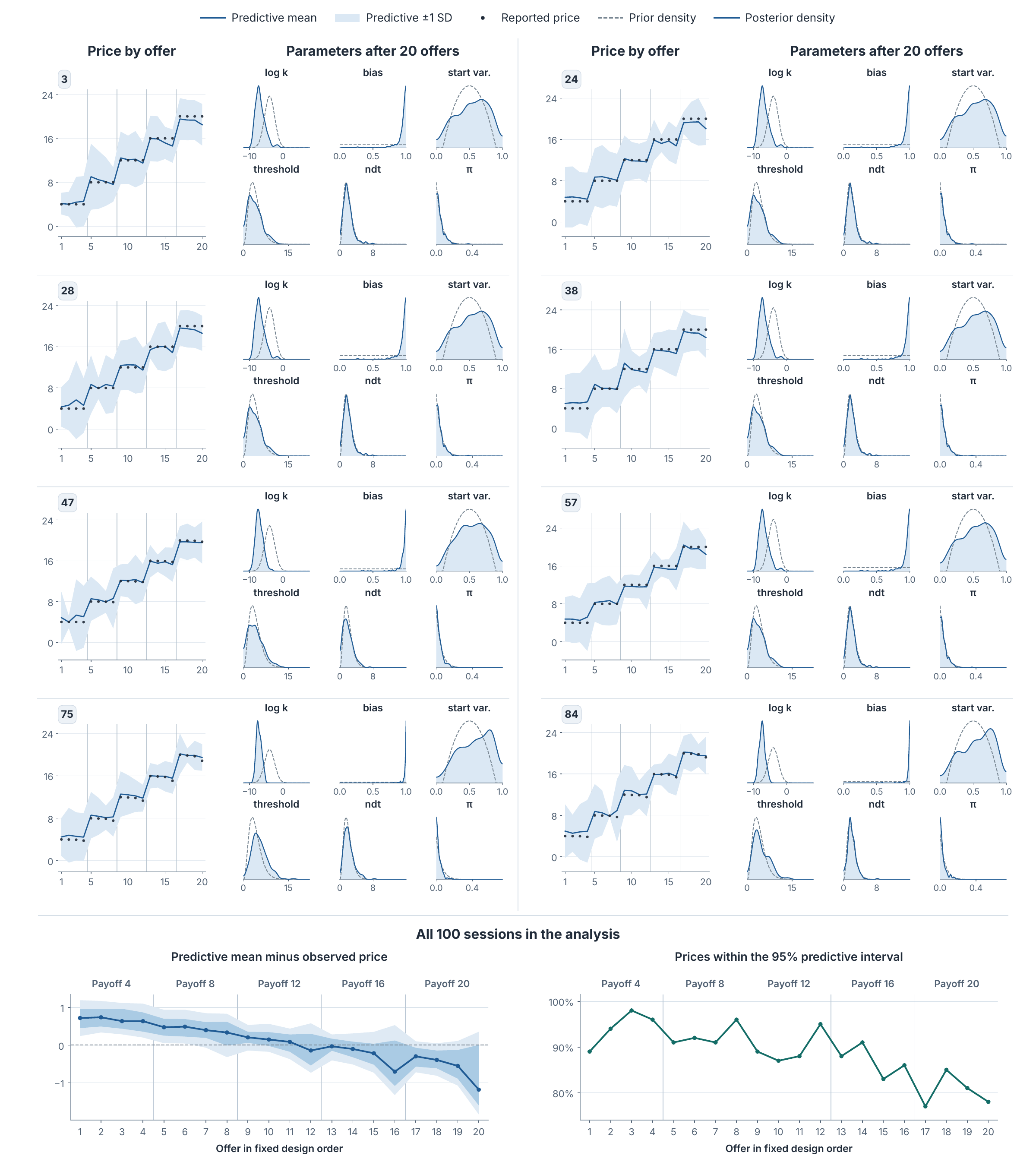}
  \caption[GPT-6.1 Terra in the delay task. Sequential elicitation, fixed order, low reasoning effort. Eight of 100 sessions]{\textbf{GPT-6.1 Terra in the delay task.} Sequential elicitation, fixed order, low reasoning effort. Eight of 100 sessions.}
  \label{fig:participants-delay-gpt-6-1-terra-sequential-fixed-low}
\end{figure}
\clearpage

\begin{figure}[p]
  \centering
  \includegraphics[width=\textwidth,height=0.85\textheight,keepaspectratio]{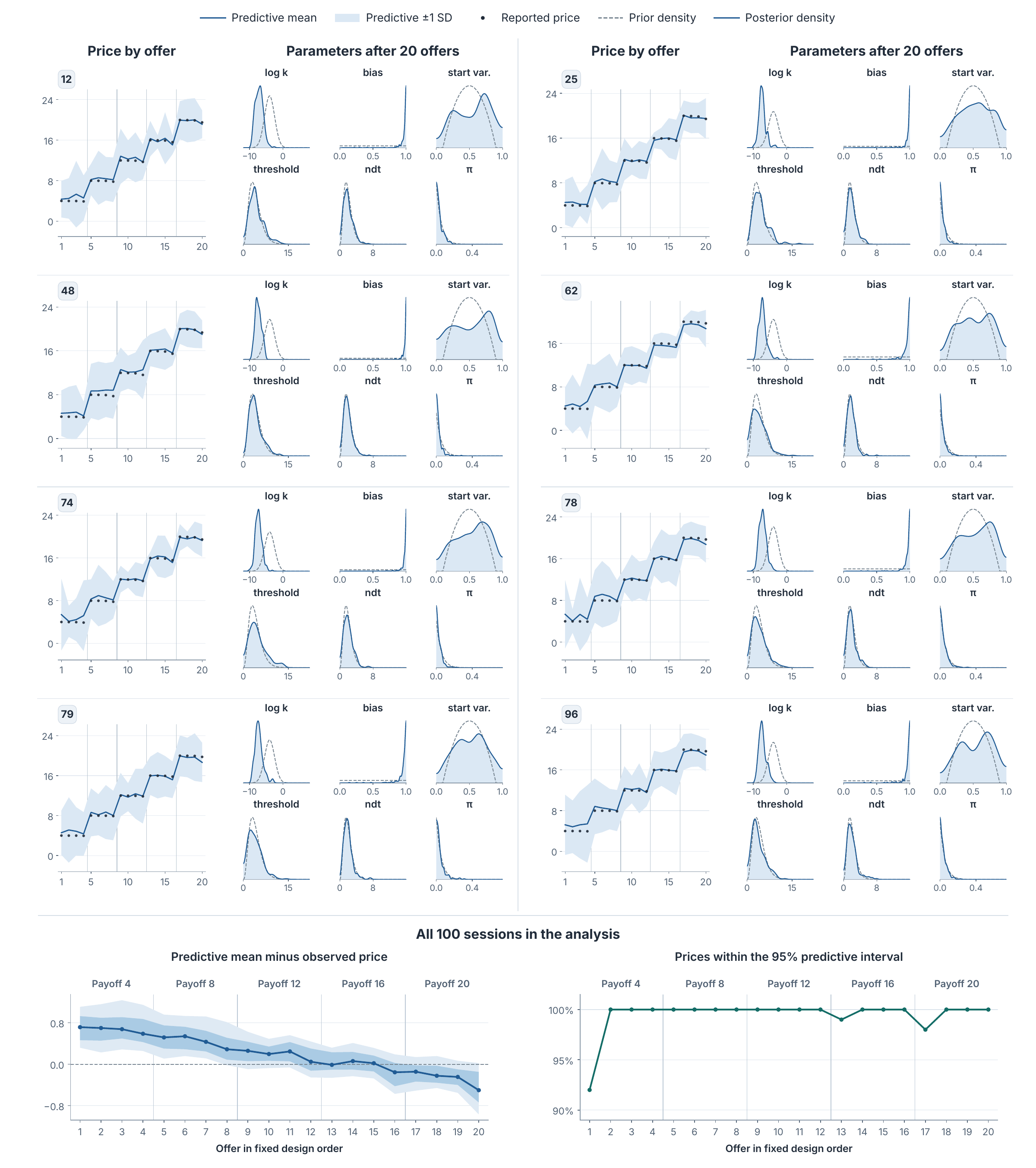}
  \caption[GPT-6.1 Terra in the delay task. Sequential elicitation, shuffled order, high reasoning effort. Eight of 100 sessions]{\textbf{GPT-6.1 Terra in the delay task.} Sequential elicitation, shuffled order, high reasoning effort. Eight of 100 sessions.}
  \label{fig:participants-delay-gpt-6-1-terra-sequential-shuffled-high}
\end{figure}
\clearpage

\begin{figure}[p]
  \centering
  \includegraphics[width=\textwidth,height=0.85\textheight,keepaspectratio]{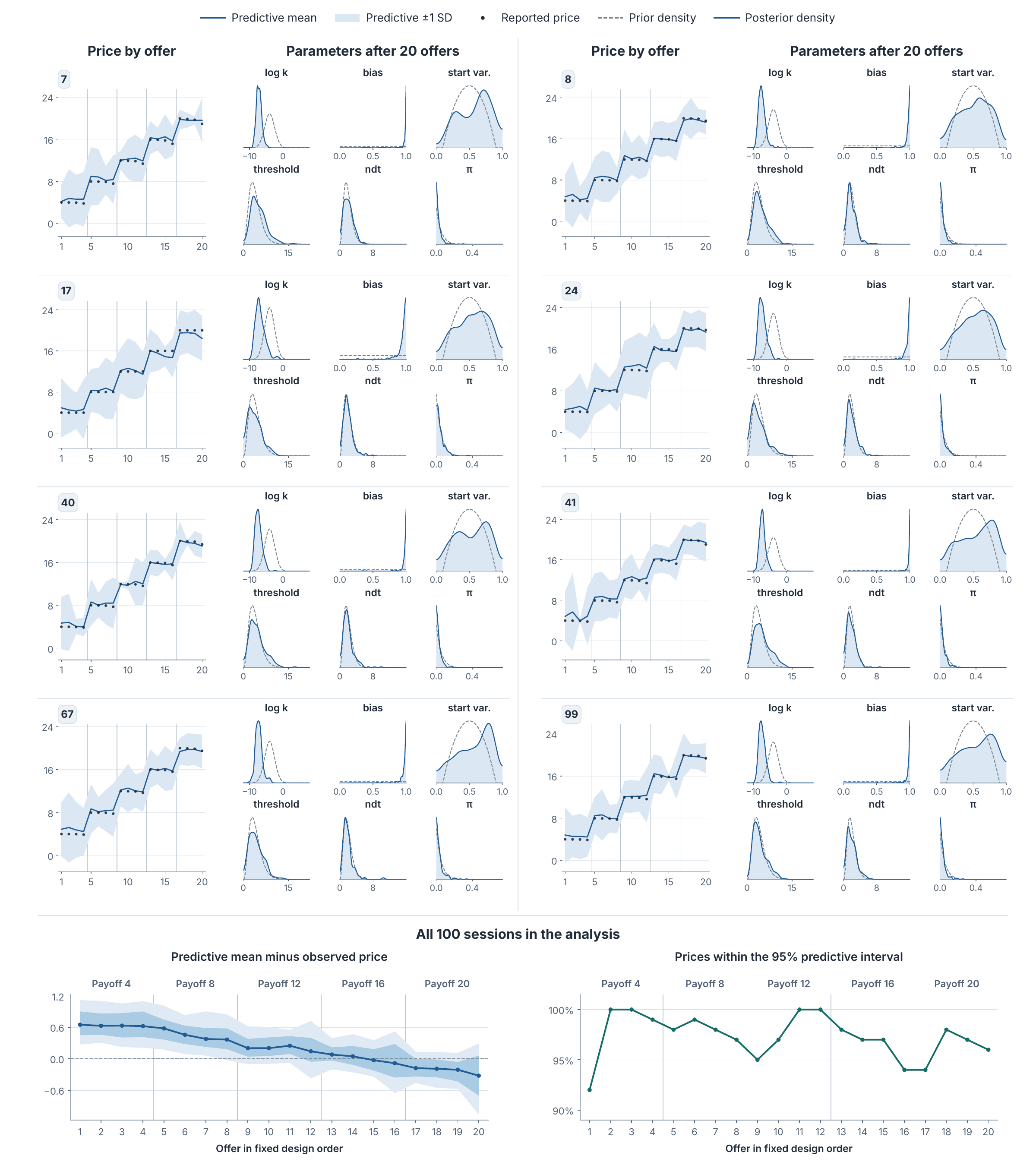}
  \caption[GPT-6.1 Terra in the delay task. Sequential elicitation, shuffled order, low reasoning effort. Eight of 100 sessions]{\textbf{GPT-6.1 Terra in the delay task.} Sequential elicitation, shuffled order, low reasoning effort. Eight of 100 sessions.}
  \label{fig:participants-delay-gpt-6-1-terra-sequential-shuffled-low}
\end{figure}
\clearpage

\begin{figure}[p]
  \centering
  \includegraphics[width=\textwidth,height=0.85\textheight,keepaspectratio]{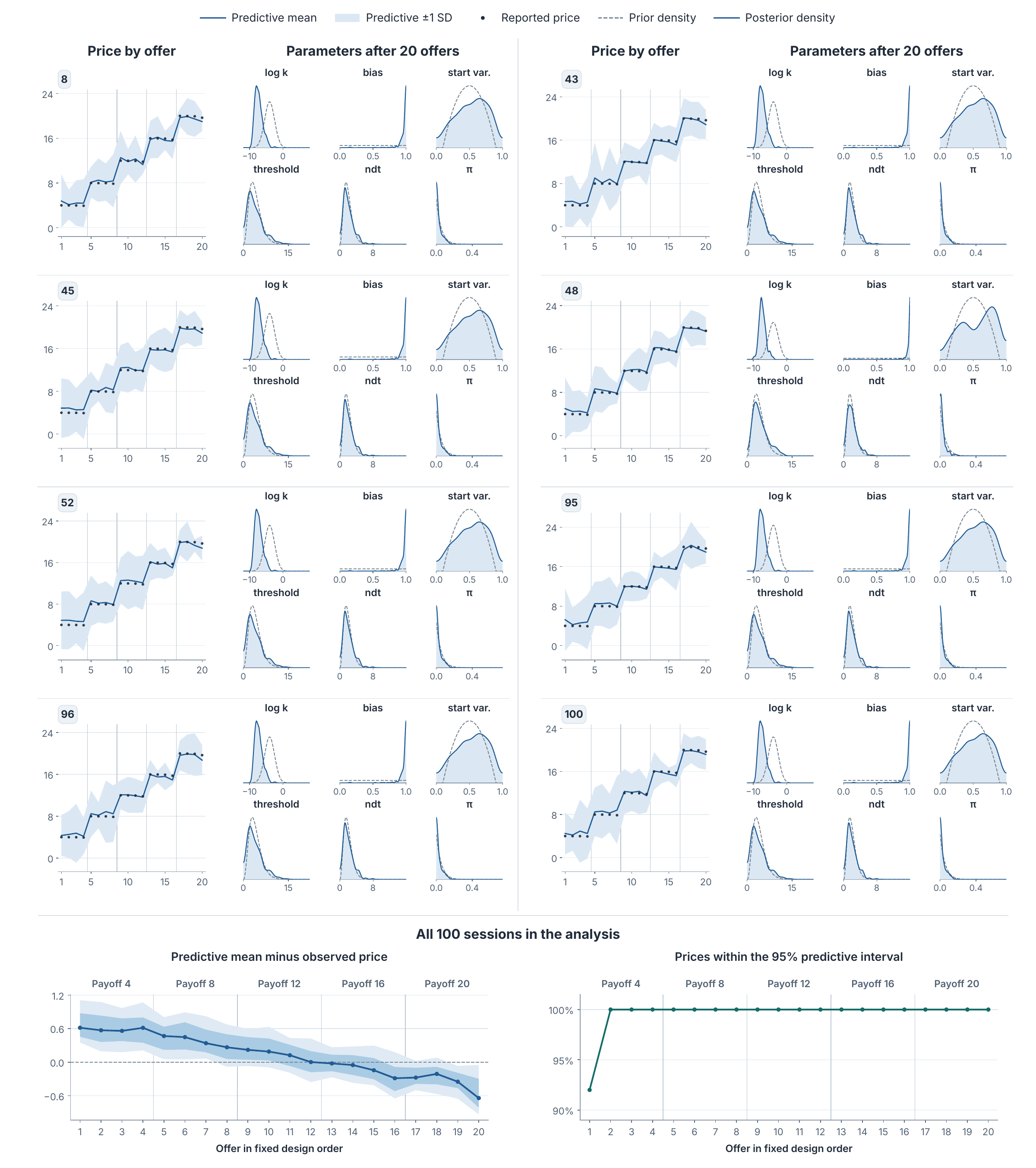}
  \caption[GPT-6.1 Terra in the delay task. Single-shot elicitation, fixed order, high reasoning effort. Eight of 100 sessions]{\textbf{GPT-6.1 Terra in the delay task.} Single-shot elicitation, fixed order, high reasoning effort. Eight of 100 sessions.}
  \label{fig:participants-delay-gpt-6-1-terra-single-shot-fixed-high}
\end{figure}
\clearpage

\begin{figure}[p]
  \centering
  \includegraphics[width=\textwidth,height=0.85\textheight,keepaspectratio]{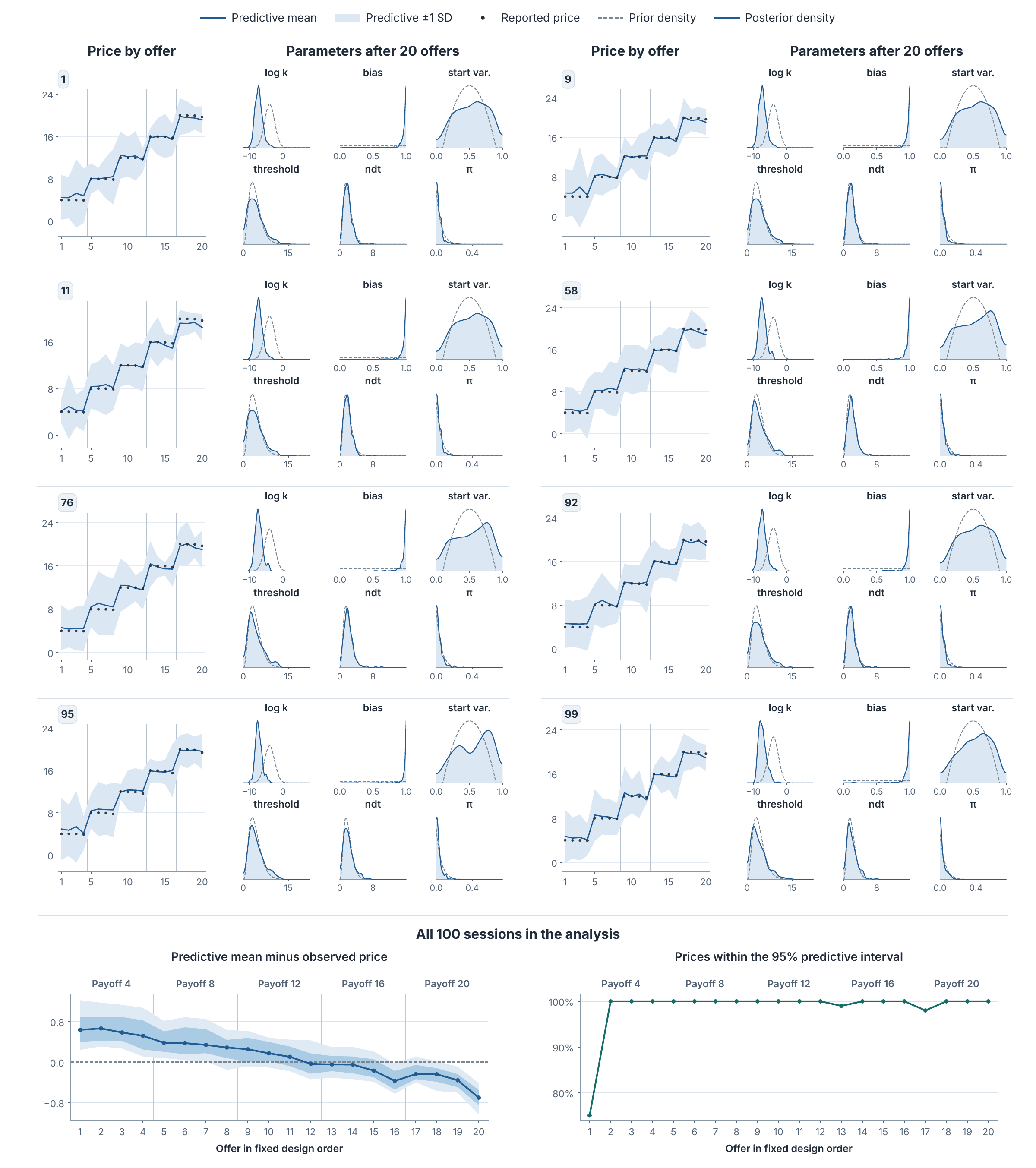}
  \caption[GPT-6.1 Terra in the delay task. Single-shot elicitation, fixed order, low reasoning effort. Eight of 100 sessions]{\textbf{GPT-6.1 Terra in the delay task.} Single-shot elicitation, fixed order, low reasoning effort. Eight of 100 sessions.}
  \label{fig:participants-delay-gpt-6-1-terra-single-shot-fixed-low}
\end{figure}
\clearpage

\begin{figure}[p]
  \centering
  \includegraphics[width=\textwidth,height=0.85\textheight,keepaspectratio]{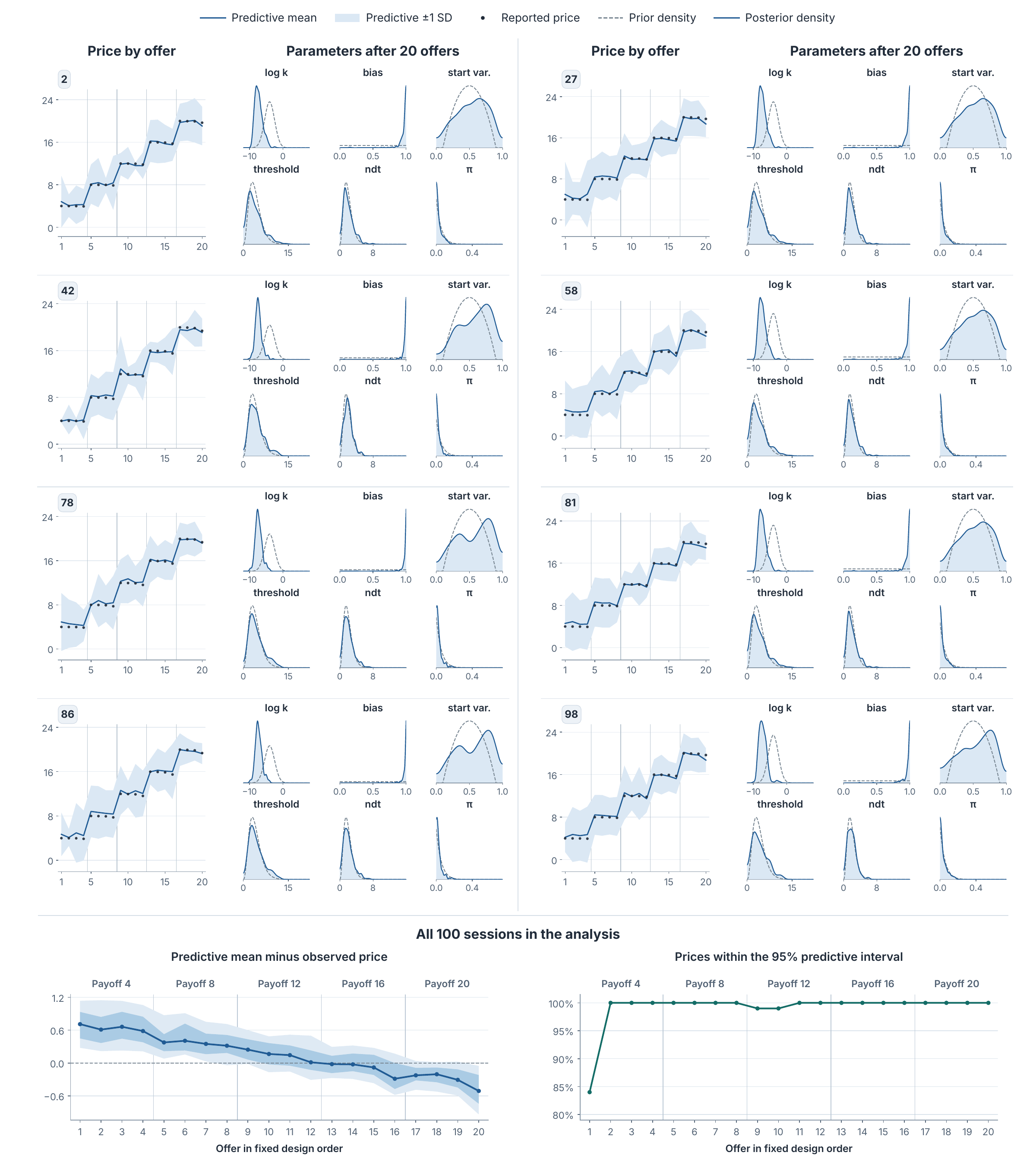}
  \caption[GPT-6.1 Terra in the delay task. Single-shot elicitation, shuffled order, high reasoning effort. Eight of 100 sessions]{\textbf{GPT-6.1 Terra in the delay task.} Single-shot elicitation, shuffled order, high reasoning effort. Eight of 100 sessions.}
  \label{fig:participants-delay-gpt-6-1-terra-single-shot-shuffled-high}
\end{figure}
\clearpage

\begin{figure}[p]
  \centering
  \includegraphics[width=\textwidth,height=0.85\textheight,keepaspectratio]{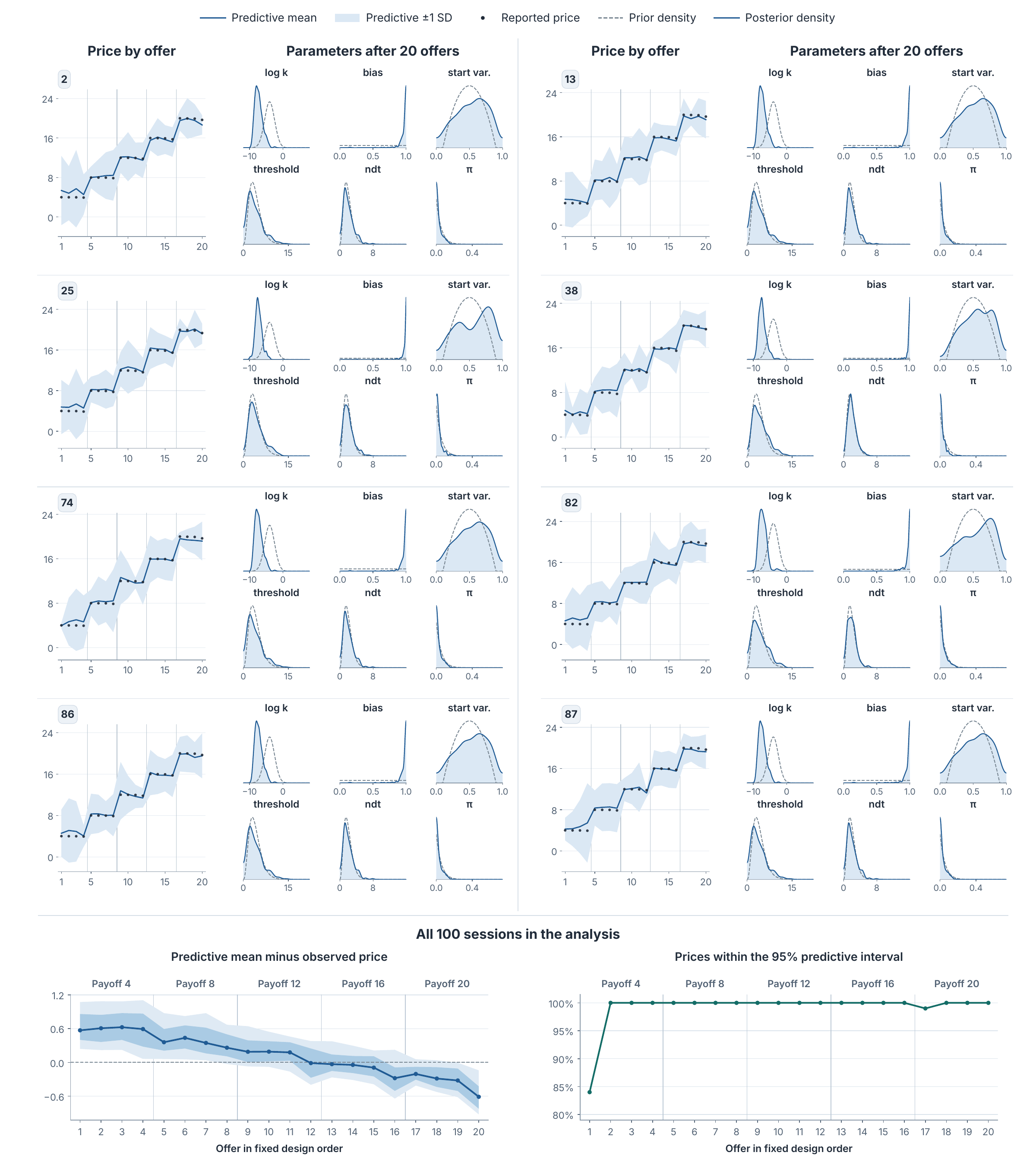}
  \caption[GPT-6.1 Terra in the delay task. Single-shot elicitation, shuffled order, low reasoning effort. Eight of 100 sessions]{\textbf{GPT-6.1 Terra in the delay task.} Single-shot elicitation, shuffled order, low reasoning effort. Eight of 100 sessions.}
  \label{fig:participants-delay-gpt-6-1-terra-single-shot-shuffled-low}
\end{figure}
\clearpage

\begin{figure}[p]
  \pdfbookmark[3]{Centaur}{participantgroup3}
  \centering
  \includegraphics[width=\textwidth,height=0.72\textheight,keepaspectratio]{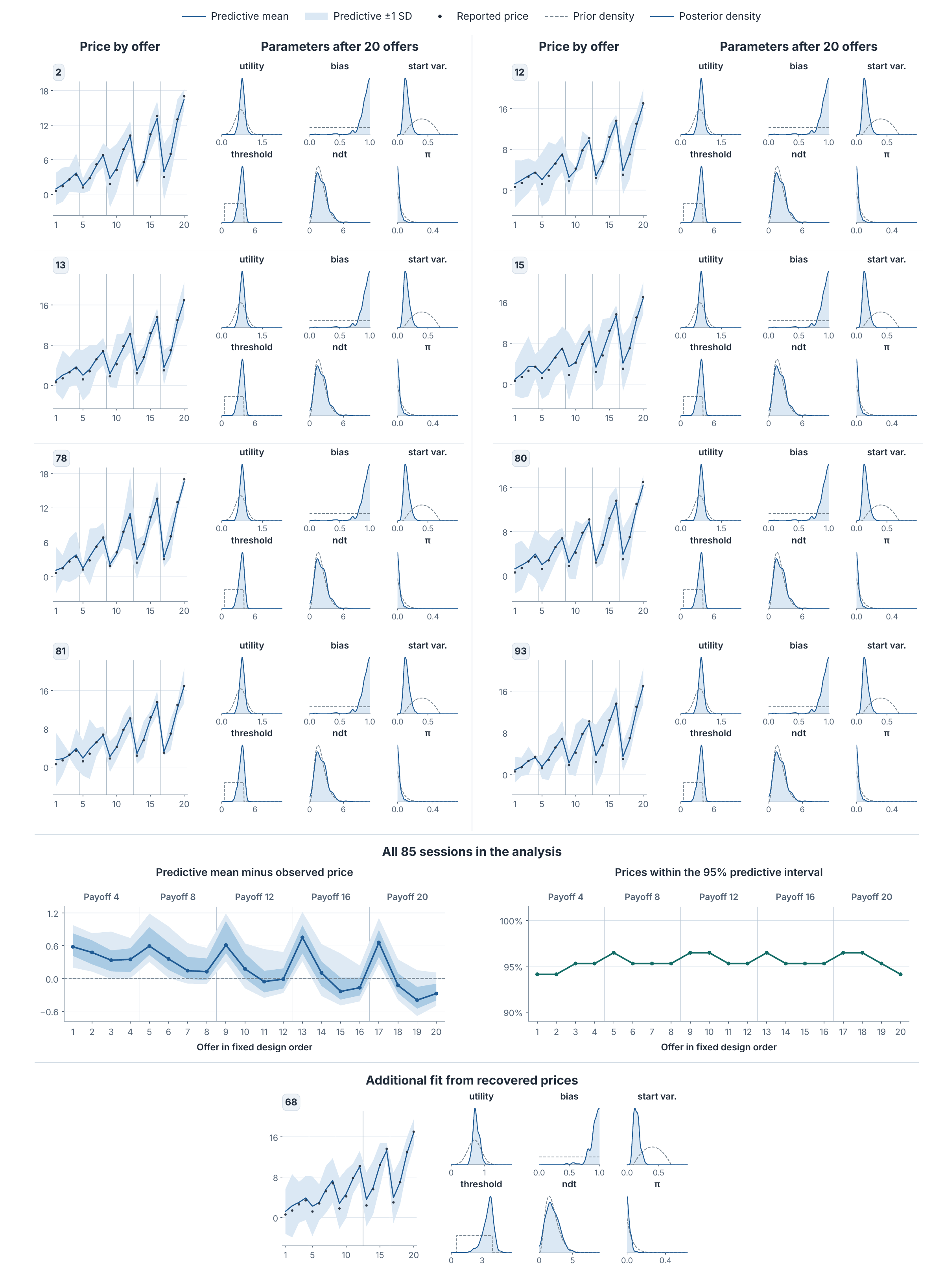}
  \caption[Centaur 70B in the risk task. Sequential elicitation, fixed order, temperature 0.5. Eight of 85 complete sessions]{\textbf{Centaur 70B in the risk task.} Sequential elicitation, fixed order, temperature 0.5. Eight of 85 complete sessions. Only sessions with 20 parsed prices enter the sample and the two summary plots. Where available, the separate bottom panel shows one additional fit from raw replies that initially yielded no parsed prices. These additional fits are excluded from the main analyses. Crosses indicate unrecovered prices.}
  \label{fig:participants-risk-centaur-sequential-fixed-temperature-0-5}
\end{figure}
\clearpage

\begin{figure}[p]
  \centering
  \includegraphics[width=\textwidth,height=0.81\textheight,keepaspectratio]{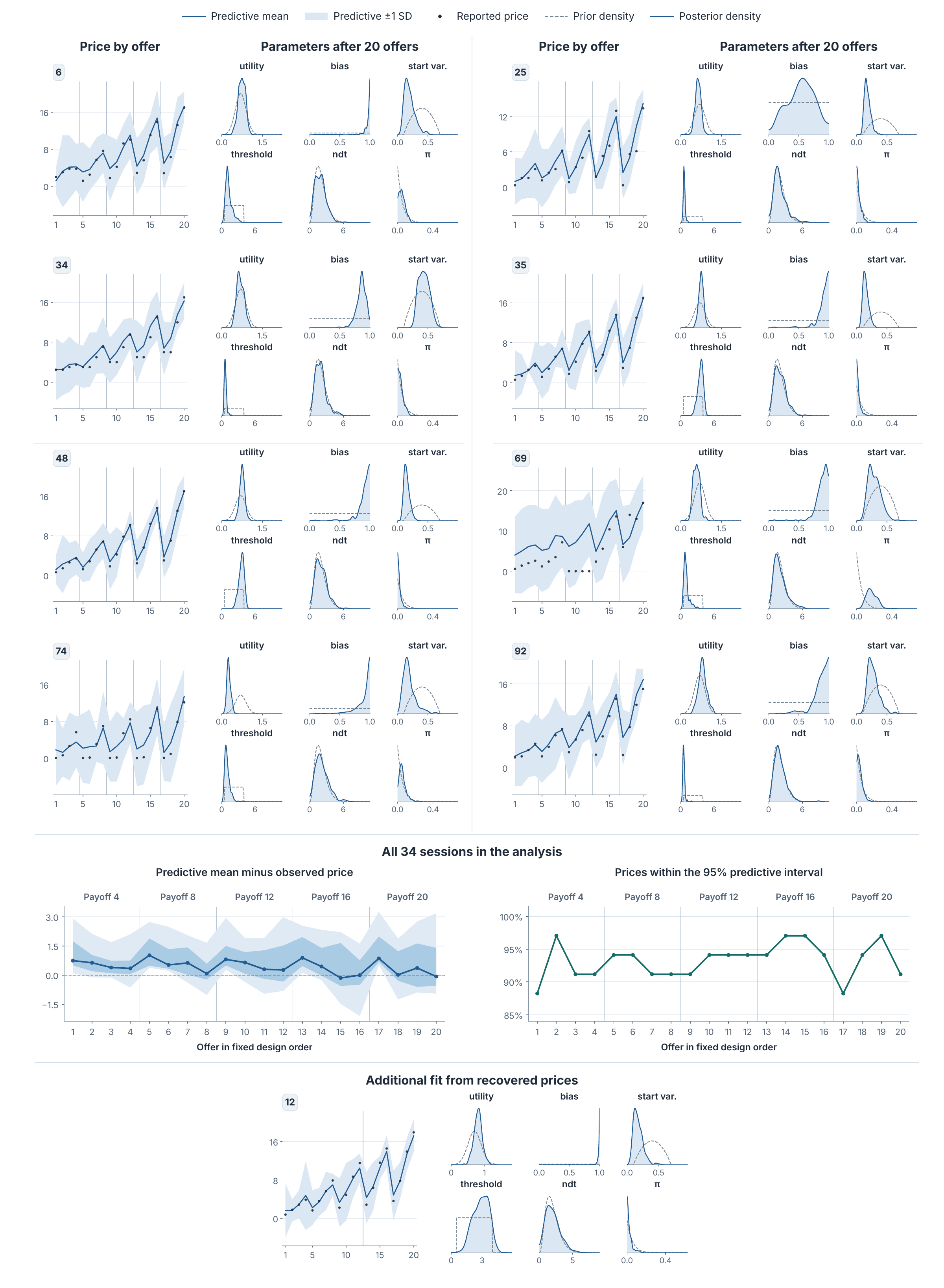}
  \caption[Centaur 70B in the risk task. Sequential elicitation, fixed order, temperature 1. Eight of 34 complete sessions]{\textbf{Centaur 70B in the risk task.} Sequential elicitation, fixed order, temperature 1. Eight of 34 complete sessions. The separate fit for session 12 uses recovered prices and is excluded from the summaries.}
  \label{fig:participants-risk-centaur-sequential-fixed-temperature-1}
\end{figure}
\clearpage

\begin{figure}[p]
  \centering
  \includegraphics[width=\textwidth,height=0.85\textheight,keepaspectratio]{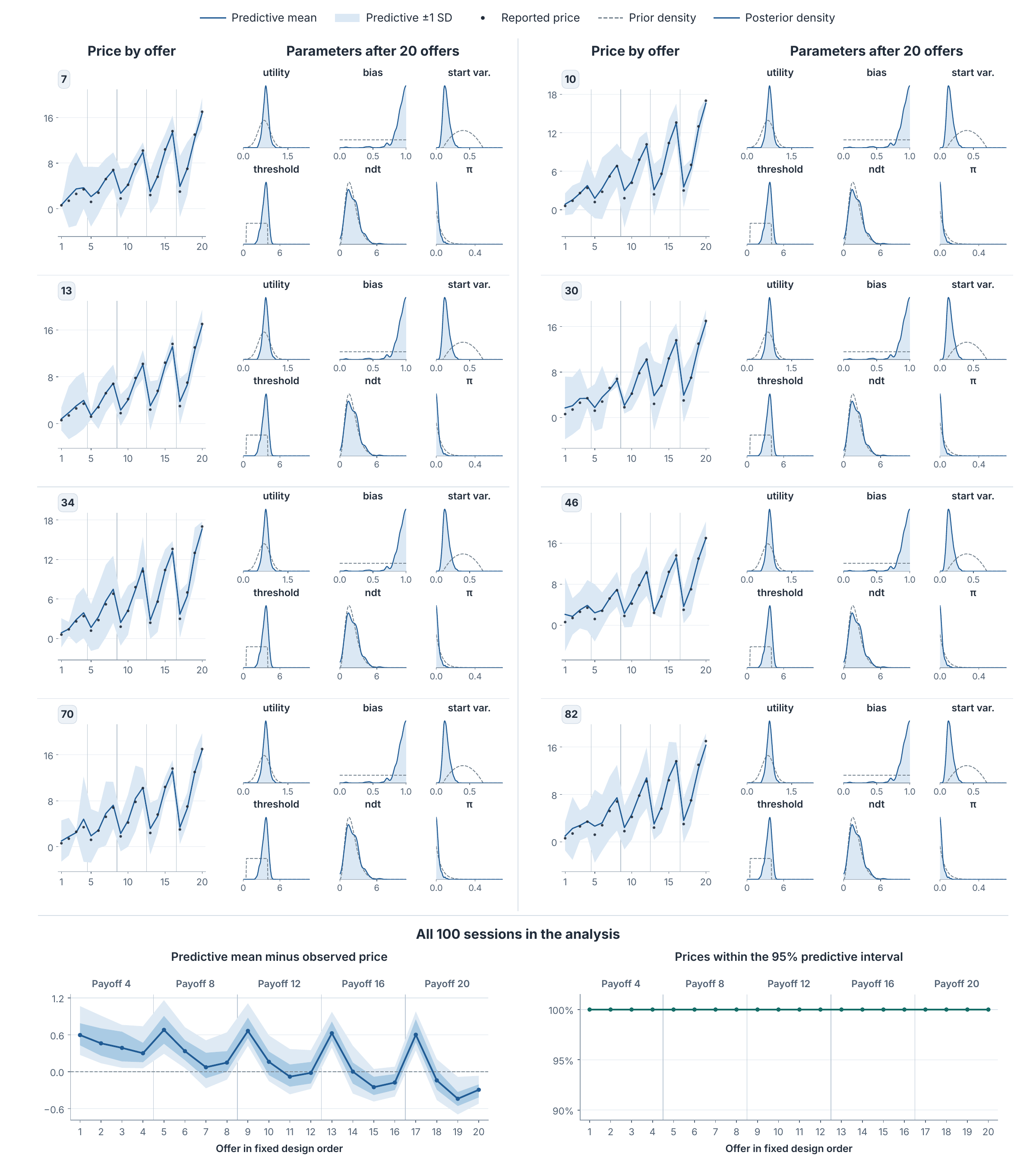}
  \caption[Centaur 70B in the risk task. Sequential elicitation, shuffled order, greedy decoding. Eight of 100 complete sessions]{\textbf{Centaur 70B in the risk task.} Sequential elicitation, shuffled order, greedy decoding. Eight of 100 complete sessions.}
  \label{fig:participants-risk-centaur-sequential-shuffled-greedy}
\end{figure}
\clearpage

\begin{figure}[p]
  \centering
  \includegraphics[width=\textwidth,height=0.85\textheight,keepaspectratio]{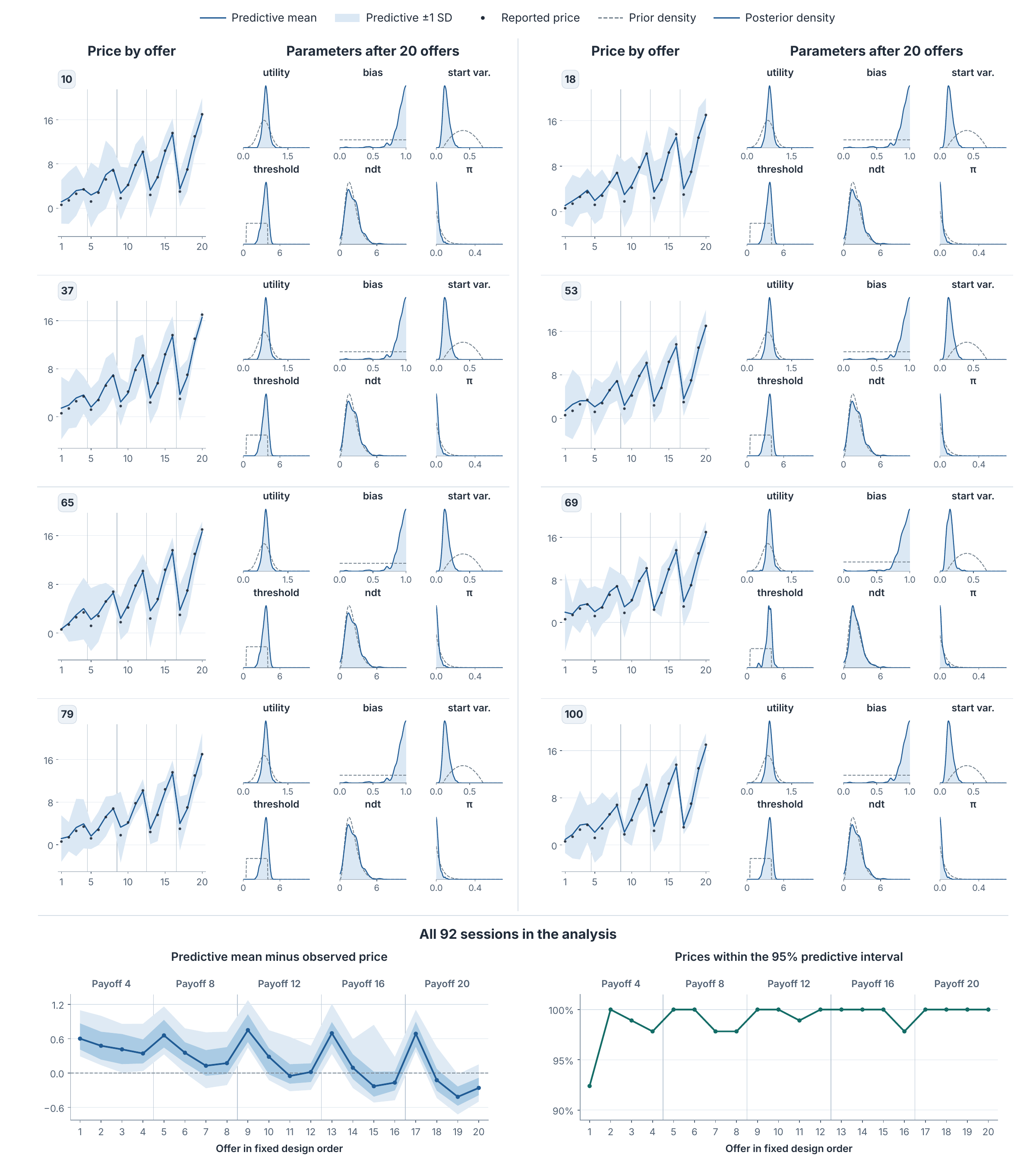}
  \caption[Centaur 70B in the risk task. Sequential elicitation, shuffled order, temperature 0.5. Eight of 92 complete sessions]{\textbf{Centaur 70B in the risk task.} Sequential elicitation, shuffled order, temperature 0.5. Eight of 92 complete sessions.}
  \label{fig:participants-risk-centaur-sequential-shuffled-temperature-0-5}
\end{figure}
\clearpage

\begin{figure}[p]
  \centering
  \includegraphics[width=\textwidth,height=0.85\textheight,keepaspectratio]{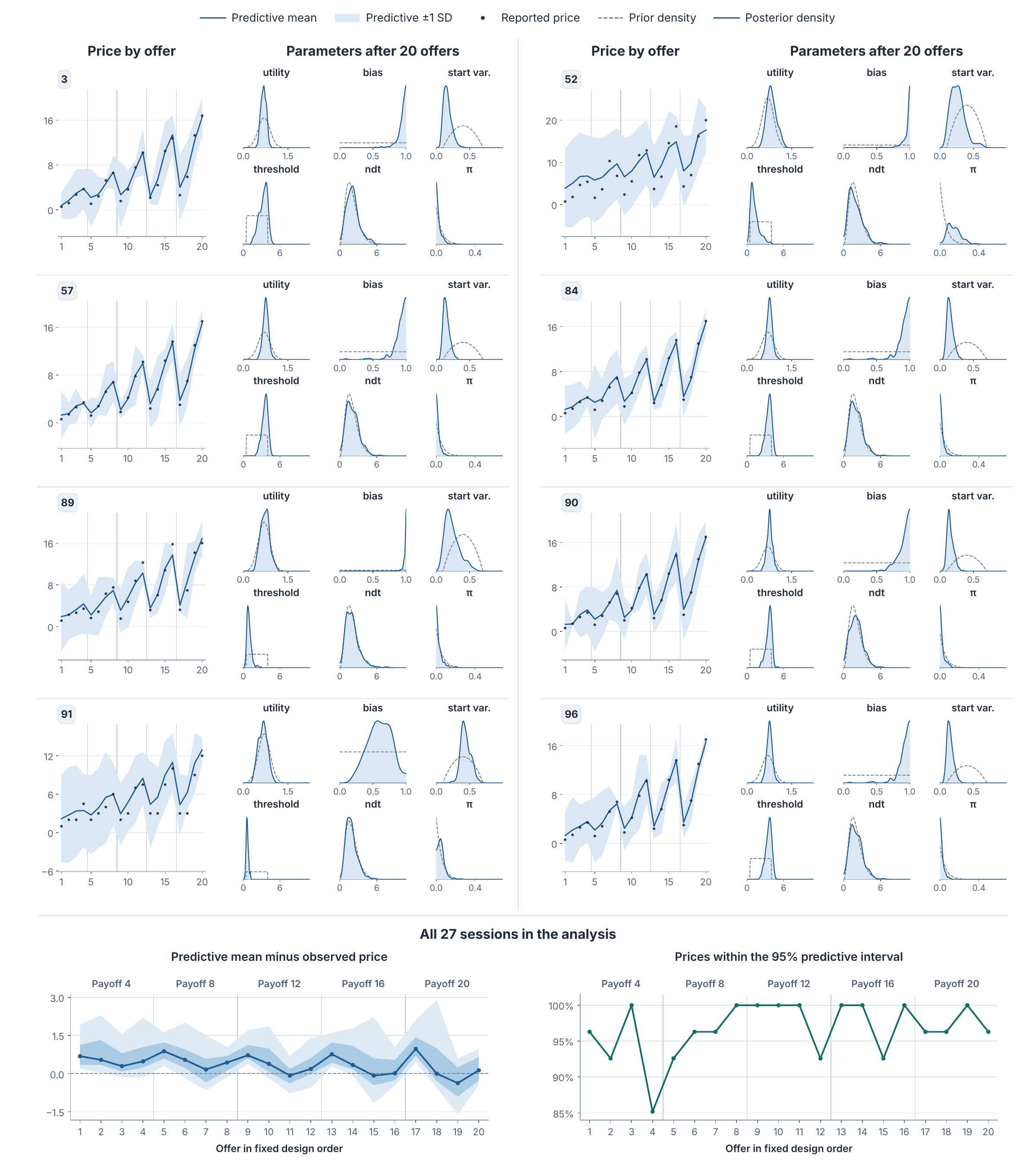}
  \caption[Centaur 70B in the risk task. Sequential elicitation, shuffled order, temperature 1. Eight of 27 complete sessions]{\textbf{Centaur 70B in the risk task.} Sequential elicitation, shuffled order, temperature 1. Eight of 27 complete sessions.}
  \label{fig:participants-risk-centaur-sequential-shuffled-temperature-1}
\end{figure}
\clearpage

\begin{figure}[p]
  \centering
  \includegraphics[width=\textwidth,height=0.81\textheight,keepaspectratio]{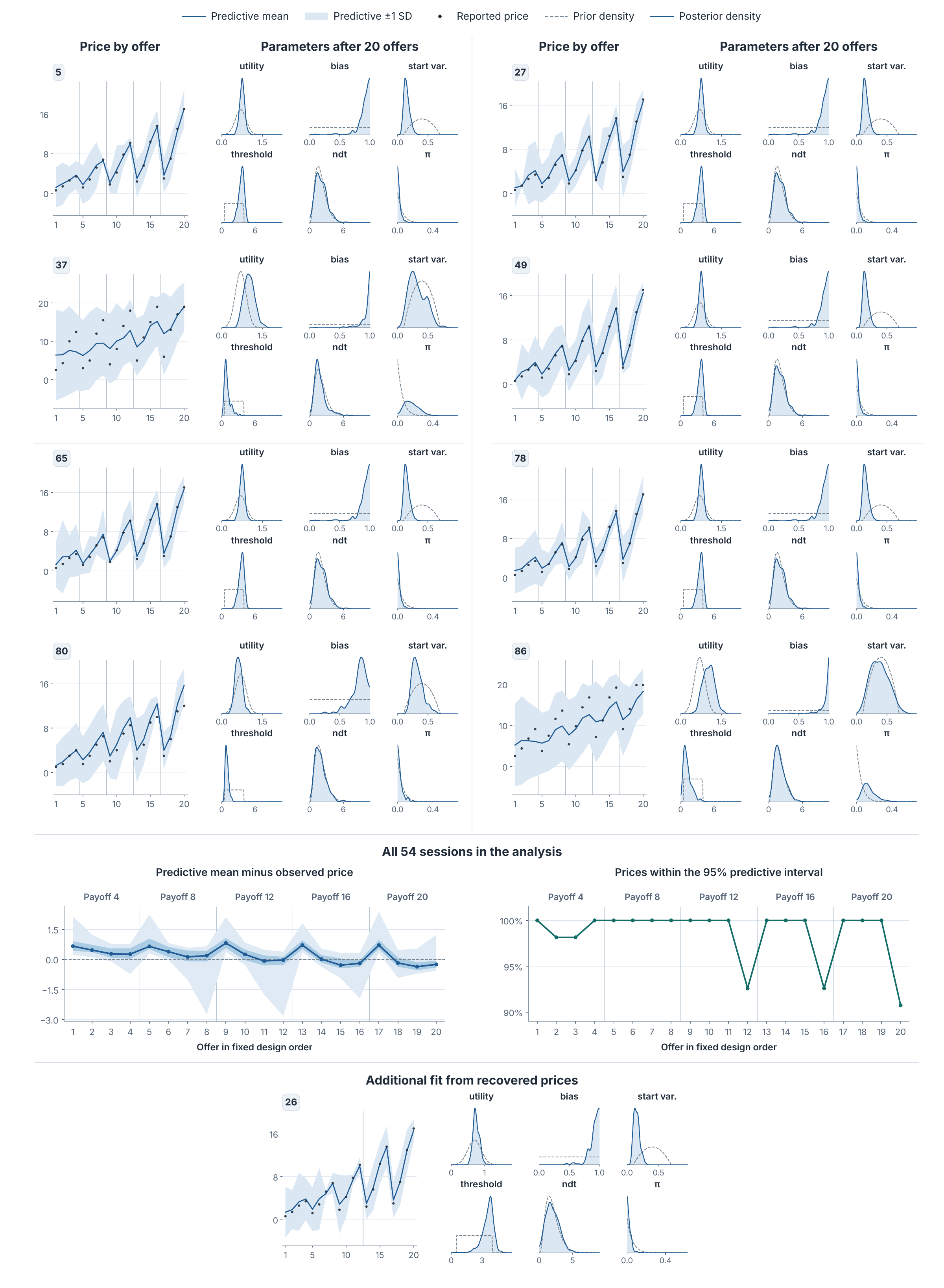}
  \caption[Centaur 70B in the risk task. Single-shot elicitation, fixed order, temperature 0.5. Eight of 54 complete sessions]{\textbf{Centaur 70B in the risk task.} Single-shot elicitation, fixed order, temperature 0.5. Eight of 54 complete sessions. The separate fit for session 26 uses recovered prices and is excluded from the summaries.}
  \label{fig:participants-risk-centaur-single-shot-fixed-temperature-0-5}
\end{figure}
\clearpage

\begin{figure}[p]
  \centering
  \includegraphics[width=\textwidth,height=0.81\textheight,keepaspectratio]{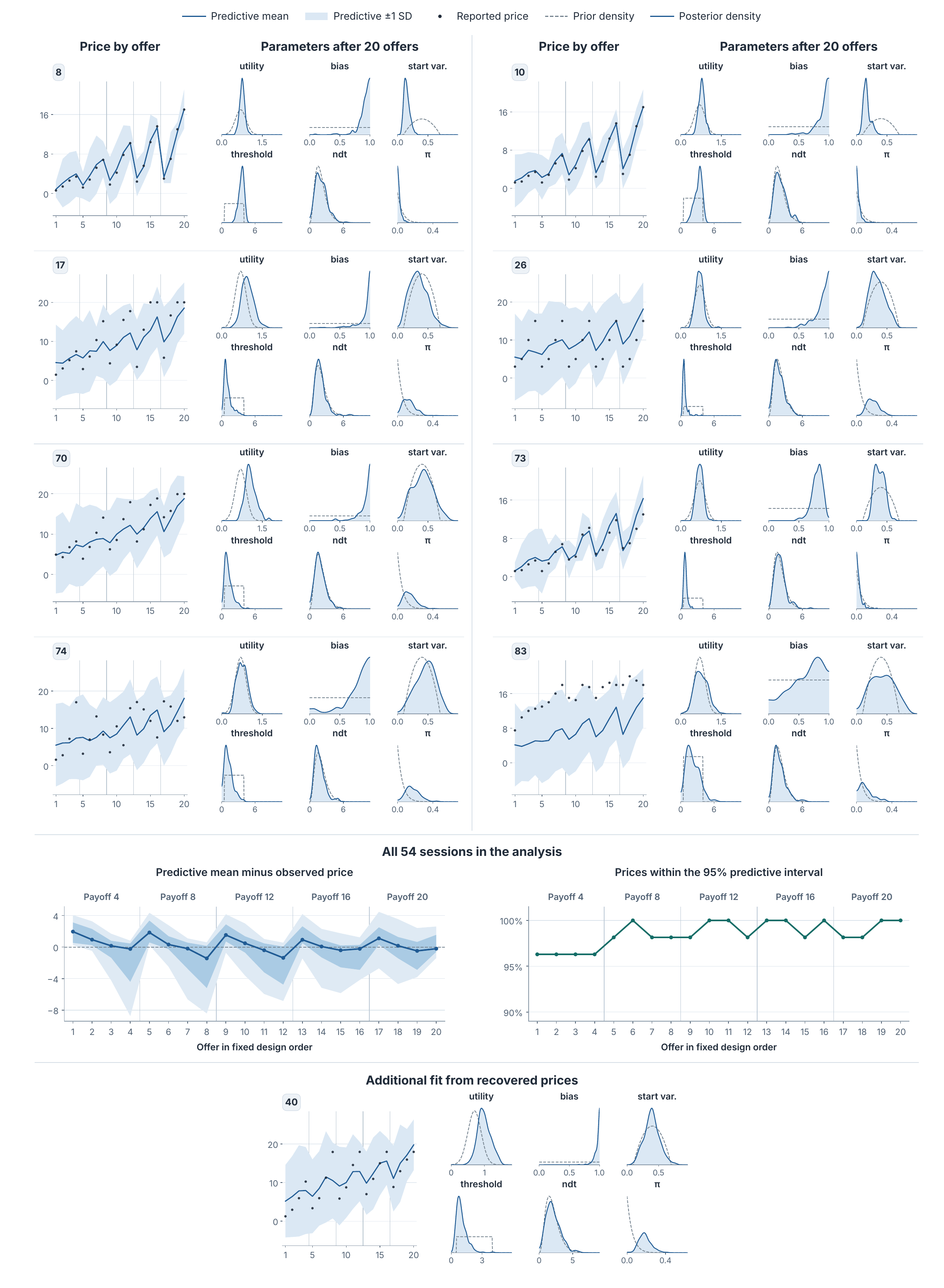}
  \caption[Centaur 70B in the risk task. Single-shot elicitation, fixed order, temperature 1. Eight of 54 complete sessions]{\textbf{Centaur 70B in the risk task.} Single-shot elicitation, fixed order, temperature 1. Eight of 54 complete sessions. The separate fit for session 40 uses recovered prices and is excluded from the summaries.}
  \label{fig:participants-risk-centaur-single-shot-fixed-temperature-1}
\end{figure}
\clearpage

\begin{figure}[p]
  \centering
  \includegraphics[width=\textwidth,height=0.85\textheight,keepaspectratio]{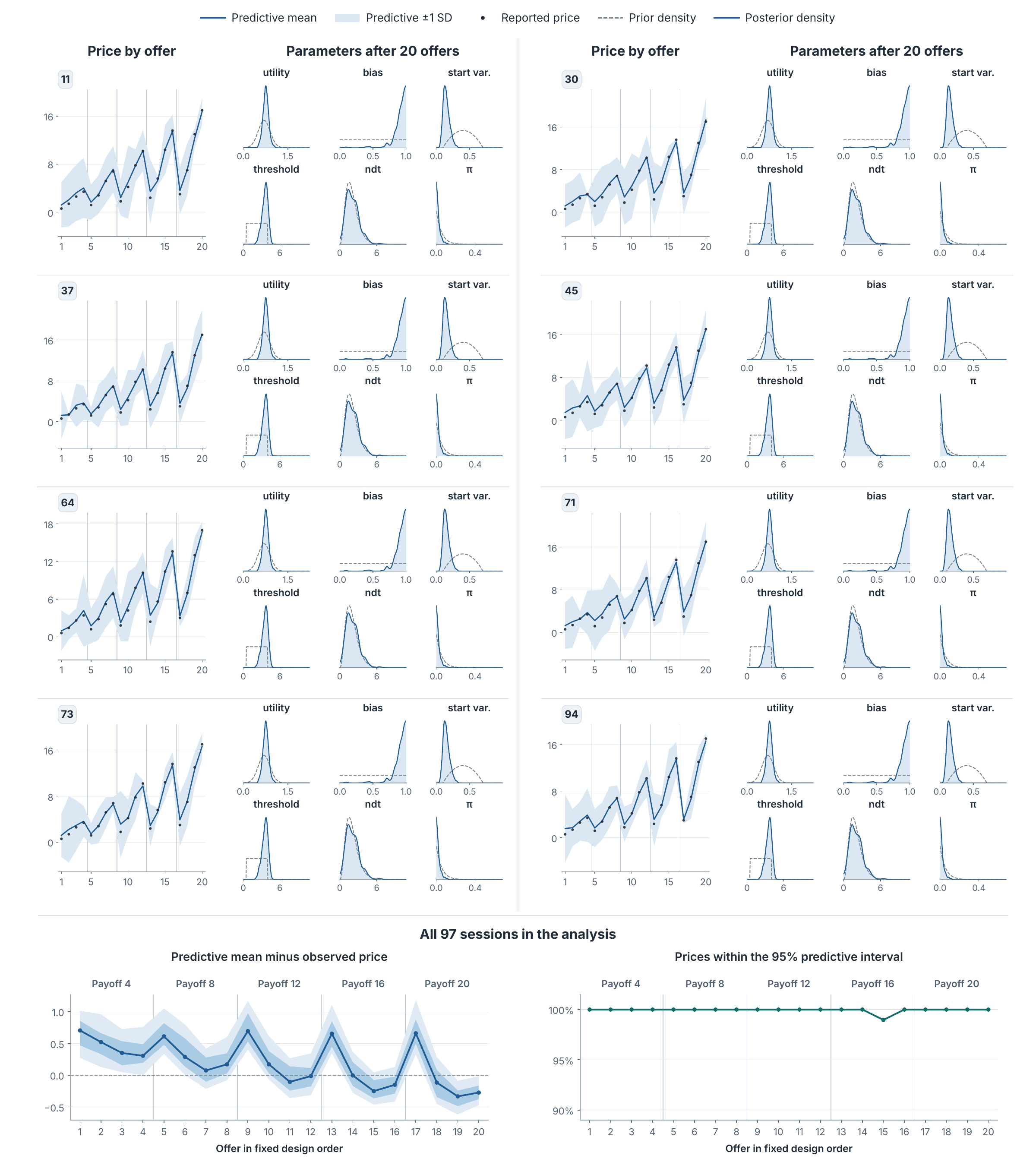}
  \caption[Centaur 70B in the risk task. Single-shot elicitation, shuffled order, greedy decoding. Eight of 97 complete sessions]{\textbf{Centaur 70B in the risk task.} Single-shot elicitation, shuffled order, greedy decoding. Eight of 97 complete sessions.}
  \label{fig:participants-risk-centaur-single-shot-shuffled-greedy}
\end{figure}
\clearpage

\begin{figure}[p]
  \centering
  \includegraphics[width=\textwidth,height=0.81\textheight,keepaspectratio]{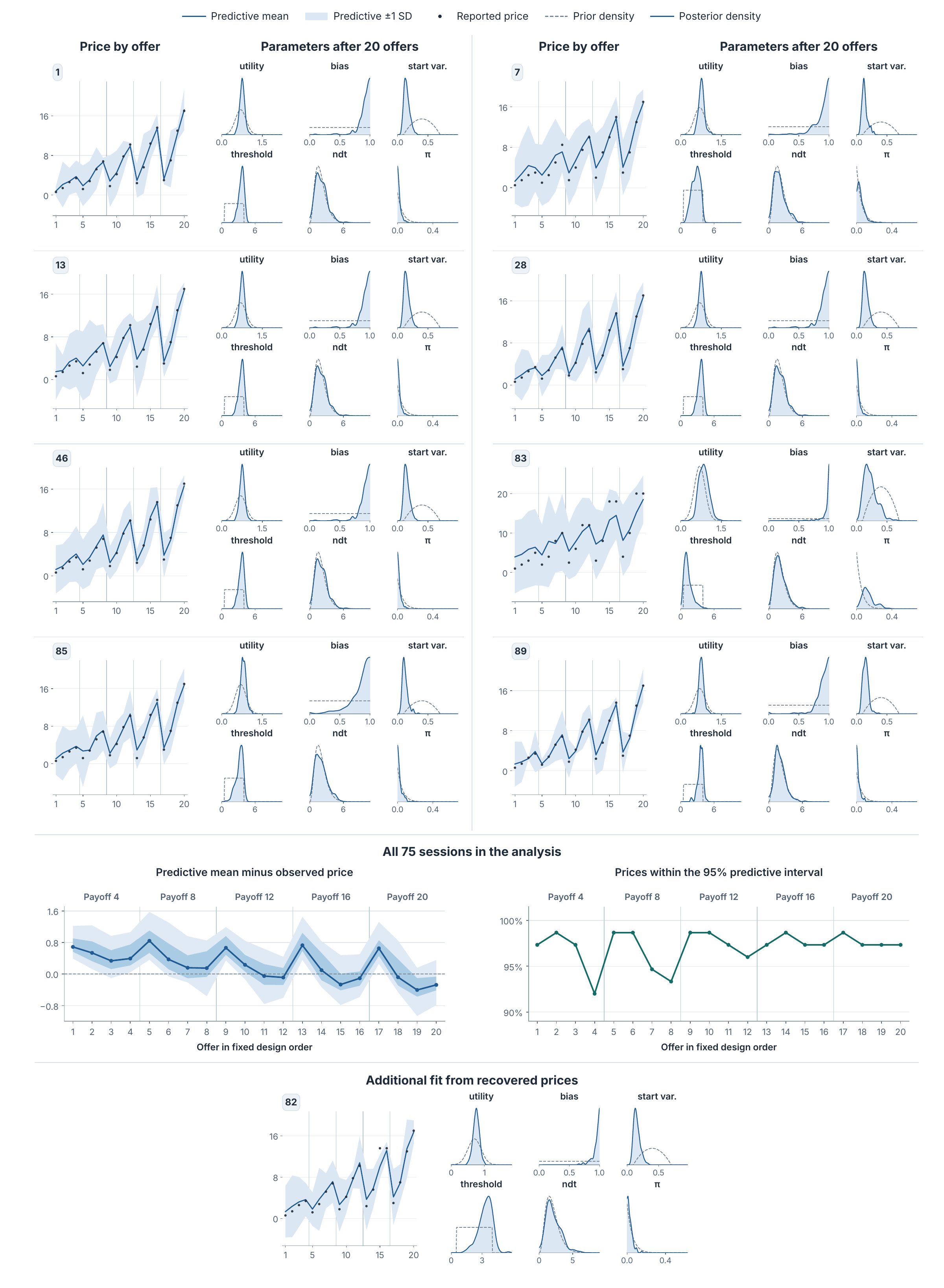}
  \caption[Centaur 70B in the risk task. Single-shot elicitation, shuffled order, temperature 0.5. Eight of 75 complete sessions]{\textbf{Centaur 70B in the risk task.} Single-shot elicitation, shuffled order, temperature 0.5. Eight of 75 complete sessions. The separate fit for session 82 uses recovered prices and is excluded from the summaries.}
  \label{fig:participants-risk-centaur-single-shot-shuffled-temperature-0-5}
\end{figure}
\clearpage

\begin{figure}[p]
  \centering
  \includegraphics[width=\textwidth,height=0.81\textheight,keepaspectratio]{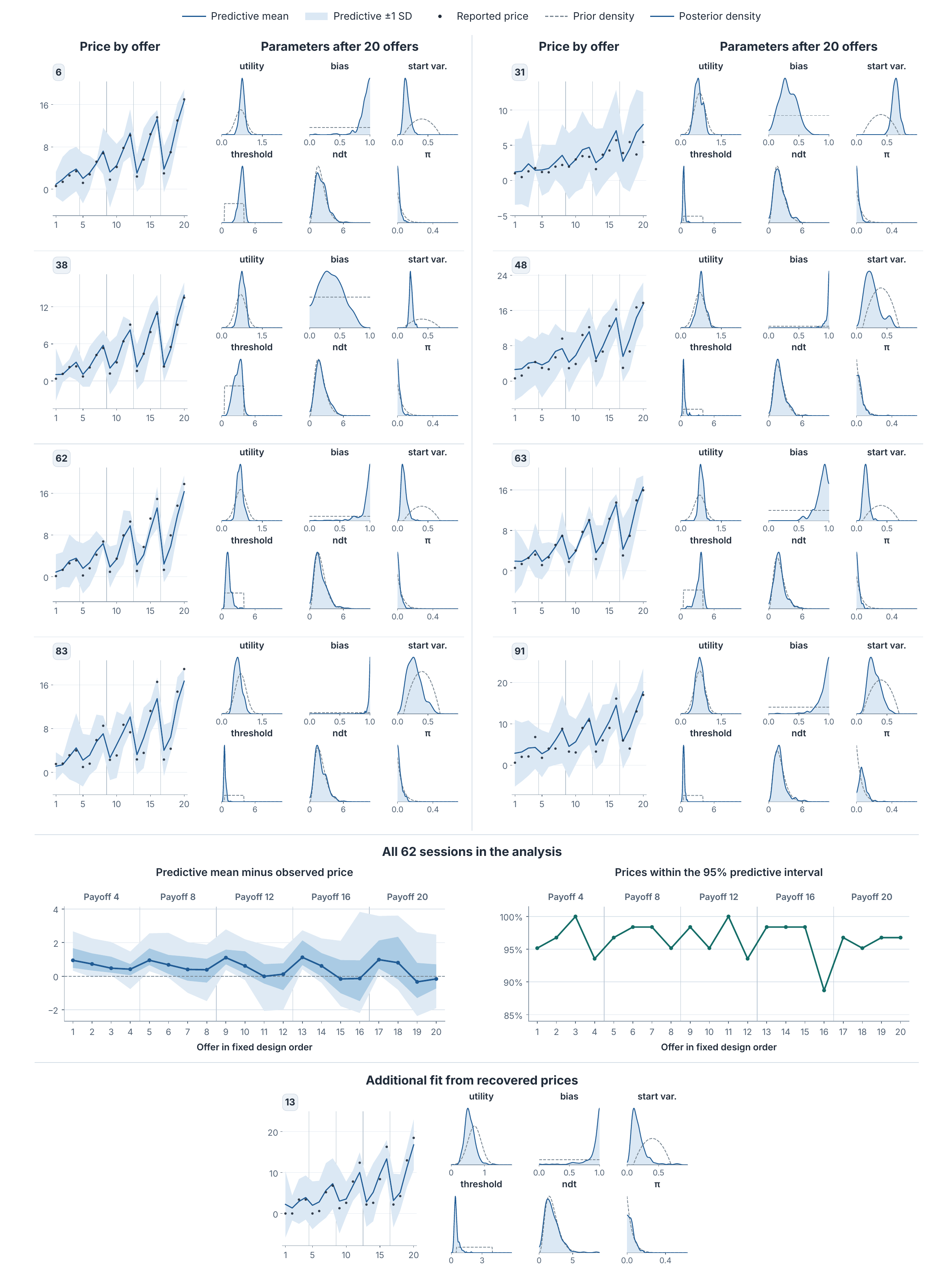}
  \caption[Centaur 70B in the risk task. Single-shot elicitation, shuffled order, temperature 1. Eight of 62 complete sessions]{\textbf{Centaur 70B in the risk task.} Single-shot elicitation, shuffled order, temperature 1. Eight of 62 complete sessions. The separate fit for session 13 uses recovered prices and is excluded from the summaries.}
  \label{fig:participants-risk-centaur-single-shot-shuffled-temperature-1}
\end{figure}
\clearpage

\begin{figure}[p]
  \centering
  \includegraphics[width=\textwidth,height=0.81\textheight,keepaspectratio]{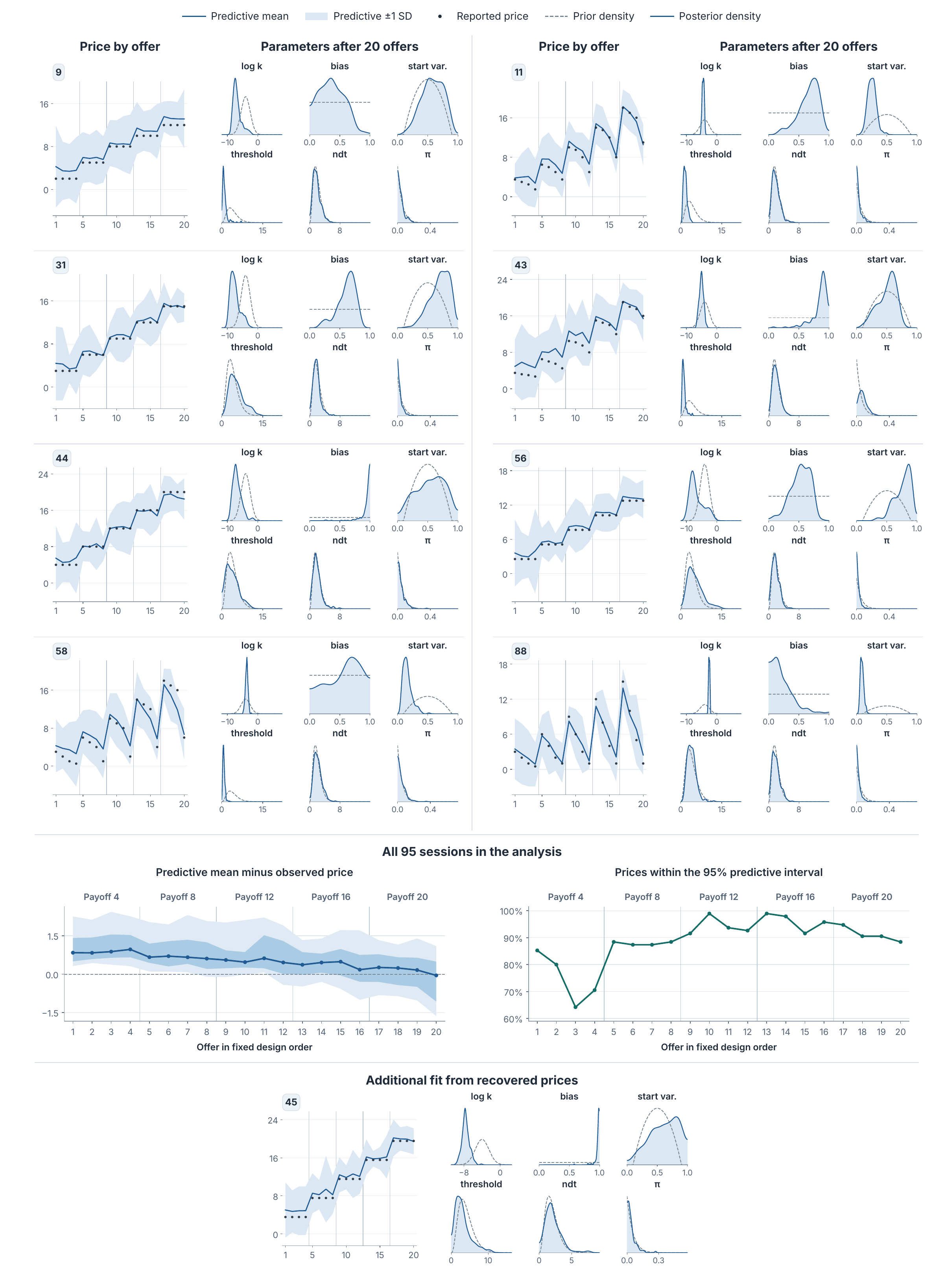}
  \caption[Centaur 70B in the delay task. Sequential elicitation, fixed order, temperature 0.5. Eight of 95 complete sessions]{\textbf{Centaur 70B in the delay task.} Sequential elicitation, fixed order, temperature 0.5. Eight of 95 complete sessions. The separate fit for session 45 uses recovered prices and is excluded from the summaries.}
  \label{fig:participants-delay-centaur-sequential-fixed-temperature-0-5}
\end{figure}
\clearpage

\begin{figure}[p]
  \centering
  \includegraphics[width=\textwidth,height=0.81\textheight,keepaspectratio]{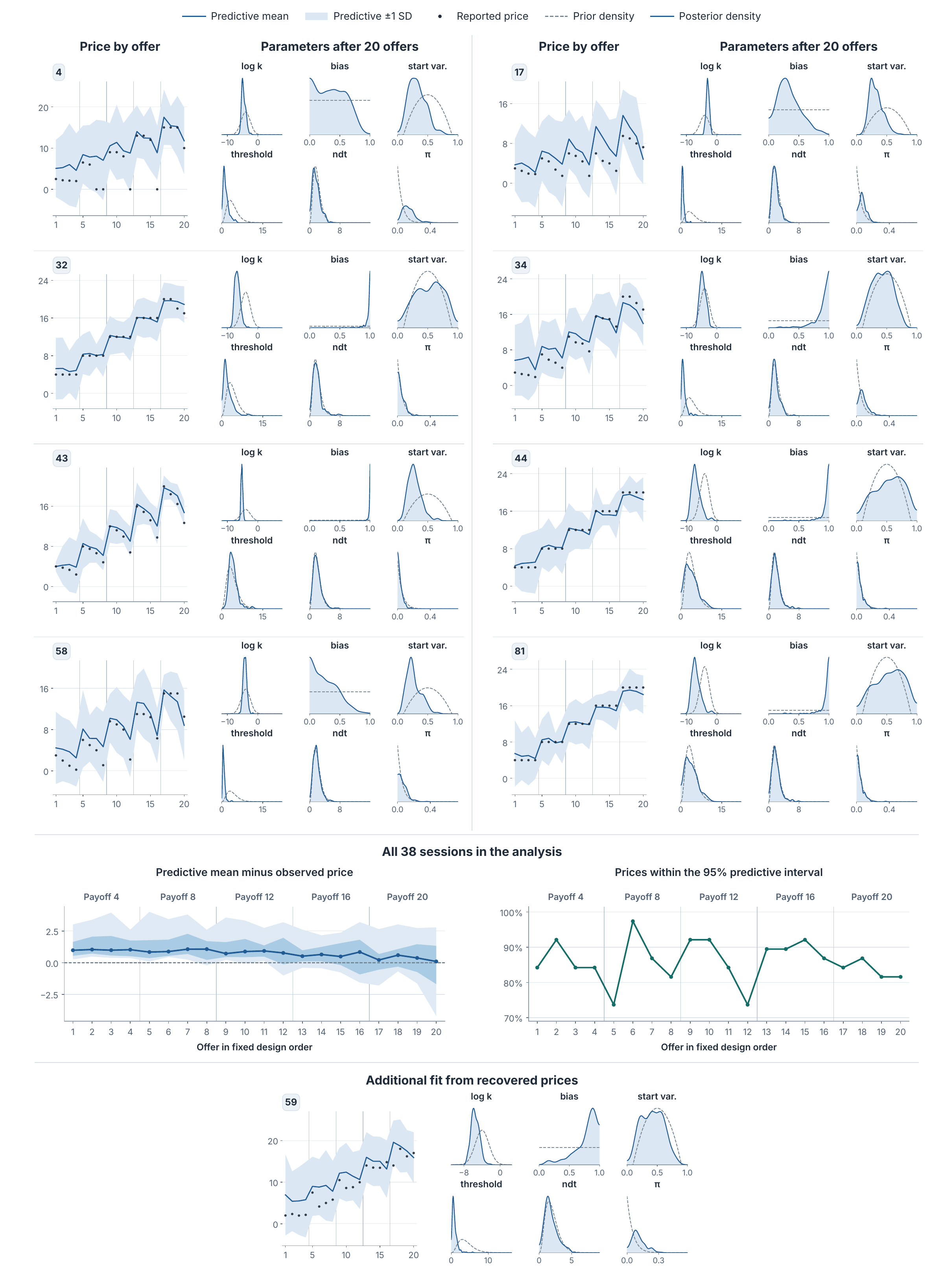}
  \caption[Centaur 70B in the delay task. Sequential elicitation, fixed order, temperature 1. Eight of 38 complete sessions]{\textbf{Centaur 70B in the delay task.} Sequential elicitation, fixed order, temperature 1. Eight of 38 complete sessions. The separate fit for session 59 uses recovered prices and is excluded from the summaries.}
  \label{fig:participants-delay-centaur-sequential-fixed-temperature-1}
\end{figure}
\clearpage

\begin{figure}[p]
  \centering
  \includegraphics[width=\textwidth,height=0.85\textheight,keepaspectratio]{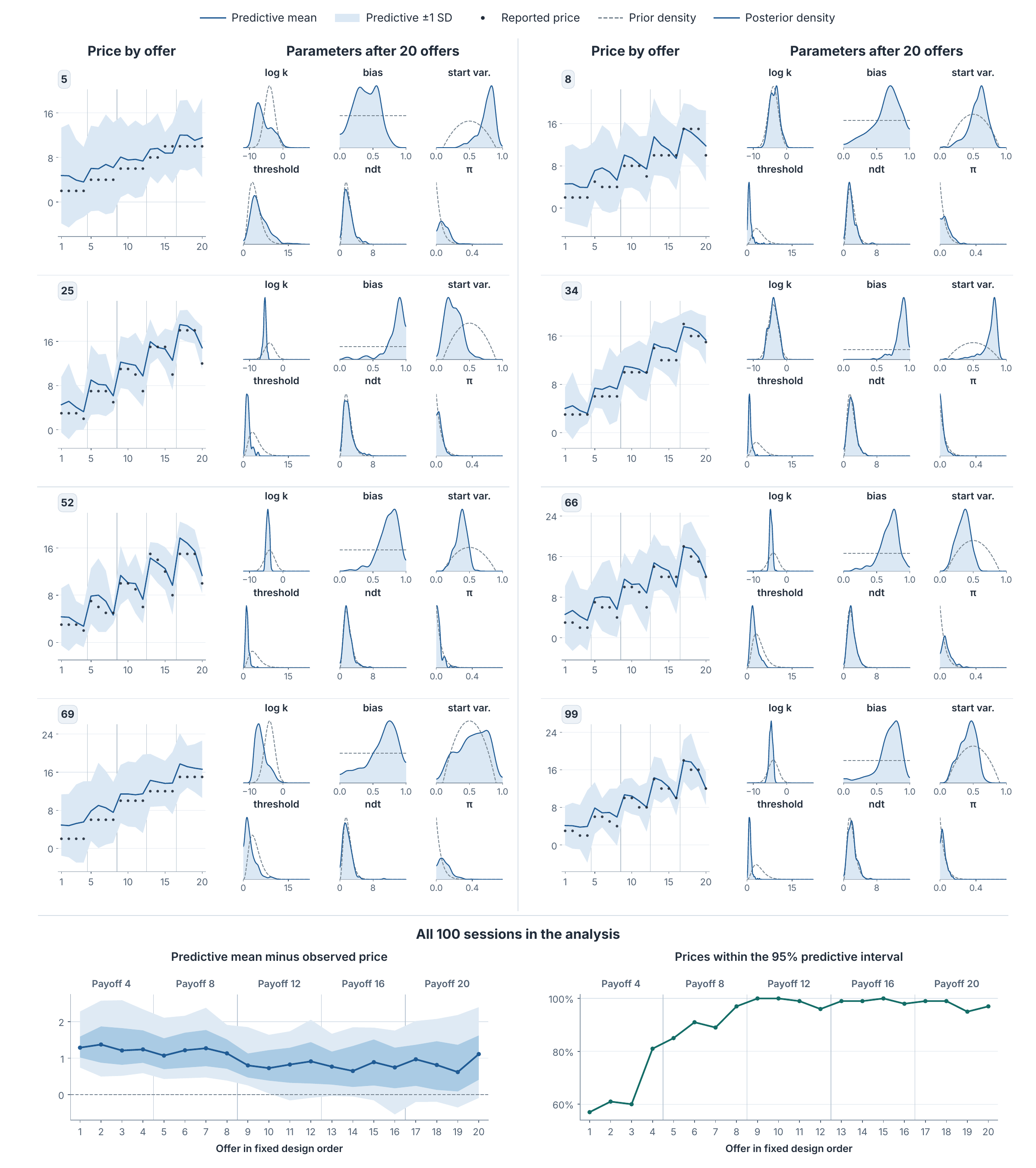}
  \caption[Centaur 70B in the delay task. Sequential elicitation, shuffled order, greedy decoding. Eight of 100 complete sessions]{\textbf{Centaur 70B in the delay task.} Sequential elicitation, shuffled order, greedy decoding. Eight of 100 complete sessions.}
  \label{fig:participants-delay-centaur-sequential-shuffled-greedy}
\end{figure}
\clearpage

\begin{figure}[p]
  \centering
  \includegraphics[width=\textwidth,height=0.81\textheight,keepaspectratio]{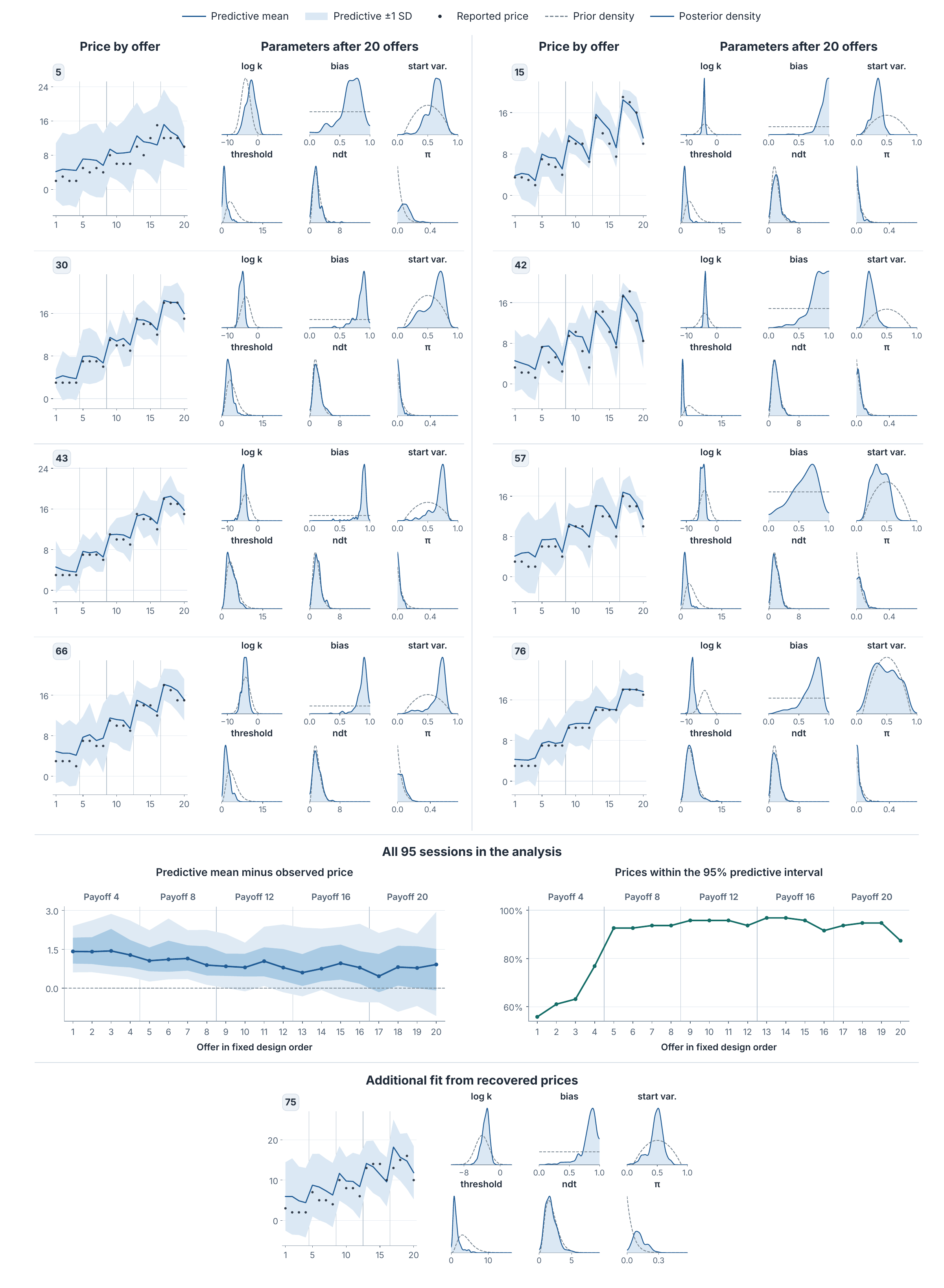}
  \caption[Centaur 70B in the delay task. Sequential elicitation, shuffled order, temperature 0.5. Eight of 95 complete sessions]{\textbf{Centaur 70B in the delay task.} Sequential elicitation, shuffled order, temperature 0.5. Eight of 95 complete sessions. The separate fit for session 75 uses recovered prices and is excluded from the summaries.}
  \label{fig:participants-delay-centaur-sequential-shuffled-temperature-0-5}
\end{figure}
\clearpage

\begin{figure}[p]
  \centering
  \includegraphics[width=\textwidth,height=0.81\textheight,keepaspectratio]{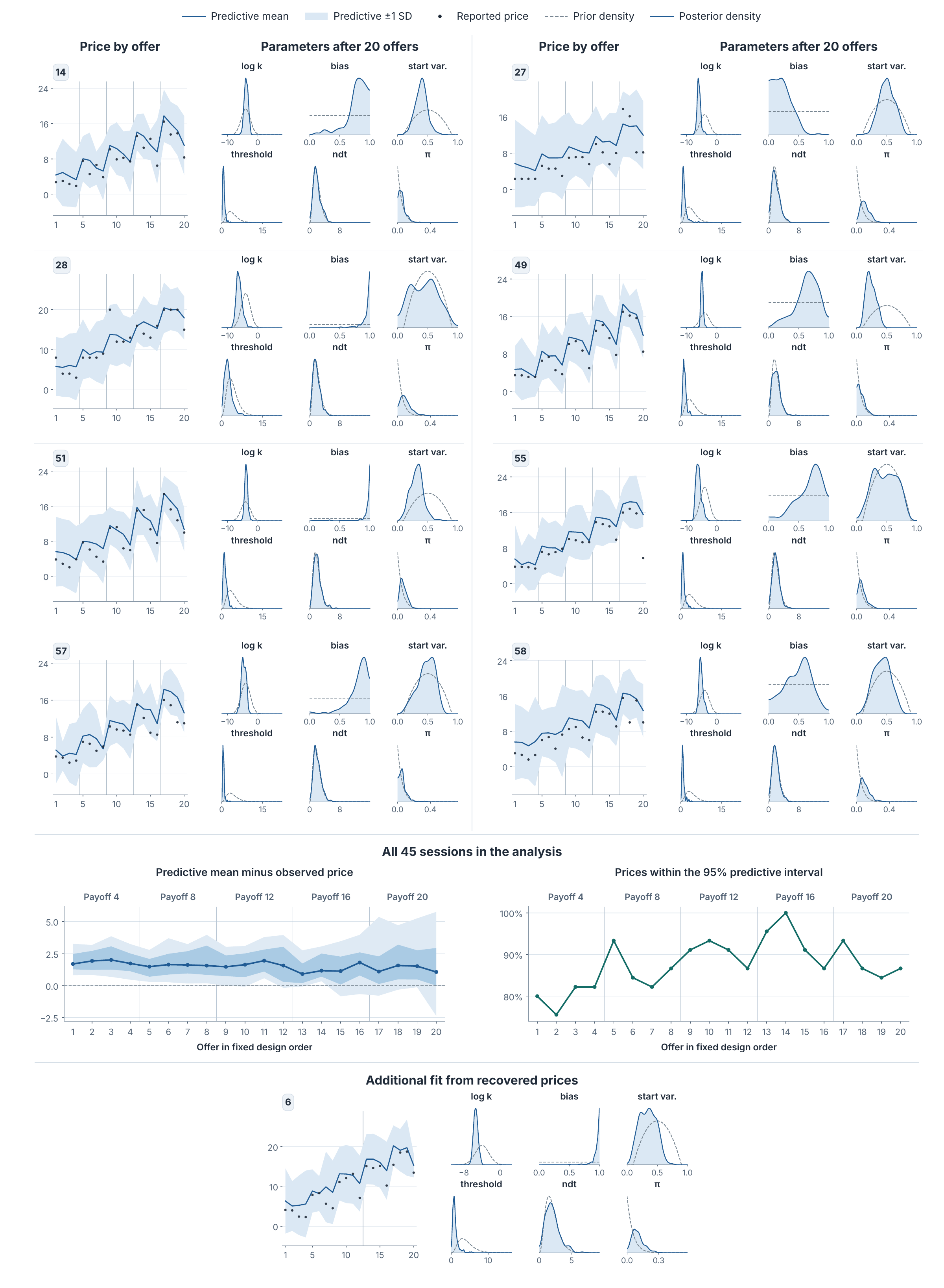}
  \caption[Centaur 70B in the delay task. Sequential elicitation, shuffled order, temperature 1. Eight of 45 complete sessions]{\textbf{Centaur 70B in the delay task.} Sequential elicitation, shuffled order, temperature 1. Eight of 45 complete sessions. The separate fit for session 6 uses recovered prices and is excluded from the summaries.}
  \label{fig:participants-delay-centaur-sequential-shuffled-temperature-1}
\end{figure}
\clearpage

\begin{figure}[p]
  \centering
  \includegraphics[width=\textwidth,height=0.81\textheight,keepaspectratio]{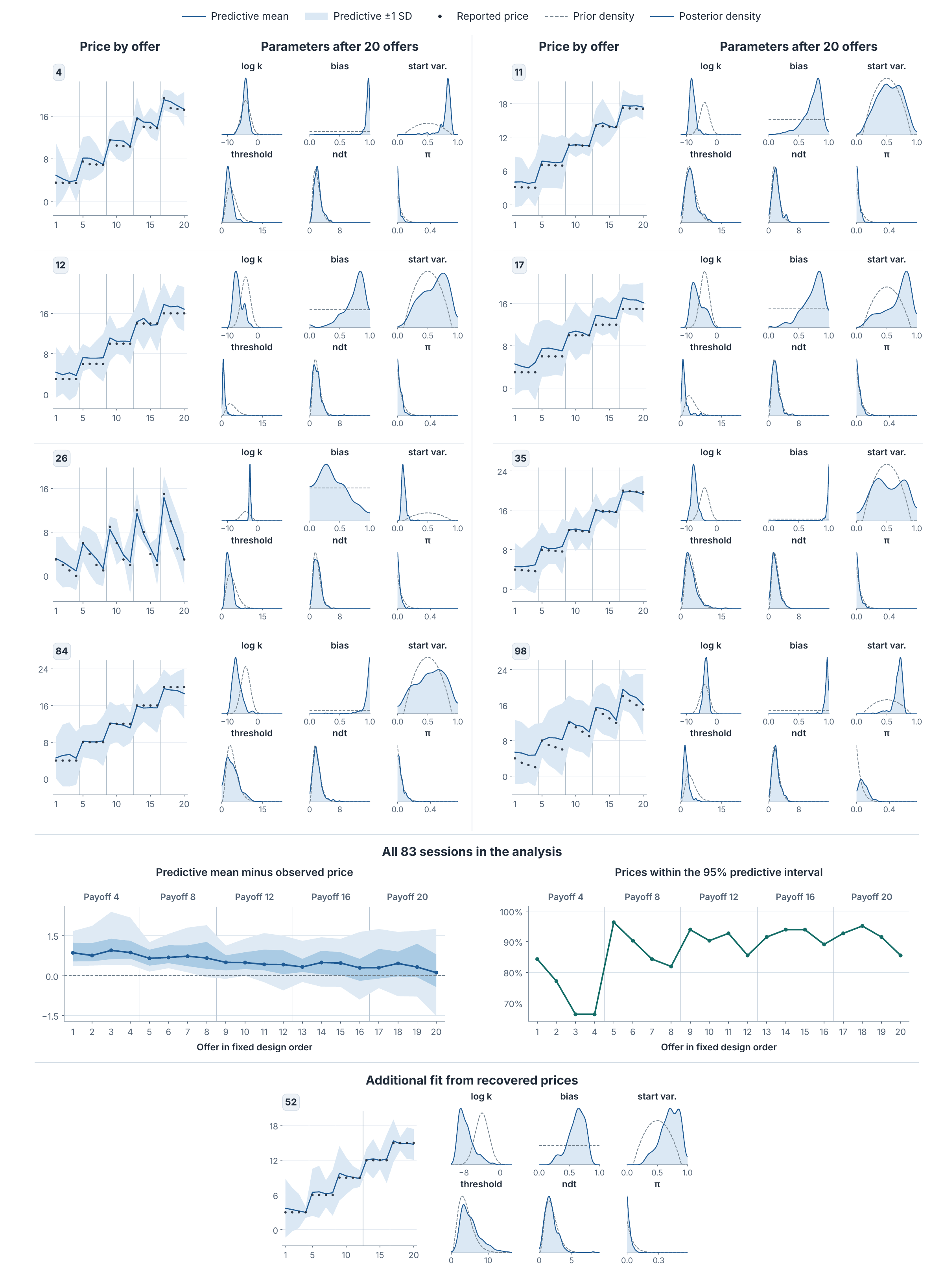}
  \caption[Centaur 70B in the delay task. Single-shot elicitation, fixed order, temperature 0.5. Eight of 83 complete sessions]{\textbf{Centaur 70B in the delay task.} Single-shot elicitation, fixed order, temperature 0.5. Eight of 83 complete sessions. The separate fit for session 52 uses recovered prices and is excluded from the summaries.}
  \label{fig:participants-delay-centaur-single-shot-fixed-temperature-0-5}
\end{figure}
\clearpage

\begin{figure}[p]
  \centering
  \includegraphics[width=\textwidth,height=0.81\textheight,keepaspectratio]{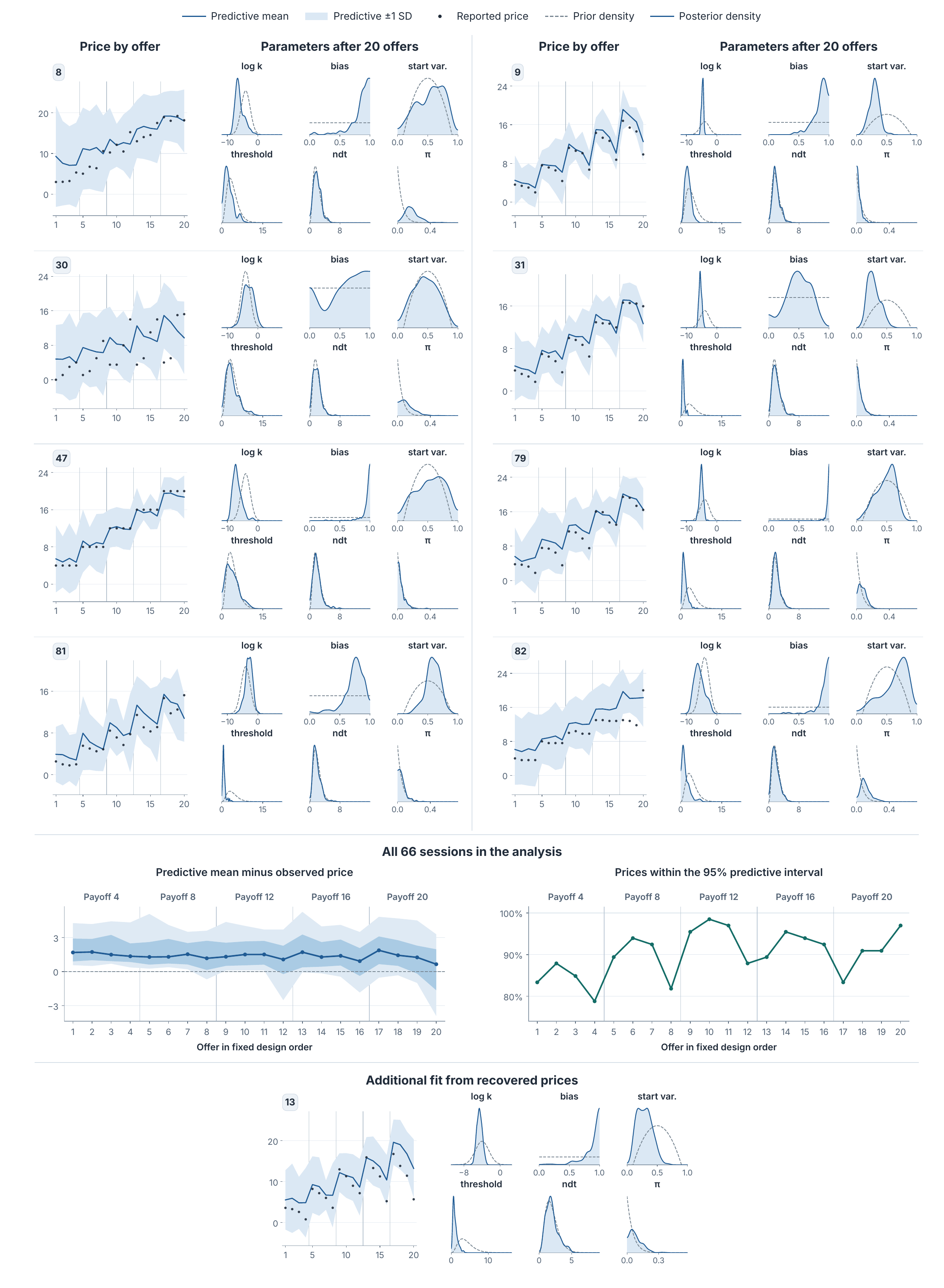}
  \caption[Centaur 70B in the delay task. Single-shot elicitation, fixed order, temperature 1. Eight of 66 complete sessions]{\textbf{Centaur 70B in the delay task.} Single-shot elicitation, fixed order, temperature 1. Eight of 66 complete sessions. The separate fit for session 13 uses recovered prices and is excluded from the summaries.}
  \label{fig:participants-delay-centaur-single-shot-fixed-temperature-1}
\end{figure}
\clearpage

\begin{figure}[p]
  \centering
  \includegraphics[width=\textwidth,height=0.85\textheight,keepaspectratio]{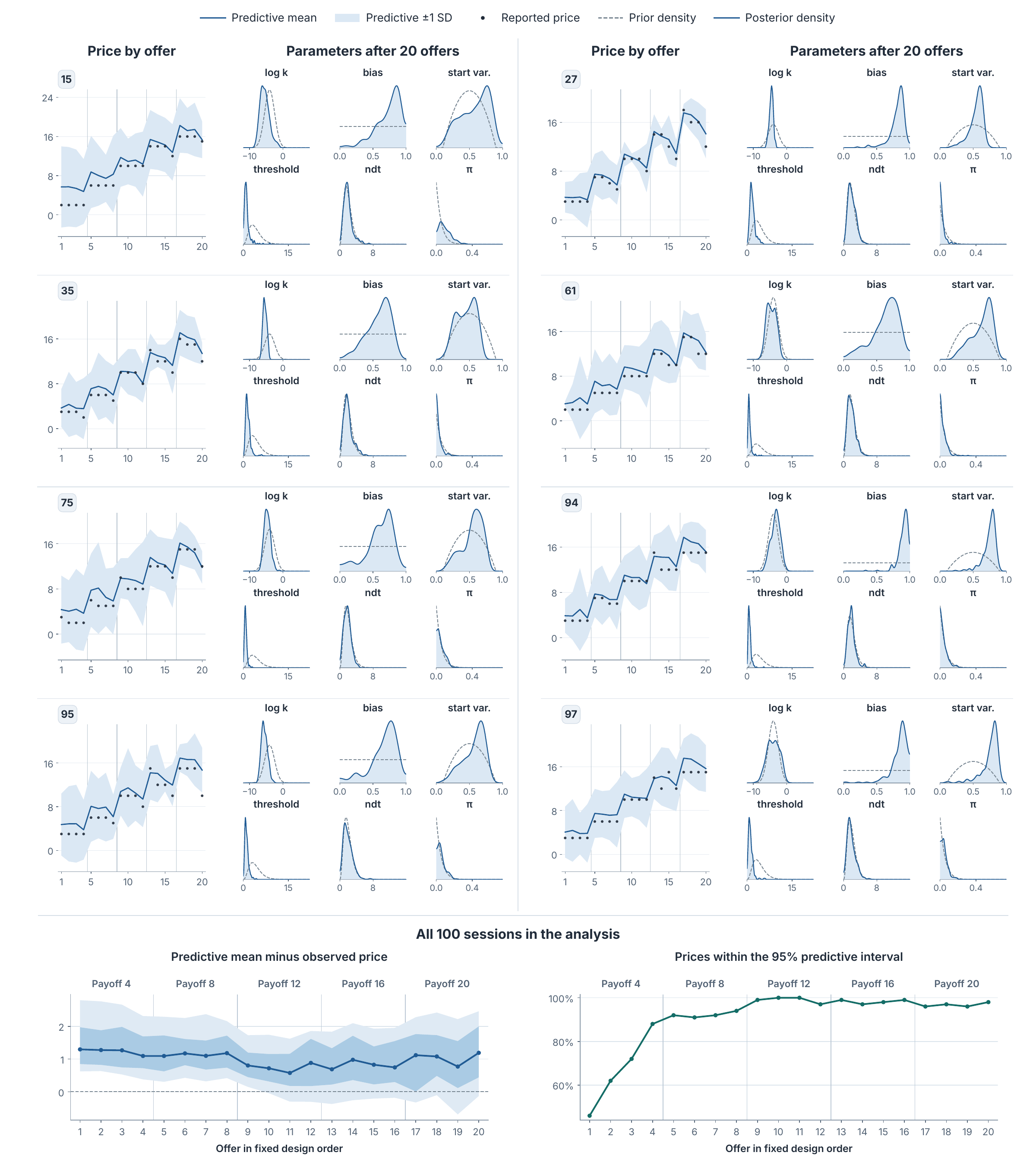}
  \caption[Centaur 70B in the delay task. Single-shot elicitation, shuffled order, greedy decoding. Eight of 100 complete sessions]{\textbf{Centaur 70B in the delay task.} Single-shot elicitation, shuffled order, greedy decoding. Eight of 100 complete sessions.}
  \label{fig:participants-delay-centaur-single-shot-shuffled-greedy}
\end{figure}
\clearpage

\begin{figure}[p]
  \centering
  \includegraphics[width=\textwidth,height=0.81\textheight,keepaspectratio]{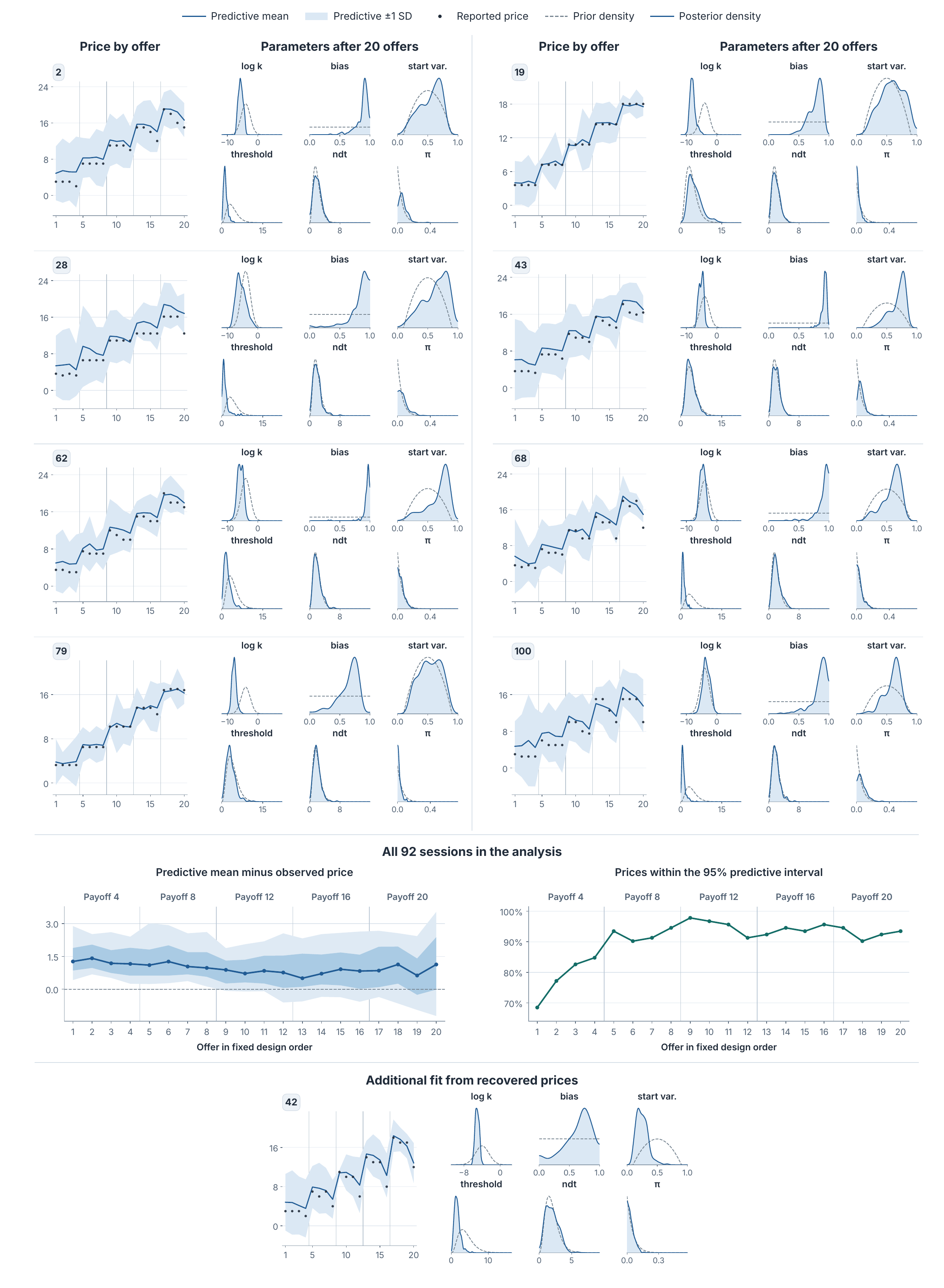}
  \caption[Centaur 70B in the delay task. Single-shot elicitation, shuffled order, temperature 0.5. Eight of 92 complete sessions]{\textbf{Centaur 70B in the delay task.} Single-shot elicitation, shuffled order, temperature 0.5. Eight of 92 complete sessions. The separate fit for session 42 uses recovered prices and is excluded from the summaries.}
  \label{fig:participants-delay-centaur-single-shot-shuffled-temperature-0-5}
\end{figure}
\clearpage

\begin{figure}[p]
  \centering
  \includegraphics[width=\textwidth,height=0.81\textheight,keepaspectratio]{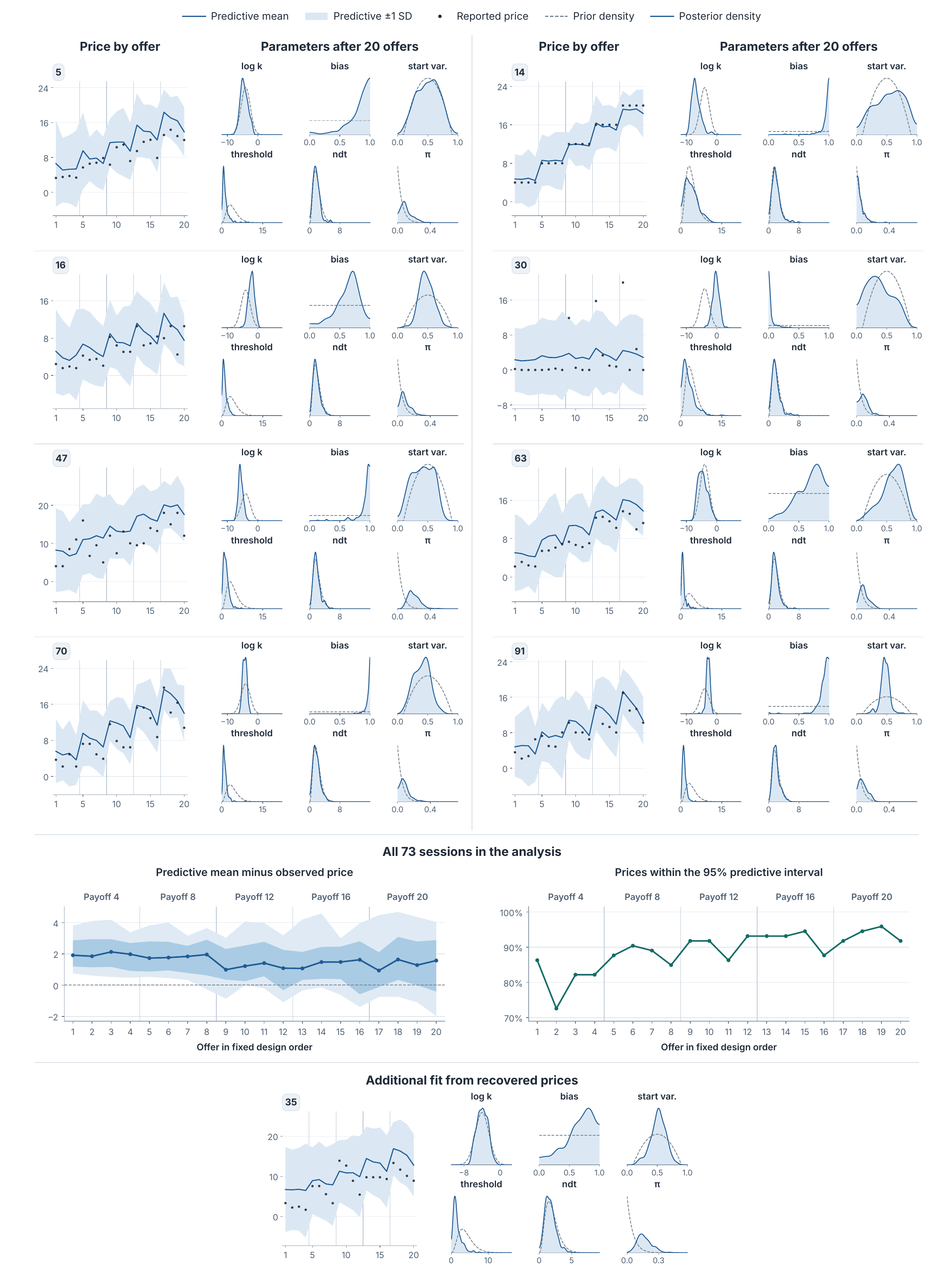}
  \caption[Centaur 70B in the delay task. Single-shot elicitation, shuffled order, temperature 1. Eight of 73 complete sessions]{\textbf{Centaur 70B in the delay task.} Single-shot elicitation, shuffled order, temperature 1. Eight of 73 complete sessions. The separate fit for session 35 uses recovered prices and is excluded from the summaries.}
  \label{fig:participants-delay-centaur-single-shot-shuffled-temperature-1}
\end{figure}
\clearpage

\begin{figure}[p]
  \pdfbookmark[3]{Prompted Sol sessions}{participantgroup4}
  \centering
  \includegraphics[width=\textwidth,height=0.81\textheight,keepaspectratio]{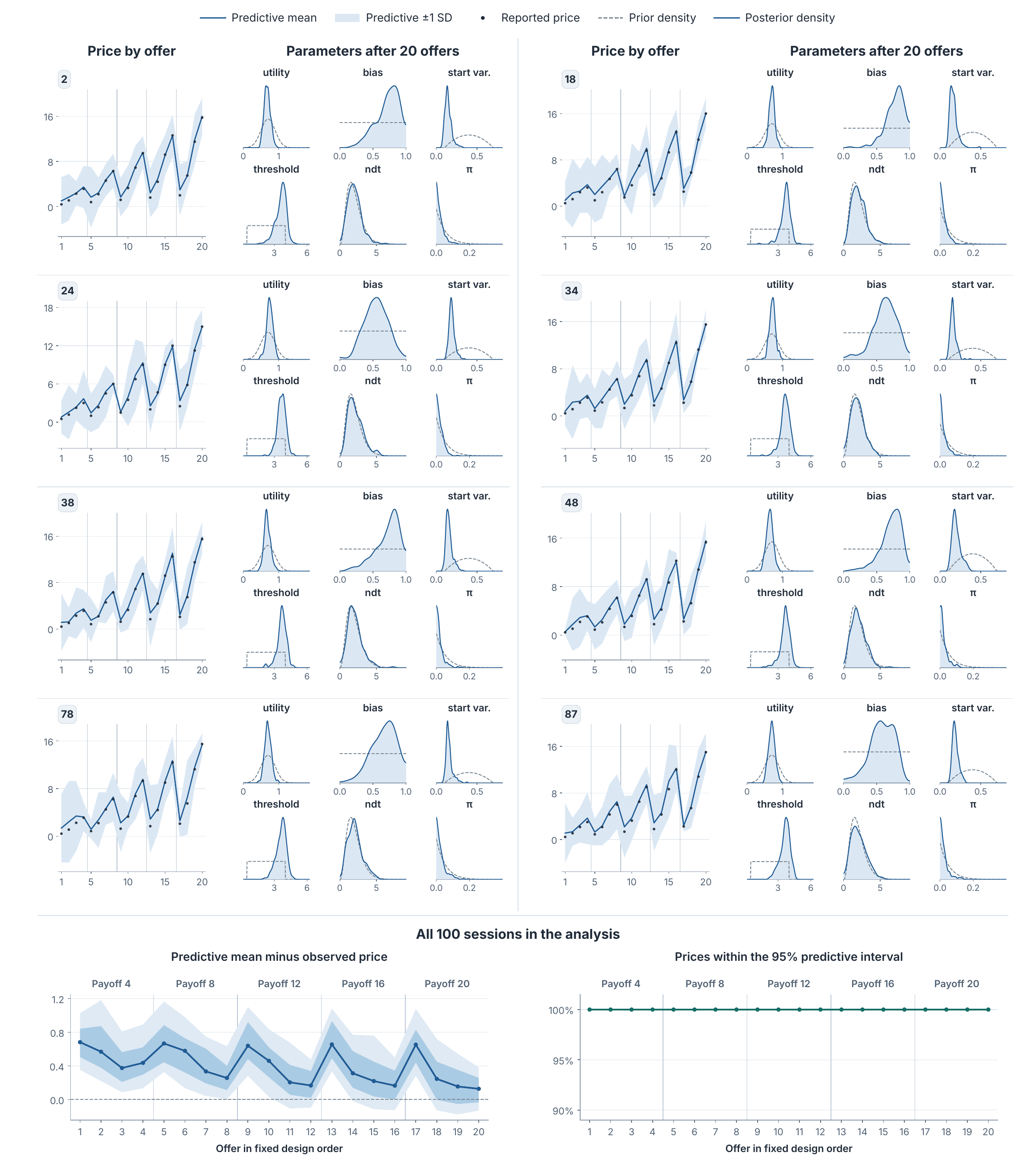}
  \caption[GPT-6.1 Sol in the risk task. ``Like human'' prompt, eight of 100 sessions]{\textbf{GPT-6.1 Sol in the risk task.} ``Like human'' prompt, eight of 100 sessions. Sol received the offers one at a time in shuffled order with low reasoning effort. The lower plots summarize all 100 sessions for the indicated prompt.}
  \label{fig:participants-risk-sol-like-human}
\end{figure}
\clearpage

\begin{figure}[p]
  \centering
  \includegraphics[width=\textwidth,height=0.85\textheight,keepaspectratio]{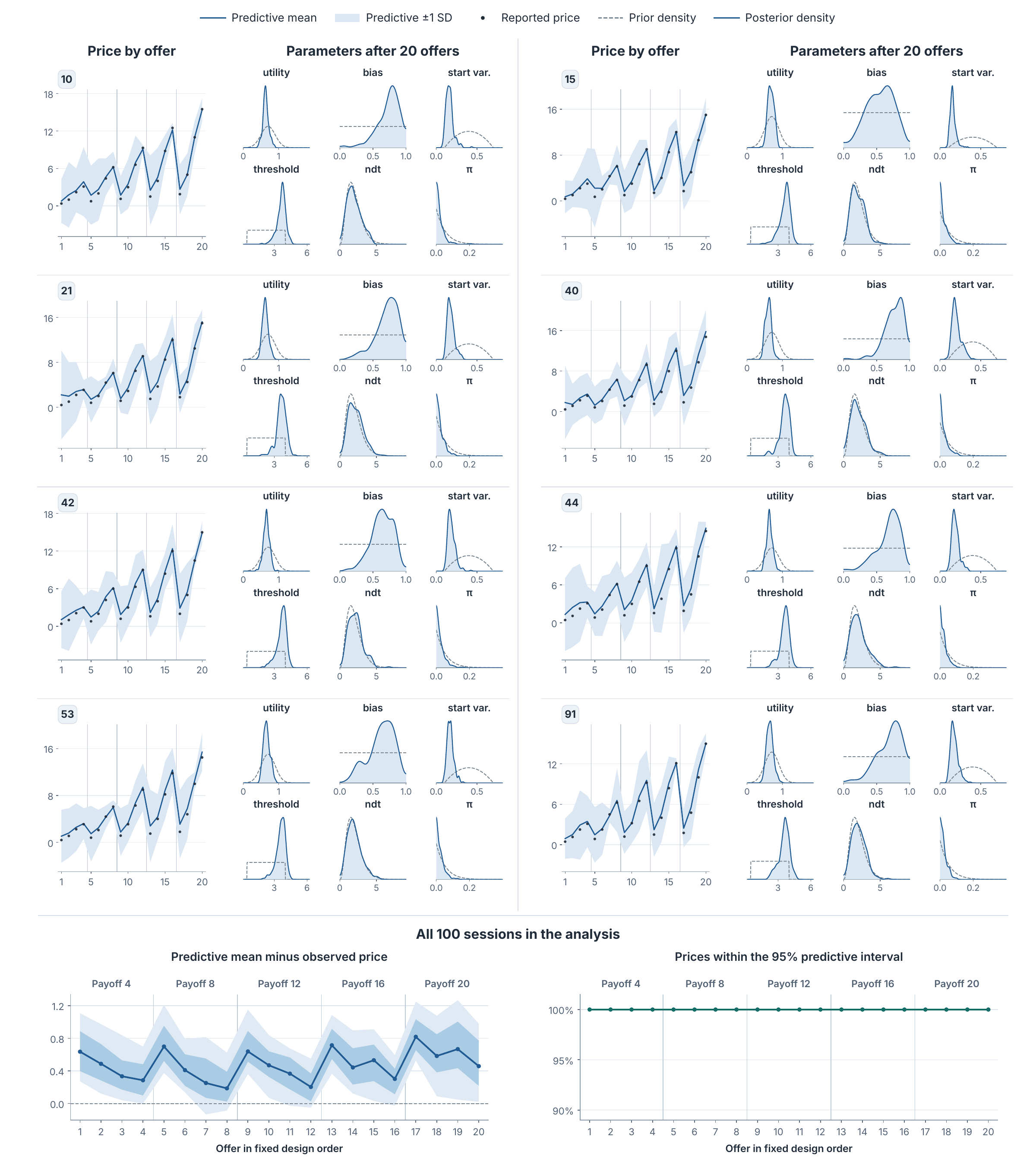}
  \caption[GPT-6.1 Sol in the risk task. ``Risk-averse'' prompt, eight of 100 sessions]{\textbf{GPT-6.1 Sol in the risk task.} ``Risk-averse'' prompt, eight of 100 sessions.}
  \label{fig:participants-risk-sol-profile-riskaverse}
\end{figure}
\clearpage

\begin{figure}[p]
  \centering
  \includegraphics[width=\textwidth,height=0.85\textheight,keepaspectratio]{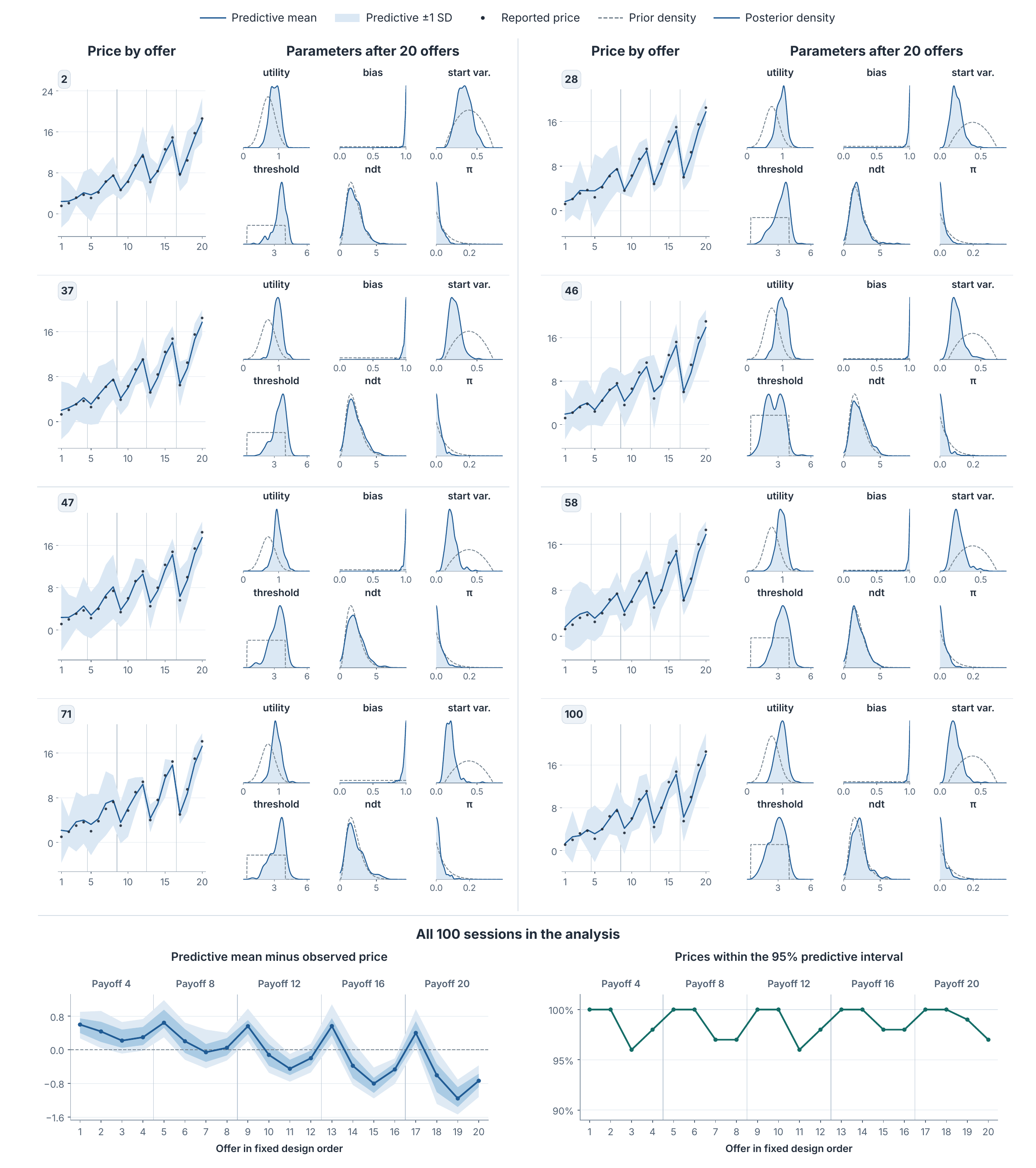}
  \caption[GPT-6.1 Sol in the risk task. ``Risk-seeking'' prompt, eight of 100 sessions]{\textbf{GPT-6.1 Sol in the risk task.} ``Risk-seeking'' prompt, eight of 100 sessions.}
  \label{fig:participants-risk-sol-profile-riskseeking}
\end{figure}
\clearpage

\begin{figure}[p]
  \centering
  \includegraphics[width=\textwidth,height=0.85\textheight,keepaspectratio]{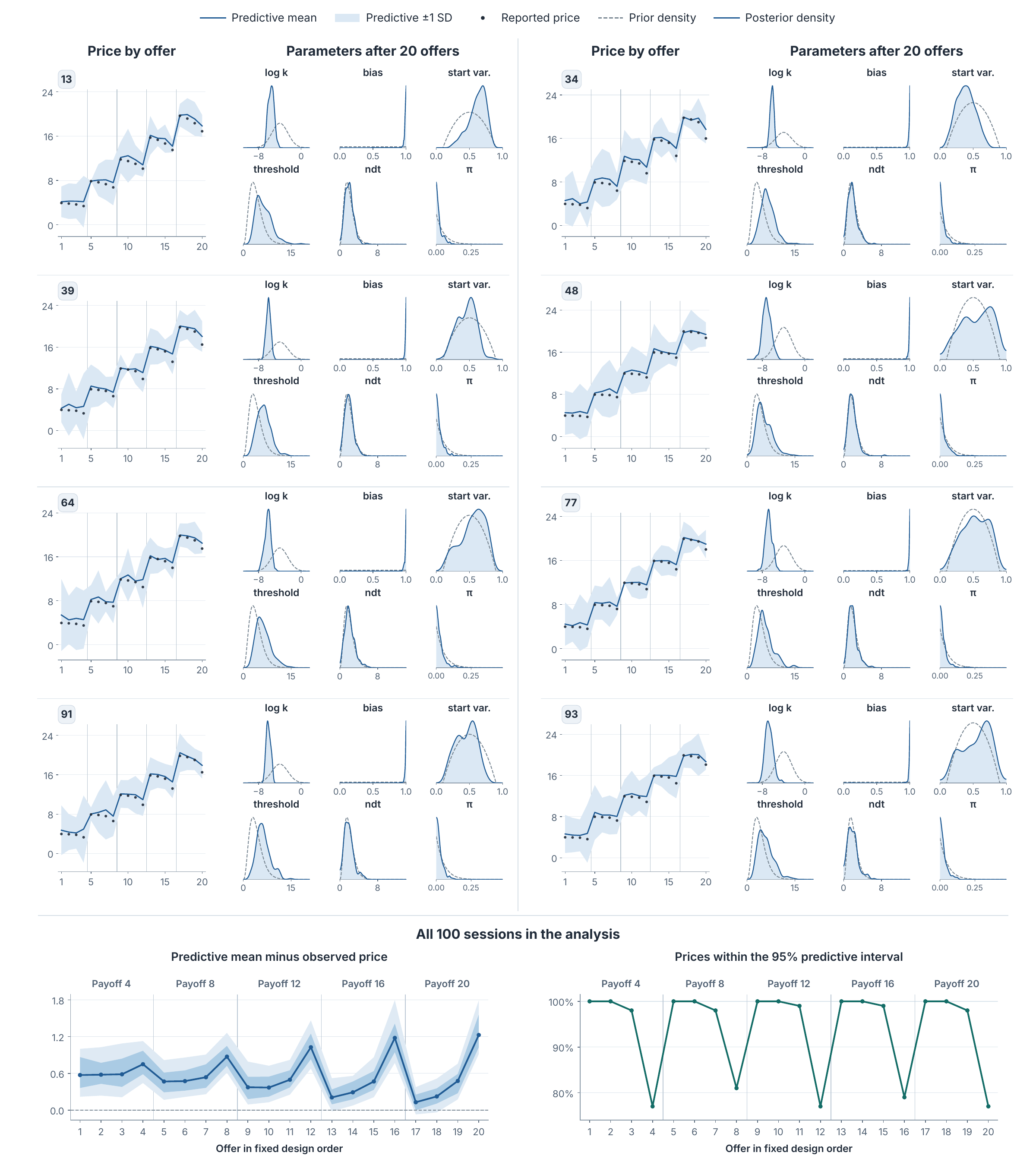}
  \caption[GPT-6.1 Sol in the delay task. ``Like human'' prompt, eight of 100 sessions]{\textbf{GPT-6.1 Sol in the delay task.} ``Like human'' prompt, eight of 100 sessions.}
  \label{fig:participants-delay-sol-like-human}
\end{figure}
\clearpage

\begin{figure}[p]
  \centering
  \includegraphics[width=\textwidth,height=0.85\textheight,keepaspectratio]{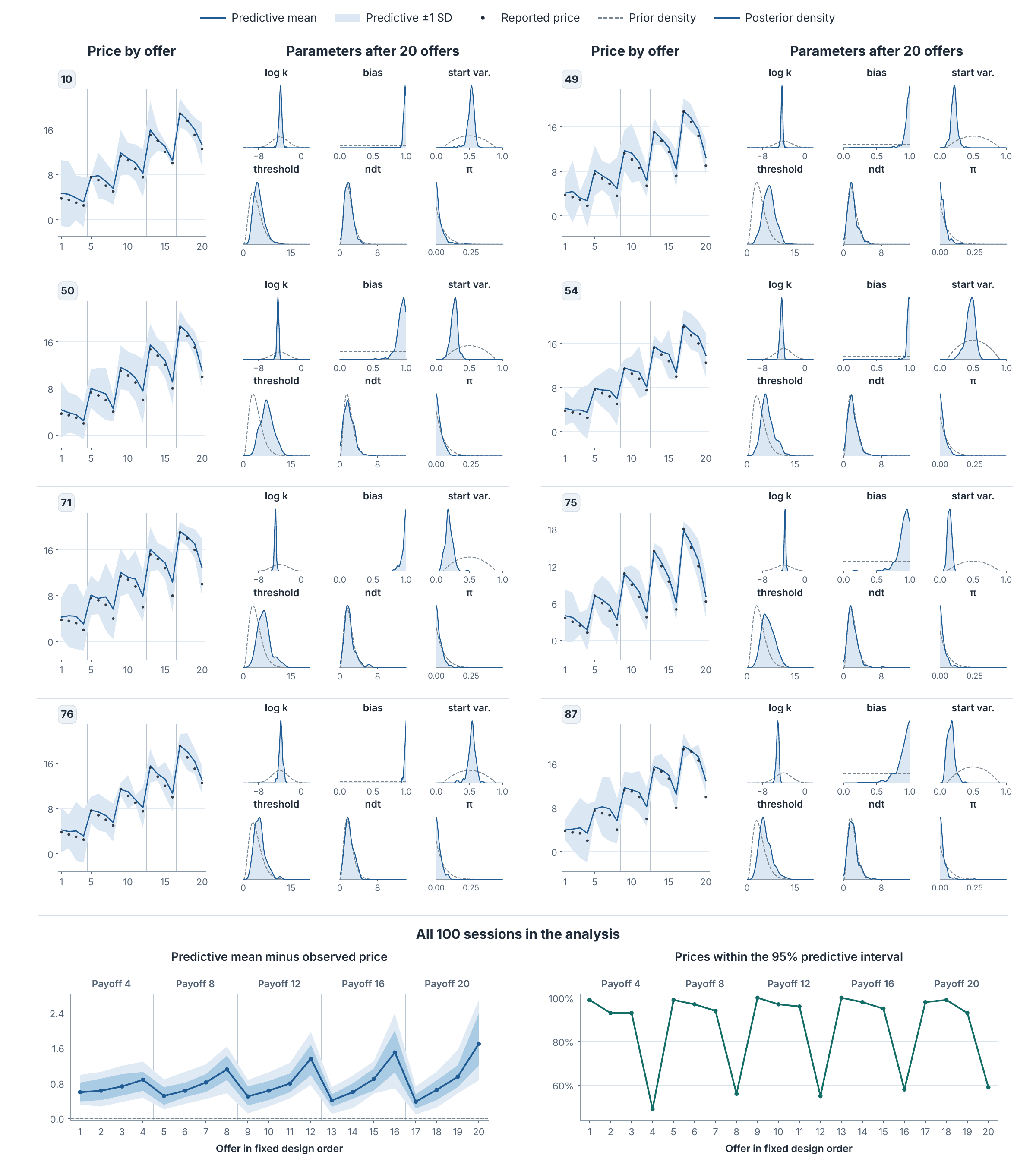}
  \caption[GPT-6.1 Sol in the delay task. ``Impatient'' prompt, eight of 100 sessions]{\textbf{GPT-6.1 Sol in the delay task.} ``Impatient'' prompt, eight of 100 sessions.}
  \label{fig:participants-delay-sol-profile-impatient}
\end{figure}
\clearpage

\begin{figure}[p]
  \centering
  \includegraphics[width=\textwidth,height=0.85\textheight,keepaspectratio]{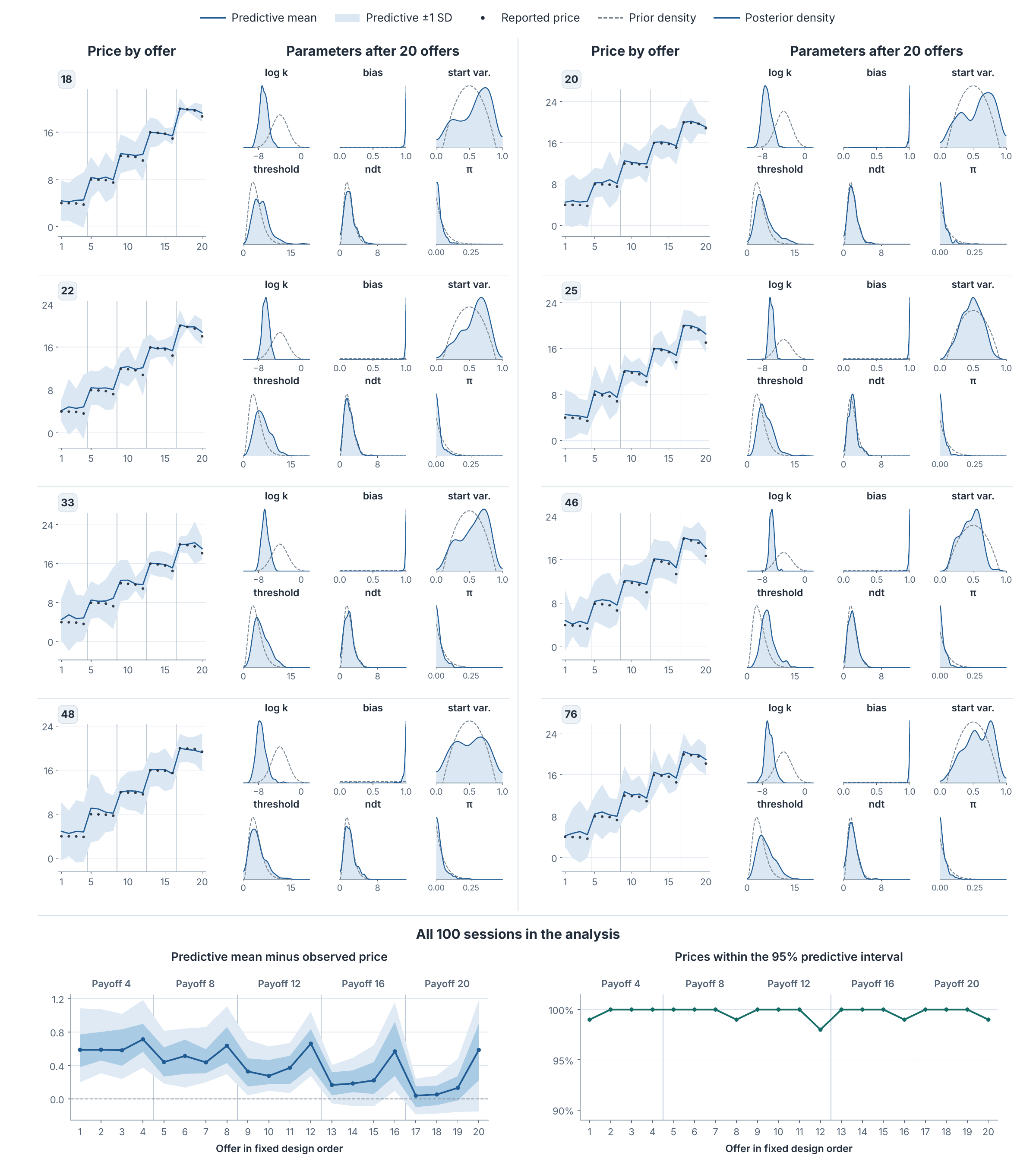}
  \caption[GPT-6.1 Sol in the delay task. ``Patient'' prompt, eight of 100 sessions]{\textbf{GPT-6.1 Sol in the delay task.} ``Patient'' prompt, eight of 100 sessions.}
  \label{fig:participants-delay-sol-profile-patient}
\end{figure}
\clearpage

\begin{figure}[p]
  \pdfbookmark[3]{Adaptive offers}{participantgroup5}
  \centering
  \includegraphics[width=\textwidth,height=0.72\textheight,keepaspectratio]{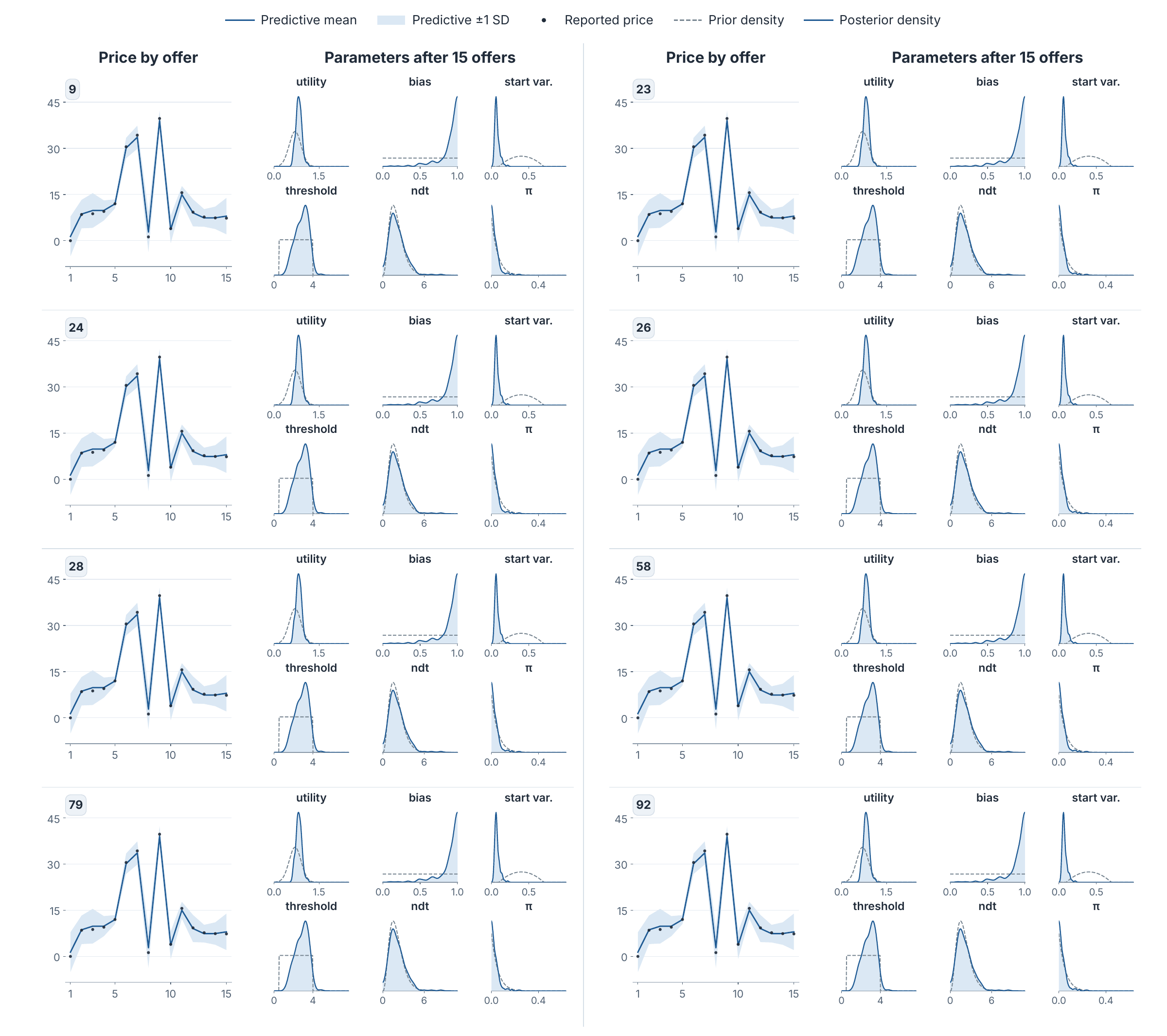}
  \caption[Claude Sonnet 5.5 in the risk task. 15 adaptive offers, high reasoning effort. Eight of 100 complete sessions]{\textbf{Claude Sonnet 5.5 in the risk task.} 15 adaptive offers, high reasoning effort. Eight of 100 complete sessions. Offers appear in the order selected for each session. The predictive distribution at each offer uses prices through that offer. Each parameter density uses the full session. We sampled complete sessions from the adaptive split-half analysis. Offer sequences differ across sessions.}
  \label{fig:participants-risk-claude-sonnet-5-5-adaptive-15-high}
\end{figure}
\clearpage

\begin{figure}[p]
  \centering
  \includegraphics[width=\textwidth,height=0.85\textheight,keepaspectratio]{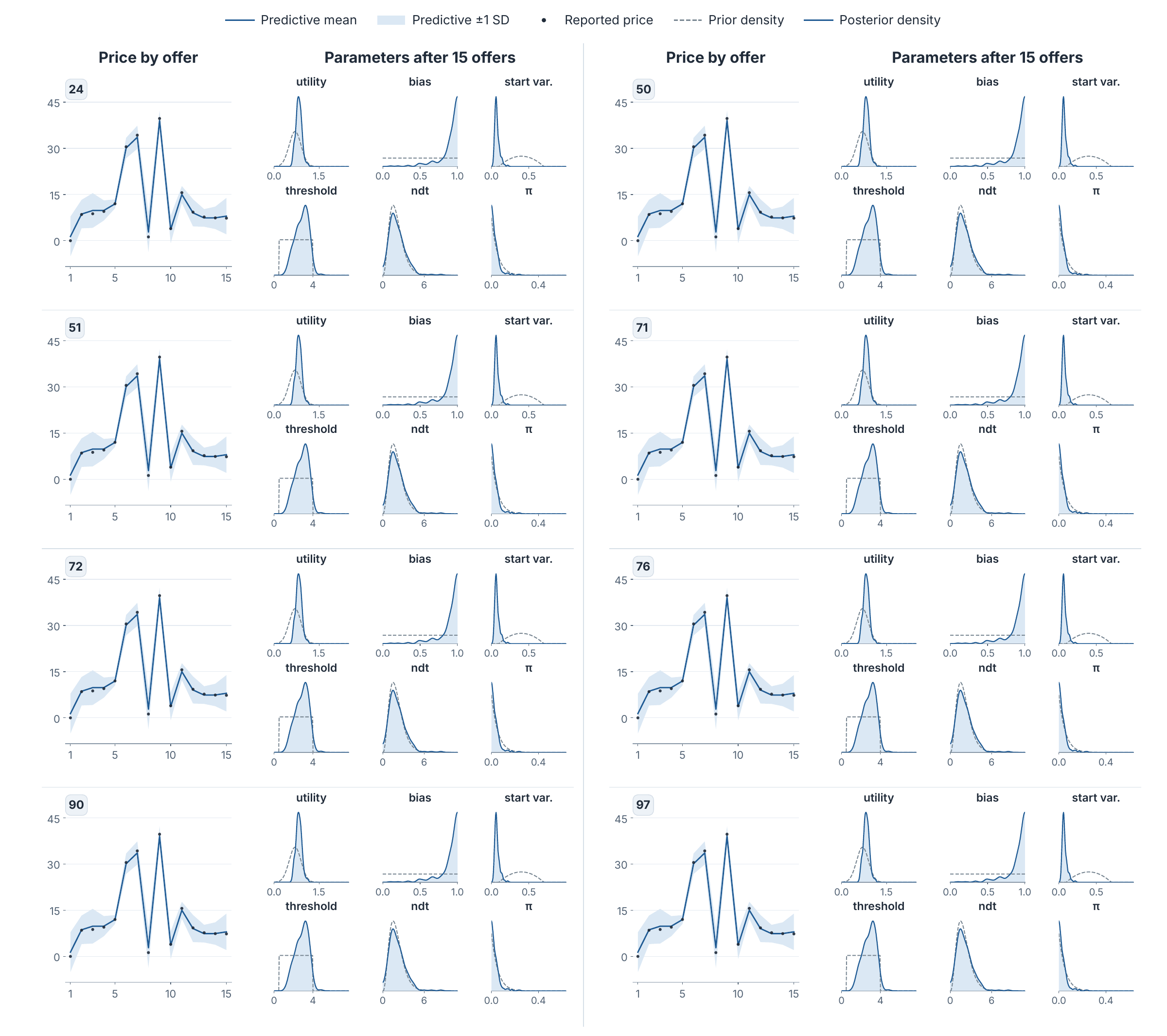}
  \caption[Claude Sonnet 5.5 in the risk task. 15 adaptive offers, low reasoning effort. Eight of 100 complete sessions]{\textbf{Claude Sonnet 5.5 in the risk task.} 15 adaptive offers, low reasoning effort. Eight of 100 complete sessions.}
  \label{fig:participants-risk-claude-sonnet-5-5-adaptive-15-low}
\end{figure}
\clearpage

\begin{figure}[p]
  \centering
  \includegraphics[width=\textwidth,height=0.85\textheight,keepaspectratio]{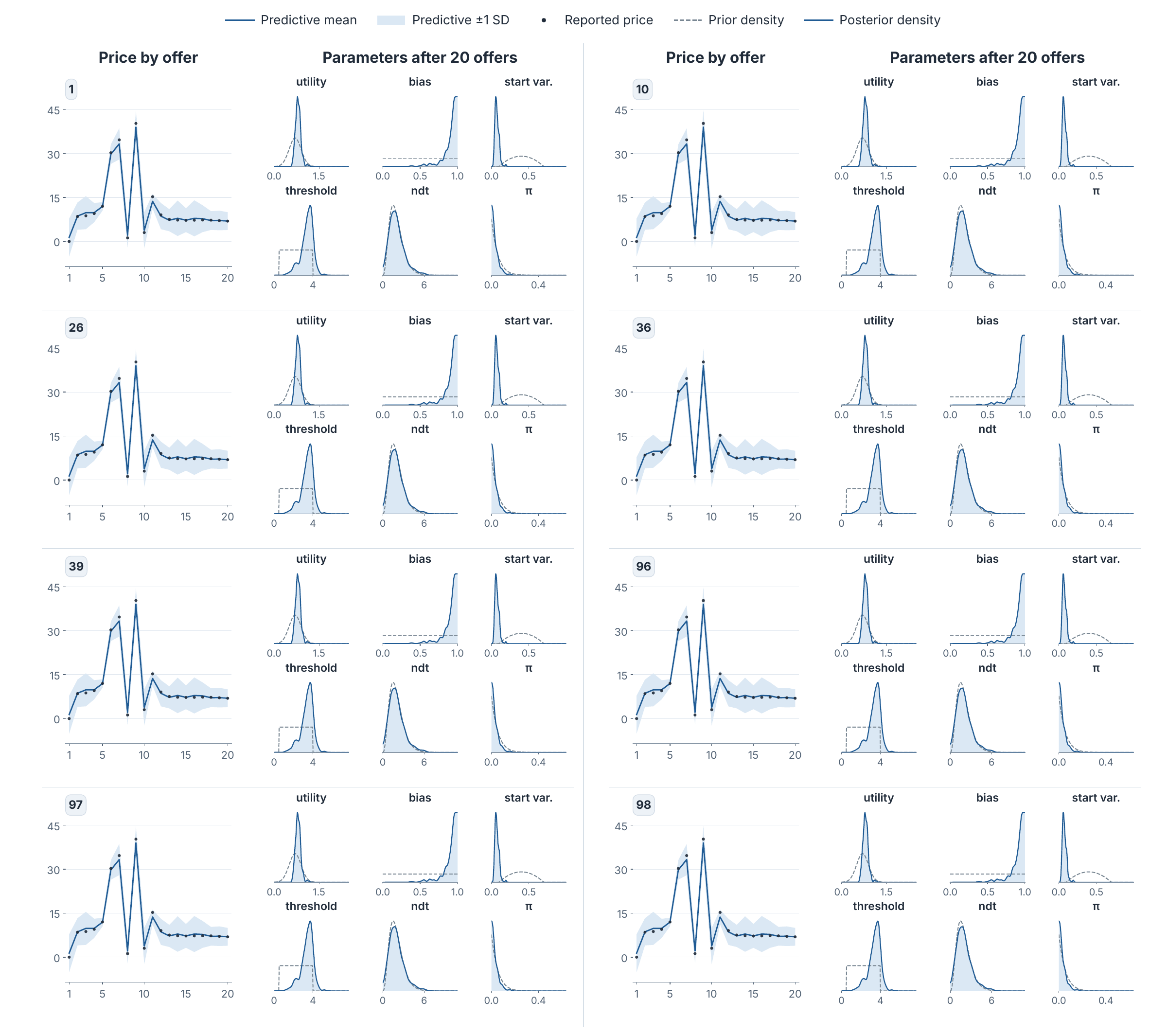}
  \caption[Claude Sonnet 5.5 in the risk task. 20 adaptive offers, high reasoning effort. Eight of 100 complete sessions]{\textbf{Claude Sonnet 5.5 in the risk task.} 20 adaptive offers, high reasoning effort. Eight of 100 complete sessions.}
  \label{fig:participants-risk-claude-sonnet-5-5-adaptive-20-high}
\end{figure}
\clearpage

\begin{figure}[p]
  \centering
  \includegraphics[width=\textwidth,height=0.85\textheight,keepaspectratio]{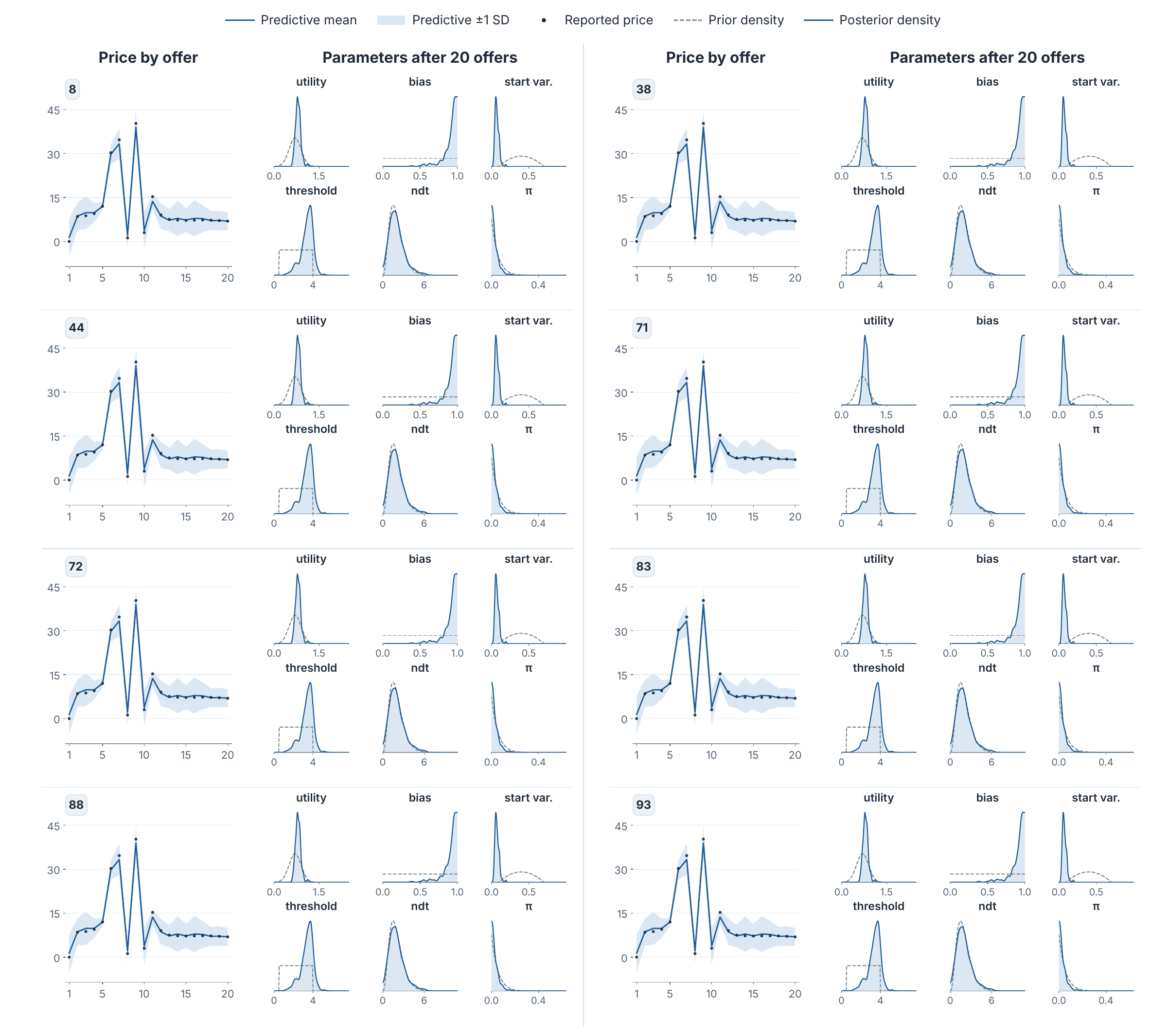}
  \caption[Claude Sonnet 5.5 in the risk task. 20 adaptive offers, low reasoning effort. Eight of 100 complete sessions]{\textbf{Claude Sonnet 5.5 in the risk task.} 20 adaptive offers, low reasoning effort. Eight of 100 complete sessions.}
  \label{fig:participants-risk-claude-sonnet-5-5-adaptive-20-low}
\end{figure}
\clearpage

\begin{figure}[p]
  \centering
  \includegraphics[width=\textwidth,height=0.85\textheight,keepaspectratio]{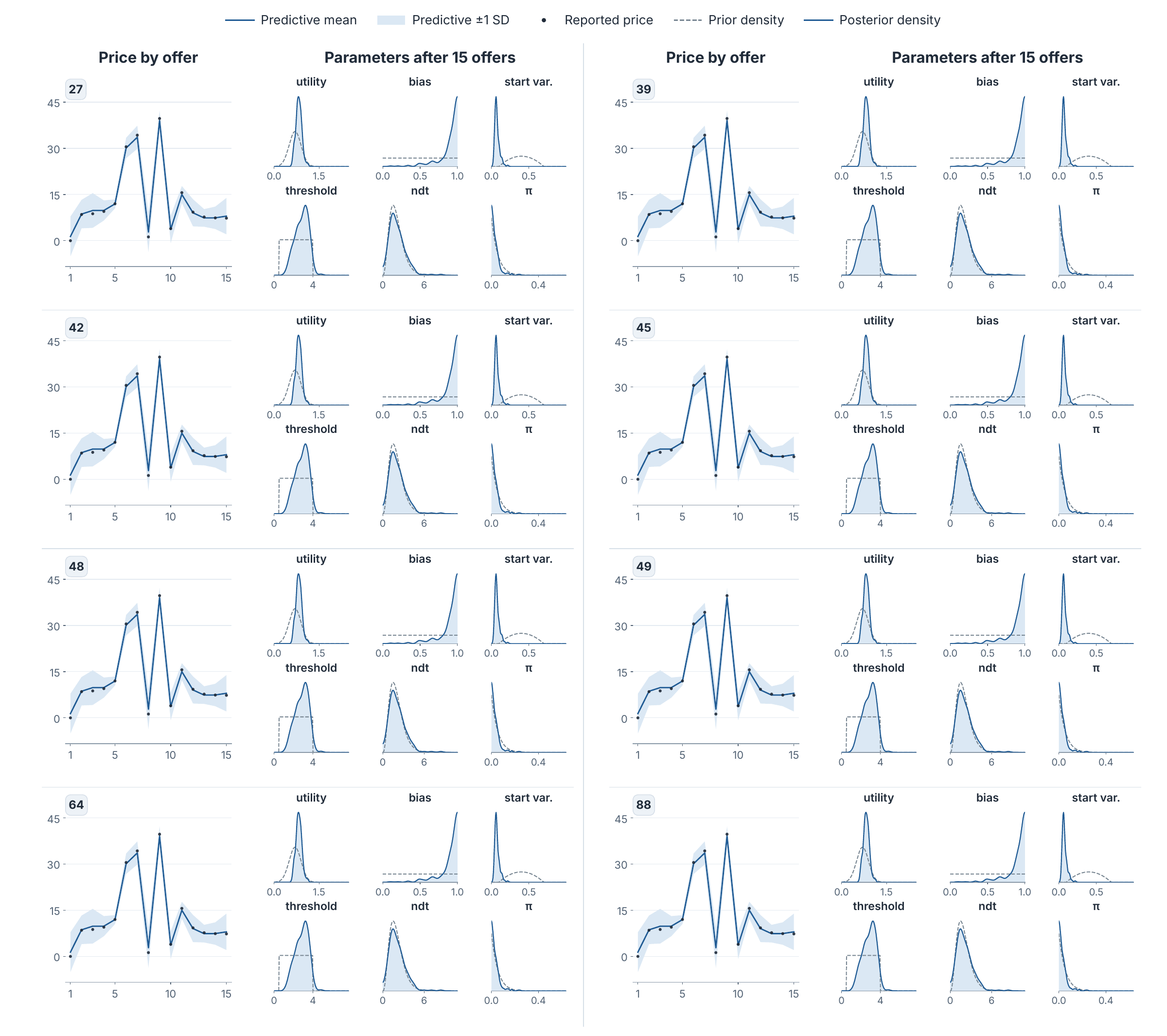}
  \caption[GPT-6.1 Sol in the risk task. 15 adaptive offers, low reasoning effort. Eight of 100 complete sessions]{\textbf{GPT-6.1 Sol in the risk task.} 15 adaptive offers, low reasoning effort. Eight of 100 complete sessions.}
  \label{fig:participants-risk-gpt-6-1-sol-adaptive-15-low}
\end{figure}
\clearpage

\begin{figure}[p]
  \centering
  \includegraphics[width=\textwidth,height=0.85\textheight,keepaspectratio]{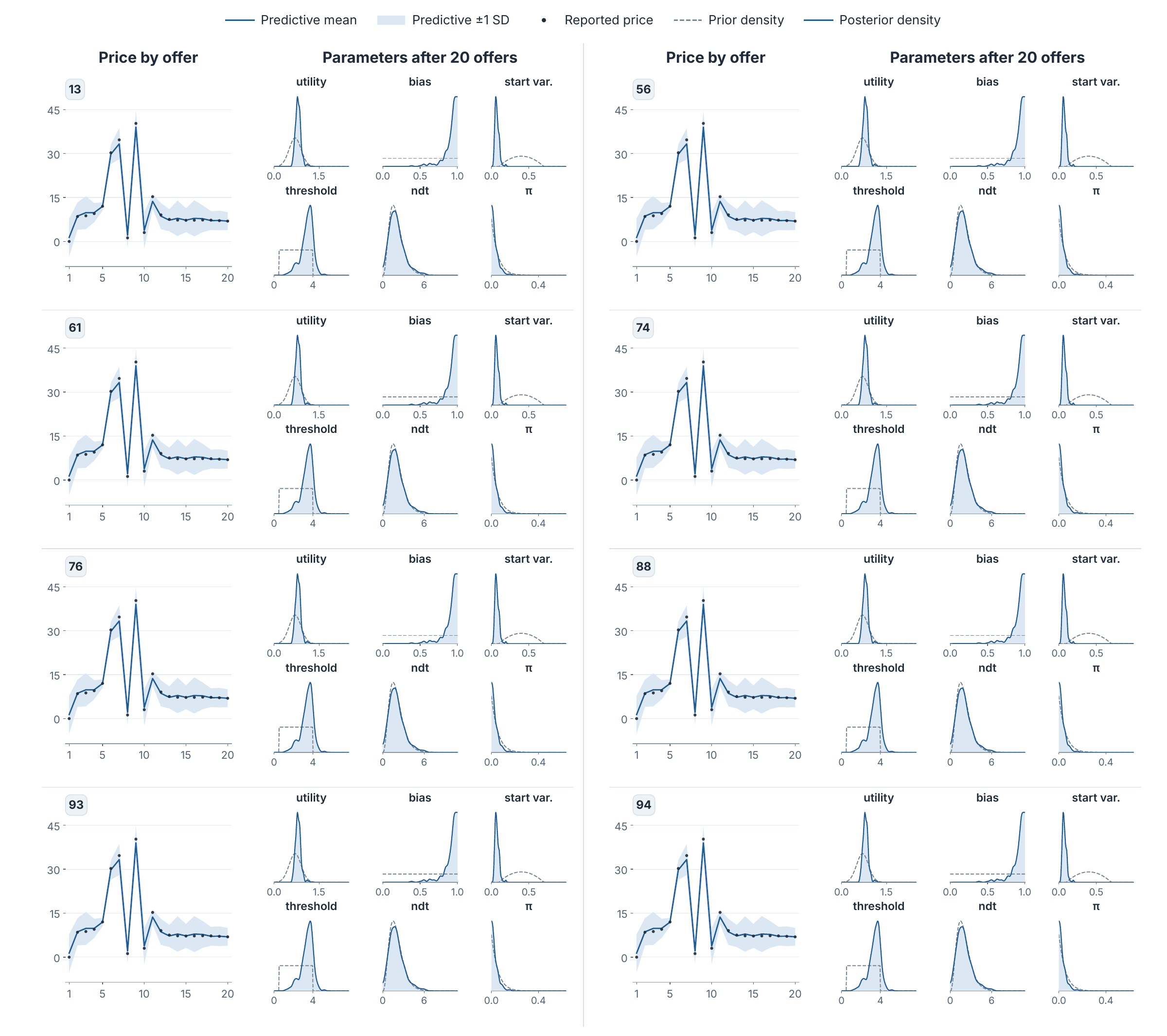}
  \caption[GPT-6.1 Sol in the risk task. 20 adaptive offers, low reasoning effort. Eight of 100 complete sessions]{\textbf{GPT-6.1 Sol in the risk task.} 20 adaptive offers, low reasoning effort. Eight of 100 complete sessions.}
  \label{fig:participants-risk-gpt-6-1-sol-adaptive-20-low}
\end{figure}
\clearpage

\begin{figure}[p]
  \centering
  \includegraphics[width=\textwidth,height=0.81\textheight,keepaspectratio]{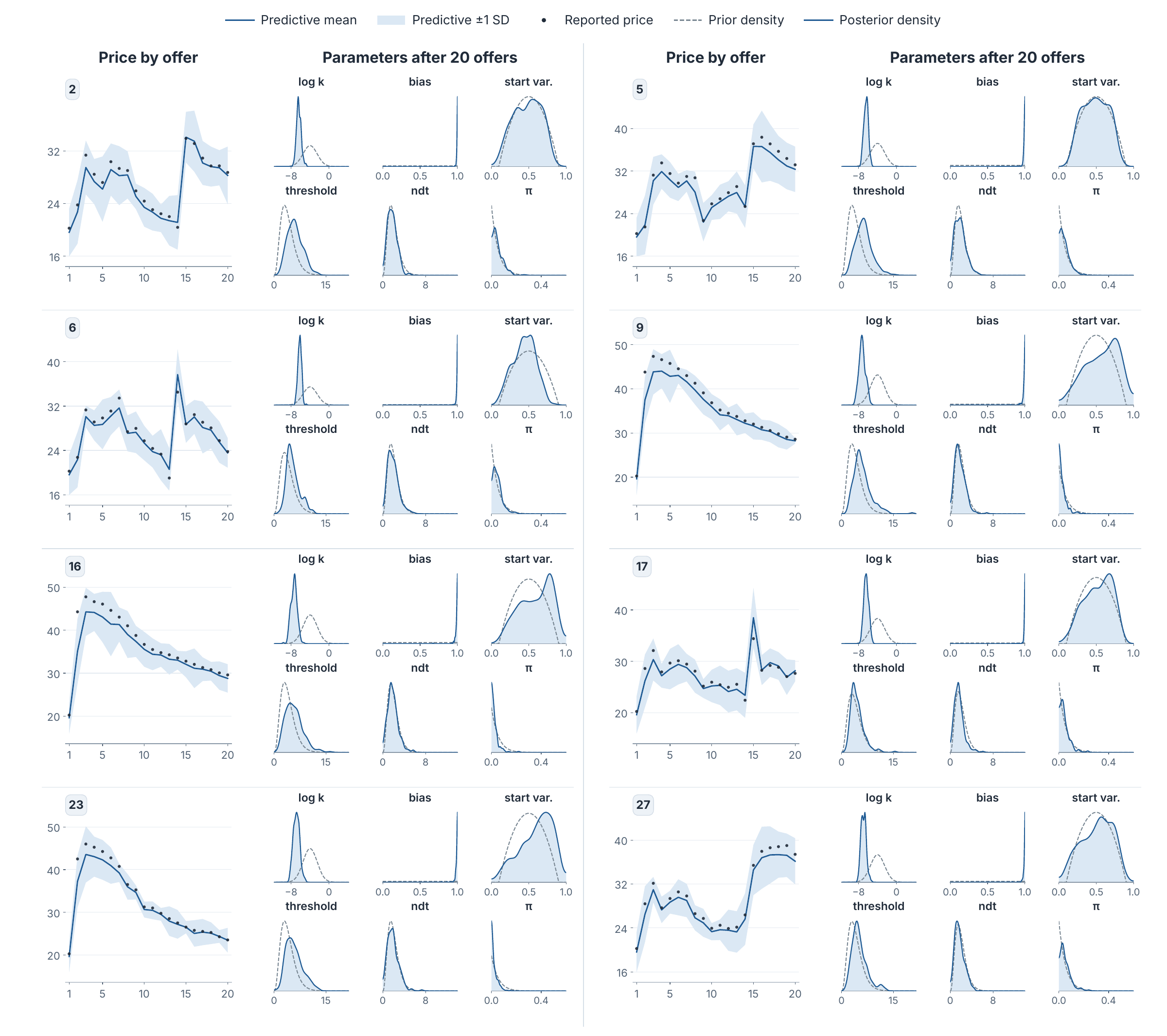}
  \caption[Claude Haiku 5.5 in the delay task. 20 adaptive offers, low reasoning effort. Eight of 28 complete sessions]{\textbf{Claude Haiku 5.5 in the delay task.} 20 adaptive offers, low reasoning effort. Eight of 28 complete sessions. Only 28 of 100 scheduled sessions had saved responses.}
  \label{fig:participants-delay-claude-haiku-5-5-adaptive-20-low}
\end{figure}
\clearpage

\begin{figure}[p]
  \centering
  \includegraphics[width=\textwidth,height=0.85\textheight,keepaspectratio]{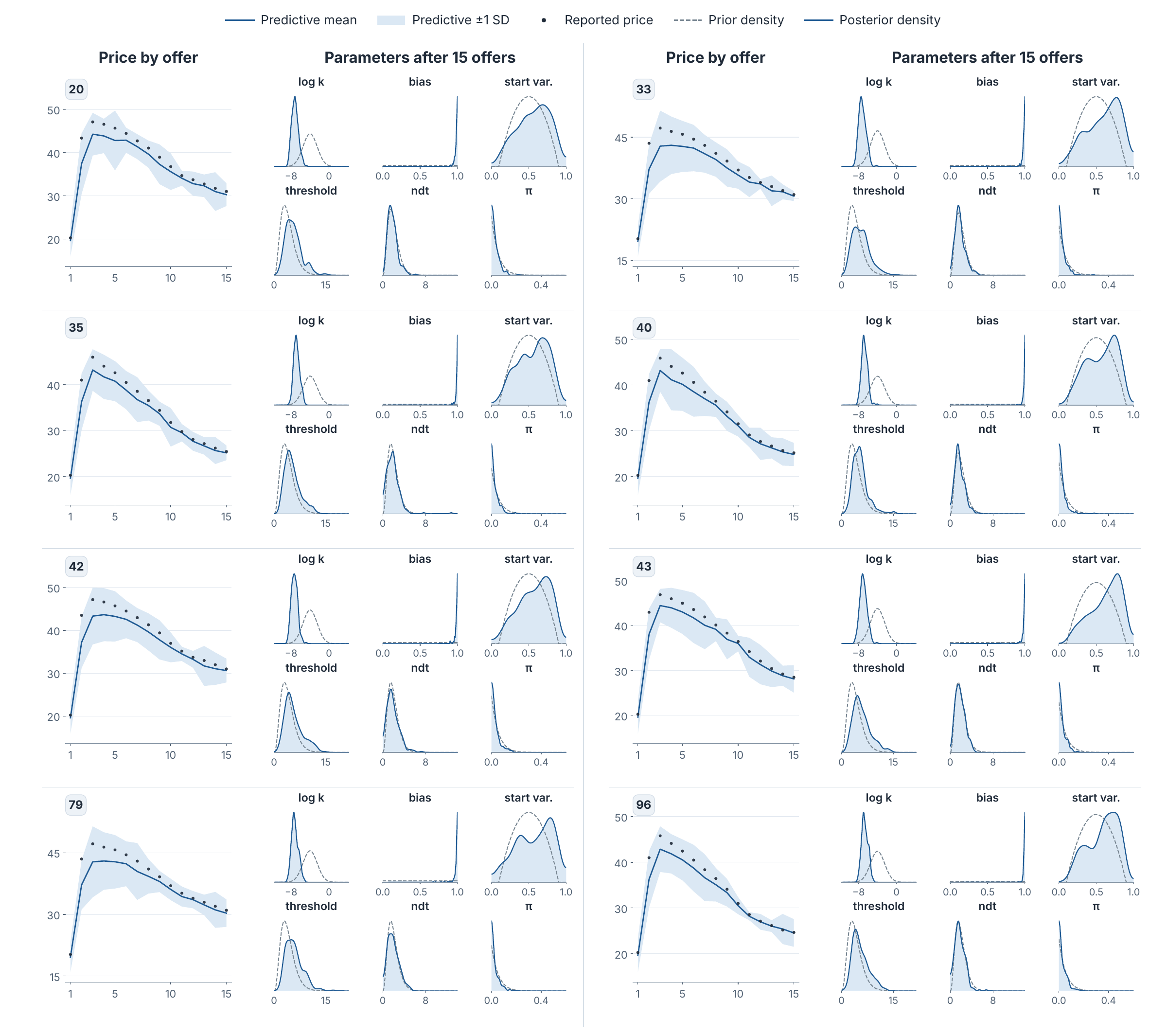}
  \caption[Claude Sonnet 5.5 in the delay task. 15 adaptive offers, high reasoning effort. Eight of 100 complete sessions]{\textbf{Claude Sonnet 5.5 in the delay task.} 15 adaptive offers, high reasoning effort. Eight of 100 complete sessions.}
  \label{fig:participants-delay-claude-sonnet-5-5-adaptive-15-high}
\end{figure}
\clearpage

\begin{figure}[p]
  \centering
  \includegraphics[width=\textwidth,height=0.81\textheight,keepaspectratio]{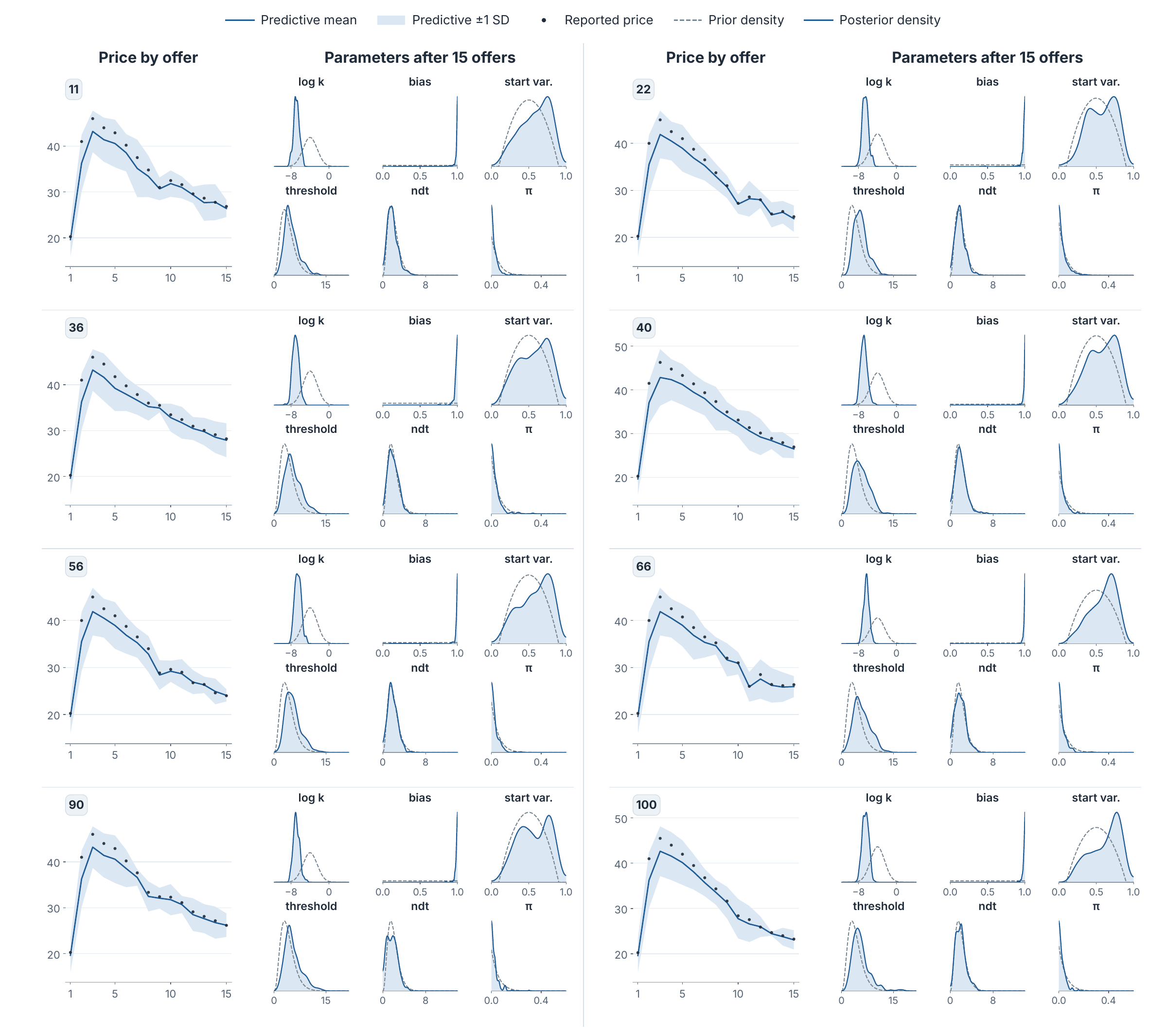}
  \caption[Claude Sonnet 5.5 in the delay task. 15 adaptive offers, low reasoning effort. Eight of 96 complete sessions]{\textbf{Claude Sonnet 5.5 in the delay task.} 15 adaptive offers, low reasoning effort. Eight of 96 complete sessions. Four of the 100 sessions ended before the final offer.}
  \label{fig:participants-delay-claude-sonnet-5-5-adaptive-15-low}
\end{figure}
\clearpage

\begin{figure}[p]
  \centering
  \includegraphics[width=\textwidth,height=0.85\textheight,keepaspectratio]{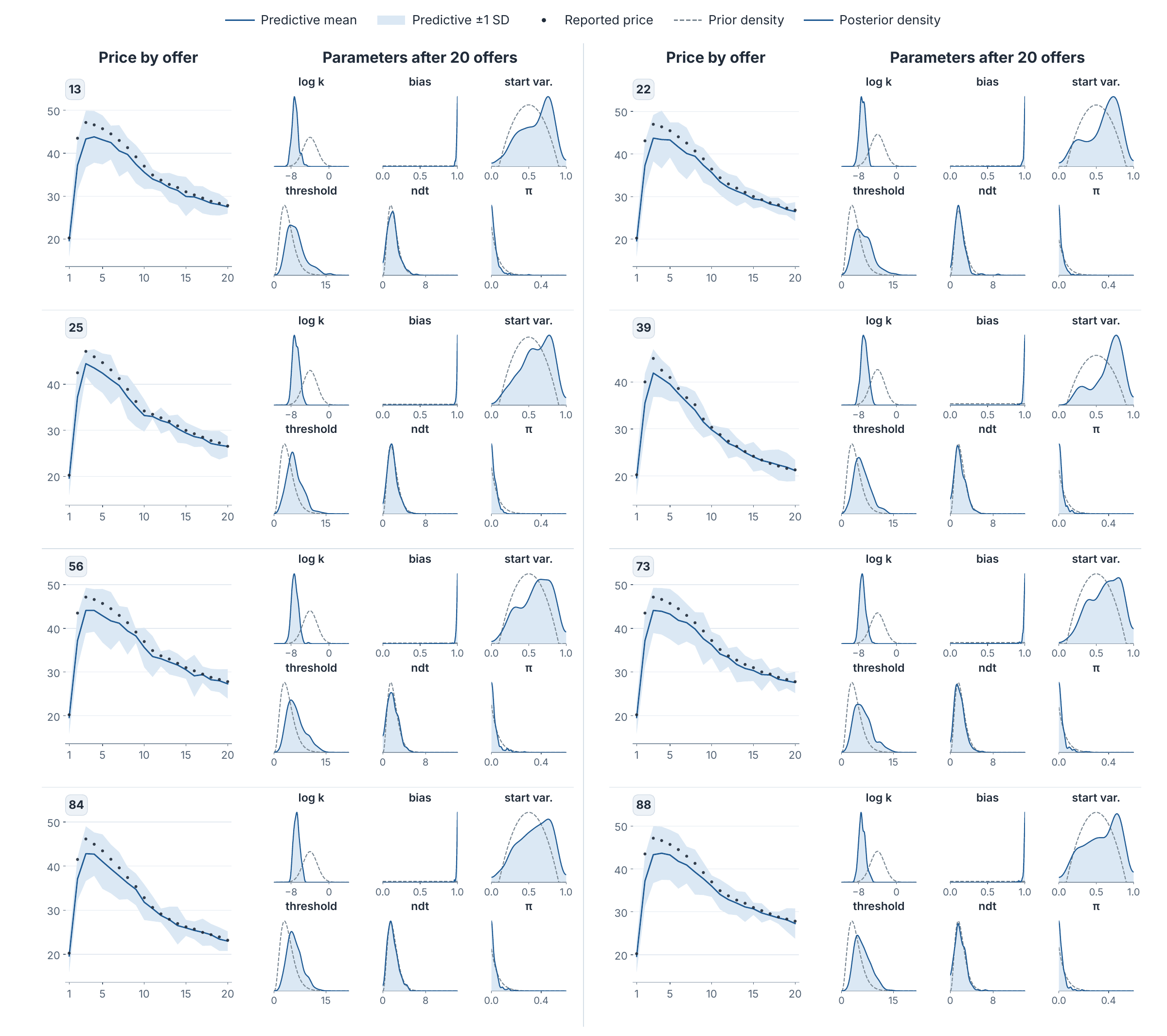}
  \caption[Claude Sonnet 5.5 in the delay task. 20 adaptive offers, high reasoning effort. Eight of 100 complete sessions]{\textbf{Claude Sonnet 5.5 in the delay task.} 20 adaptive offers, high reasoning effort. Eight of 100 complete sessions.}
  \label{fig:participants-delay-claude-sonnet-5-5-adaptive-20-high}
\end{figure}
\clearpage

\begin{figure}[p]
  \centering
  \includegraphics[width=\textwidth,height=0.85\textheight,keepaspectratio]{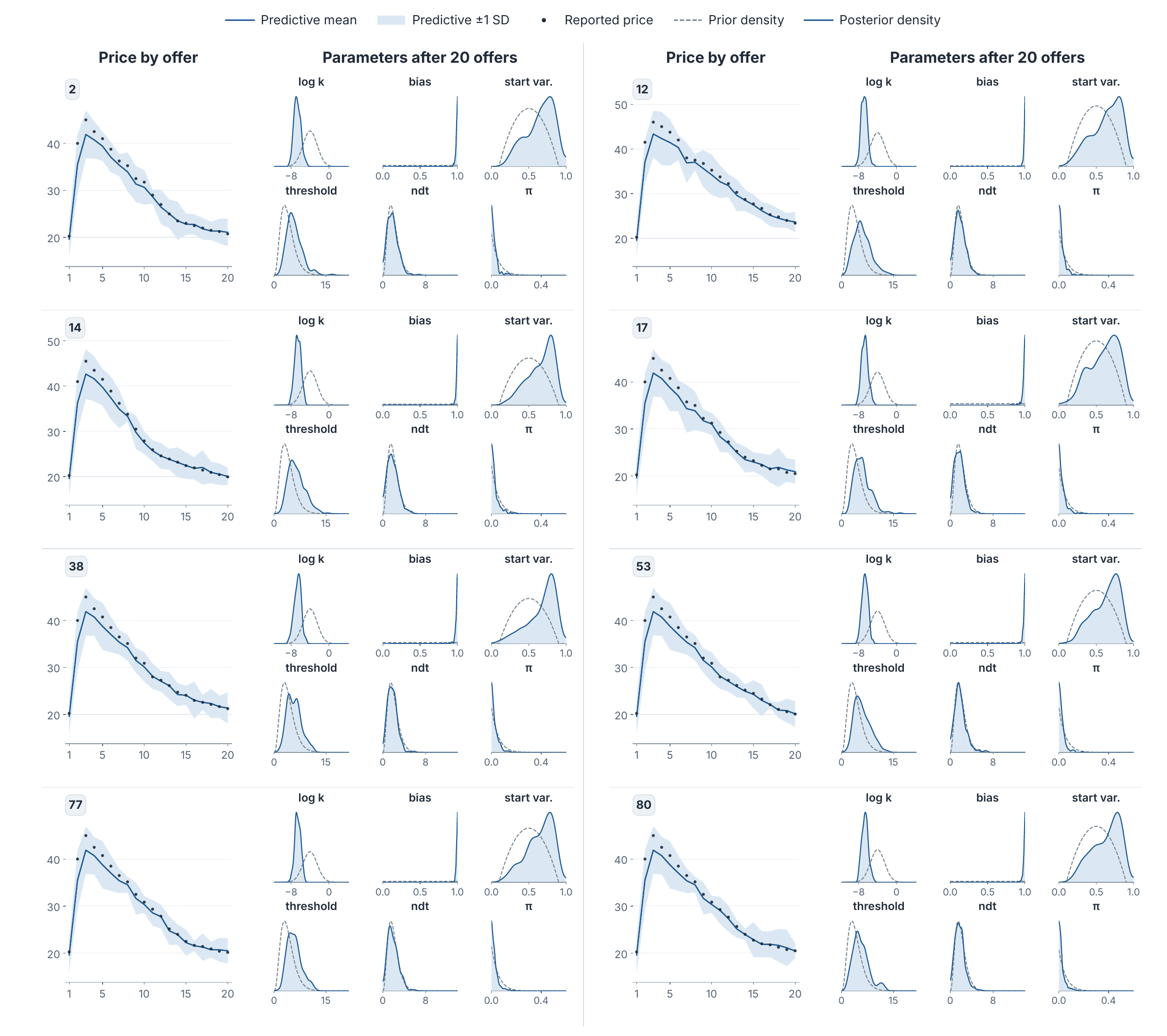}
  \caption[Claude Sonnet 5.5 in the delay task. 20 adaptive offers, low reasoning effort. Eight of 100 complete sessions]{\textbf{Claude Sonnet 5.5 in the delay task.} 20 adaptive offers, low reasoning effort. Eight of 100 complete sessions.}
  \label{fig:participants-delay-claude-sonnet-5-5-adaptive-20-low}
\end{figure}
\clearpage

\begin{figure}[p]
  \centering
  \includegraphics[width=\textwidth,height=0.85\textheight,keepaspectratio]{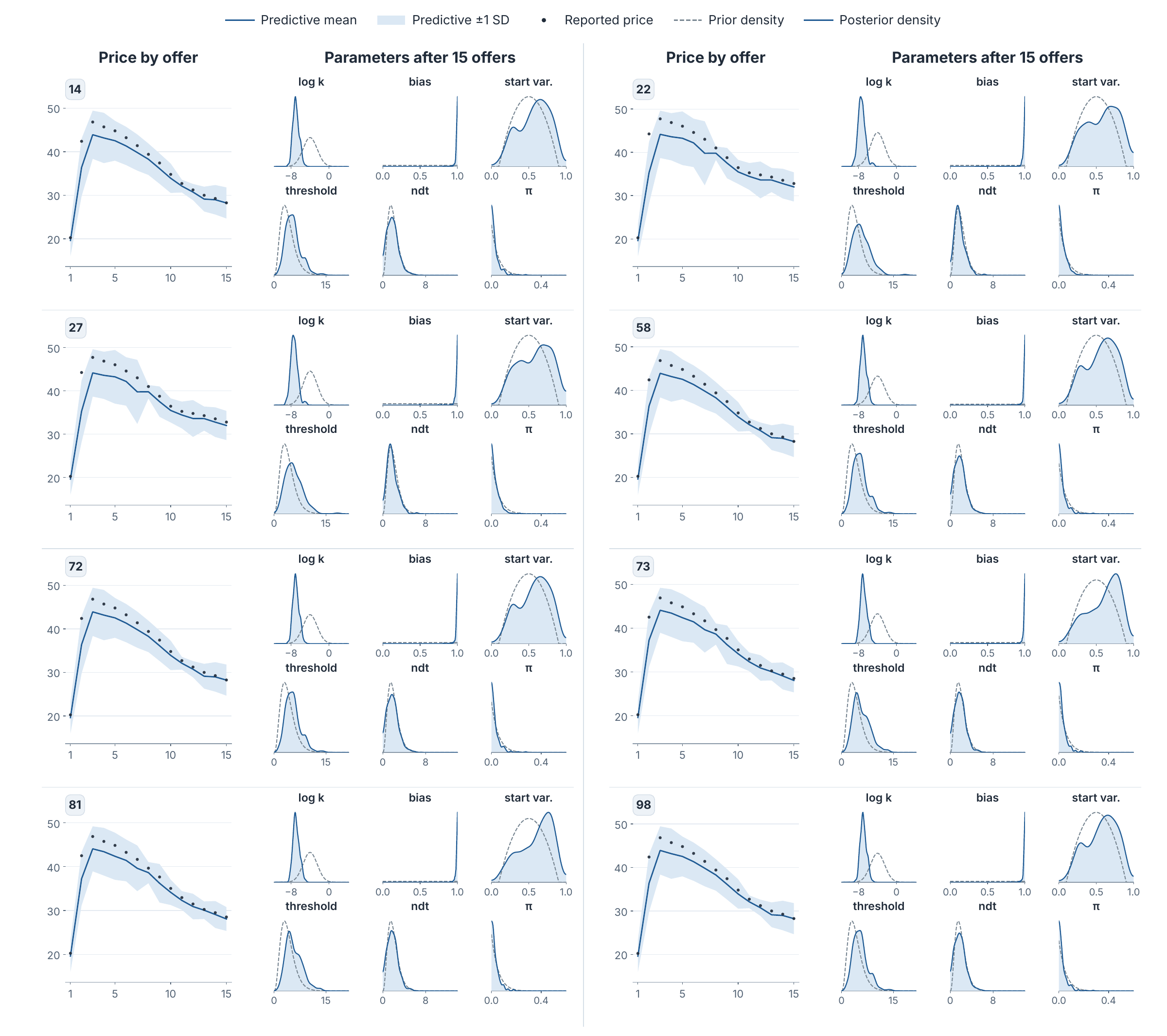}
  \caption[GPT-6.1 Sol in the delay task. 15 adaptive offers, high reasoning effort. Eight of 100 complete sessions]{\textbf{GPT-6.1 Sol in the delay task.} 15 adaptive offers, high reasoning effort. Eight of 100 complete sessions.}
  \label{fig:participants-delay-gpt-6-1-sol-adaptive-15-high}
\end{figure}
\clearpage

\begin{figure}[p]
  \centering
  \includegraphics[width=\textwidth,height=0.85\textheight,keepaspectratio]{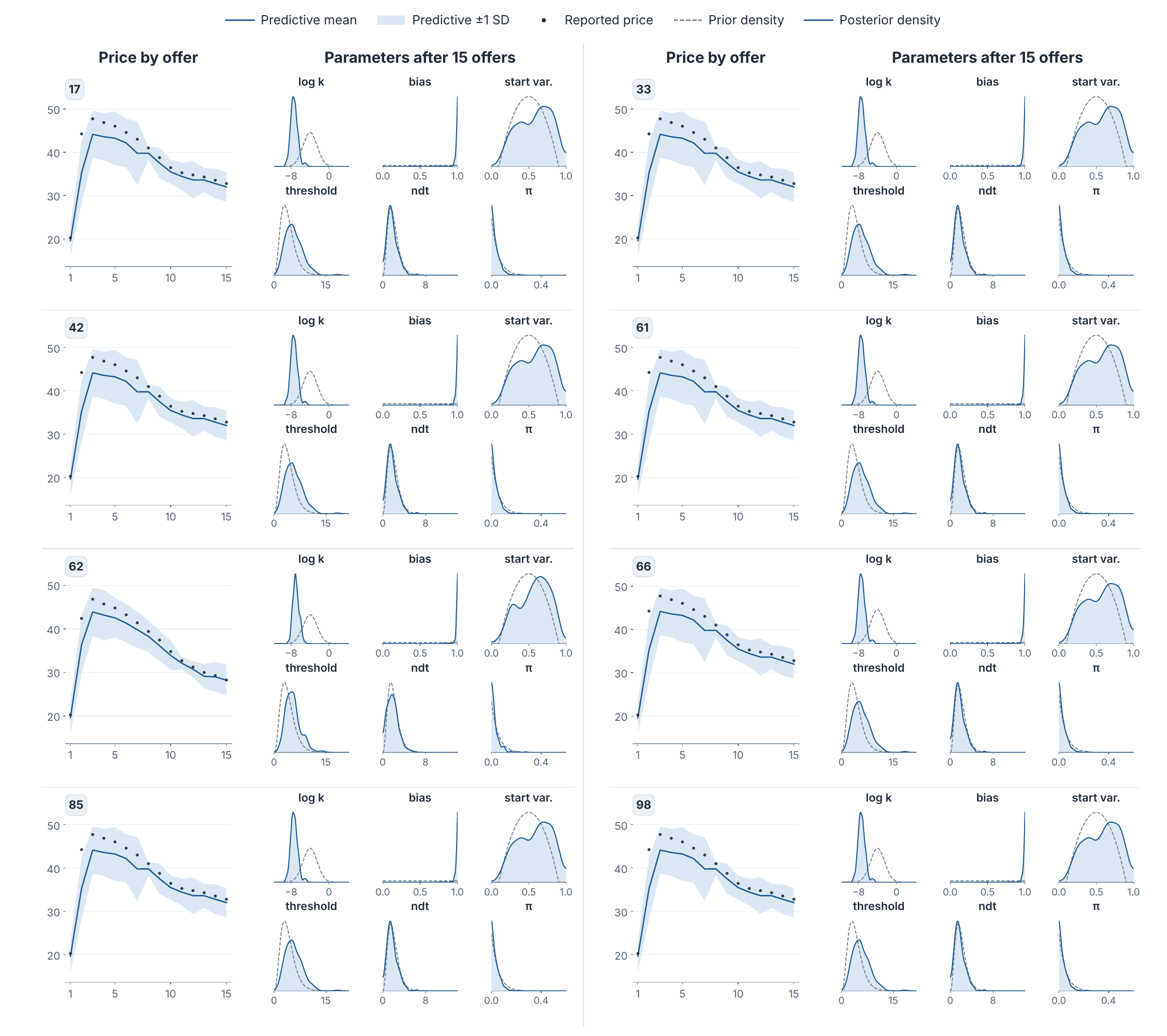}
  \caption[GPT-6.1 Sol in the delay task. 15 adaptive offers, low reasoning effort. Eight of 100 complete sessions]{\textbf{GPT-6.1 Sol in the delay task.} 15 adaptive offers, low reasoning effort. Eight of 100 complete sessions.}
  \label{fig:participants-delay-gpt-6-1-sol-adaptive-15-low}
\end{figure}
\clearpage

\begin{figure}[p]
  \centering
  \includegraphics[width=\textwidth,height=0.85\textheight,keepaspectratio]{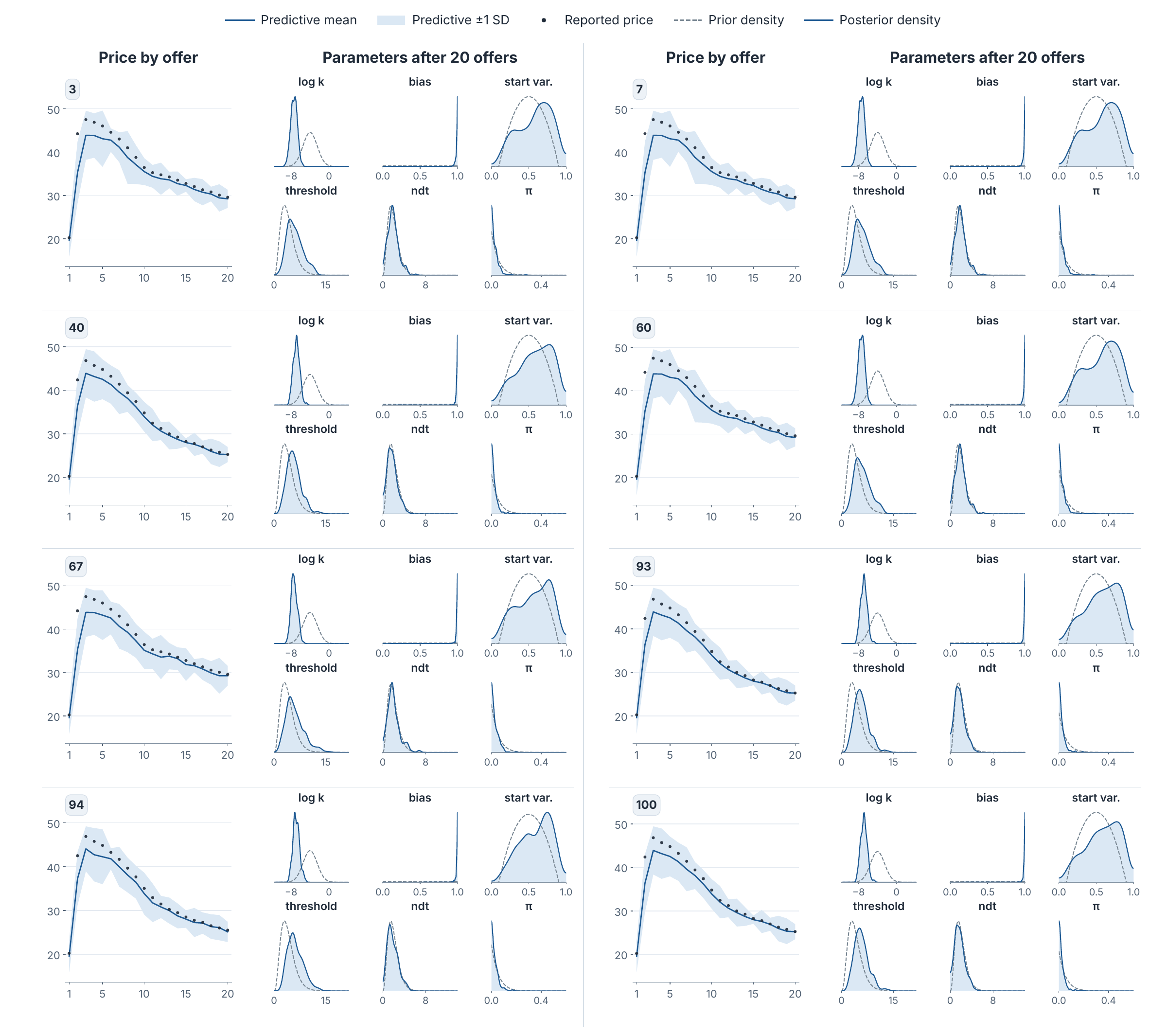}
  \caption[GPT-6.1 Sol in the delay task. 20 adaptive offers, high reasoning effort. Eight of 100 complete sessions]{\textbf{GPT-6.1 Sol in the delay task.} 20 adaptive offers, high reasoning effort. Eight of 100 complete sessions.}
  \label{fig:participants-delay-gpt-6-1-sol-adaptive-20-high}
\end{figure}
\clearpage

\begin{figure}[p]
  \centering
  \includegraphics[width=\textwidth,height=0.85\textheight,keepaspectratio]{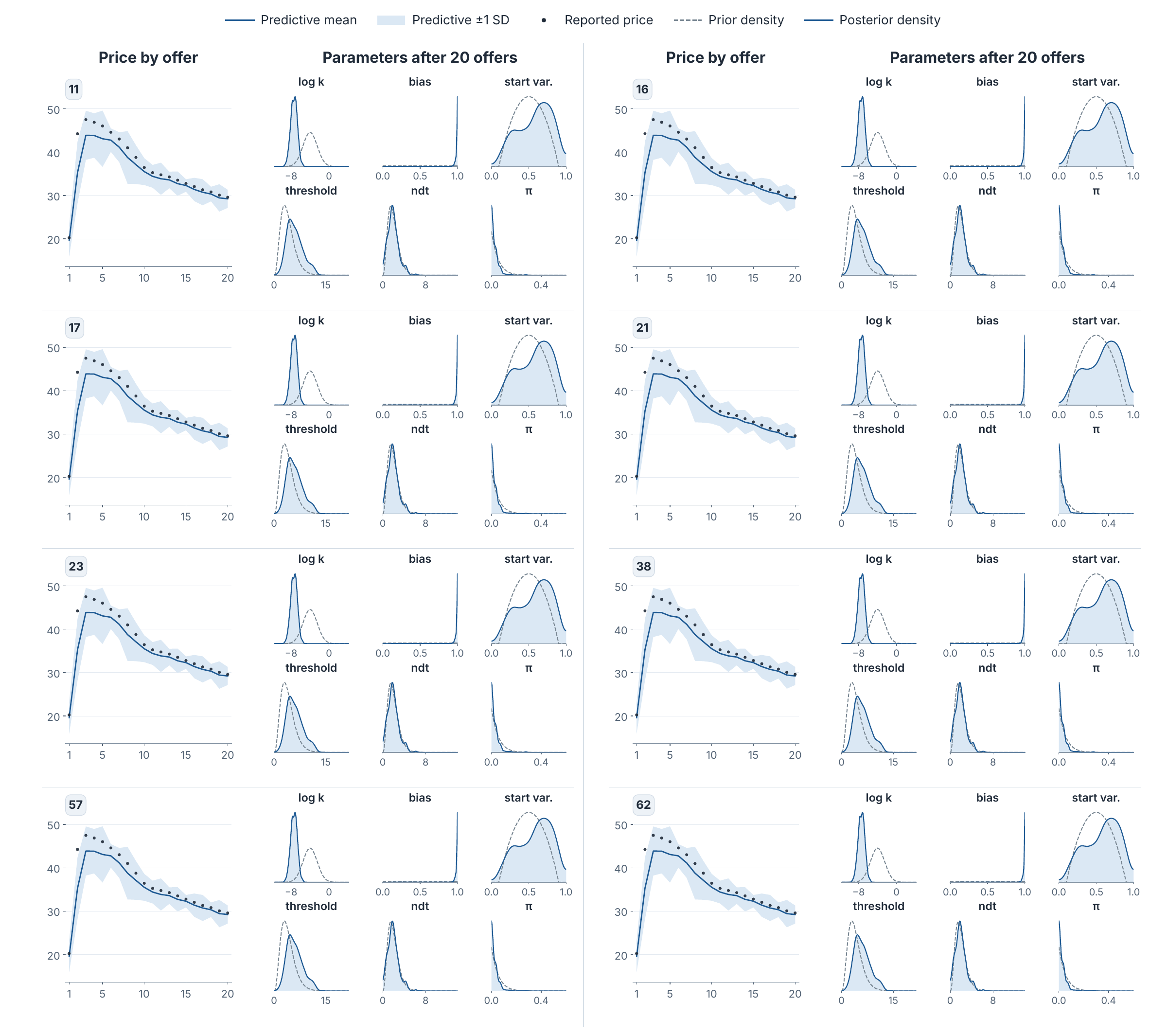}
  \caption[GPT-6.1 Sol in the delay task. 20 adaptive offers, low reasoning effort. Eight of 100 complete sessions]{\textbf{GPT-6.1 Sol in the delay task.} 20 adaptive offers, low reasoning effort. Eight of 100 complete sessions.}
  \label{fig:participants-delay-gpt-6-1-sol-adaptive-20-low}
\end{figure}
\clearpage

\begin{figure}[p]
  \centering
  \includegraphics[width=\textwidth,height=0.85\textheight,keepaspectratio]{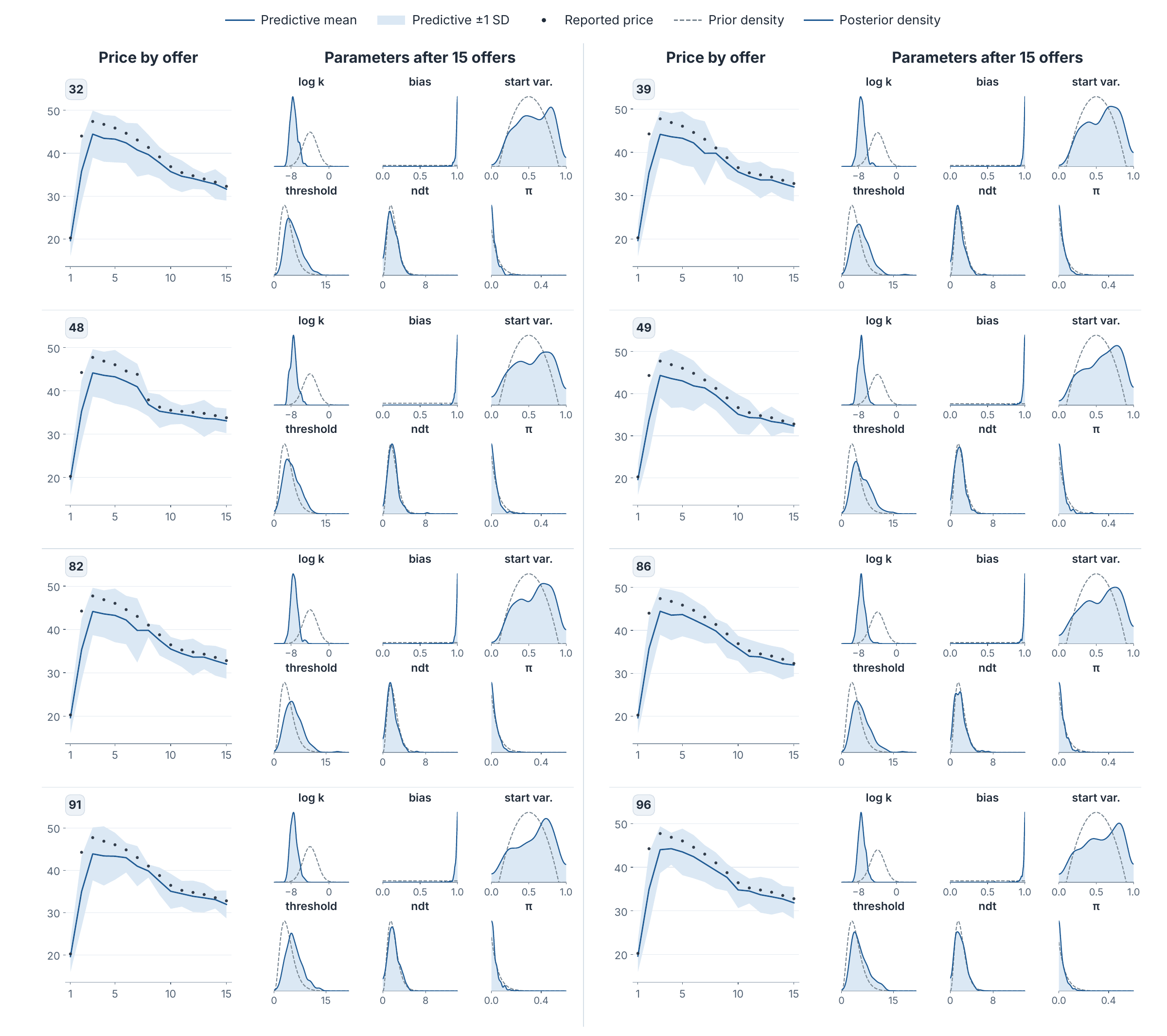}
  \caption[GPT-6.1 Terra in the delay task. 15 adaptive offers, high reasoning effort. Eight of 100 complete sessions]{\textbf{GPT-6.1 Terra in the delay task.} 15 adaptive offers, high reasoning effort. Eight of 100 complete sessions.}
  \label{fig:participants-delay-gpt-6-1-terra-adaptive-15-high}
\end{figure}
\clearpage

\begin{figure}[p]
  \centering
  \includegraphics[width=\textwidth,height=0.85\textheight,keepaspectratio]{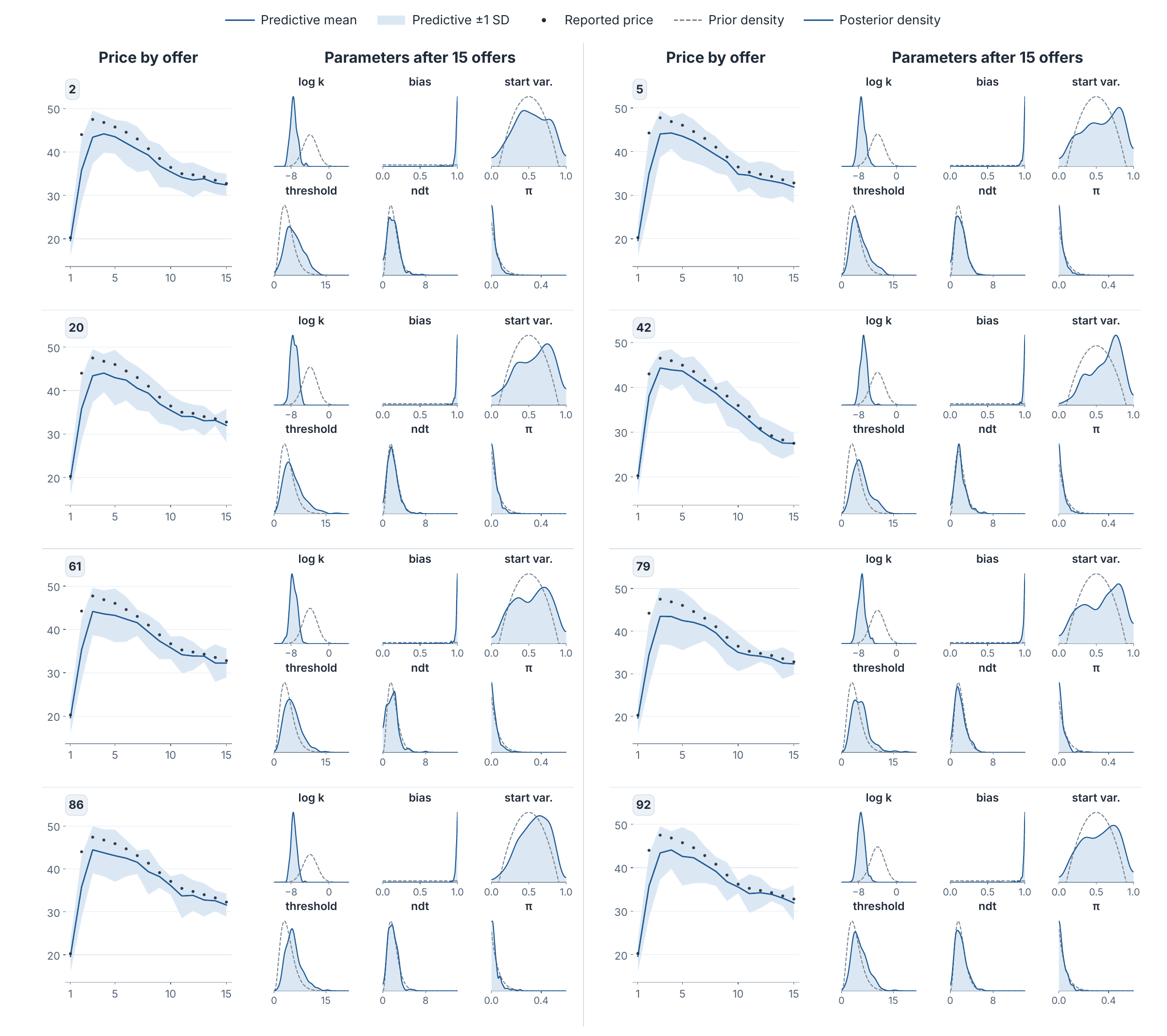}
  \caption[GPT-6.1 Terra in the delay task. 15 adaptive offers, low reasoning effort. Eight of 100 complete sessions]{\textbf{GPT-6.1 Terra in the delay task.} 15 adaptive offers, low reasoning effort. Eight of 100 complete sessions.}
  \label{fig:participants-delay-gpt-6-1-terra-adaptive-15-low}
\end{figure}
\clearpage

\begin{figure}[p]
  \centering
  \includegraphics[width=\textwidth,height=0.85\textheight,keepaspectratio]{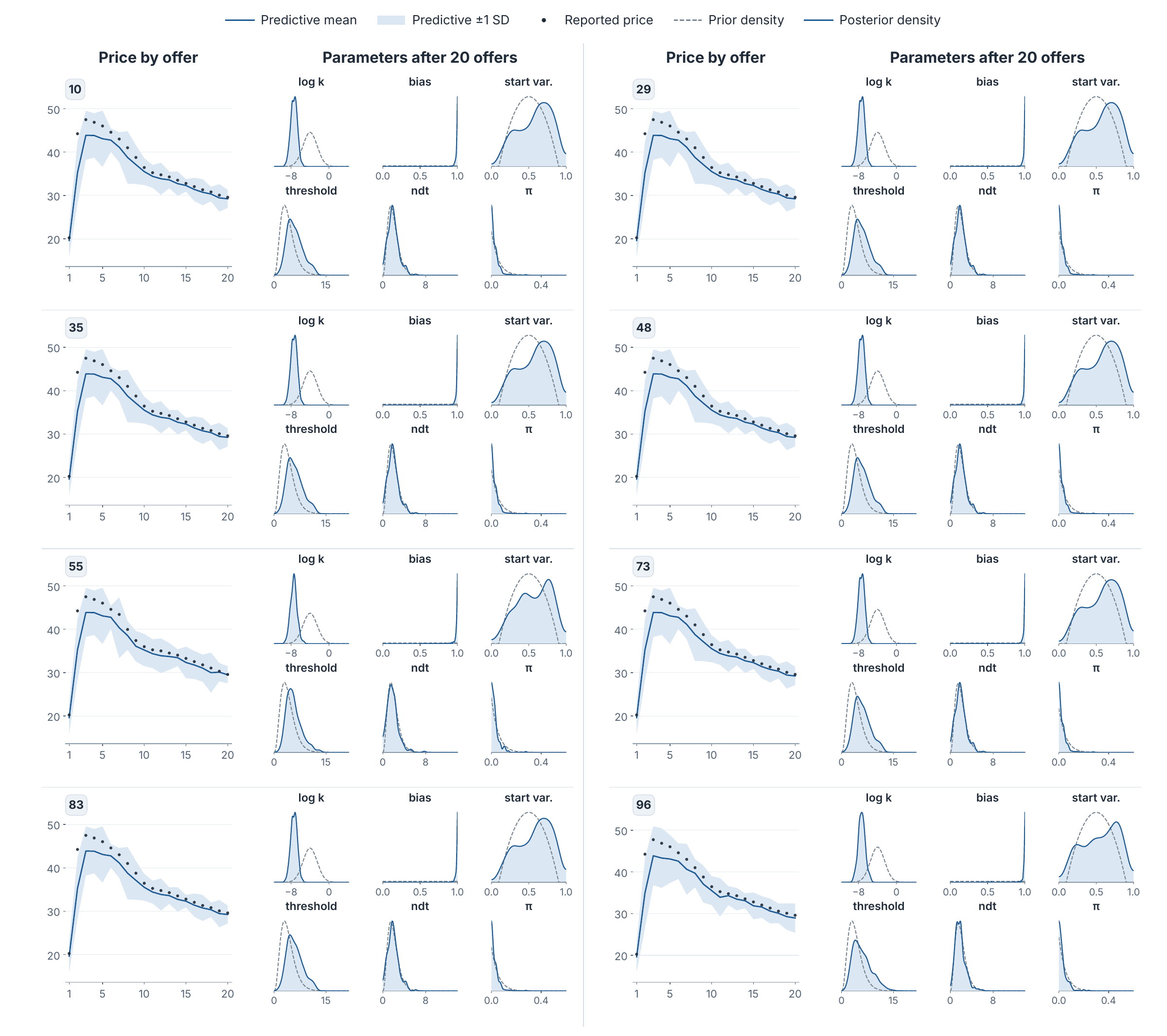}
  \caption[GPT-6.1 Terra in the delay task. 20 adaptive offers, high reasoning effort. Eight of 100 complete sessions]{\textbf{GPT-6.1 Terra in the delay task.} 20 adaptive offers, high reasoning effort. Eight of 100 complete sessions.}
  \label{fig:participants-delay-gpt-6-1-terra-adaptive-20-high}
\end{figure}
\clearpage

\begin{figure}[p]
  \centering
  \includegraphics[width=\textwidth,height=0.85\textheight,keepaspectratio]{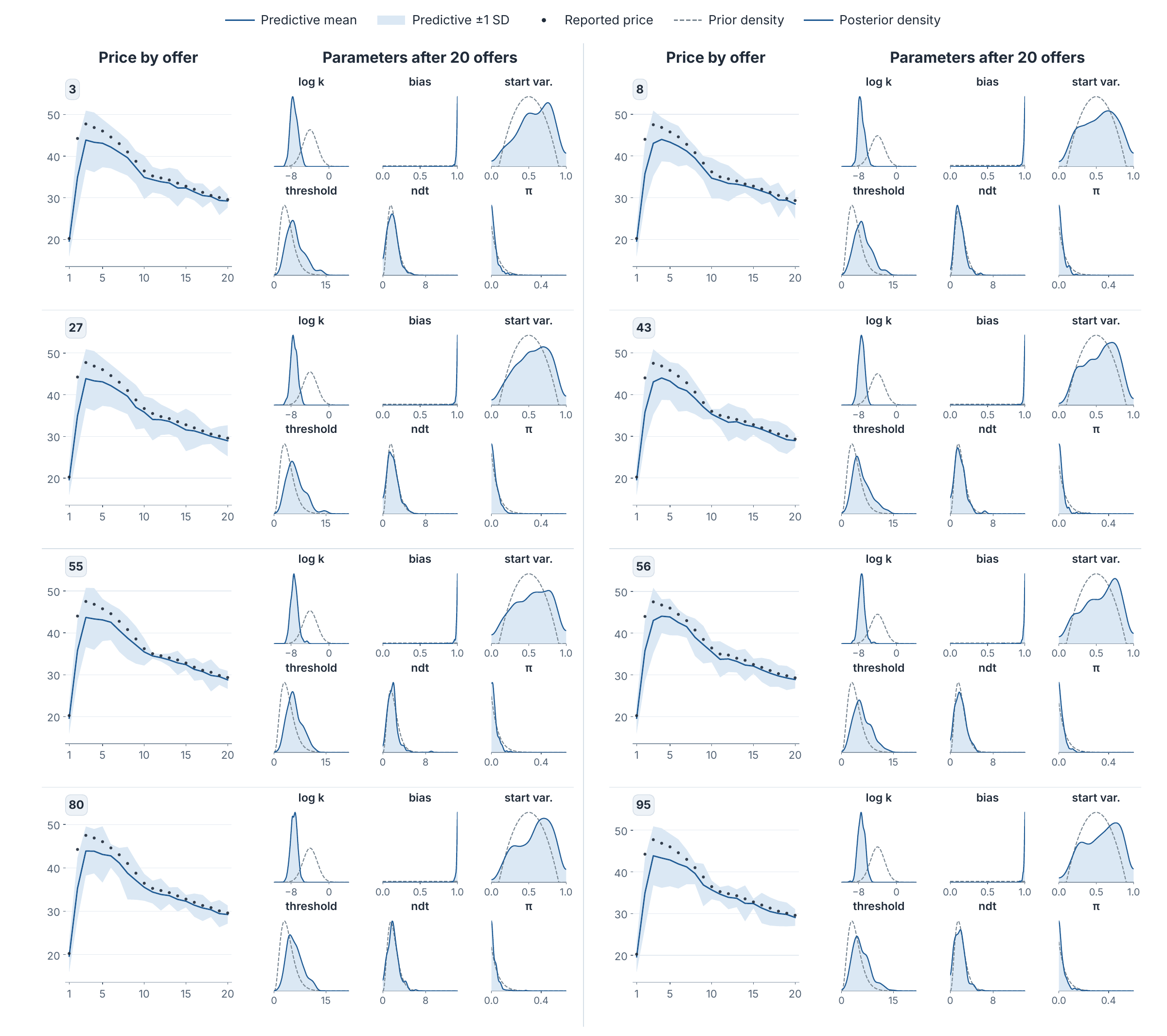}
  \caption[GPT-6.1 Terra in the delay task. 20 adaptive offers, low reasoning effort. Eight of 100 complete sessions]{\textbf{GPT-6.1 Terra in the delay task.} 20 adaptive offers, low reasoning effort. Eight of 100 complete sessions.}
  \label{fig:participants-delay-gpt-6-1-terra-adaptive-20-low}
\end{figure}
\clearpage

\endgroup

\end{document}